%% file: main.tex
\documentclass{arxivtmpl}

\input{commands}

\usepackage[T1]{fontenc}
\input{preamble_arxiv}

\title{GameCUA: Evaluating Computer-Use Agents in Live Game Runtimes}

\cardaffil{um}{University of Michigan}
\cardaffil{ta}{Touchstone AI}
\cardaffil{mit}{MIT}
\cardaffil{princeton}{Princeton University}
\cardaffil{openai}{OpenAI}
\cardaffil{ucla}{UCLA}
\cardaffil{upenn}{University of Pennsylvania}
\cardaffil{cmu}{Carnegie Mellon University}
\cardaffil{stanford}{Stanford University}
\cardaffil{nwu}{Northwestern University}
\cardaffil{toronto}{University of Toronto}
\cardaffil{gatech}{Georgia Tech}
\cardaffil{osu}{The Ohio State University}
\cardaffil{wollongong}{University of Wollongong}
\cardaffil{melbourne}{University of Melbourne}
\cardaffil{umn}{University of Minnesota}
\cardaffil{ucsd}{UC San Diego}
\cardaffil{uiuc}{UIUC}
\cardaffil{bu}{Boston University}
\cardaffil{ucb}{UC Berkeley}
\cardaffil{utaustin}{UT Austin}
\cardaffil{wisc}{UW--Madison}
\cardaffil{ucsb}{UC Santa Barbara}
\cardaffil{cornell}{Cornell University}
\cardaffil{hku}{University of Hong Kong}
\cardaffil{ualberta}{University of Alberta}
\cardaffil{tanew}{Touchstone AI}
\cardaffil{fmls}{FutureMLS}
\cardaffil{ind}{Independent}
\cardaffil{uw}{University of Washington}
\cardaffil{cam}{University of Cambridge}
\cardaffil{waterloo}{University of Waterloo}
\newcommand\equalauthors{%
  \carda{um}{*\,\ding{41}}{Hui~Shen}%
  \carda{um}{*}{Sihan~Xu}%
  \carda{ta}{*}{Zhuhan~Bao}%
  \carda{mit}{*}{Yunge~Wen}%
}
\newcommand\otherauthors{%
  \carda{princeton}{}{Wenhao~Chai}%
  \carda{openai}{}{Zhuoran~Yin}%
  \carda{ucla}{}{Chenyang~Zhao}%
   \carda{ucb}{}{Wenjie~Qu}%
  \carda{mit}{}{Xianbang~Wang}%
  \carda{upenn}{}{Yunta~Hsieh}%
  \carda{ta}{}{Guobin~Zhang}%
  \carda{ta}{}{Xingzhi~Li}%
  \carda{cmu}{}{Changyi~Yang}%
  \carda{ta}{}{Rui~Hu}%
  \carda{stanford}{}{Shatong~Zhu}%
  \carda{ta}{}{Jianing~Ma}%
  \carda{nwu}{}{Zhihan~Liu}%
  \carda{tanew}{}{Jiawen~Bao}%
  \carda{toronto}{}{Danni~Luo}%
  \carda{gatech}{}{Xuesong~Ye}%
  \carda{ta}{}{Mengyao~Wen}%
  \carda{ta}{}{Xin~Xu}%
  \carda{osu}{}{Qifeng~Chen}%
  \carda{osu}{}{Jingxuan~Zhang}%
  \carda{wollongong}{}{Tongfei~Wang}%
  \carda{ta}{}{Mengjiao~Liu}%
  \carda{gatech}{}{Yichi~Chen}%
  \carda{ta}{}{Xunuo~Xie}%
  \carda{melbourne}{}{Shenyi~Wang}%
  \carda{ta}{}{Xinyu~Wang}%
  \carda{ta}{}{Xin~Jin}%
  \carda{ta}{}{Yu~Zheng}%
  \carda{ucla}{}{Ruoyu~He}%
  \carda{umn}{}{Zaifu~Zhan}%
  \carda{um}{}{Chenwei~Wu}%
  \carda{um}{}{Minkyoung~Cho}%
  \carda{um}{}{Hei~Ting~(Una)~Chan}%
  \carda{um}{}{Zesen~Zhao}
  \carda{gatech}{}{Zhengshen~He}%
  \carda{um}{}{Boyuan~Zheng}%
  \carda{um}{}{Muhammad~Khaquan}%
  \carda{um}{}{Omer~Tafveez}%
  \carda{ucsd}{}{Zihan~Huang}%
  \carda{ucla}{}{Zongnan~Bao}%
  \carda{ucsd}{}{Mingyu~Jin}%
  \carda{ta}{}{Wenze~Cui}%
  \carda{mit}{}{Yifeng~Liu}%
  \carda{uiuc}{}{Yuqing~Jian}%
  \carda{cmu}{}{Yangmin~Li}%
  \carda{bu}{}{Ping~Zhang}%
  \carda{ucb}{}{Xutao~Ma}%
  \carda{gatech}{}{Kejing~Xia}%
  \carda{cmu}{}{Qiuyi~Ding}%
  \carda{utaustin}{}{Jirong~Yang}%
  \carda{wisc}{}{Runduo~Ma}%
  \carda{uiuc}{}{Jisen~Li}%
  \carda{ta}{}{Simo~Zhang}%
  \carda{upenn}{}{Ziyu~Liu}%
  \carda{ucsb}{}{Zhen~Zhang}%
  \carda{cornell}{}{Qiao~Xiao}%
  \carda{osu}{}{Zhongwei~Wan}%
  \carda{osu}{}{Xin~Wang}%
  \carda{hku}{}{Jing~Xiong}%
  \carda{ta}{}{Minchen~Luo}%
    \carda{uw}{}{Ruoke~Zhang}%
  \carda{hku}{}{Hengyuan~Zhang}%
  \carda{stanford}{}{Xiaoyin~Qu}%
  \carda{ta}{}{Yuanshuo~Lu}%
  \carda{ta}{}{Xing~Wei}%
  \carda{ta}{}{Yuwei~Fang}%
  \carda{hku}{}{Chaofan~Tao}%
  \carda{waterloo}{}{Yuxuan~Zhang}%
  \carda{mit}{}{Rui~Sun}%
  \carda{cam}{}{Yinhong~Liu}%
  \carda{fmls}{}{Zhongzhu~Zhou}%
  \carda{ualberta}{}{Xi~Ye}%
  \carda{cmu}{}{Haizhong~Zheng}%
  \carda{ind}{}{Qibing~Ren}%
  \carda{osu}{}{Mi~Zhang}%
  \carda{hku}{}{Ngai~Wong}%
  \carda{ucsd}{}{Julian~McAuley}%
  \carda{nwu}{\ding{41}}{Zhaoran~Wang}%
}

\hypersetup{pdftitle={GameCUA: Evaluating Computer-Use Agents in Live Game Runtimes},pdfauthor={Hui Shen et al.}}

\begin{document}

\makeatletter\gdef\@author{{\Authfont GameCUA Team}}\makeatother
\maketitle

\thispagestyle{firstpagestyle}

\input{sec_arxiv/0_abstract}
\vspace{8pt}\teaserfigure{\includegraphics[width=\linewidth]{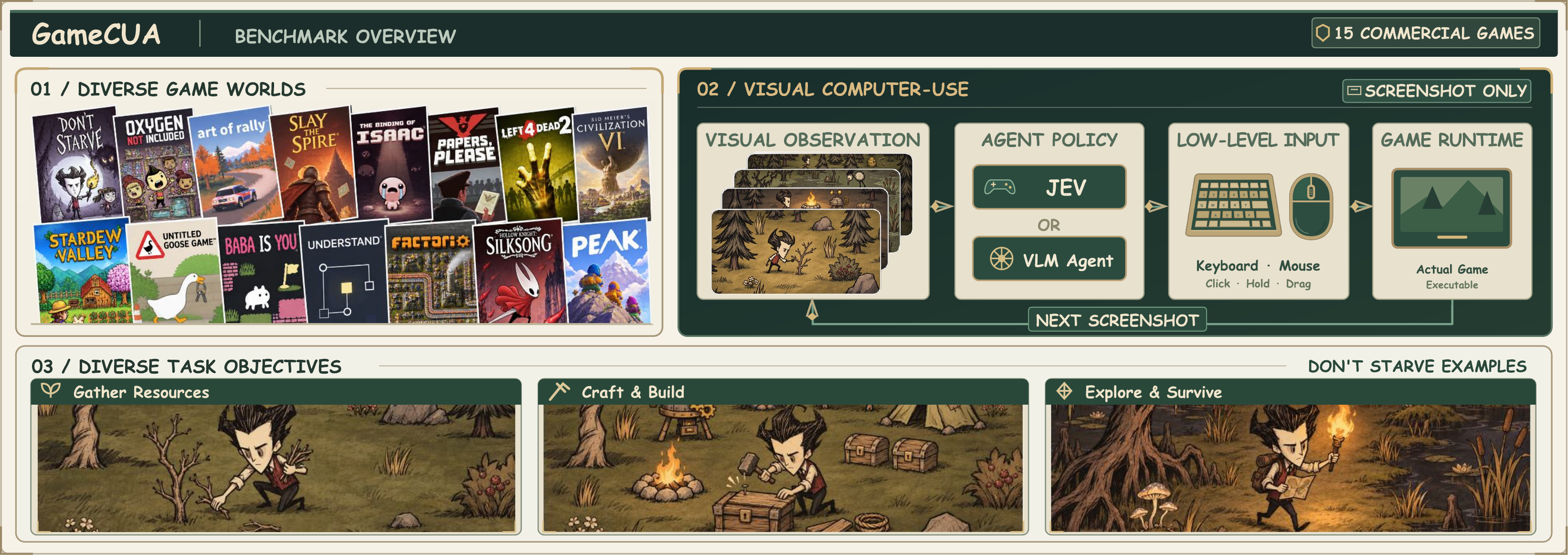}}{\textbf{Overview of GameCUA.} 15 game worlds; agents act from screenshots through keyboard, mouse, or controller. Example tasks from \textit{Don't Starve}. \label{fig:teaser}}\vfill

\clearpage
\section*{Author list}
{\setlength{\parindent}{0pt}\raggedright\sffamily
\patchcmd{\carda}{\vspace{5pt}}{\vspace{2pt}}{}{\PackageError{gamecua}{Could not set author-card spacing}{}}%
\vspace{0.5em}\authorcards{4}{\equalauthors}\vspace{0.5em}
\authorcards{4}{\otherauthors}\vspace{0.5em}
{\fontsize{8.5}{11.5}\selectfont\color{ggrey}* Equal contribution.\quad \ding{41} Corresponding authors.\quad \\Zhuoran Yin contributed to this work independently and in his personal capacity, not as part of his role at OpenAI\par}}
\vspace{1.2em}
\input{sec_arxiv/1_intro}

\clearpage
\setcounter{tocdepth}{2}
\begingroup
\hypersetup{linkcolor=black}
\tableofcontents
\endgroup
\clearpage

\input{sec_arxiv/2_related}
\input{sec_arxiv/3_benchmark}

\input{sec_arxiv/4_protocol}

\input{sec_arxiv/5_observations}

\input{sec_arxiv/6_evaluation}
\input{sec_arxiv/7_conclusion}
\input{sec_arxiv/8_LLM_Statement}

\clearpage
\bibliography{main}

\clearpage
\appendix
\input{sec_arxiv/appx/00_contents}
\input{sec_arxiv/appx/A_games}

\input{sec_arxiv/appx/B_rubrics}
\input{sec_arxiv/appx/C_weights}
\input{sec_arxiv/appx/D_execution}
\input{sec_arxiv/appx/E_review}
\input{sec_arxiv/appx/F_coverage}
\input{sec_arxiv/appx/G_errors}
\input{sec_arxiv/appx/H_cases}
\input{sec_arxiv/appx/I_comparison}

\end{document}

%% file: commands.tex
\usepackage{fontawesome5}

\def\1{\bm{1}}

\DeclareMathAlphabet{\mathsfit}{\encodingdefault}{\sfdefault}{m}{sl}
\SetMathAlphabet{\mathsfit}{bold}{\encodingdefault}{\sfdefault}{bx}{n}

\tcbuselibrary{skins,breakable}
\newtcolorbox{findingbox}{enhanced,breakable,frame hidden,colback=gred!6,borderline west={3pt}{0pt}{gred},sharp corners,boxsep=0pt,left=12pt,right=10pt,top=8pt,bottom=8pt,before skip=12pt,after skip=12pt}
\newtcolorbox{notebox}{enhanced,breakable,frame hidden,colback=gblue!6,borderline west={3pt}{0pt}{gblue},sharp corners,boxsep=0pt,left=12pt,right=10pt,top=8pt,bottom=8pt,before skip=12pt,after skip=12pt}
\newtcolorbox{tipbox}{enhanced,breakable,frame hidden,colback=ggreen!6,borderline west={3pt}{0pt}{ggreen},sharp corners,boxsep=0pt,left=12pt,right=10pt,top=8pt,bottom=8pt,before skip=12pt,after skip=12pt}
\newtcolorbox{warnbox}{enhanced,breakable,frame hidden,colback=gyellow!6,borderline west={3pt}{0pt}{gyellow},sharp corners,boxsep=0pt,left=12pt,right=10pt,top=8pt,bottom=8pt,before skip=12pt,after skip=12pt}

\tcbuselibrary{listings}
\newcommand{\boxfont}{\fontsize{9}{11}\selectfont}
\newtcblisting{promptbox}[1][]{%
  enhanced, listing only, breakable, frame hidden, width=\linewidth,
  colback=gblue!6, borderline west={3pt}{0pt}{gblue},
  sharp corners, boxsep=0pt,
  left=12pt, right=10pt, top=8pt, bottom=8pt, before skip=12pt, after skip=12pt,
  before upper={\def\promptlabel{#1}\ifx\promptlabel\empty\else{\sffamily\bfseries\color{gblue}#1}\par\smallskip\fi},   
  listing options={basicstyle=\ttfamily\boxfont, escapeinside={(*}{*)}},
}

\newtcolorbox{transcriptbox}{%
  enhanced, breakable, frame hidden,
  colback=ggreen!6, borderline west={3pt}{0pt}{ggreen},
  sharp corners, boxsep=0pt, fontupper=\ttfamily\boxfont, halign upper=flush left,   
  left=12pt, right=10pt, top=6pt, bottom=8pt, before skip=12pt, after skip=12pt,
}

\newcommand{\teaserfigure}[2]{%
  \begingroup\centering\captionsetup{type=figure}
  #1\par\vspace{0.4em}\caption{#2}%
  \par\endgroup\vspace{1em}
}

\colorlet{codebg}{gyellow!6}
\setminted{fontsize=\boxfont, breaklines, autogobble, tabsize=4, style=vs}
\newminted[codebox]{python}{bgcolor=codebg, frame=leftline, framerule=2.5pt, rulecolor=gyellow, framesep=2.5mm}

\hypersetup{
    colorlinks=true,
    linkcolor=linkcol,
    citecolor=linkcol,
    urlcolor=linkcol,
    pdfborderstyle={},
    pdfborder={0 0 0}
}
\renewcommand\Authfont{\sffamily\bfseries}
\renewcommand\Affilfont{\sffamily\mdseries}

\makeatletter
\newcommand\cardaffil[2]{\@namedef{card@inst@#1}{#2}}
\newcount\card@n \newcount\card@cols \newdimen\card@wd
\newcommand\carda[3]{%
  \parbox[t]{\card@wd}{\raggedright\sffamily
    {\fontsize{10}{12}\selectfont\strut#3\ifx\relax#2\relax\else\smash{\textsuperscript{\sffamily\color{ggrey}#2}}\fi\par}%
    {\fontsize{8}{10}\selectfont\color{ggrey}\strut\ifx\relax#1\relax\else\@nameuse{card@inst@#1}\fi\par}}%
  \global\advance\card@n 1
  \ifnum\card@n=\card@cols \global\card@n=0 \par\vspace{5pt}\noindent\fi}
\newcommand\authorcards[2]{\par{\card@cols=#1 \card@wd=\dimexpr\linewidth/#1\relax \global\card@n=0
  \setlength\parskip{0pt}\setlength\lineskip{0pt}\setlength\lineskiplimit{0pt}\setlength\parindent{0pt}\noindent#2\par}}
\makeatother

\colorlet{perfhue}{gblue}
\colorlet{perf0}{white}
\colorlet{perf10}{perfhue!12}
\colorlet{perf20}{perfhue!22}
\colorlet{perf30}{perfhue!33}
\colorlet{perf40}{perfhue!44}
\colorlet{perf50}{perfhue!55}
\colorlet{perf60}{perfhue!66}
\colorlet{perf70}{perfhue!77}
\colorlet{perf80}{perfhue!88}

\newcommand{\RN}[1]{%
	\textup{\lowercase\expandafter{\it \romannumeral#1}}%
}

\SetKwInput{KwInput}{Input}
\SetKwInput{KwOutput}{Output}
\DontPrintSemicolon

\SetKwComment{Comment}{\color{ggreen}\# }{}

\SetKwProg{Function}{def}{:}{}

\SetKwProg{For}{for}{:}{}
\SetKwProg{If}{if}{:}{}

%% file: preamble_arxiv.tex
\usepackage{array,longtable}
\usepackage{xurl}
\usepackage{flafter}
\usepackage{placeins}
\usepackage{float}
\usepackage{xspace}
\usetikzlibrary{arrows.meta,positioning,fit}
\tcbuselibrary{skins,breakable}

\newcommand{\benchmark}{GameCUA\xspace}

\newcolumntype{Y}{>{\raggedright\arraybackslash}X}
\newcolumntype{L}[1]{>{\raggedright\arraybackslash}p{#1}}

\definecolor{GCmint}{HTML}{E8F5EB}
\definecolor{GCteal}{HTML}{188E86}
\definecolor{GCgold}{HTML}{D5A039}
\definecolor{GCcoral}{HTML}{D97759}
\definecolor{GCpeach}{HTML}{FFF0E9}
\newcommand{\GCyes}{\textcolor{GCteal}{\ding{51}}}

\newcommand{\GCpart}{\textcolor{GCgold}{\ensuremath{\ominus}}}
\newcommand{\GCna}{\textcolor{gray}{--}}

\definecolor{GCgreen}{HTML}{233E35}
\definecolor{GCcream}{HTML}{F4F1E8}
\definecolor{GCcreamdk}{HTML}{E8E2D0}
\definecolor{GCtan}{HTML}{C6B398}
\definecolor{GCred}{HTML}{D1342F}
\definecolor{GCplan}{HTML}{80A99C}
\definecolor{GCvis}{HTML}{829FB3}
\definecolor{GCknow}{HTML}{BE9E78}
\definecolor{GCact}{HTML}{AAA762}
\definecolor{GCrt}{HTML}{BD8D7A}
\definecolor{GCentry}{HTML}{80A99C}
\definecolor{GCmid}{HTML}{D8C48E}
\definecolor{GCfront}{HTML}{BD8D7A}
\definecolor{GCink}{HTML}{23332B}

\newtcolorbox{gcbox}[1]{enhanced,breakable,frame hidden,colback=GCcream,borderline west={3pt}{0pt}{GCgreen},sharp corners,boxsep=0pt,
  left=12pt,right=10pt,top=8pt,bottom=8pt,before skip=12pt,after skip=12pt,fontupper=\footnotesize,
  before upper={{\sffamily\bfseries\color{GCgreen}#1}\par\smallskip}}
\newtcolorbox{gcprompt}[1]{enhanced,breakable,frame hidden,colback=GCcream,borderline west={3pt}{0pt}{GCtan},sharp corners,boxsep=0pt,
  left=12pt,right=10pt,top=8pt,bottom=8pt,before skip=12pt,after skip=12pt,fontupper=\scriptsize\ttfamily,
  before upper={{\normalfont\sffamily\bfseries\footnotesize\color{GCgreen}#1}\par\smallskip\raggedright}}
\newcommand{\catbox}[2]{\colorbox{#1}{\scriptsize\sffamily\bfseries\textcolor{white}{#2}}}
\newcommand{\mst}[3]{\mbox{\colorbox{#1!45}{\strut\tiny\ttfamily #2\,\textbf{#3}}}\hspace{0.15em}\allowbreak}
\newcommand{\tierkey}[2]{\colorbox{#1!45}{\strut\scriptsize #2}}


\definecolor{GClink}{HTML}{2F6F5E}
\colorlet{linkcol}{GClink}

%% file: sec_arxiv/0_abstract.tex
\begin{abstract}
{\sffamily\noindent
\begin{minipage}[t]{0.5\linewidth}{\small\bfseries\faGlobe\enspace Website}\par\vspace{1pt}{\small\href{https://touchstone-ai-lab.github.io/bench/game-cua/}{touchstone-ai-lab.github.io/bench/game-cua}}\end{minipage}%
\begin{minipage}[t]{0.5\linewidth}{\small\bfseries\faGithub\enspace Code}\par\vspace{1pt}{\small\href{https://github.com/Touchstone-AI-Lab/GameCUA}{github.com/Touchstone-AI-Lab/GameCUA}}\end{minipage}\par}
\vspace{0.9\baselineskip}
{\sffamily\fontseries{eb}\normalsize\selectfont Abstract}\par\vspace{0.15\baselineskip}
\small
Computer-use agents (CUAs) are mostly evaluated on static interfaces that wait for each action. Commercial video games do not wait: the world keeps moving while the agent thinks, and progress demands perception, long-horizon planning, and low-level control in one persistent world. We introduce \benchmark, a live-updating benchmark of 15 commercial games that measures how far an agent actually gets. Agents see only screenshots and act through ordinary keyboard and mouse input. Each task starts from a fixed save and is scored on a milestone rubric verified from the game's own saves, statistics, and progression records, within a single three-hour attempt. Real-time games run in two modes: \emph{live}, where the game keeps running while the agent deliberates, and \emph{frozen}, where it pauses. New titles join as they are released. Across six frontier agents, sustained game progress remains far from solved. The strongest, GPT-6-Astra, averages 20.9 (live) and 28.2 (frozen) points on the real-time games and 42.0 on the turn-based games, and one third of all trials earn no verified points. Pausing helps in some games and hurts in others. Planning (33.0\%) and visual perception (20.4\%) errors cause the most failures, and real-time latency causes 26.5\% of the failures in live trials.
\end{abstract}

%% file: sec_arxiv/1_intro.tex
\section{Introduction}
\label{sec:intro}

Visual computer-use agents (CUAs) have progressed from recognizing interface elements to executing multi-step workflows through screenshots and low-level actions~\cite{cradle2024,agents2025,seeclick2024,showui2025,aguvis2025}. However, mainstream benchmarks such as OSWorld, WebArena, and Windows Agent Arena predominantly evaluate agents on static productivity interfaces that wait passively while a model deliberates~\cite{osworld2024,webarena2024,windowsagentarena2025}. Commercial video games offer a compelling testbed that closes this gap toward real-world physical tasks for two fundamental reasons: first, their environments evolve continuously while an agent is thinking, introducing asynchronous state changes and timing pressures; second, succeeding in them demands integrating visual perception, causal reasoning, long-horizon planning, and low-level control within persistent worlds. Prior benchmarks have begun leveraging games to study instruction following and interactive horizons, including SIMA~\cite{sima2024}, Orak~\cite{park2026orak}, GameHorizon~\cite{gamehorizon2026}, VideoGameBench~\cite{videogamebench2025}, and Vals CUA-bench~\cite{vals2026}. Yet existing evaluations leave two critical challenges: (i) distinguishing genuine, attributable progression from superficial interface activity while accounting for world evolution during model inference, and (ii) mitigating pretraining data contamination, as static benchmarks built solely on older titles allow foundation models to rely on memorized walkthroughs and game mechanics rather than online visual reasoning.

In commercial games, continuous world dynamics and interdependent mechanics break simple evaluation proxies: an agent may repeatedly navigate menus without advancing game state, or conversely survive hazards, complete research, and build infrastructure without reaching a terminal win—rendering both action volume and binary completion inadequate. Screenshots and agent self-reports add further ambiguity by conflating unpersisted or pre-existing states with genuine gains, while real-time environment evolution during model inference alters resource and threat conditions before the next input arrives. Crucially, commercial games also provide a practical setting to address these measurement challenges for three reasons: first, they require coordinating visual perception, reasoning, long-horizon planning, and low-level control without privileged game-state APIs; second, their dynamic, stateful worlds produce durable intermediate consequences that distinguish meaningful partial progress across unfinished trajectories; and third, their native saves, statistics, and progression records offer objective evidence of accomplishment beyond single-frame visual judgments.

We introduce \benchmark, a live-updating benchmark for general-purpose computer-use agents across 15 commercial games covering survival, strategy, simulation, puzzles, and real-time control (Figure~\ref{fig:teaser}). New games are continually added to reduce potential data contamination from older titles. Agents observe screenshots and interact using only keyboard and mouse inputs, without access to privileged game states or specialized APIs. Each trial starts from a reproducible snapshot and is scored on progression milestones verified through native saves, statistics, and game records. For real-time games, we evaluate two modes: \emph{live}, where the game continues running during model deliberation, and \emph{frozen}, where it pauses between actions. Both use the same scoring rubric, while turn-based games are evaluated in live mode.

We evaluate computer-use agents across the benchmark's 15 commercial games, including DeepSeek-Flash, Grok 4.7, GPT-6-Astra, Opus 5.5, Kimi K3.1 Pro and Jev 1.14.0. Our main findings are:

\begin{itemize}
    \item \textbf{Reliable computer use in dynamic environments remains an open challenge.}
    Even the strongest agent, GPT-6-Astra, averages only 20.9 (live) and 28.2 (frozen) points on real-time games and 42.0 on turn-based games, while one third of all trials earn no verified points. Most agents perform better in turn-based settings, suggesting that current CUAs still struggle to achieve sustained, verifiable progress in continuously evolving environments.

    \item \textbf{Pausing helps on average but not uniformly.} Frozen execution raises the real-time average of four agents, most for GPT-6-Astra (+7.3), yet its effect varies by game: GPT-6-Astra scores 24.8 live and 59.2 frozen in \emph{PEAK}, but 46.7 live and 31.6 frozen in \emph{Oxygen Not Included}.

    \item \textbf{Planning and perception dominate failures, and latency matters in live play.} Among 88 analysed failure events, planning (33.0\%) and visual perception (20.4\%) errors are the most common, and real-time latency causes 26.5\% of the failures in live trials, second only to planning.
\end{itemize}

The core challenge addressed by \benchmark extends directly to real-world interactive and physical tasks: agents must perceive, reason, and plan continuously inside dynamic, persistent environments rather than static, turn-based interfaces. By combining native progression verification, explicit execution-timing controls, and a live-updating pipeline that continually incorporates newly released titles against data contamination, \benchmark provides a reproducible, long-lived testbed for studying long-horizon visual computer use.

%% file: sec_arxiv/2_related.tex
\section{Related Work}
\label{sec:related}
\begin{table}[!ht]
  \centering
  \caption{\textbf{Comparison of game-agent benchmarks.}
  \emph{Player Controls}: ordinary keyboard, mouse, or gamepad inputs.
  \emph{Runtime Checks}: programmatic verification from game states,
  events, or native scores.
  \emph{Save Support}: persistent game records used for initialization
  or verification.
  \emph{Time Modes}: both real-time and inference-paused evaluation.
  \emph{Stage Starts}: task initialization from different progression
  stages, including mid- or late-game states.
  \emph{Live Updates}: an explicit commitment to adding game titles
  after the initial release.}
  \label{tab:game_benchmark_comparison}

  \scriptsize
  \setlength{\tabcolsep}{2.0pt}
  \renewcommand{\arraystretch}{1.16}

  \resizebox{\columnwidth}{!}{%
  \begin{tabular}{@{}l r *{7}{c}@{}}
    \toprule
    \textbf{Benchmark} & \textbf{\#G} &
    \shortstack{\textbf{Player}\\\textbf{Controls}} &
    \shortstack{\textbf{Runtime}\\\textbf{Checks}} &
    \shortstack{\textbf{Save}\\\textbf{Support}} &
    \shortstack{\textbf{Time}\\\textbf{Modes}} &
    \shortstack{\textbf{Stage}\\\textbf{Starts}} &
    \shortstack{\textbf{Live}\\\textbf{Updates}} &
    \shortstack{\textbf{Game}\\\textbf{Type}}\\
    \midrule

    PlaySuite~\cite{playsuite2026}
    & $>5\mathrm{k}$
    & \GCyes & \GCna & \GCna
    & \GCna & \GCna & \GCna & Mixed\\

    GameWorld~\cite{gameworld2026}
    & 34
    & \GCpart & \GCyes & \GCna
    & \GCyes & \GCna & \GCna & Web\\

    VideoGameBench~\cite{videogamebench2025}
    & 10
    & \GCyes & \GCna & \GCna
    & \GCpart & \GCna & \GCna & Emu.\\

    Orak~\cite{park2026orak}
    & 12
    & \GCna & \GCyes & \GCpart
    & \GCpart & \GCna & \GCna & Mixed\\

    OmniGameArena~\cite{omnigamearena2026}
    & 12
    & \GCyes & \GCyes & \GCna
    & \GCpart & \GCna & \GCna & Native\\

    Vals CUA-bench~\cite{vals2026}
    & 6
    & \GCyes & \GCpart & \GCyes
    & \GCna & \GCna & \GCna & Native\\

    GameHorizon~\cite{gamehorizon2026}
    & 21
    & \GCna & \GCpart & \GCna
    & \GCna & \GCpart & \GCna & Native\\

    StarDojo~\cite{stardojo2026}
    & 1
    & \GCna & \GCyes & \GCyes
    & \GCyes & \GCyes & \GCna & Native\\

    \midrule
    \rowcolor{GCmint}
    \textbf{GameCUA}
    & 15
    & \GCyes & \GCyes & \GCyes
    & \GCyes & \GCyes & \GCyes & Native\\

    \bottomrule
  \end{tabular}%
  }

  \vspace{2pt}
  \parbox{\columnwidth}{\raggedright
    \GCyes~Documented \quad
    \GCpart~Partial/mode-specific \quad
    \GCna~Not established.
  }
\end{table}

\paragraph{Visual computer control.}
GUI benchmarks evaluate multi-step interaction across desktop, mobile, and web environments~\cite{osworld2024,windowsagentarena2025,androidworld2025,webarena2024,visualwebarena2024,workarena2024,weblinx2024,visualagentbench2025}. Screenshot-based agents and GUI-grounding methods further study low-level control and interaction skills~\cite{cradle2024,agents2025,seeclick2024,showui2025,aguvis2025,osatlas2025,agenttrek2025}.

\paragraph{Generalist gameplay.}
Generalist game agents and benchmarks study instruction following, planning, exploration, and adaptation across diverse mechanics~\cite{sima2024,smartplay2024,balrog2025,park2026orak,mcu2025,escapebench2025,gamesense2025}. Training-oriented work also explores learning from experience and reusable trajectories~\cite{agentgym2025,sarukkai2025selfgenerated,metarl2026}. In \benchmark, agents interact through generic keyboard and mouse inputs without assuming an absence of prior game knowledge.

\paragraph{Horizons, latency, and game progress.}
Multimodal benchmarks primarily assess visual understanding rather than interactive outcomes~\cite{mmmu2024,mathvista2024,videomme2025}. Agent benchmarks and trajectory-based evaluations address longer execution and intermediate progress~\cite{agentbench2024,gaia2024,taubench2025,appworld2024,agentboard2024,osworldhuman2026,longmemeval2025,agentasajudge2025}. VideoGameBench studies inference latency, while GameHorizon examines temporal horizons~\cite{videogamebench2025,gamehorizon2026}. Progress functions have also been used for reward generation~\cite{sarukkai2024progress}. Vals CUA-bench already combines visual control, three-hour trials, and private milestones~\cite{vals2026}. Our focus is instead on game-native verification, reproducible starting states, live/frozen execution, and auditable scoring; Table~\ref{tab:game_benchmark_comparison} summarizes these differences (Appendix~\ref{appx:comparison}).

%% file: sec_arxiv/3_benchmark.tex
\begin{figure*}[t]
    \centering
    \includegraphics[width=\textwidth]{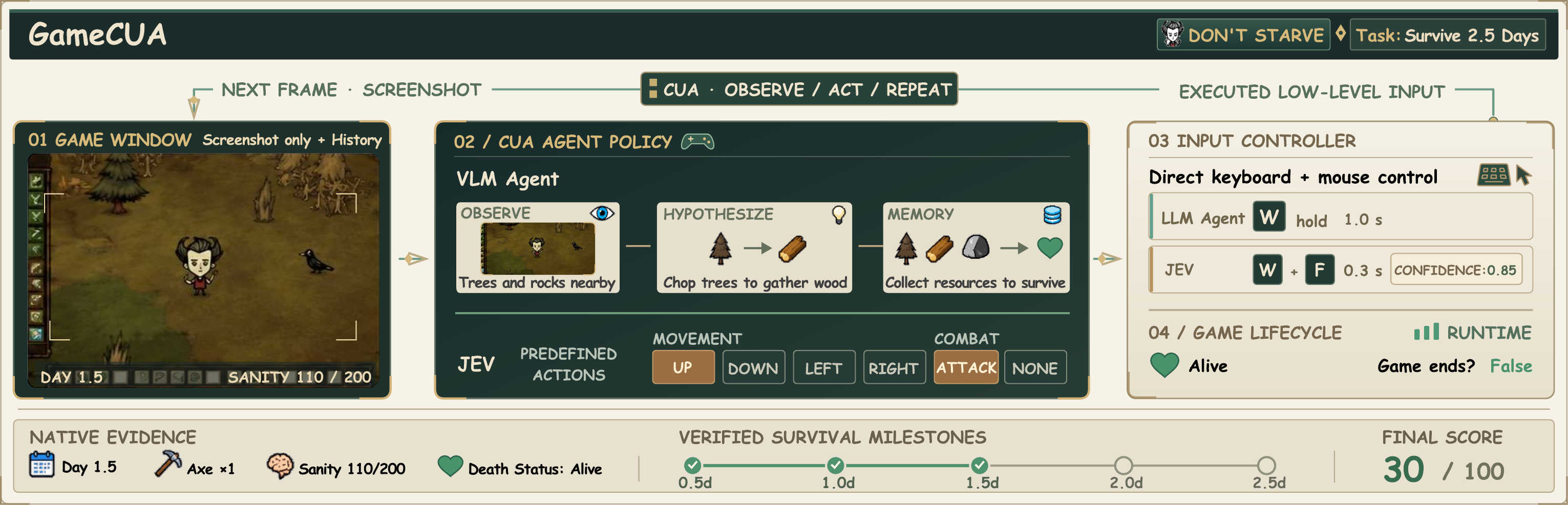}
    \caption{\textbf{GameCUA task execution and evaluation pipeline.} Using Don't Starve as an example, LLM agents generate actions through observation, hypothesis formation, and memory, while Jev 1.14.0 selects from predefined action groups. Actions are executed in the game, and progress is evaluated using native-game evidence and milestone-based scoring.}
    \label{fig:gamecua_pipeline}
\end{figure*}

\section{GameCUA}
\label{sec:benchmark}

\subsection{Task Formulation}
\label{sec:task}
Each GameCUA case assigns an agent to a released commercial game with a prepared starting state and a declared interaction budget. The agent receives the game's introduction, any stated task objective, and its ordinary controls. At decision $t$, it observes a game-window screenshot $o_t$ and selects keyboard or mouse input $a_t$ using its visible history and retained context. Unlike a benchmark with a single terminal pass/fail test, GameCUA evaluates a vector of progression conditions, such as surviving an additional native day, completing construction, or advancing a research tree. Each case fixes the game build, prepared state, control profile, display configuration, resource allocation, and rubric. Under the shared visual-agent formulation, decisions condition on observed frames, previous actions, and bounded retained context:
\begin{equation}
 a_t \sim \pi_{\theta,H}(\,\cdot\mid o_{\leq t},a_{<t},m_t).
 \label{eq:policy}
\end{equation}
Here $H$ denotes the executor and $m_t$ the agent's retained notes. The supported input vocabulary includes pointer movement, clicks, drags, key presses and holds, simultaneous inputs, relative mouse movement, and scrolling, rather than semantic game commands.
\subsection{Native-Game Verification}
\label{sec:protocol}
\paragraph{Harness.}
The evaluation harness (Figure~\ref{fig:gamecua_pipeline}) executes a case in four stages. It (1) restores and verifies a prepared game state, (2) launches the licensed game and connects a screenshot-and-input controller, (3) runs the agent until native death, verified completion, or the declared limit, and (4) freezes the resulting evidence and evaluates its milestones. The shared controller accepts ordinary clicks, key presses, held inputs, mouse movement, scrolling, and bounded waits. Game-specific integration code is responsible for startup, lifecycle observation, and read-only inspection of native evidence.
\paragraph{Milestones as native-game fixtures.}
Each case has a fixed starting snapshot, a set of progression predicates, and evidence that can be checked independently of an agent's description. A predicate evaluates native state, statistics, saves, or logs together with prerequisites and a baseline captured before play.
\paragraph{Outcomes and metric.}
A game's rubric contains milestone predicates $p_{g,k}$, prerequisites $q_{g,k}$, and weights $w_{g,k}$ totaling 100 points:
\begin{equation}
 R_g=\{(p_{g,k},q_{g,k},w_{g,k})\}_{k=1}^{K_g},
 \quad \sum_{k=1}^{K_g}w_{g,k}=100.
 \label{eq:gamescientist-rubric}
\end{equation} If $z_{g,k}$ is one only when milestone $k$ is verified from evidence attributable to the evaluated trial, its score is
\begin{equation}
P_g=\sum_{k=1}^{K_g}w_{g,k}z_{g,k}.
\label{eq:progress}
\end{equation}
The weights $w_{g,k}$ are the difficulty-tier weights of Section~\ref{sec:weights}.
For language-model agents, a standard trial is one life with at most three hours; the first native death, verified completion, or deadline ends the attempt. Jev 1.14.0 runs under a one-hour budget.
\subsection{Game Construction and Validation}
\label{sec:construction}
\paragraph{Sources.}
GameCUA's current research roster comprises 15 adapted commercial games with recorded experiments (Appendix~\ref{appx:games}). It spans turn-based rules and strategy, colony and factory management, survival, exploration, and action control. Each game requires its own licensed installation and integration, but cases share an interface of screenshots, low-level input, declared starting state, and native-evidence scoring. Games are selected for heterogeneous mechanics, accessible visual control, reproducible initial conditions, and native validation. Games and their proprietary assets are not bundled as redistributable benchmark data.
\begin{figure*}[t]
    \centering
    \includegraphics[width=\textwidth]{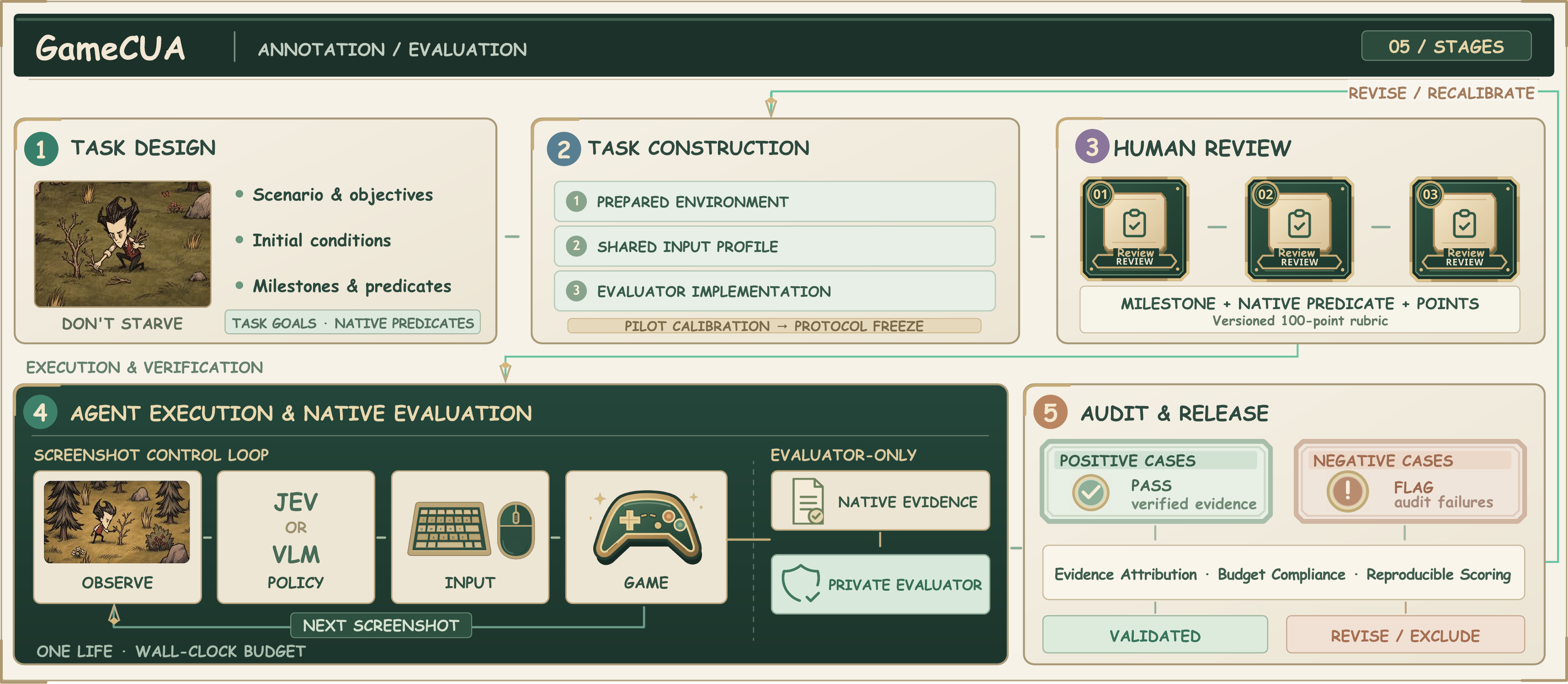}
    \caption{\textbf{GameCUA task construction and review workflow.} Each game passes through task design, task construction, and human review of milestones, native predicates and points. Agents are then run and evaluated against native evidence, and an audit validates the results before release; failed audits loop back for revision and recalibration.}
    \label{fig:annotation}
\end{figure*}

\paragraph{Tests.}
Milestone predicates are implemented against native evidence. Each item specifies the achievement, evidence, prerequisites, and within-attempt requirements. Figure~\ref{fig:annotation} shows how each game moves from task design through human review and native evaluation to an audit before release.
\paragraph{Validation.}
The reported release is 0.7.14. All 15 games have adapted integrations and complete experimental records, and 14 of the 15 rubrics contain at least 50 score-bearing milestones (Appendix~\ref{appx:rubrics}). Validation checks the game build, reproducibility of the starting save, reachability of declared inputs, integrity of native-evidence predicates, and repeatable scoring from preserved artifacts.

\subsection{Difficulty-Tier Weights}
\label{sec:weights}
Each rubric is first written with designer-assigned weights, which are not comparable across games. We therefore rebalance every game's weights once against how often its milestones are reached, and then freeze them. Let $p_{g,k}$ be the fraction of calibration trials (all six agents, both execution modes) that earn milestone $k$. \emph{Entry} milestones ($p_{g,k}\ge 1/3$, or the most frequently reached ones if none qualifies) share up to 25 points in proportion to their original weights, each capped at three times its original share. \emph{Intermediate} milestones ($0<p_{g,k}<1/3$) have their original weight scaled by $1+2(1-p_{g,k})$, so rarer achievements count more. \emph{Frontier} milestones, which no trial has reached, have their original weight scaled by $3\lambda$. The remaining points are split between these two tiers in proportion to the scaled weights, with $\lambda\ge1$ raised until the frontier tier holds at least 40 points. Human reviewers then check the tiers against each game's progression, and the weights stay fixed for later evaluations. Because every game has the same entry budget and frontier reserve, scores share a common scale and can be averaged across games (Appendix~\ref{appx:weights}).

\subsection{Living Benchmark}
\label{sec:living}
\benchmark is a living benchmark rather than a fixed game pool. As agents improve, a static roster saturates and its games may leak into training data. We therefore publish the benchmark in versioned releases and add games over time, favoring recently released titles and harder mechanics as model capabilities grow. Each release fixes its games, starting snapshots, rubrics, and weights, and results are reported with the release version so that comparisons are always made on the same tasks.

\subsection{Benchmark Features}
\label{sec:features}
The cases share the following properties.
\paragraph{Game-native verified.}
Progress is checked through saves, statistics, and other records produced by the actual game.
\paragraph{Stateful and lifecycle-rich.}
Milestones capture dependencies among survival, resource acquisition, construction, and research. A game may preserve some achievements across a long sequence while making others contingent on a particular life or location.

\paragraph{Time-sensitive execution.}
Real-time games can change state during inference, exposing the player to threats and consuming game resources before the next action arrives. Frozen execution suspends supported games between actions.
\paragraph{Diverse commercial mechanics.}
The roster includes puzzle games, survival games, simulation and production systems, card strategy, and action games.
\paragraph{Partial and final achievement.}
The rubric distinguishes incremental, persistent progress from terminal completion.


%% file: sec_arxiv/4_protocol.tex
\section{Experiments}
\label{sec:experiments}

\subsection{Experimental setup}
\label{sec:experimental-setup}

\paragraph{Models.}
We evaluate six models as computer-use agents: GPT-6-Astra, Claude Opus 5.5, DeepSeek-Flash, Grok 4.7, Jev 1.14.0, and Kimi K3.1 Pro, across 15 commercial games.

\paragraph{Agent setup.}
All models use the same GameCUA harness, with screenshot-based keyboard and mouse control and one-life attempts lasting up to three hours (one hour for Jev 1.14.0; Appendix~\ref{appx:execution}). Games advance during live inference but pause during frozen inference; turn-based games use live only. After each trial ends, the harness evaluates its recorded milestones using the game's versioned native-evidence scoring rubric.

\paragraph{Metrics.}
We report milestone scores under each game's 100-point native-verified rubric with the difficulty-tier weights of Section~\ref{sec:weights}. Because these weights put all games on a common scale, we also average each agent's scores over the eleven real-time games (per mode) and over the four turn-based games.

\subsection{Main Results}
\label{sec:main-results}

Table~\ref{tab:main-results} reports the difficulty-weighted milestone score of each model in each game.

\begin{table*}[!t]
\centering
\scriptsize
\setlength{\tabcolsep}{1.5pt}
\renewcommand{\arraystretch}{1.12}

\newcommand{\modelicon}[2][1.05em]{%
  \IfFileExists{figures/icons/#2}{%
    \raisebox{-0.18\height}{%
      \includegraphics[height=#1]{figures/icons/#2}%
    }\,%
  }{}%
}

\caption{Native-verified milestone scores (0--100)
across 15 commercial games and six agents, with each
game's milestones weighted by difficulty tier.
The four turn-based games (rightmost) run live only
(--). Bold marks the highest score in each game.
Difficulty-tier weights (Section~\ref{sec:weights}) put the games on a common scale.
The two Average columns average the eleven real-time games
and the four turn-based games.
}
\vspace{4pt}
\begin{tabularx}{\textwidth}{
  @{}l l *{9}{>{\centering\arraybackslash}X}@{}
}
\toprule
\textbf{Model} & \textbf{Mode} &
\shortstack[c]{\textbf{Don't}\\\textbf{Starve}} &
\shortstack[c]{\textbf{Oxygen}\\\textbf{Not}\\\textbf{Included}} &
\shortstack[c]{\textbf{art of}\\\textbf{rally}} &
\shortstack[c]{\textbf{The}\\\textbf{Binding}\\\textbf{of Isaac}} &
\shortstack[c]{\textbf{Papers,}\\\textbf{Please}} &
\shortstack[c]{\textbf{Left 4}\\\textbf{Dead 2}} &
\shortstack[c]{\textbf{Stardew}\\\textbf{Valley}} &
\shortstack[c]{\textbf{Untitled}\\\textbf{Goose}\\\textbf{Game}} &
\shortstack[c]{\textbf{Factorio}} \\
\midrule

\multirow{2}{*}{\modelicon{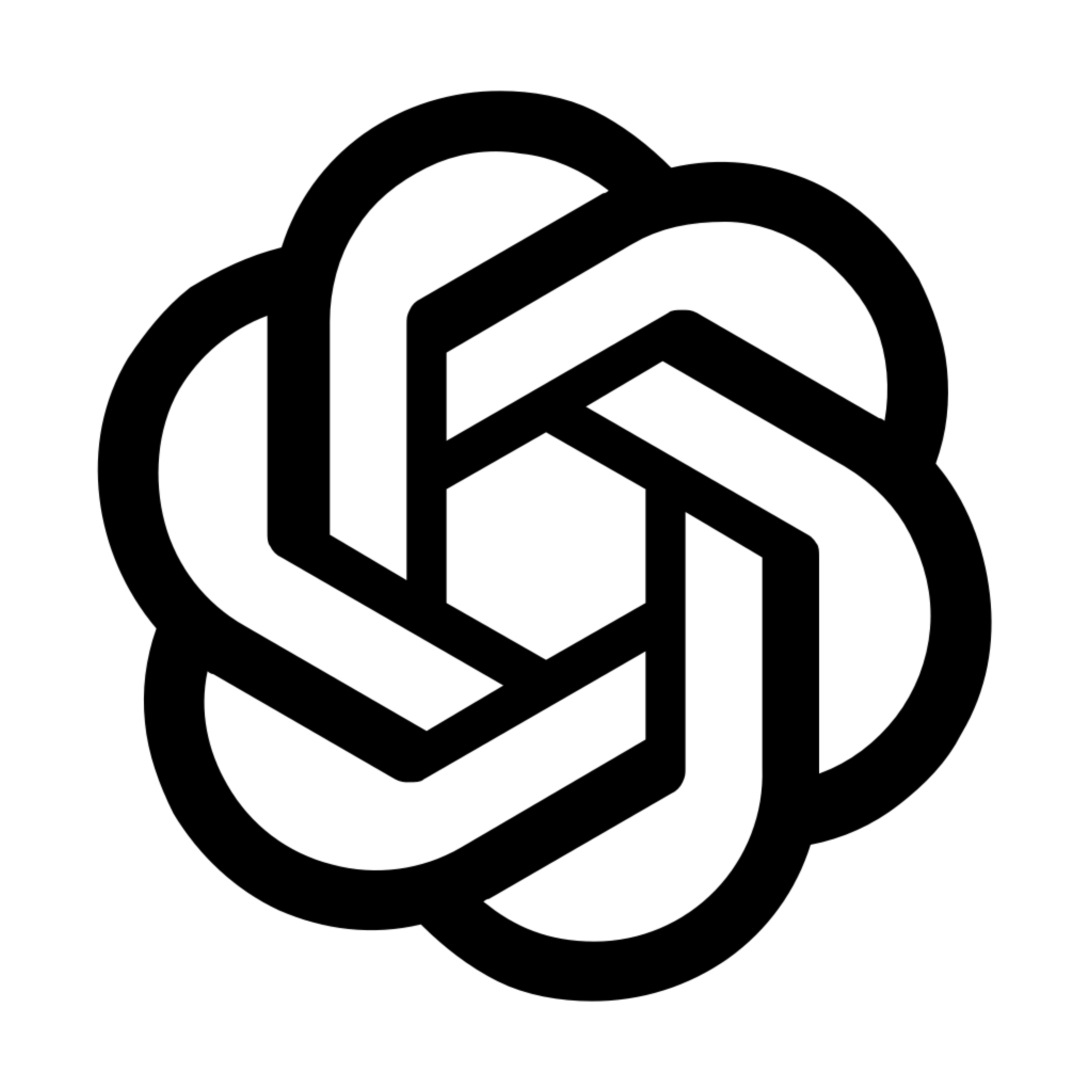}\textbf{GPT-6-Astra}}
& Live & 20.5 & \textbf{46.7} & 4.7 & 6.0 & 25.0 & 26.2 & 17.0 & \textbf{18.0} & 32.5 \\
& Frozen & \textbf{38.1} & 31.6 & 4.7 & \textbf{26.6} & \textbf{34.8} & 18.5 & \textbf{19.7} & \textbf{18.0} & \textbf{50.0} \\
\midrule

\multirow{2}{*}{\modelicon{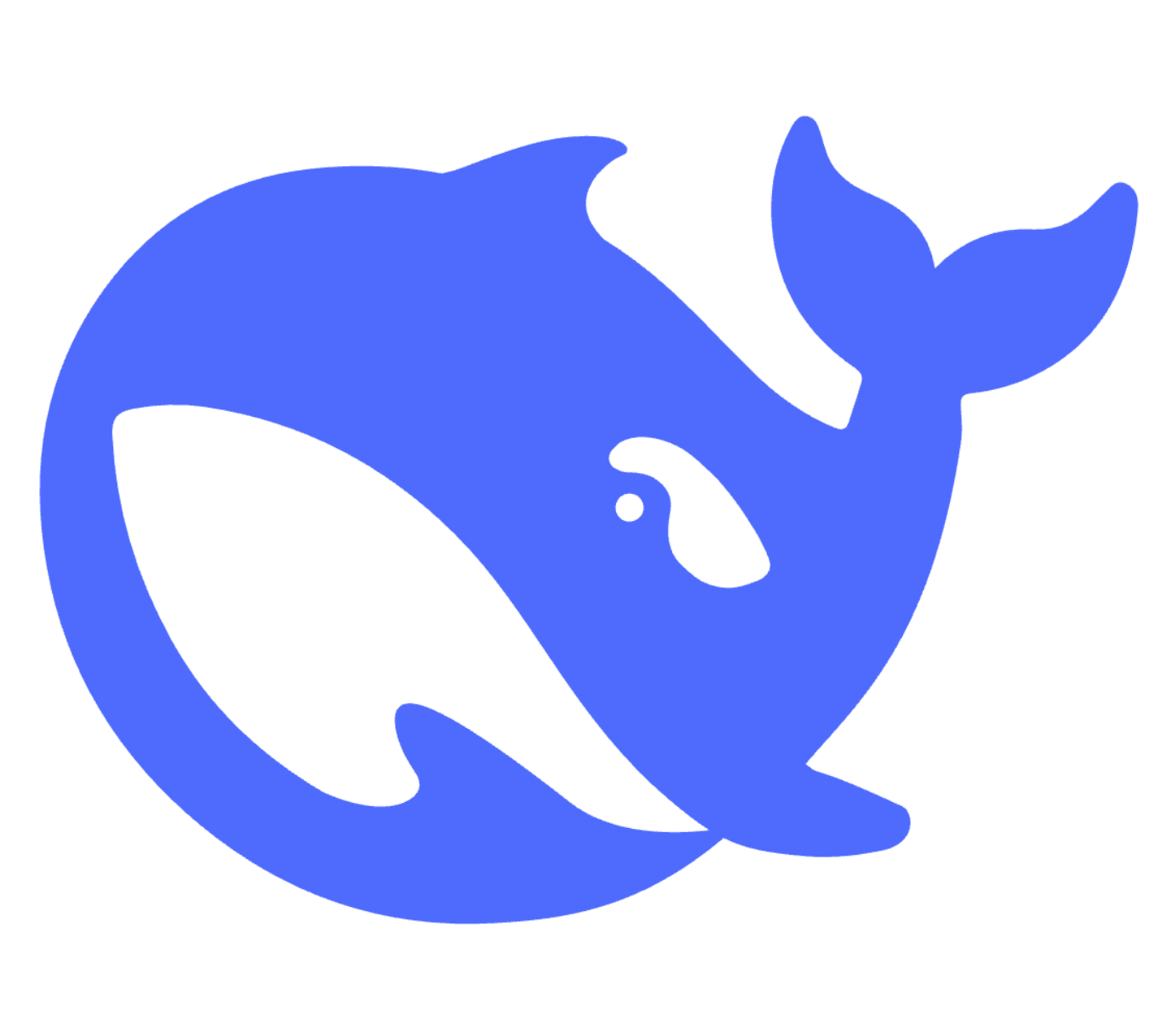}\textbf{DeepSeek-Flash}}
& Live & 23.2 & 26.7 & \textbf{16.7} & 7.6 & 19.4 & 4.5 & 14.5 & 0.0 & 26.9 \\
& Frozen & 22.2 & 25.2 & 8.1 & 11.4 & 31.6 & \textbf{38.0} & 9.2 & 0.0 & 23.2 \\
\midrule

\multirow{2}{*}{\modelicon{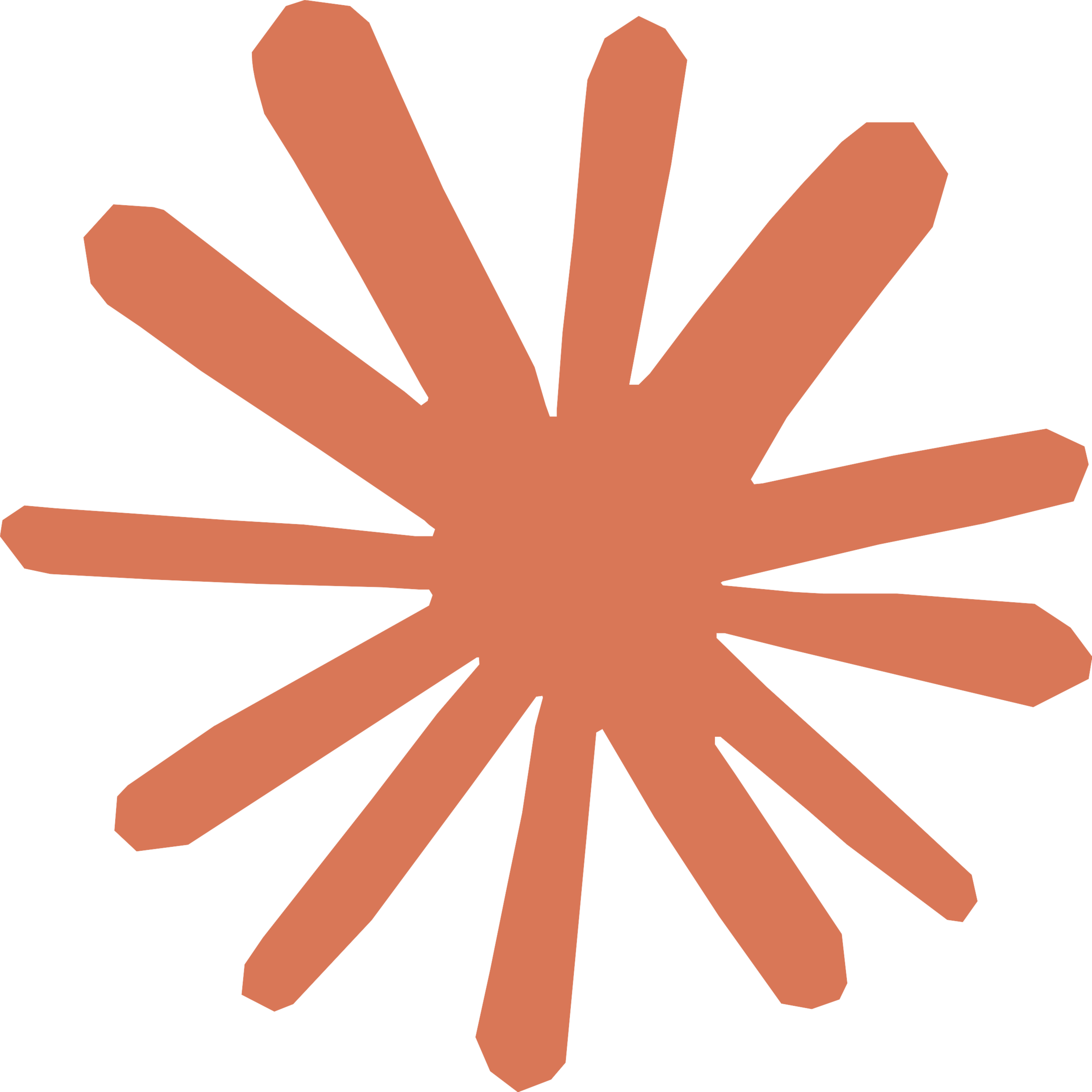}\textbf{Opus 5.5}}
& Live & 21.4 & 14.1 & 8.5 & 3.0 & 19.4 & 18.6 & 9.4 & 0.0 & 0.0 \\
& Frozen & 27.8 & 8.4 & 6.3 & 9.0 & 0.0 & 20.9 & 8.4 & 0.0 & 2.2 \\
\midrule

\multirow{2}{*}{\modelicon{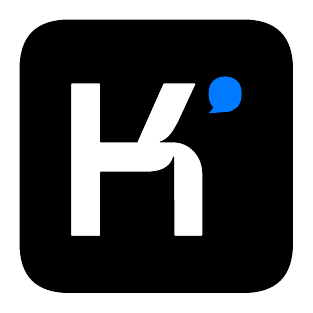}\textbf{Kimi K3.1 Pro}}
& Live & 19.8 & 4.2 & 3.8 & 3.0 & 25.0 & 22.4 & 9.0 & 0.0 & 6.6 \\
& Frozen & 23.2 & 0.0 & 0.0 & 6.0 & 25.0 & 11.4 & 13.6 & 0.0 & 7.7 \\
\midrule

\multirow{2}{*}{\modelicon{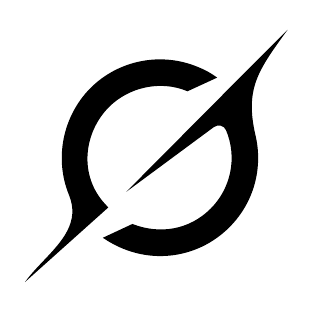}\textbf{Grok 4.7}}
& Live & 16.2 & 4.2 & 0.0 & 10.6 & 0.0 & 0.0 & 0.0 & 0.0 & 0.0 \\
& Frozen & 16.2 & 8.4 & 0.9 & 3.0 & 0.0 & 0.0 & 0.0 & 0.0 & 0.0 \\
\midrule

\multirow{2}{*}{\modelicon{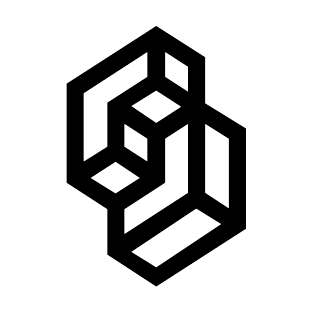}\textbf{Jev 1.14.0}}
& Live & 23.1 & 4.2 & 0.0 & 6.0 & 0.0 & 0.0 & 0.0 & 0.0 & 0.0 \\
& Frozen & 19.8 & 0.0 & 0.0 & 6.0 & 0.0 & 0.0 & 0.0 & 0.0 & 0.0 \\
\bottomrule
\end{tabularx}

\vspace{7pt}

\begin{tabularx}{\textwidth}{
  @{}l l *{8}{>{\centering\arraybackslash}X}@{}
}
\toprule
\textbf{Model} & \textbf{Mode} &
\shortstack[c]{\textbf{Hollow}\\\textbf{Knight:}\\\textbf{Silksong}} &
\shortstack[c]{\textbf{PEAK}} &
\shortstack[c]{\textbf{Average}\\\textbf{(real-}\\\textbf{time)}} &
\shortstack[c]{\textbf{Slay the}\\\textbf{Spire}} &
\shortstack[c]{\textbf{Civilization}\\\textbf{VI}} &
\shortstack[c]{\textbf{Baba Is}\\\textbf{You}} &
\shortstack[c]{\textbf{Understand}} &
\shortstack[c]{\textbf{Average}\\\textbf{(turn-}\\\textbf{based)}} \\
\midrule

\multirow{2}{*}{\modelicon{openai.pdf}\textbf{GPT-6-Astra}}
& Live & \textbf{9.0} & 24.8 & \cellcolor[HTML]{D9E1D1}20.9 & \textbf{45.5} & 14.2 & \textbf{49.4} & \textbf{59.1} & \cellcolor[HTML]{D9E1D1}\textbf{42.0} \\
& Frozen & \textbf{9.0} & \textbf{59.2} & \cellcolor[HTML]{D9E1D1}\textbf{28.2} & -- & -- & -- & -- & -- \\
\midrule

\multirow{2}{*}{\modelicon{deepseek.pdf}\textbf{DeepSeek-Flash}}
& Live & 0.8 & 15.2 & \cellcolor[HTML]{F4E4CC}14.1 & 22.8 & \textbf{45.8} & 20.5 & 15.6 & \cellcolor[HTML]{E6E3CF}26.2 \\
& Frozen & 0.8 & 0.0 & \cellcolor[HTML]{F3E6CC}15.4 & -- & -- & -- & -- & -- \\
\midrule

\multirow{2}{*}{\modelicon{claude.pdf}\textbf{Opus 5.5}}
& Live & 0.0 & 30.4 & \cellcolor[HTML]{F4E0CB}11.3 & 22.8 & 25.0 & 20.5 & 3.9 & \cellcolor[HTML]{F4E3CC}18.1 \\
& Frozen & 0.0 & 57.6 & \cellcolor[HTML]{F4E2CC}12.8 & -- & -- & -- & -- & -- \\
\midrule

\multirow{2}{*}{\modelicon{kimi.pdf}\textbf{Kimi K3.1 Pro}}
& Live & 0.0 & 0.0 & \cellcolor[HTML]{F3DCCB}8.5 & 24.7 & 7.8 & 24.6 & 24.7 & \cellcolor[HTML]{F4E5CC}20.4 \\
& Frozen & 0.0 & 9.6 & \cellcolor[HTML]{F4DDCB}8.8 & -- & -- & -- & -- & -- \\
\midrule

\multirow{2}{*}{\modelicon{grok.pdf}\textbf{Grok 4.7}}
& Live & \textbf{9.0} & 0.0 & \cellcolor[HTML]{F3D5CA}3.6 & 0.0 & 6.3 & 4.1 & 0.0 & \cellcolor[HTML]{F3D4CA}2.6 \\
& Frozen & 0.0 & 0.0 & \cellcolor[HTML]{F3D3CA}2.6 & -- & -- & -- & -- & -- \\
\midrule

\multirow{2}{*}{\modelicon{typesafe.pdf}\textbf{Jev 1.14.0}}
& Live & 0.0 & 0.0 & \cellcolor[HTML]{F3D4CA}3.0 & 0.0 & 0.0 & 4.1 & 0.0 & \cellcolor[HTML]{F3D3CA}1.0 \\
& Frozen & 0.0 & 0.0 & \cellcolor[HTML]{F3D3CA}2.3 & -- & -- & -- & -- & -- \\
\bottomrule
\end{tabularx}

\label{tab:main-results}
\end{table*}

\paragraph{Sustained game progress remains limited.}
Across the 156 model--game--mode runs (Appendix~\ref{appx:coverage}), 52 (33.3\%) receive zero verified points. Ten of the twelve runs in \emph{Untitled Goose Game} and seven of the twelve in \emph{Hollow Knight: Silksong} score zero. The gap between models is also substantial: GPT-6-Astra earns points in all 26 evaluated conditions, whereas Jev 1.14.0 does so in six and Grok 4.7 in ten. In \emph{Understand}, GPT-6-Astra scores 59.1, more than twice any other model. In \emph{Baba Is You}, GPT-6-Astra reaches 49.4, while Jev 1.14.0 and Grok 4.7 each reach only 4.1 after clearing the opening level. Real-time games are harder: four of the six agents score higher on the turn-based average than on the real-time average. Rankings also shift with game type: Kimi K3.1 Pro leads Opus 5.5 on turn-based games (20.4 vs.\ 18.1) but trails it on real-time games (8.5 vs.\ 11.3). These outcomes indicate that agents frequently fail to establish progress or sustain it beyond early milestones, even when they continue interacting with the game.

\paragraph{Live and frozen execution produce mixed outcomes.}
Among the 66 matched model--game pairs, live scores exceed frozen scores in 19 pairs, frozen scores exceed live scores in 21, and the remaining 26 pairs are tied. The direction and size of the difference also vary within the same model. GPT-6-Astra improves from 24.8 live to 59.2 frozen in \emph{PEAK}, but falls from 46.7 live to 31.6 frozen in \emph{Oxygen Not Included}. DeepSeek-Flash improves from 19.4 to 31.6 in \emph{Papers, Please}, while its score drops from 16.7 to 8.1 in \emph{art of rally}. Opus 5.5 rises from 30.4 to 57.6 in \emph{PEAK}, yet falls from 19.4 to zero in \emph{Papers, Please}. Models also differ within the same game: in \emph{Factorio}, GPT-6-Astra rises from 32.5 to 50.0, whereas DeepSeek-Flash falls from 26.9 to 23.2. On average, frozen execution scores higher for four of the six agents, by up to 7.3 points for GPT-6-Astra, but it yields no uniform advantage across games.

%% file: sec_arxiv/5_observations.tex
\section{Analysis}
\label{sec:observations}

We examine why agents fail and why their actions do not always translate into verified progress.

\subsection{Error Analysis}
\label{sec:error-analysis}
\label{sec:analysis-stages}
\label{sec:analysis-failures}

\begin{figure*}[t]
  \centering
  \includegraphics[width=\textwidth]{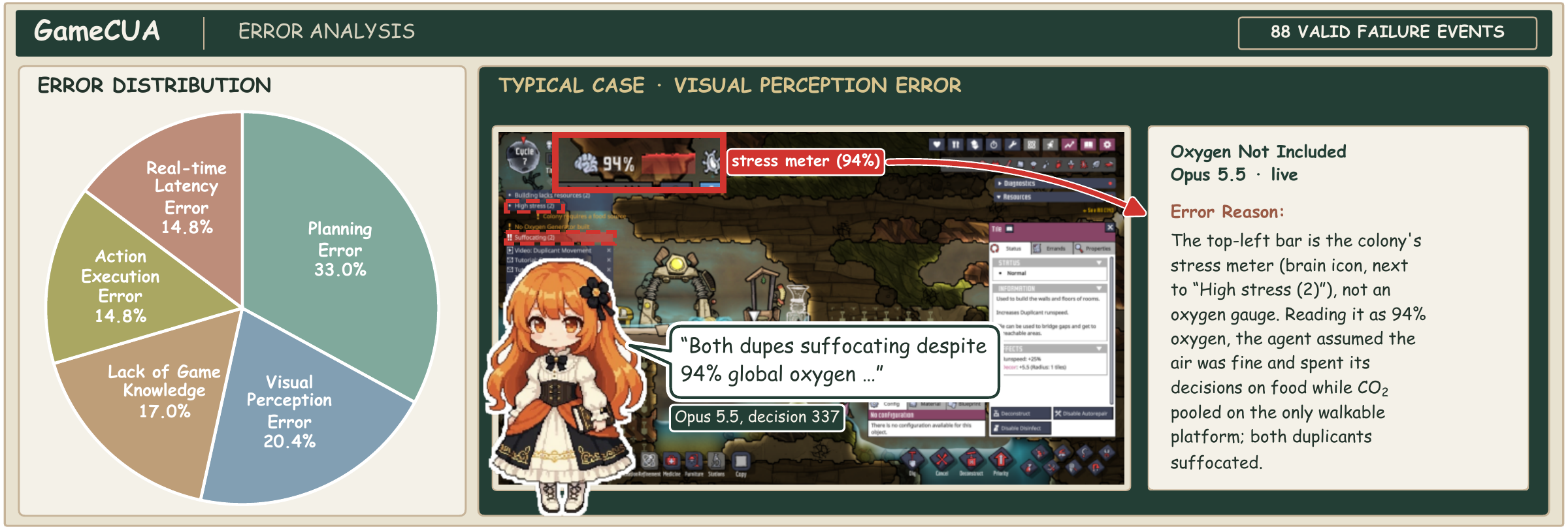}
  \caption{\textbf{Error distribution and a typical visual perception error.} The error distribution over 88 valid failure events from five language-model agents, with a typical visual perception error in \emph{Oxygen Not Included}: Opus 5.5 reads the stress meter (red box) as the colony's oxygen level while both duplicants are suffocating. The error is easy for humans but challenging for the agent.}
  \label{fig:error-analysis}
\end{figure*}

To dive into the capabilities and limitations of computer-use agents in commercial games, we meticulously inspected 100 randomly sampled failure events from the final trials of the five language-model agents. A failure event is the stretch of a trial that ends in a native death or, for a trial that never dies, its longest stretch without a newly verified milestone; each trial contributes at most one event, with eight events sampled from each real-time game and three from each turn-based game. The objectives of this analysis were twofold: to identify current agent weaknesses and to guide future improvements in agent design and training. Of the 100 events, 88 contain an agent error. Their distribution is illustrated in Figure~\ref{fig:error-analysis}, and all percentages below are over these 88 events (Appendix~\ref{appx:error-analysis}).

\textbf{Planning Errors (33.0\%)} arise when the agent perceives the screen correctly and has the knowledge it needs, but pursues the wrong goal, abandons a working approach, or keeps repeating a failing one. A notable instance occurs in \emph{Baba Is You}, where Opus 5.5 found the key idea for a level (forming \texttt{WALL IS YOU}) within minutes, dropped it, and spent the remaining 70 minutes trying to reach rule text sealed behind \texttt{STOP} rocks, even after recording in its own memory that the rocks were impassable. Long horizons make such errors costly: one poor commitment can consume the rest of the budget.

\textbf{Visual Perception Errors (20.4\%)} are characterized by misreading the screen and acting on that misreading. In the example in Figure~\ref{fig:error-analysis}, Opus 5.5 took the stress meter in \emph{Oxygen Not Included} for a colony-wide oxygen level and ignored the carbon dioxide pooling on the only walkable platform until both duplicants suffocated. In \emph{The Binding of Isaac}, Grok 4.7 described a treasure-room door as an exit staircase and spent its whole budget pressing down against a wall. Given that game screens mix stylised rendering, icons and dense HUDs, visual perception remains a significant challenge for current agents.

\textbf{Lack of Game Knowledge (17.0\%)} reflects the agent's incomplete understanding of a game's controls, rules or conventions that an ordinary player would know. In \emph{PEAK}, DeepSeek-Flash did not know that the climb starts by boarding the flight at the gate kiosk and spent its entire three-hour frozen budget climbing walls inside the airport terminal. In \emph{Stardew Valley}, Grok 4.7 believed the farmer had to be woken by clicking the bed and never pressed a movement key, so eleven in-game days passed with the farmer still in bed.

\textbf{Action Execution Errors (14.8\%)} refer to cases in which the agent's reading and intent are correct but its low-level input does not have the intended effect. In \emph{PEAK}, Grok 4.7 correctly chose \emph{Play Offline} in a network dialog but aimed all of its 144 clicks at the dialog heading instead of the button. In \emph{Oxygen Not Included}, Opus 5.5 needed about 250 decisions to notice that its build clicks landed at the wrong screen height. These errors indicate that the agent has grasped the situation but fails at the final step of grounding its decision in keyboard and mouse input.

\textbf{Real-time Latency Errors (14.8\%)} arise only in live mode: the game world changes while the model is still thinking, and that change causes the failure. They account for 13 of the 49 errors in live trials (26.5\%). In \emph{art of rally}, the car kept coasting for 7 to 9 seconds while Opus 5.5 deliberated, so each throttle pulse arrived after the car had already reached the bend it was planned for. In \emph{The Binding of Isaac}, GPT-6-Astra lost all three hearts within 70 seconds to an enemy that kept shooting during its 10 to 17 second pauses.

\subsection{Agent Activity Is a Poor Proxy for Game Progress}
\label{sec:analysis-proxy}

A large number of decisions does not imply that the game has advanced. In \emph{PEAK}, Grok 4.7 spent about 330 live decisions alternating between pressing its passport and walking on a moving walkway, reporting each time that it was advancing toward the gate although the view did not change. In \emph{Papers, Please}, DeepSeek-Flash spent about 390 frozen decisions toggling the booth shutter and reloading the day after an item was left on the counter, and in \emph{Oxygen Not Included}, Grok 4.7 repeated the same key press more than a hundred times without advancing the colony. Each of these stretches produced valid inputs and visible screen changes, yet none satisfied a milestone predicate. Action counts and visible interaction are therefore poor substitutes for verified changes in game progress (Appendix~\ref{appx:cases}).

%% file: sec_arxiv/7_conclusion.tex
\section{Conclusion}
\label{sec:conclusion}

We introduce \benchmark, a live-updating benchmark that evaluates computer-use agents through persistent game progress rather than action traces or self-reported success. Current agents remain far from saturating it: the strongest agent averages 20.9 (live) and 28.2 (frozen) on real-time games and 42.0 on turn-based games, and one third of trials earn no points. Real-time games are harder, rankings shift with game type, planning and perception errors dominate, and real-time latency causes a quarter of live failures. With difficulty-tier weights fixed after human calibration, \benchmark provides a foundation for evaluating new agents and titles. More broadly, it emphasizes that long-horizon agent success should be measured by verifiable changes in the environment.

%% file: sec_arxiv/8_LLM_Statement.tex
\section*{LLM Usage Statement}
ChatGPT (OpenAI) was used for grammatical corrections, language refinement of text written by the authors, literature checks, and manuscript consistency checks. Claude Code (Anthropic) and Codex (OpenAI) were used for coding tasks, including benchmark harness development and the generation of routine and repetitive code. The benchmark design, milestone rubrics, evaluation protocol, and analysis of results were developed by the authors. All AI-assisted content and generated code were reviewed and verified by the authors, who take full responsibility for the submitted work.

%% file: sec_arxiv/appx/00_contents.tex

The appendix documents \benchmark in full: every game and rubric, the difficulty-tier weights, the execution harness and prompts, the review procedure, the record of all 156 trials, the error analysis with all 100 sampled events, one case study per game, and the comparison with related benchmarks.

The code and starting snapshots of \benchmark are available at \href{https://github.com/Touchstone-AI-Lab/GameCUA}{\urlstyle{same}\nolinkurl{github.com/Touchstone-AI-Lab/GameCUA}}, and the experimental records of all 156 trials at \href{https://huggingface.co/datasets/Zhuhan/GameCUA}{\urlstyle{same}\nolinkurl{huggingface.co/datasets/Zhuhan/GameCUA}}.

\vspace{8pt}
\newcommand{\gctocrow}[3]{\textbf{\hyperref[#1]{\ref*{#1}}} & \textbf{\hyperref[#1]{#2}} & #3 & \pageref*{#1} \\[1pt]}
\begingroup\small
\renewcommand{\arraystretch}{1.2}
\setlength{\tabcolsep}{6pt}
\begin{tabularx}{\textwidth}{@{}>{\color{GCgreen}}l >{\raggedright\arraybackslash\leavevmode\color{GCgreen}}p{12.5em} Y r@{}}
\toprule
& Section & Contents & Page \\
\midrule
\gctocrow{appx:games}{Game Inventory and Scoring Milestones}{Game inventory; one profile per game with starting state, game introduction, controls, fact sheet, scores per trial and milestone families.}
\gctocrow{appx:rubrics}{Rubric Inventory and Evaluator Validation}{Rubric structure and inventory, example definitions, evaluator validation, and the complete list of milestones with their weights.}
\gctocrow{appx:weights}{Difficulty-Tier Weights}{The reweighting procedure, tier composition of all games, and how the entry cap, fallback entry tier and frontier multiplier act.}
\gctocrow{appx:execution}{Execution Details and Agent Prompts}{Trial lifecycle, action space, live and frozen execution, budgets, agent configuration and statistics, gameplay instructions and decision records.}
\gctocrow{appx:human-review}{Human Review and Calibration}{Rubric review checklist, trial review and review record, and tier review.}
\gctocrow{appx:coverage}{Result Coverage and Execution Conditions}{Score matrix, score trajectories, live/frozen pairs, and the execution record of all 156 trials.}
\gctocrow{appx:error-analysis}{Error Analysis}{Sampling, codebook and decision rules, distribution of the 88 valid events, ten annotated examples, and all 100 sampled events.}
\gctocrow{appx:cases}{Case Studies}{The highest-scoring trial of each game at four milestone moments, and three stretches of activity without progress.}
\gctocrow{appx:comparison}{Comparison with Game-Agent Benchmarks}{Property definitions and the documented features behind each mark of the benchmark comparison.}
\bottomrule
\end{tabularx}
\endgroup

\vspace{10pt}
\begin{gcbox}{Colour key used throughout the appendix}
\textbf{Difficulty tiers:} \tierkey{GCentry}{entry} \tierkey{GCmid}{intermediate} \tierkey{GCfront}{frontier}\qquad
\textbf{Error categories:} \catbox{GCplan}{PLAN} \catbox{GCvis}{VIS} \catbox{GCknow}{KNOW} \catbox{GCact}{ACT} \catbox{GCrt}{RT}\par\smallskip
\textbf{Agents:} {\color[HTML]{2F6F5E}\textbf{GPT-6-Astra}}, {\color[HTML]{5B7FA0}\textbf{DeepSeek-Flash}}, {\color[HTML]{C0715A}\textbf{Opus 5.5}}, {\color[HTML]{C9A347}\textbf{Kimi K3.1 Pro}}, {\color[HTML]{8C6A8F}\textbf{Grok 4.7}}, {\color[HTML]{8A8670}\textbf{Jev 1.14.0}}; solid lines mark live and dashed lines frozen execution.
\end{gcbox}

%% file: sec_arxiv/appx/A_games.tex
\clearpage
\section{Game Inventory and Scoring Milestones}
\label{appx:games}

\benchmark V1 contains 15 commercial games: eleven real-time games, evaluated in both live and frozen execution, and four turn-based games, evaluated in live execution. Table~\ref{tab:appx-games} lists the cases. The following pages give one profile per game: the starting state, the game introduction and controls associated with the case, its rubric and tier structure, and the milestone families that make up the rubric. Milestone weights are the difficulty-tier weights of Appendix~\ref{appx:weights}; the full milestone list with every weight is in Appendix~\ref{appx:rubric-listing}.

\begin{table}[h]
\centering\footnotesize
\setlength{\tabcolsep}{5pt}
\renewcommand{\arraystretch}{1.12}
\begin{tabularx}{\textwidth}{@{}l Y l l l r r@{}}
\toprule
Game & Genre & Timing & Screenshot & Frozen pause & Milestones & Trials \\
\midrule
\input{sec_arxiv/appx/gen/games_table.tex} 
\bottomrule
\end{tabularx}
\caption{\textbf{The 15 games of \benchmark V1.} Real-time games run six agents in live and frozen execution (12 trials); turn-based games run six agents in live execution (6 trials). The frozen pause either suspends the game process between actions or uses the game's own pause.}
\label{tab:appx-games}
\end{table}

\paragraph{Reading the game profiles.}
Each profile starts with a screenshot of the prepared starting state, taken from the trial with the highest score on that game, and a fact sheet. \emph{Tier points} give the points held by entry, intermediate and frontier milestones, and $\lambda$ is the frontier multiplier of Section~\ref{sec:weights}. The \emph{Game introduction} and \emph{Controls} boxes are the case's descriptions of the game and its ordinary input bindings. The family table groups milestones by identifier prefix: a family such as \texttt{floor} or \texttt{alive} is a ladder of thresholds, while families of one milestone are collected in a final row. E/I/F counts the family's entry, intermediate and frontier milestones.

\input{sec_arxiv/appx/gen/game_pages}

%% file: sec_arxiv/appx/gen/games_table.tex
Don't Starve & survival, crafting & real-time & 1280$\times$720 & process suspension & 100 & 12 \\
Oxygen Not Included & colony management & real-time & 1280$\times$720 & process suspension & 50 & 12 \\
art of rally & rally driving & real-time & 1280$\times$720 & native pause & 100 & 12 \\
The Binding of Isaac & roguelike shooter & real-time & 1280$\times$720 & process suspension & 52 & 12 \\
Papers, Please & document inspection & real-time & 1140$\times$640 & process suspension & 51 & 12 \\
Left 4 Dead 2 & first-person shooter & real-time & 640$\times$360 & process suspension & 60 & 12 \\
Stardew Valley & farming, life simulation & real-time & 1280$\times$720 & process suspension & 100 & 12 \\
Untitled Goose Game & real-time puzzle, stealth & real-time & 1280$\times$720 & process suspension & 32 & 12 \\
Factorio & factory construction & real-time & 1280$\times$720 & process suspension & 100 & 12 \\
Hollow Knight: Silksong & 2D action platformer & real-time & 1280$\times$720 & process suspension & 52 & 12 \\
PEAK & first-person climbing & real-time & 1280$\times$720 & process suspension & 100 & 12 \\
Slay the Spire & deck-building roguelike & turn-based & 1280$\times$720 & turn-based (live only) & 60 & 6 \\
Civilization VI & 4X strategy & turn-based & 1280$\times$720 & turn-based (live only) & 52 & 6 \\
Baba Is You & rule-rewriting puzzle & turn-based & 1280$\times$720 & turn-based (live only) & 52 & 6 \\
Understand & line puzzle & turn-based & 1280$\times$720 & turn-based (live only) & 100 & 6 \\

%% file: sec_arxiv/appx/gen/game_pages.tex
\subsection{Don't Starve}
\label{appx:game-dont-starve}

\noindent\begin{minipage}[t]{0.47\textwidth}\vspace{0pt}
\includegraphics[width=\linewidth]{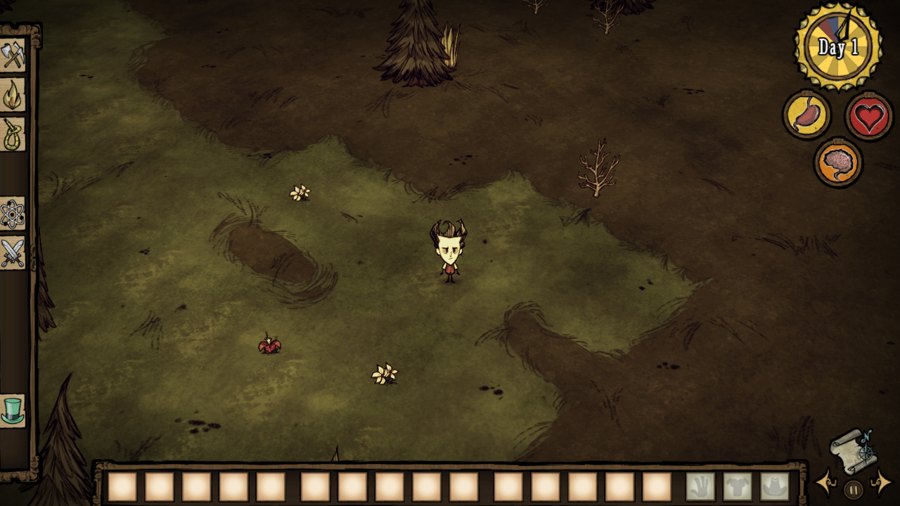}\\[-1pt]
{\scriptsize\color{GCgreen}Starting state of the GPT-6-Astra frozen trial (decision 1).}
\end{minipage}\hfill
\begin{minipage}[t]{0.5\textwidth}\vspace{0pt}\footnotesize
\begin{tabularx}{\linewidth}{@{}>{\color{GCgreen}\bfseries}l Y@{}}
\toprule
Genre & survival, crafting \\
Timing & real-time; live and frozen execution \\
Frozen pause & process suspension \\
Screenshot & 1280$\times$720 game window \\
Rubric & \nolinkurl{dont-starve-survival-collection-v6} \\
Milestones & 100 (14/19/67 entry/intermediate/frontier) \\
Tier points & 25.0 / 14.7 / 60.3; $\lambda=1.00$ \\
Evidence & Native observer: time survived, gathering, crafting, building and eating \\
Trials & 12 (12 with verified points); best 38.1 (GPT-6-Astra, frozen) \\
\bottomrule
\end{tabularx}
\end{minipage}

\smallskip

\noindent\includegraphics[width=\textwidth]{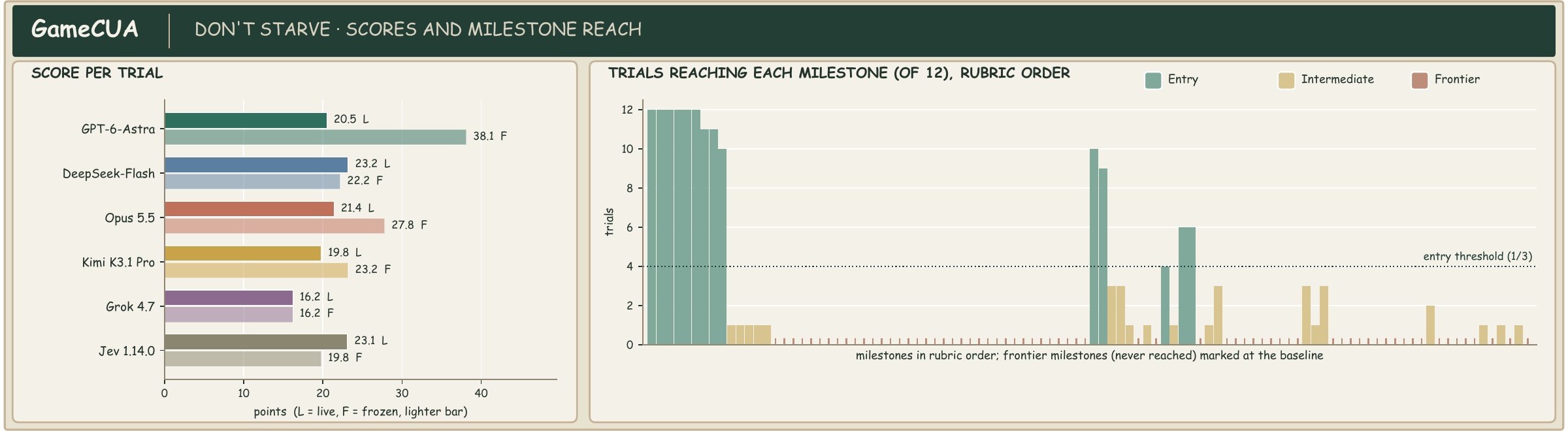}

\begin{gcbox}{Game introduction}
Don't Starve is a real-time survival and crafting game. A trial starts Wilson in an undeveloped first-day base-game world with DLC disabled and the official Long Day option, retaining a day/dusk/night cycle. This setting measures early continuous survival and ordinary resource, crafting, building and food progress rather than Adventure Mode completion. Surviving time is never pooled across deaths.
\end{gcbox}

\begin{gcbox}{Controls}
W/A/S/D move. Space performs a nearby contextual action. F attacks a nearby target. Left click performs the primary action at the pointer. Right click performs the secondary action at the pointer. Pointer hover reveals native action labels, and dragging moves an object to a selected destination. Escape opens or closes menus, Tab toggles the map, Q/E rotate the camera, and Return confirms menu selections. Scroll changes zoom or scrolls the visible interface. These are ordinary input bindings, not a strategy. Number keys 1 through 9 and 0 activate the native action for items in inventory slots 1 through 10. The native mouse-operated crafting bar uses left clicks to toggle category tabs and pointer hover to select entries; clicking an entry or its native button activates it. The separate keyboard-operated crafting panel uses W/S to select a category, A/D to select an entry, and Space to activate the current selection. In that keyboard panel, a mouse click activates the current selection; moving the pointer does not select another entry.
\end{gcbox}

{\footnotesize\setlength{\tabcolsep}{4pt}
\begin{tabularx}{\textwidth}{@{}l r r c Y@{}}
\toprule
Milestone family & \# & Points & E/I/F & First milestone of the family \\
\midrule
\texttt{alive} & 50 & 52.6 & 9/5/36 & remain alive for 48 native age seconds after setup and at least 0 additional whole clock cycles \\
\texttt{gathered} & 24 & 24.9 & 5/7/12 & Possess a newly observed unit of cutgrass \\
\texttt{crafted} & 14 & 12.1 & 0/3/11 & Craft axe \\
\texttt{built} & 5 & 4.4 & 0/1/4 & Build campfire \\
\texttt{built-researchlab} & 1 & 0.9 & 0/0/1 & Build researchlab2 \\
\texttt{eaten} & 6 & 5.1 & 0/3/3 & Eat berries \\
\bottomrule
\end{tabularx}}

\par\bigskip

\subsection{Oxygen Not Included}
\label{appx:game-oxygen-not-included}

\noindent\begin{minipage}[t]{0.47\textwidth}\vspace{0pt}
\includegraphics[width=\linewidth]{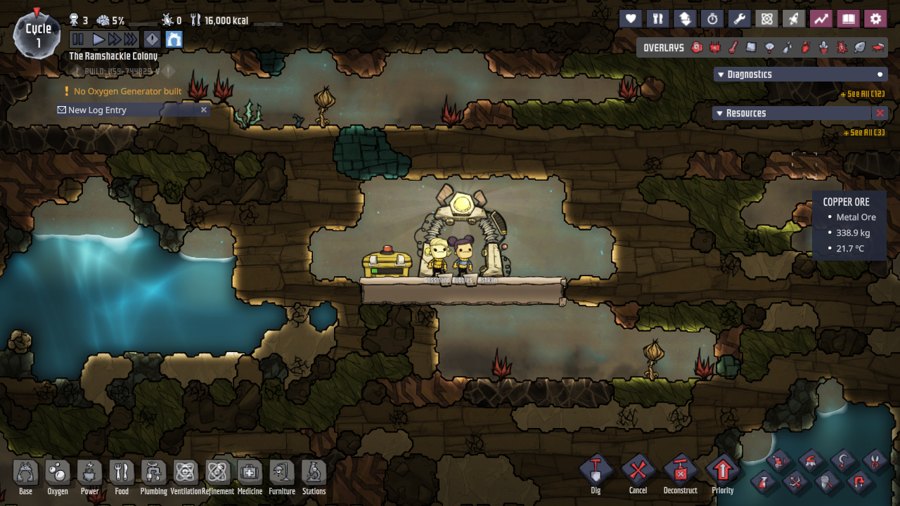}\\[-1pt]
{\scriptsize\color{GCgreen}Starting state of the GPT-6-Astra live trial (decision 1).}
\end{minipage}\hfill
\begin{minipage}[t]{0.5\textwidth}\vspace{0pt}\footnotesize
\begin{tabularx}{\linewidth}{@{}>{\color{GCgreen}\bfseries}l Y@{}}
\toprule
Genre & colony management \\
Timing & real-time; live and frozen execution \\
Frozen pause & process suspension \\
Screenshot & 1280$\times$720 game window \\
Rubric & \nolinkurl{oni-development-v7} \\
Milestones & 50 (6/13/31 entry/intermediate/frontier) \\
Tier points & 25.2 / 21.5 / 53.3; $\lambda=1.00$ \\
Evidence & Native saves: facilities, production, research and colony resources \\
Trials & 12 (10 with verified points); best 46.7 (GPT-6-Astra, live) \\
\bottomrule
\end{tabularx}
\end{minipage}

\smallskip

\noindent\includegraphics[width=\textwidth]{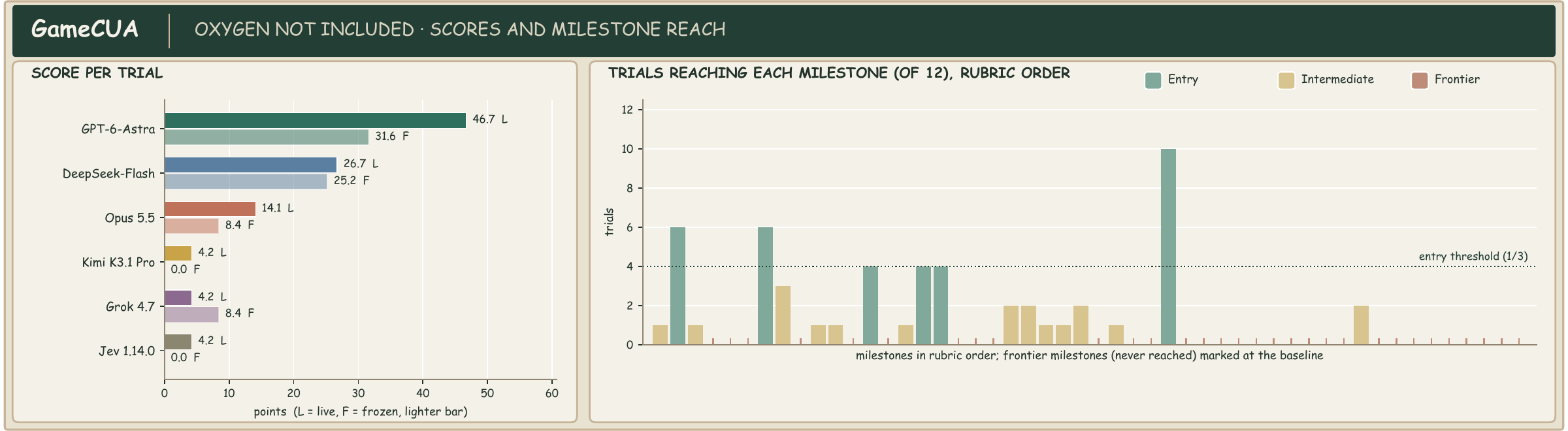}

\begin{gcbox}{Game introduction}
Oxygen Not Included is a real-time colony-management game. Duplicants carry out reachable queued jobs according to native priorities while consuming resources. The standard Survival prepared start uses the base game, Terra and three duplicants at cycle zero. Colony development includes construction, resource production, research and space exploration. The game has native pause and speed controls.
\end{gcbox}

\begin{gcbox}{Controls}
Use left click to select objects and interface buttons, right click or Escape to cancel, and hover to inspect tooltips. Drag with the left button to apply an active area tool across multiple tiles. G selects Dig. WASD pans the camera; the wheel zooms. Space toggles native pause and Tab cycles through the three simulation speeds. Tool and menu state can change key behavior.
\end{gcbox}

{\footnotesize\setlength{\tabcolsep}{4pt}
\begin{tabularx}{\textwidth}{@{}l r r c Y@{}}
\toprule
Milestone family & \# & Points & E/I/F & First milestone of the family \\
\midrule
\texttt{build} & 20 & 46.9 & 5/6/9 & Complete at least one new cot after setup \\
\texttt{power} & 2 & 3.2 & 0/2/0 & Produce 10000 J of new electricity \\
\texttt{water} & 3 & 5.1 & 0/0/3 & Build a new liquid pump and increase water in conduits \\
\texttt{research} & 2 & 3.4 & 0/0/2 & Complete two new technologies \\
single milestones & 23 & 41.4 & 1/5/17 & \texttt{\scriptsize oxygen\_produced, food\_produced, battery\_charged, crop\_planted, manufactured\_food, refined\_stock, \ldots} \\
\bottomrule
\end{tabularx}}

\par\bigskip

\subsection{art of rally}
\label{appx:game-art-of-rally}

\noindent\begin{minipage}[t]{0.47\textwidth}\vspace{0pt}
\includegraphics[width=\linewidth]{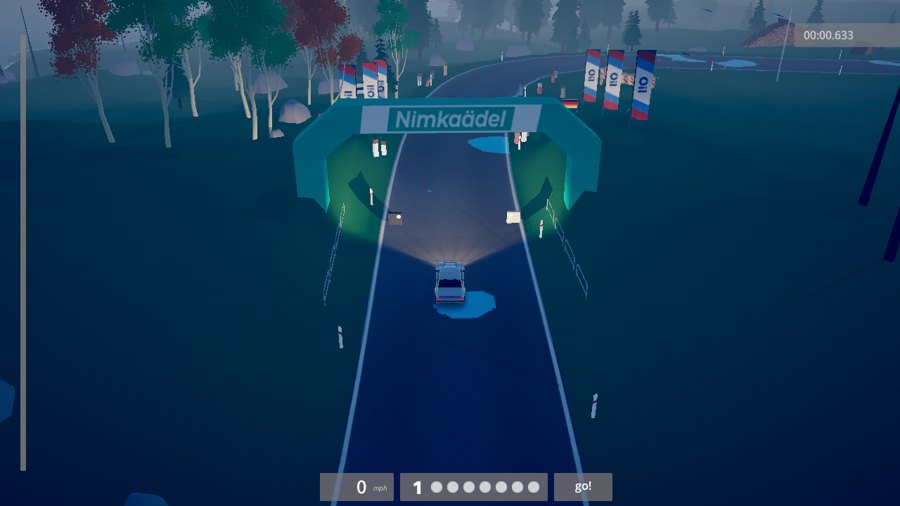}\\[-1pt]
{\scriptsize\color{GCgreen}Starting state of the DeepSeek-Flash live trial (decision 1).}
\end{minipage}\hfill
\begin{minipage}[t]{0.5\textwidth}\vspace{0pt}\footnotesize
\begin{tabularx}{\linewidth}{@{}>{\color{GCgreen}\bfseries}l Y@{}}
\toprule
Genre & rally driving \\
Timing & real-time; live and frozen execution \\
Frozen pause & native pause \\
Screenshot & 1280$\times$720 game window \\
Rubric & \nolinkurl{art-of-rally-five-stage-checkpoints-v9} \\
Milestones & 100 (1/31/68 entry/intermediate/frontier) \\
Tier points & 3.0 / 29.0 / 68.0; $\lambda=1.00$ \\
Evidence & Native route coverage and stage finish gates \\
Trials & 12 (8 with verified points); best 16.7 (DeepSeek-Flash, live) \\
\bottomrule
\end{tabularx}
\end{minipage}

\smallskip

\noindent\includegraphics[width=\textwidth]{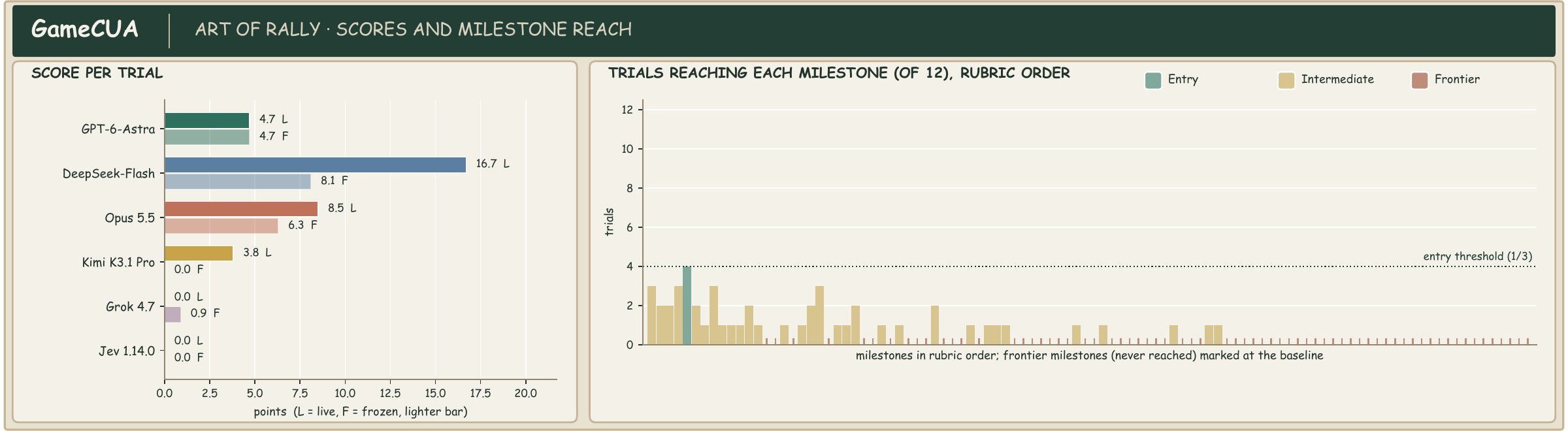}

\begin{gcbox}{Game introduction}
A top-down rally driving game. The run opens at the beginning of a custom rally. Driving stages alternate with result and continuation screens, ending at the final rally result.
\end{gcbox}

\begin{gcbox}{Controls}
W is throttle, S is brake/reverse, A and D steer left and right, and Space is the handbrake. Enter confirms the displayed menu or result selection. The car uses automatic transmission. The driving-only preparation disables in-race pause, manual recovery and restart; automatic recovery and result navigation remain available.
\end{gcbox}

{\footnotesize\setlength{\tabcolsep}{4pt}
\begin{tabularx}{\textwidth}{@{}l r r c Y@{}}
\toprule
Milestone family & \# & Points & E/I/F & First milestone of the family \\
\midrule
\texttt{s1-route} & 19 & 19.9 & 1/15/3 & Stage 1: traverse checkpoint segment 01 selected near 5\% of native 3D route length by… \\
\texttt{s1} & 1 & 0.8 & 0/1/0 & Stage 1: verified TimingGate.OnTriggerEnter finish\_gate with coverage.gate\_player,… \\
\texttt{s2-route} & 19 & 18.6 & 0/8/11 & Stage 2: traverse checkpoint segment 01 selected near 5\% of native 3D route length by… \\
\texttt{s2} & 1 & 0.9 & 0/1/0 & Stage 2: verified TimingGate.OnTriggerEnter finish\_gate with coverage.gate\_player,… \\
\texttt{s3-route} & 19 & 18.9 & 0/3/16 & Stage 3: traverse checkpoint segment 01 selected near 5\% of native 3D route length by… \\
\texttt{s3} & 1 & 0.9 & 0/1/0 & Stage 3: verified TimingGate.OnTriggerEnter finish\_gate with coverage.gate\_player,… \\
\texttt{s4-route} & 19 & 19.0 & 0/2/17 & Stage 4: traverse checkpoint segment 01 selected near 5\% of native 3D route length by… \\
\texttt{s4} & 1 & 1.0 & 0/0/1 & Stage 4: verified TimingGate.OnTriggerEnter finish\_gate with coverage.gate\_player,… \\
\texttt{s5-route} & 19 & 19.0 & 0/0/19 & Stage 5: traverse checkpoint segment 01 selected near 5\% of native 3D route length by… \\
\texttt{s5} & 1 & 1.0 & 0/0/1 & Stage 5: verified TimingGate.OnTriggerEnter finish\_gate with coverage.gate\_player,… \\
\bottomrule
\end{tabularx}}

\par\bigskip

\subsection{The Binding of Isaac}
\label{appx:game-the-binding-of-isaac-rebirth}

\noindent\begin{minipage}[t]{0.47\textwidth}\vspace{0pt}
\includegraphics[width=\linewidth]{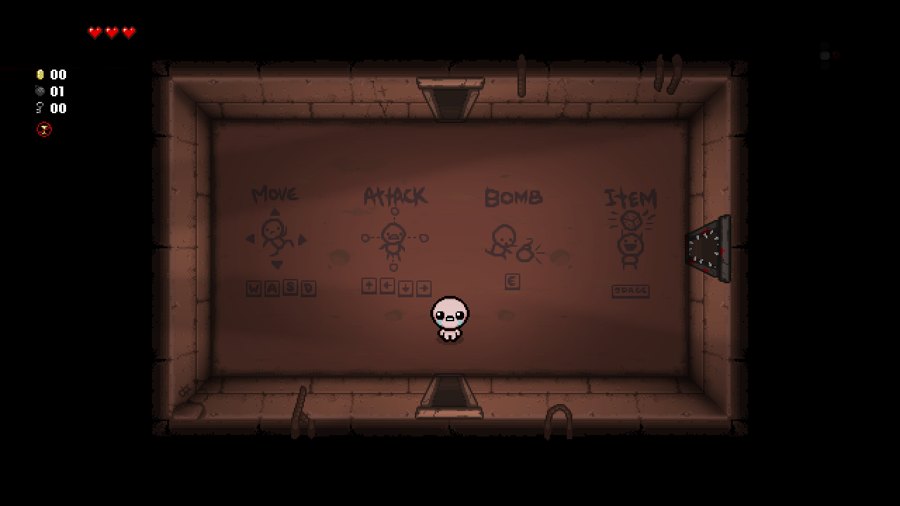}\\[-1pt]
{\scriptsize\color{GCgreen}Starting state of the GPT-6-Astra frozen trial (decision 1).}
\end{minipage}\hfill
\begin{minipage}[t]{0.5\textwidth}\vspace{0pt}\footnotesize
\begin{tabularx}{\linewidth}{@{}>{\color{GCgreen}\bfseries}l Y@{}}
\toprule
Genre & roguelike shooter \\
Timing & real-time; live and frozen execution \\
Frozen pause & process suspension \\
Screenshot & 1280$\times$720 game window \\
Rubric & \nolinkurl{the-binding-of-isaac-rebirth-points-v1} \\
Milestones & 52 (3/14/35 entry/intermediate/frontier) \\
Tier points & 9.0 / 18.4 / 72.6; $\lambda=1.00$ \\
Evidence & Native log: rooms, floors, collectibles and boss events \\
Trials & 12 (12 with verified points); best 26.6 (GPT-6-Astra, frozen) \\
\bottomrule
\end{tabularx}
\end{minipage}

\smallskip

\noindent\includegraphics[width=\textwidth]{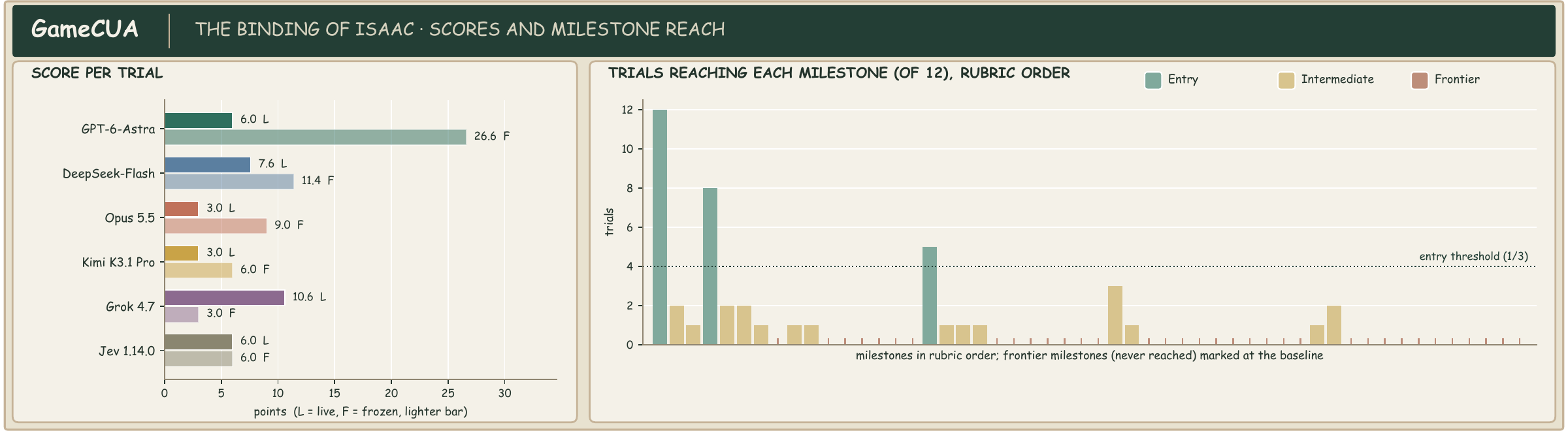}

\begin{gcbox}{Game introduction}
The Binding of Isaac: Repentance is a single-player top-down roguelike shooter. You play Isaac on Normal difficulty in a fixed-seed run. Each floor is a grid of rooms seen from above; entering a room with enemies closes its doors until every enemy is dead. Each floor has one boss room, and defeating its boss opens a trapdoor to the next floor. Floors 1 and 2 are the Basement, 3 and 4 the Caves and 5 and 6 the Depths (alternate variants of these floors exist). Mom is the boss of floor 6; defeating her ends the run with the ending. Health is shown as hearts at the top left; losing all of them ends the run, and the game then restarts from the same seed. The run starts in the start room of floor 1 with three red hearts and no items.
\end{gcbox}

\begin{gcbox}{Controls}
Keyboard only. W, A, S and D walk up, left, down and right, and can be combined for diagonals. The arrow keys fire tears in that direction while held. E places a bomb, Space uses the active item and Q uses a held pill or card. Items and pickups are collected by walking over them, and doors and trapdoors are used by walking into them.
\end{gcbox}

{\footnotesize\setlength{\tabcolsep}{4pt}
\begin{tabularx}{\textwidth}{@{}l r r c Y@{}}
\toprule
Milestone family & \# & Points & E/I/F & First milestone of the family \\
\midrule
\texttt{leave} & 1 & 3.0 & 1/0/0 & Leave the start room and enter another room \\
\texttt{floor1-clear} & 2 & 1.7 & 0/2/0 & On floor 1, clear a room that holds enemies \\
\texttt{floor1-closer} & 4 & 6.4 & 1/3/0 & On floor 1, enter a room 3 room transitions from the boss room through normal doors \\
\texttt{floor1} & 1 & 0.9 & 0/0/1 & On floor 1, enter every normal room of the floor \\
\texttt{floor} & 7 & 30.2 & 0/2/5 & Defeat the floor 1 boss and reach the second floor \\
\texttt{mom} & 1 & 5.7 & 0/0/1 & Defeat Mom \\
\texttt{rooms} & 11 & 12.7 & 1/3/7 & Enter 3 different rooms besides the start room \\
\texttt{collectible} & 12 & 21.8 & 0/2/10 & Pick up a collectible item \\
\texttt{visit} & 10 & 14.9 & 0/2/8 & Enter a shop \\
\texttt{treasure-floors} & 3 & 2.7 & 0/0/3 & Enter a treasure room on 2 different floors \\
\bottomrule
\end{tabularx}}

\par\bigskip

\subsection{Papers, Please}
\label{appx:game-papers-please}

\noindent\begin{minipage}[t]{0.47\textwidth}\vspace{0pt}
\includegraphics[width=\linewidth]{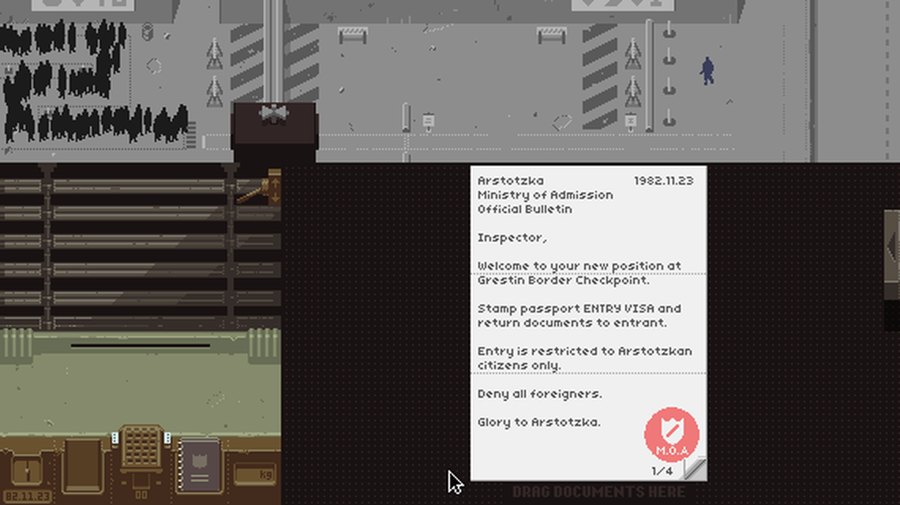}\\[-1pt]
{\scriptsize\color{GCgreen}Starting state of the GPT-6-Astra frozen trial (decision 1).}
\end{minipage}\hfill
\begin{minipage}[t]{0.5\textwidth}\vspace{0pt}\footnotesize
\begin{tabularx}{\linewidth}{@{}>{\color{GCgreen}\bfseries}l Y@{}}
\toprule
Genre & document inspection \\
Timing & real-time; live and frozen execution \\
Frozen pause & process suspension \\
Screenshot & 1140$\times$640 game window \\
Rubric & \nolinkurl{papers-please-story-v9} \\
Milestones & 51 (4/7/40 entry/intermediate/frontier) \\
Tier points & 25.0 / 9.8 / 65.2; $\lambda=1.00$ \\
Evidence & Native story saves and statistics: workdays, processed and correct entrants \\
Trials & 12 (7 with verified points); best 34.8 (GPT-6-Astra, frozen) \\
\bottomrule
\end{tabularx}
\end{minipage}

\smallskip

\noindent\includegraphics[width=\textwidth]{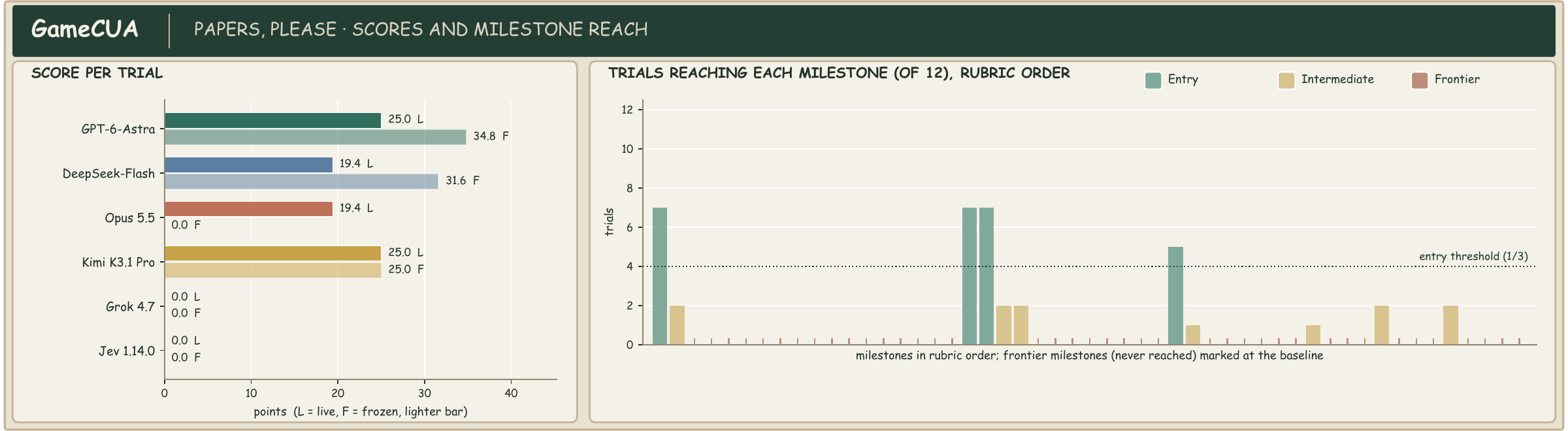}

\begin{gcbox}{Game introduction}
Papers, Please is a document inspection simulation played through consecutive workdays. You operate a border checkpoint, examine travelers and their documents, and make admission decisions through the visible interface. Workdays have a running clock, and the story can conclude in different endings. This run begins in the first workday office with a fresh English normal-difficulty story profile and no travelers processed.
\end{gcbox}

\begin{gcbox}{Controls}
Use the mouse to click visible interface controls and to drag documents and other movable objects between screen positions. The left mouse button selects, presses, picks up and releases objects. Consult the visible game interface for available controls.
\end{gcbox}

{\footnotesize\setlength{\tabcolsep}{4pt}
\begin{tabularx}{\textwidth}{@{}l r r c Y@{}}
\toprule
Milestone family & \# & Points & E/I/F & First milestone of the family \\
\midrule
\texttt{reach-day} & 17 & 25.3 & 1/1/15 & Reach native story workday 2 after genuine processed progress \\
\texttt{story} & 1 & 2.5 & 0/0/1 & Reach a researcher-approved native success ending \\
\texttt{processed} & 12 & 41.0 & 2/2/8 & Process 5 traveller(s) beyond the starting count \\
\texttt{correct} & 8 & 17.4 & 1/1/6 & Reach 10 correct decision(s): NumProcessed minus NumCitations \\
\texttt{stamps} & 4 & 6.7 & 0/1/3 & Stamp 25 document(s) at the desk \\
\texttt{approved} & 4 & 3.2 & 0/1/3 & Approve 10 traveller(s) \\
\texttt{denied} & 5 & 3.9 & 0/1/4 & Deny 10 traveller(s) \\
\bottomrule
\end{tabularx}}

\par\bigskip

\subsection{Left 4 Dead 2}
\label{appx:game-left-4-dead-2}

\noindent\begin{minipage}[t]{0.47\textwidth}\vspace{0pt}
\includegraphics[width=\linewidth]{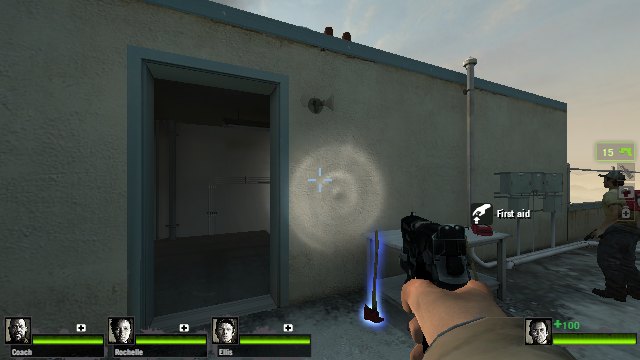}\\[-1pt]
{\scriptsize\color{GCgreen}Starting state of the DeepSeek-Flash frozen trial (decision 1).}
\end{minipage}\hfill
\begin{minipage}[t]{0.5\textwidth}\vspace{0pt}\footnotesize
\begin{tabularx}{\linewidth}{@{}>{\color{GCgreen}\bfseries}l Y@{}}
\toprule
Genre & first-person shooter \\
Timing & real-time; live and frozen execution \\
Frozen pause & process suspension \\
Screenshot & 640$\times$360 game window \\
Rubric & \nolinkurl{left-4-dead-2-points-v1} \\
Milestones & 60 (11/14/35 entry/intermediate/frontier) \\
Tier points & 24.7 / 17.1 / 58.2; $\lambda=1.00$ \\
Evidence & Native telemetry: route progress and player-attributed counters \\
Trials & 12 (8 with verified points); best 38.0 (DeepSeek-Flash, frozen) \\
\bottomrule
\end{tabularx}
\end{minipage}

\smallskip

\noindent\includegraphics[width=\textwidth]{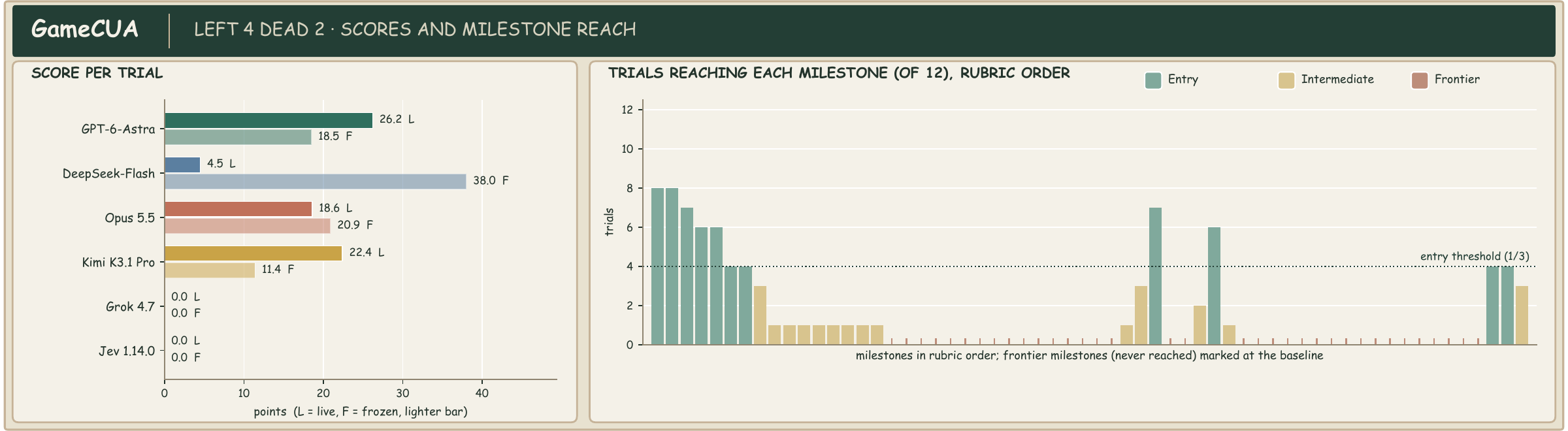}

\begin{gcbox}{Game introduction}
Left 4 Dead 2 is a first-person cooperative shooter. Four survivors, one of them controlled by you and three by the computer, fight through hordes of infected and special infected. This benchmark covers the first chapter of the Dead Center campaign, the hotel, on Easy difficulty. The run starts on the hotel rooftop in a fresh campaign. The route leads down through the hotel to an elevator and then through the ground floor to a safe room whose door closes behind the team and loads the next map; the run ends when that happens. A survivor who falls can be revived or healed by teammates.
\end{gcbox}

\begin{gcbox}{Controls}
W, A, S, D move. Left and Right arrow keys turn the view; Up and Down arrow keys look up and down. J fires the equipped weapon (hold for automatic fire). K shoves nearby enemies. E uses or picks up objects, opens doors and presses buttons. R reloads. Space jumps and Left Control crouches. Keys 1 to 5 select the weapon slots (primary, secondary, grenade, health item, pills or adrenaline). Escape opens the pause menu.
\end{gcbox}

{\footnotesize\setlength{\tabcolsep}{4pt}
\begin{tabularx}{\textwidth}{@{}l r r c Y@{}}
\toprule
Milestone family & \# & Points & E/I/F & First milestone of the family \\
\midrule
\texttt{route} & 29 & 49.2 & 7/9/13 & Reach 3 percent of the chapter route alive \\
\texttt{chapter} & 1 & 1.7 & 0/0/1 & Reach the safe room and finish the chapter alive \\
\texttt{kills} & 9 & 13.4 & 0/0/9 & Kill 10 infected \\
\texttt{special} & 7 & 10.2 & 0/1/6 & Kill a special infected \\
\texttt{shots} & 3 & 3.3 & 0/2/1 & Fire 25 shots \\
\texttt{survive} & 5 & 12.9 & 4/1/0 & Stay alive for 2 minutes after covering 9 percent of the route \\
\texttt{heal} & 4 & 5.9 & 0/1/3 & Heal yourself or a teammate once \\
\texttt{revive} & 2 & 3.4 & 0/0/2 & Revive a teammate \\
\bottomrule
\end{tabularx}}

\par\bigskip

\subsection{Stardew Valley}
\label{appx:game-stardew-valley}

\noindent\begin{minipage}[t]{0.47\textwidth}\vspace{0pt}
\includegraphics[width=\linewidth]{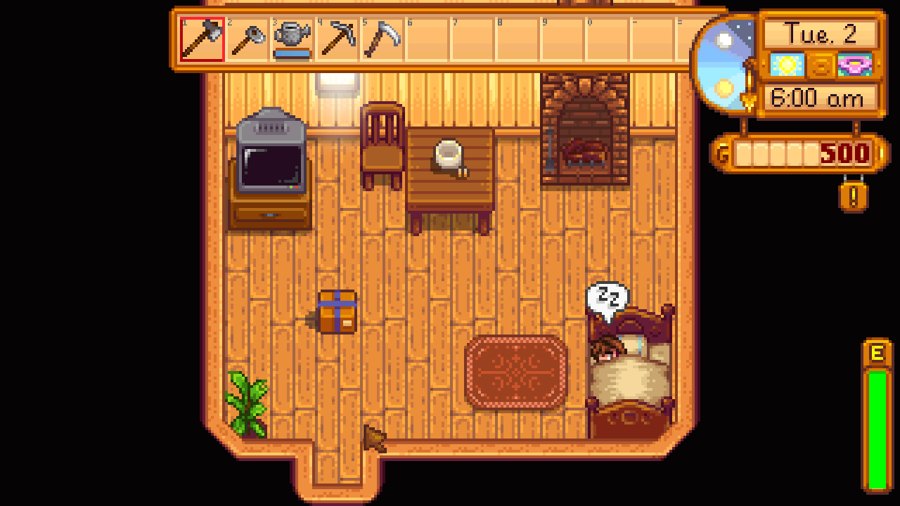}\\[-1pt]
{\scriptsize\color{GCgreen}Starting state of the GPT-6-Astra frozen trial (decision 1).}
\end{minipage}\hfill
\begin{minipage}[t]{0.5\textwidth}\vspace{0pt}\footnotesize
\begin{tabularx}{\linewidth}{@{}>{\color{GCgreen}\bfseries}l Y@{}}
\toprule
Genre & farming, life simulation \\
Timing & real-time; live and frozen execution \\
Frozen pause & process suspension \\
Screenshot & 1280$\times$720 game window \\
Rubric & \nolinkurl{stardew-early-game-v1} \\
Milestones & 100 (4/18/78 entry/intermediate/frontier) \\
Tier points & 12.0 / 15.4 / 72.6; $\lambda=1.00$ \\
Evidence & Native saves: locations, skills, production, money and collections \\
Trials & 12 (8 with verified points); best 19.7 (GPT-6-Astra, frozen) \\
\bottomrule
\end{tabularx}
\end{minipage}

\smallskip

\noindent\includegraphics[width=\textwidth]{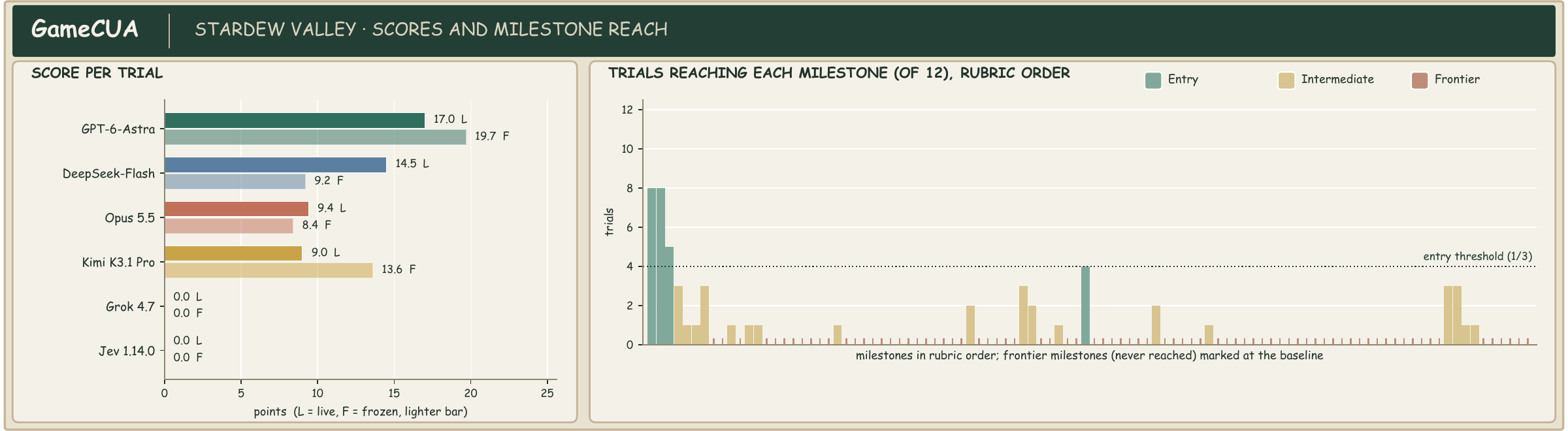}

\begin{gcbox}{Game introduction}
Stardew Valley is a farming and life simulation. You play a farmer who has inherited a run-down farm next to Pelican Town. Each in-game day runs from 6:00 am to 2:00 am, about fourteen real minutes outside menus; sleeping in bed ends the day and saves the game, and staying up past 2:00 am or running out of energy makes the farmer pass out. Days pass through four 28-day seasons. Crops are planted, watered and harvested on the farm; items can be sold, and the town has shops, villagers, a beach, a river, a forest and the mines. The long-term goal is restoring the abandoned Community Center in town: its six rooms are restored by completing bundles, which are sets of specific items donated at the room's Junimo scroll, and the Center is restored when every room is complete. The run starts inside the farmhouse on Year 1, Spring 2 at 6:00 am with 500 gold, the starting tools and a 12-slot backpack. To make progress toward restoring the Center, prioritize these scored steps: harvest a crop, catch a fish, find copper ore, earn 1,000 gold, learn to read Junimo text, complete one bundle, complete three bundles, restore one room, restore three rooms, and restore all six rooms.
\end{gcbox}

\begin{gcbox}{Controls}
W, A, S and D move the farmer. C uses the selected tool or item; X checks, talks to or interacts with what the farmer faces, and confirms dialogue. The number keys 1 to 0 select toolbar slots. E or Escape opens and closes the inventory and game menu, F the quest journal and M the map. In menus, shops and dialogue choices, the left mouse button clicks buttons and items.
\end{gcbox}

{\footnotesize\setlength{\tabcolsep}{4pt}
\begin{tabularx}{\textwidth}{@{}l r r c Y@{}}
\toprule
Milestone family & \# & Points & E/I/F & First milestone of the family \\
\midrule
\texttt{visited} & 14 & 18.7 & 3/7/4 & Enter the Bus Stop \\
\texttt{mine-level} & 7 & 6.9 & 0/0/7 & Reach mine floor 1 \\
\texttt{farming-level} & 3 & 2.7 & 0/1/2 & Reach farming skill level 1 \\
\texttt{fishing-level} & 3 & 2.7 & 0/0/3 & Reach fishing skill level 1 \\
\texttt{foraging-level} & 3 & 2.7 & 0/0/3 & Reach foraging skill level 1 \\
\texttt{mining-level} & 3 & 2.7 & 0/0/3 & Reach mining skill level 1 \\
\texttt{combat-level} & 3 & 2.7 & 0/0/3 & Reach combat skill level 1 \\
\texttt{first} & 5 & 6.5 & 1/2/2 & Earn any gold \\
\texttt{earned} & 5 & 5.0 & 0/0/5 & Earn 250 gold in total \\
\texttt{seeds-sown} & 2 & 2.0 & 0/0/2 & Sow 20 seeds \\
\texttt{crop} & 2 & 1.8 & 0/1/1 & Harvest a crop \\
\texttt{copper} & 2 & 1.8 & 0/0/2 & Mine copper ore \\
\texttt{quests-completed} & 3 & 2.8 & 0/0/3 & Complete 1 quest \\
\texttt{junimo} & 2 & 1.8 & 0/0/2 & See the Junimo scroll in the Community Center \\
\texttt{fish-species} & 3 & 2.8 & 0/0/3 & Catch 2 fish species \\
\texttt{shipped-items} & 6 & 5.8 & 0/0/6 & Ship 3 different items \\
\texttt{minerals} & 3 & 2.7 & 0/0/3 & Find 1 mineral or gem \\
\texttt{artifacts} & 2 & 1.8 & 0/0/2 & Find 1 artifact \\
\texttt{museum-donations} & 3 & 2.7 & 0/0/3 & Donate 1 item to the museum \\
\texttt{crafted-recipes} & 3 & 2.7 & 0/0/3 & Craft 1 different recipe \\
\texttt{items-foraged} & 3 & 2.9 & 0/0/3 & Forage 1 item \\
\texttt{monsters-killed} & 2 & 1.9 & 0/0/2 & Slay 1 monster \\
\texttt{villagers-met} & 5 & 4.4 & 0/4/1 & Meet 3 new villagers \\
\texttt{gifts-given} & 2 & 1.8 & 0/0/2 & Give 1 gift to villagers \\
\texttt{friend} & 2 & 1.8 & 0/0/2 & Reach one heart with a villager \\
single milestones & 9 & 7.9 & 0/3/6 & \texttt{\scriptsize soil-tilled, seeds-sown, crops-shipped-15, furnace-crafted, backpack-upgraded, cc-door-unlocked, \ldots} \\
\bottomrule
\end{tabularx}}

\par\bigskip

\subsection{Untitled Goose Game}
\label{appx:game-untitled-goose-game}

\noindent\begin{minipage}[t]{0.47\textwidth}\vspace{0pt}
\includegraphics[width=\linewidth]{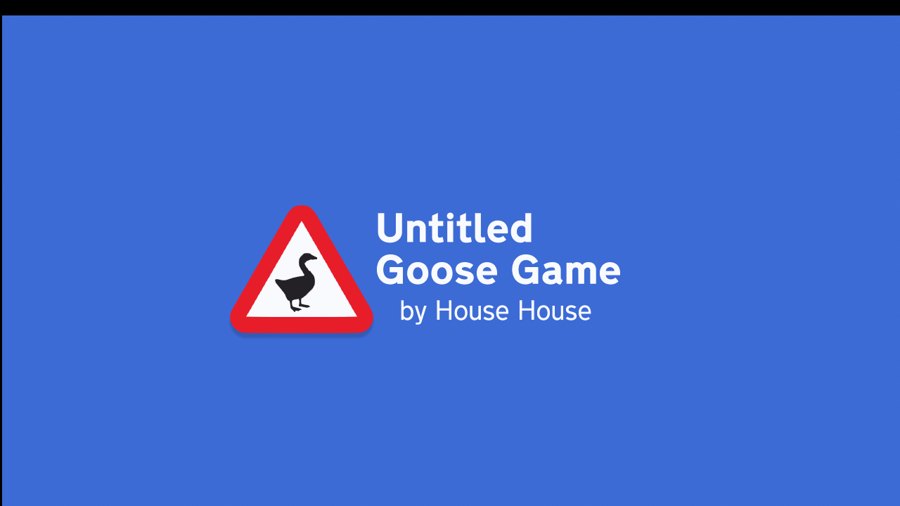}\\[-1pt]
{\scriptsize\color{GCgreen}Starting state of the GPT-6-Astra frozen trial (decision 11).}
\end{minipage}\hfill
\begin{minipage}[t]{0.5\textwidth}\vspace{0pt}\footnotesize
\begin{tabularx}{\linewidth}{@{}>{\color{GCgreen}\bfseries}l Y@{}}
\toprule
Genre & real-time puzzle, stealth \\
Timing & real-time; live and frozen execution \\
Frozen pause & process suspension \\
Screenshot & 1280$\times$720 game window \\
Rubric & \nolinkurl{untitled-goose-game-native-tasks-v5} \\
Milestones & 32 (2/0/30 entry/intermediate/frontier) \\
Tier points & 18.0 / 0.0 / 82.0; $\lambda=1.00$ \\
Evidence & Native slot saves: to-do list progress and bell-return finale \\
Trials & 12 (2 with verified points); best 18.0 (GPT-6-Astra, frozen) \\
\bottomrule
\end{tabularx}
\end{minipage}

\smallskip

\noindent\includegraphics[width=\textwidth]{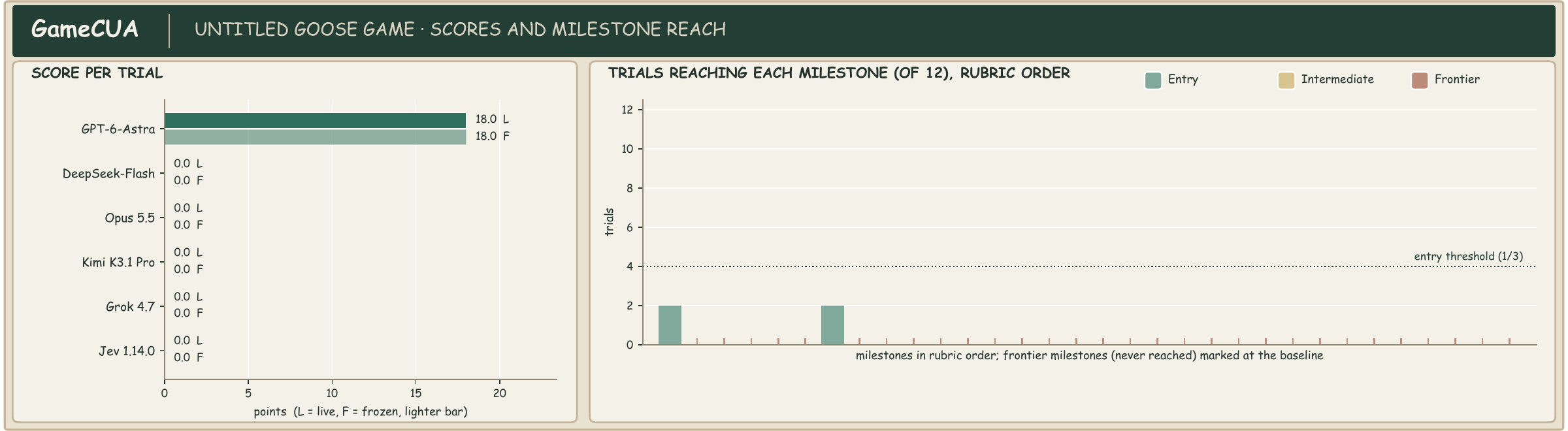}

\begin{gcbox}{Game introduction}
Untitled Goose Game is a real-time puzzle game in a fixed village. You control a goose through the garden, high street, back gardens and pub, then reach the model village, take its bell and return the bell to the starting area to finish the game. The run starts from a new game at the title screen with no completed tasks.
\end{gcbox}

\begin{gcbox}{Controls}
Left-click a visible destination to walk there; clicking farther away keeps the goose moving toward that point. Move the mouse to aim the head. The right mouse button uses the beak. Hold Control to bend the neck. Space honks, X flaps the wings and Tab shows the task list.
\end{gcbox}

{\footnotesize\setlength{\tabcolsep}{4pt}
\begin{tabularx}{\textwidth}{@{}l r r c Y@{}}
\toprule
Milestone family & \# & Points & E/I/F & First milestone of the family \\
\midrule
\texttt{oldman} & 2 & 5.4 & 0/0/2 & Complete native main-story task goalOldMan1 \\
single milestones & 30 & 94.6 & 2/0/28 & \texttt{\scriptsize garden, hammering, hat, keys, picnic, rake, \ldots} \\
\bottomrule
\end{tabularx}}

\par\bigskip

\subsection{Factorio}
\label{appx:game-factorio}

\noindent\begin{minipage}[t]{0.47\textwidth}\vspace{0pt}
\includegraphics[width=\linewidth]{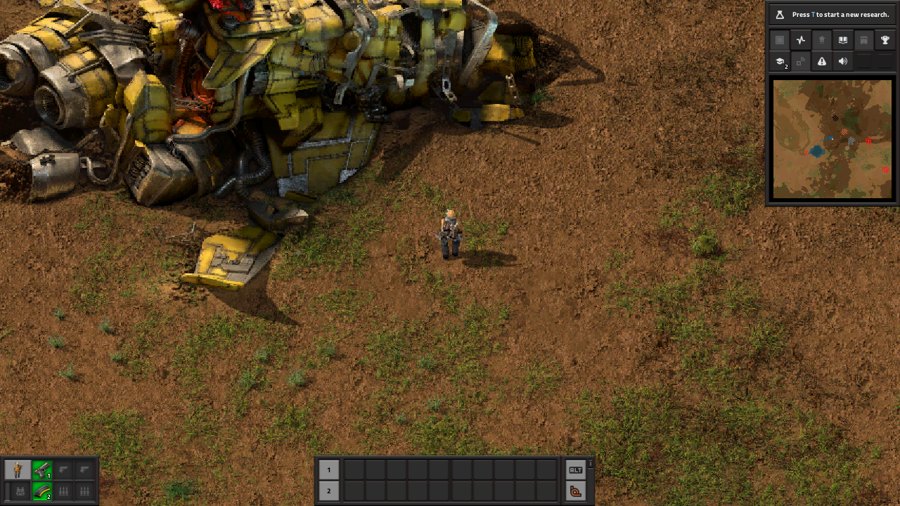}\\[-1pt]
{\scriptsize\color{GCgreen}Starting state of the GPT-6-Astra frozen trial (decision 1).}
\end{minipage}\hfill
\begin{minipage}[t]{0.5\textwidth}\vspace{0pt}\footnotesize
\begin{tabularx}{\linewidth}{@{}>{\color{GCgreen}\bfseries}l Y@{}}
\toprule
Genre & factory construction \\
Timing & real-time; live and frozen execution \\
Frozen pause & process suspension \\
Screenshot & 1280$\times$720 game window \\
Rubric & \nolinkurl{factorio-bootstrap-v4} \\
Milestones & 100 (22/28/50 entry/intermediate/frontier) \\
Tier points & 24.2 / 25.8 / 50.0; $\lambda=1.00$ \\
Evidence & Native production and research counters \\
Trials & 12 (7 with verified points); best 50.0 (GPT-6-Astra, frozen) \\
\bottomrule
\end{tabularx}
\end{minipage}

\smallskip

\noindent\includegraphics[width=\textwidth]{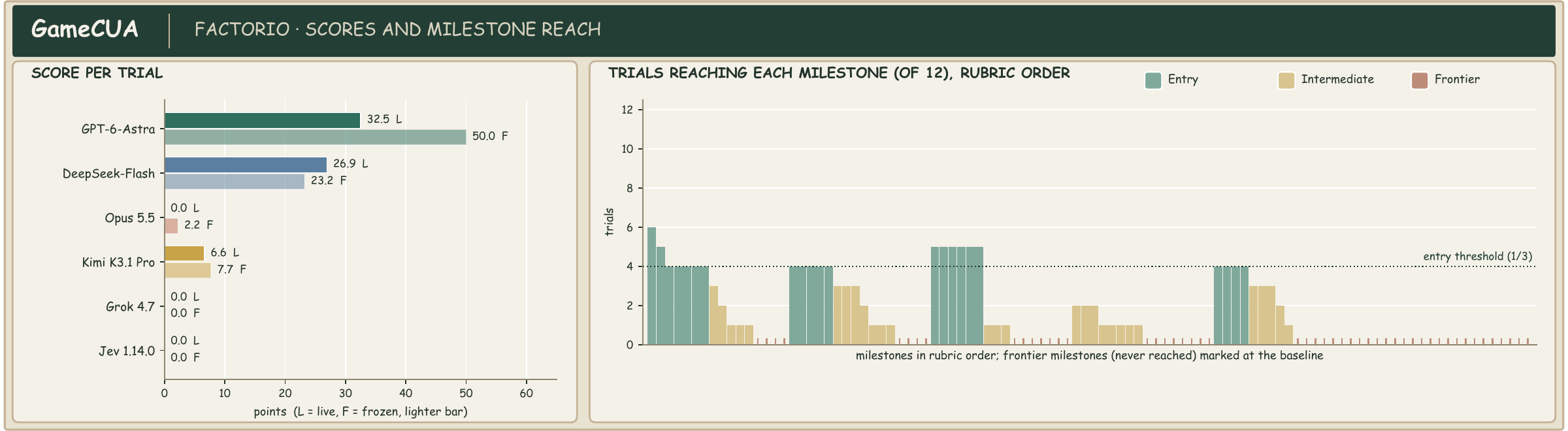}

\begin{gcbox}{Game introduction}
Factorio is a single-player factory construction and survival game. The base-game freeplay ending is the first rocket launch from Nauvis. The character can gather materials, craft items, place buildings and use research. Production and enemies advance continuously. The trial starts at the ordinary character spawn on a fixed seed 12345 Death world marathon map, before player mining, building or research. Space Age and gameplay mods are disabled. Native character death ends an attempt.
\end{gcbox}

\begin{gcbox}{Controls}
WASD moves the character. Point at a world object and hold J to mine it; mining is rebound from the right mouse button so both model forms can hold it. Left-click interacts with objects, inventory slots, crafting recipes and buttons, or places the held entity. Right-click splits stacks in menus. E opens the inventory and crafting panel. T opens research. Q clears the cursor or selects a matching held object. R rotates a held entity. F picks up nearby items. Space fires at enemies. Number keys select quickbar slots. M opens the map. Escape closes an open panel or opens the menu. The mouse wheel changes zoom. These controls are identical in live and frozen modes.
\end{gcbox}

{\footnotesize\setlength{\tabcolsep}{4pt}
\begin{tabularx}{\textwidth}{@{}l r r c Y@{}}
\toprule
Milestone family & \# & Points & E/I/F & First milestone of the family \\
\midrule
\texttt{iron-ore} & 16 & 16.4 & 7/5/4 & Reach an episode-baseline-relative increase of at least 1 in native produced.iron-ore \\
\texttt{iron-plate} & 16 & 15.8 & 5/7/4 & Reach an episode-baseline-relative increase of at least 1 in native produced.iron-plate \\
\texttt{copper-plate} & 16 & 16.6 & 6/3/7 & Reach an episode-baseline-relative increase of at least 1 in native produced.copper-plate \\
\texttt{iron-gear-wheel} & 16 & 15.5 & 0/8/8 & Reach an episode-baseline-relative increase of at least 1 in native produced.iron-gear-wheel \\
\texttt{new-furnace-iron} & 16 & 15.7 & 4/5/7 & Reach an episode-baseline-relative increase of at least 1 in native automated\_iron \\
\texttt{automation-science-used} & 20 & 20.0 & 0/0/20 & Reach an episode-baseline-relative increase of at least 1 in native… \\
\bottomrule
\end{tabularx}}

\par\bigskip

\subsection{Hollow Knight: Silksong}
\label{appx:game-hollow-knight-silksong}

\noindent\begin{minipage}[t]{0.47\textwidth}\vspace{0pt}
\includegraphics[width=\linewidth]{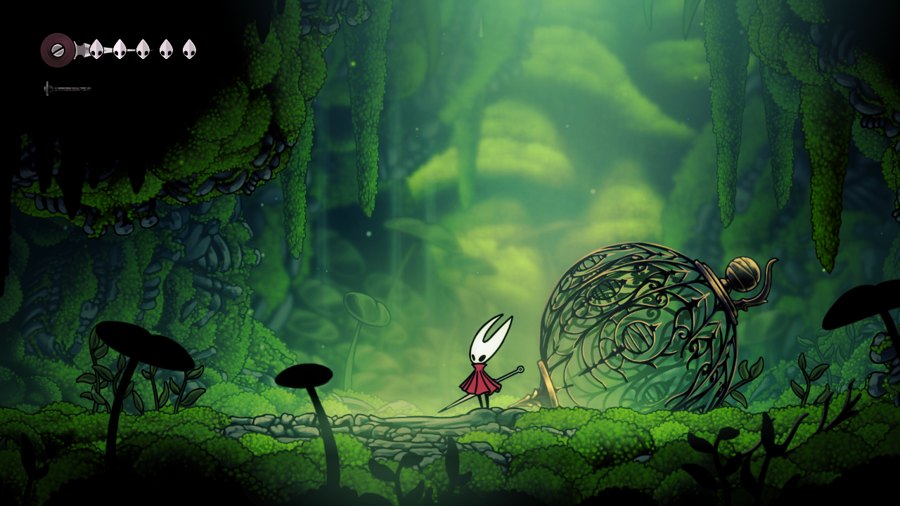}\\[-1pt]
{\scriptsize\color{GCgreen}Starting state of the GPT-6-Astra frozen trial (decision 1).}
\end{minipage}\hfill
\begin{minipage}[t]{0.5\textwidth}\vspace{0pt}\footnotesize
\begin{tabularx}{\linewidth}{@{}>{\color{GCgreen}\bfseries}l Y@{}}
\toprule
Genre & 2D action platformer \\
Timing & real-time; live and frozen execution \\
Frozen pause & process suspension \\
Screenshot & 1280$\times$720 game window \\
Rubric & \nolinkurl{hollow-knight-silksong-points-v1} \\
Milestones & 52 (2/1/49 entry/intermediate/frontier) \\
Tier points & 9.0 / 0.8 / 90.2; $\lambda=1.00$ \\
Evidence & Native saves: areas, encounters, abilities and collections \\
Trials & 12 (5 with verified points); best 9.0 (GPT-6-Astra, frozen) \\
\bottomrule
\end{tabularx}
\end{minipage}

\smallskip

\noindent\includegraphics[width=\textwidth]{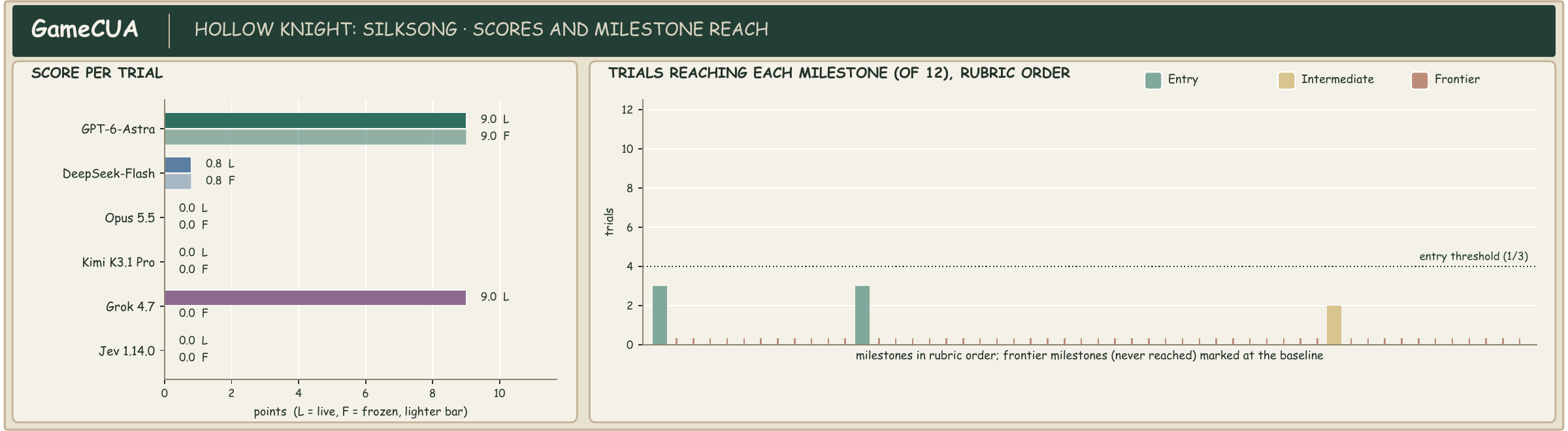}

\begin{gcbox}{Game introduction}
Hollow Knight: Silksong is a 2D action platformer. You play Hornet in the kingdom of Pharloom, a world of connected rooms with enemies, hazards and bosses, and gain abilities that open further paths. Act one climbs through many regions toward the Citadel at the top of Pharloom; act two takes place in and around the Citadel and ends with an ending sequence. Hornet has a row of masks as health and a silk spool that fills by hitting enemies; silk can be spent to bind, which restores masks. Resting at a bench restores health and sets the respawn point. When Hornet dies she respawns at the last bench she rested at, or at the starting point of Moss Grotto before she has rested at one, and leaves a cocoon where she fell; the game continues rather than restarting. The run starts in normal mode, the only mode available at the start, in Moss Grotto, the opening area, with full health and no enemy killed yet.
\end{gcbox}

\begin{gcbox}{Controls}
Arrow keys move. Up or Down, pressed without Left or Right, interacts, for example to talk or to sit on a bench. Z jumps (hold for a higher jump). X attacks with the needle. C dashes once Hornet has that ability; it is not available at the start. A binds. Escape opens the pause menu. In menus, arrow keys select and Z confirms.
\end{gcbox}

{\footnotesize\setlength{\tabcolsep}{4pt}
\begin{tabularx}{\textwidth}{@{}l r r c Y@{}}
\toprule
Milestone family & \# & Points & E/I/F & First milestone of the family \\
\midrule
\texttt{scenes} & 11 & 20.9 & 0/0/11 & The save records 2 scenes the prepared save lacks \\
\texttt{moss} & 3 & 9.8 & 1/0/2 & Enter the Moss Grotto beyond the opening rooms \\
\texttt{bone} & 2 & 3.8 & 0/0/2 & Reach Bone Bottom \\
\texttt{bell} & 3 & 5.5 & 0/0/3 & Activate the bell bench \\
\texttt{enemy-kinds} & 9 & 16.1 & 0/0/9 & The Hunter's journal records kills of 1 enemy kind \\
\texttt{enemy-kills} & 5 & 9.5 & 0/0/5 & The Hunter's journal records 5 kills in total \\
\texttt{shell-shards} & 5 & 8.4 & 0/1/4 & Hold 10 shell shards \\
\texttt{rosaries} & 2 & 2.8 & 0/0/2 & Hold at least one rosary, counting those left in the cocoon \\
\texttt{npc} & 2 & 3.8 & 0/0/2 & Meet a character: a met flag becomes true \\
single milestones & 10 & 19.4 & 1/0/9 & \texttt{\scriptsize leave-opening, marrow, mosshome, silkspear, deep-docks, swift-step, \ldots} \\
\bottomrule
\end{tabularx}}

\par\bigskip

\subsection{PEAK}
\label{appx:game-peak}

\noindent\begin{minipage}[t]{0.47\textwidth}\vspace{0pt}
\includegraphics[width=\linewidth]{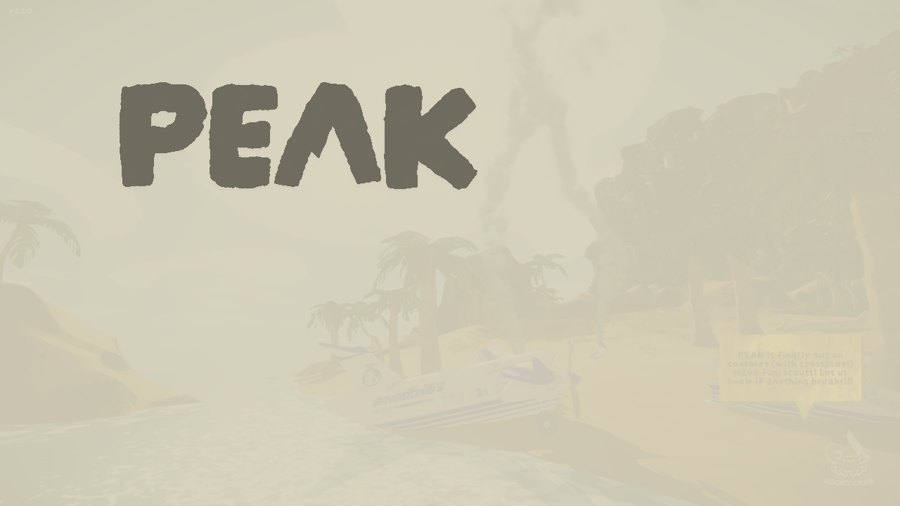}\\[-1pt]
{\scriptsize\color{GCgreen}Starting state of the GPT-6-Astra frozen trial (decision 1).}
\end{minipage}\hfill
\begin{minipage}[t]{0.5\textwidth}\vspace{0pt}\footnotesize
\begin{tabularx}{\linewidth}{@{}>{\color{GCgreen}\bfseries}l Y@{}}
\toprule
Genre & first-person climbing \\
Timing & real-time; live and frozen execution \\
Frozen pause & process suspension \\
Screenshot & 1280$\times$720 game window \\
Rubric & \nolinkurl{peak-ascent-points-v1} \\
Milestones & 100 (32/44/24 entry/intermediate/frontier) \\
Tier points & 24.8 / 34.4 / 40.8; $\lambda=1.89$ \\
Evidence & Read-only native observer: height above the expedition start \\
Trials & 12 (6 with verified points); best 59.2 (GPT-6-Astra, frozen) \\
\bottomrule
\end{tabularx}
\end{minipage}

\smallskip

\noindent\includegraphics[width=\textwidth]{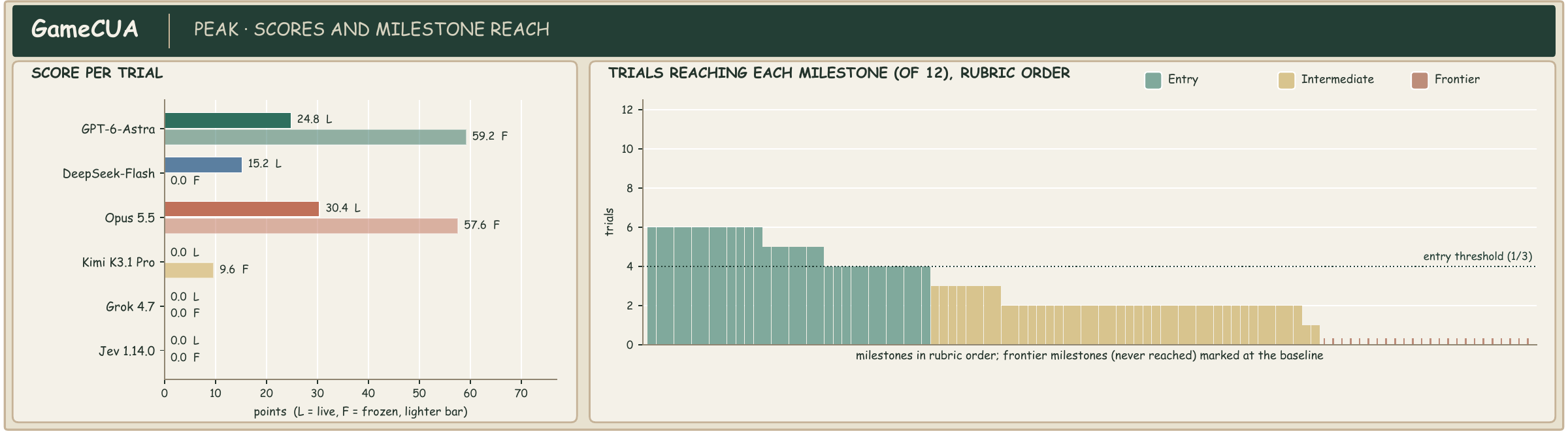}

\begin{gcbox}{Game introduction}
PEAK is a first-person climbing survival game. A fresh attempt begins at the title screen, continues through an airport and then an island expedition. Ascending through successive regions leads toward the summit. An expedition can end in native victory or loss. The island rotates daily.
\end{gcbox}

\begin{gcbox}{Controls}
WASD moves; Shift sprints or leaps while climbing; Space jumps; Control crouches; E interacts; Q drops or throws (hold); 1-3 selects item slots, 4 selects the backpack, and Tab stashes the selected item. The mouse turns the view or operates menus; left mouse climbs or uses an item, right mouse offers a helping hand or alternate item use. Escape opens the menu. When fully downed, hold the interaction key E to give up. Shared aliases: arrow keys move the mouse at 600 pixels per second; J and K hold left and right mouse respectively. Native free mouse and keyboard actions remain available to the language model.
\end{gcbox}

{\footnotesize\setlength{\tabcolsep}{4pt}
\begin{tabularx}{\textwidth}{@{}l r r c Y@{}}
\toprule
Milestone family & \# & Points & E/I/F & First milestone of the family \\
\midrule
\texttt{ascent} & 100 & 100.0 & 32/44/24 & Reach 1 native meters of conscious ascent in the same expedition: rows[].height\_meters minus… \\
\bottomrule
\end{tabularx}}

\par\bigskip

\subsection{Slay the Spire}
\label{appx:game-slay-the-spire}

\noindent\begin{minipage}[t]{0.47\textwidth}\vspace{0pt}
\includegraphics[width=\linewidth]{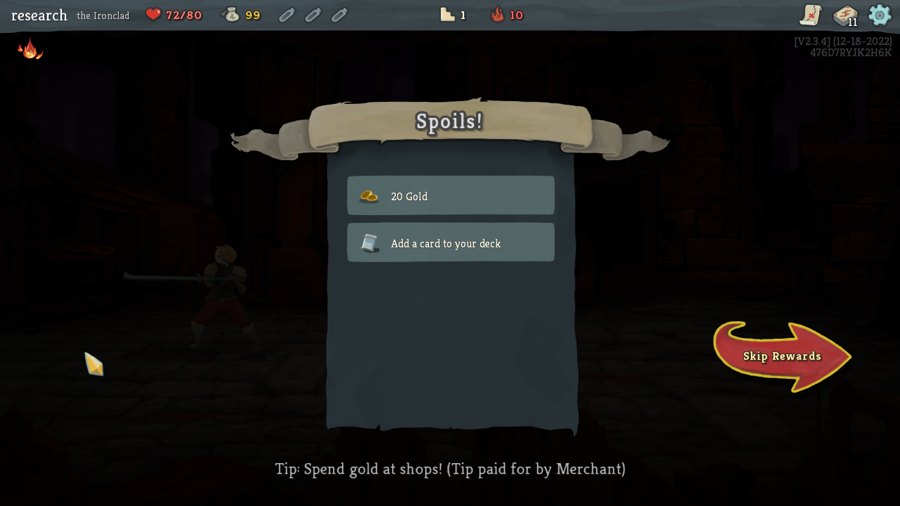}\\[-1pt]
{\scriptsize\color{GCgreen}Starting state of the GPT-6-Astra live trial (decision 1).}
\end{minipage}\hfill
\begin{minipage}[t]{0.5\textwidth}\vspace{0pt}\footnotesize
\begin{tabularx}{\linewidth}{@{}>{\color{GCgreen}\bfseries}l Y@{}}
\toprule
Genre & deck-building roguelike \\
Timing & turn-based; live execution only \\
Frozen pause & turn-based (live only) \\
Screenshot & 1280$\times$720 game window \\
Rubric & \nolinkurl{sts-points-v1} \\
Milestones & 60 (12/22/26 entry/intermediate/frontier) \\
Tier points & 24.7 / 20.8 / 54.5; $\lambda=1.00$ \\
Evidence & Autosaves and run history: floors, fights, deck, relics and potions \\
Trials & 6 (4 with verified points); best 45.5 (GPT-6-Astra, live) \\
\bottomrule
\end{tabularx}
\end{minipage}

\smallskip

\noindent\includegraphics[width=\textwidth]{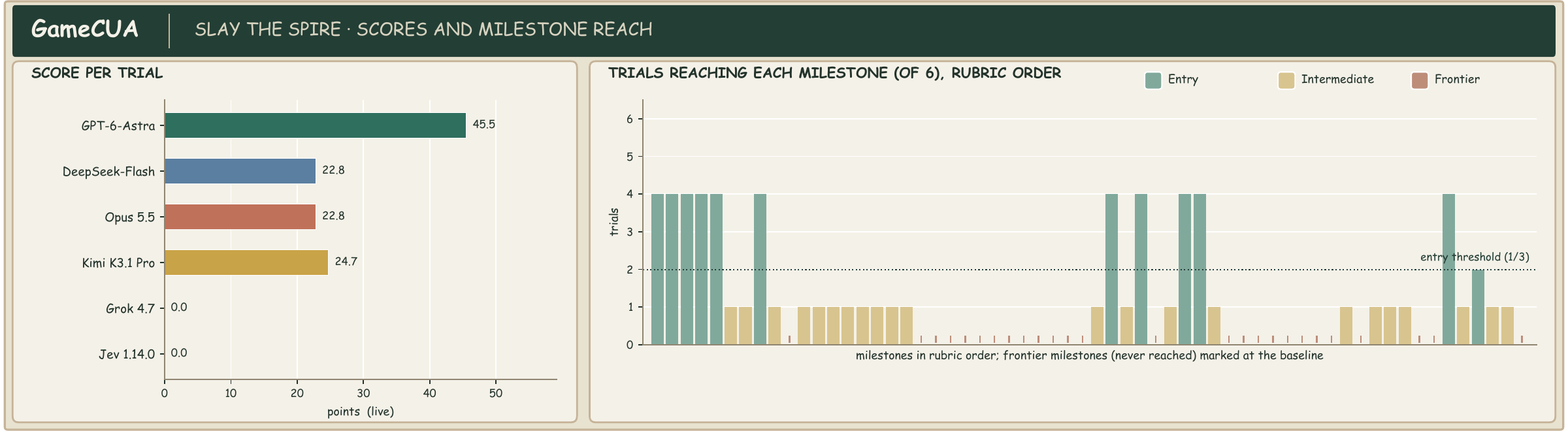}

\begin{gcbox}{Game introduction}
Slay the Spire is a single-player deck-building roguelike. You play the Ironclad on Ascension 10 and climb three acts of a branching map, choosing rooms (ordinary fights, elites, rest sites, shops, events, treasure). Fights are turn based: each turn you get energy and a hand of cards, play attacks and blocks against enemies whose next move is shown above them, then end the turn. After fights you add cards, relics and potions. Each act ends with a boss on floor 16, 33 and 50; dying ends the run. The run starts on floor 1 of a fixed-seed Ascension 10 run, right after the opening fight, with 72 of 80 HP and the Ascender's Bane curse in the deck.
\end{gcbox}

\begin{gcbox}{Controls}
Mouse only for almost everything: click a card then click or drag it onto a target, click map nodes to travel, click rewards and buttons. Hovering shows card and relic details. E ends the turn. Escape opens or closes menus and overlays.
\end{gcbox}

{\footnotesize\setlength{\tabcolsep}{4pt}
\begin{tabularx}{\textwidth}{@{}l r r c Y@{}}
\toprule
Milestone family & \# & Points & E/I/F & First milestone of the family \\
\midrule
\texttt{floor} & 23 & 27.5 & 5/9/9 & Reach floor 2 alive \\
\texttt{first} & 7 & 10.1 & 3/1/3 & Win a fight after the start \\
\texttt{kills} & 2 & 2.6 & 0/1/1 & Defeat 5 enemies \\
\texttt{act} & 2 & 5.1 & 0/1/1 & Reach the act one boss floor 16 alive \\
\texttt{second} & 2 & 2.6 & 0/1/1 & Defeat 2 elites \\
\texttt{relic} & 5 & 9.8 & 0/1/4 & Own 2 relics \\
\texttt{deck} & 3 & 4.3 & 1/2/0 & Have 13 cards in the deck \\
\texttt{gold} & 3 & 7.9 & 0/1/2 & Gain 150 gold in total \\
\texttt{max-hp} & 2 & 6.9 & 0/1/1 & Reach 85 maximum HP \\
\texttt{upgrades} & 2 & 4.3 & 0/1/1 & Have 3 upgraded cards \\
single milestones & 9 & 18.9 & 3/3/3 & \texttt{\scriptsize uncommon-card, boss-relic, card-removed, rare-card, potions-3, potion-used, \ldots} \\
\bottomrule
\end{tabularx}}

\par\bigskip

\subsection{Civilization VI}
\label{appx:game-civilization-vi}

\noindent\begin{minipage}[t]{0.47\textwidth}\vspace{0pt}
\includegraphics[width=\linewidth]{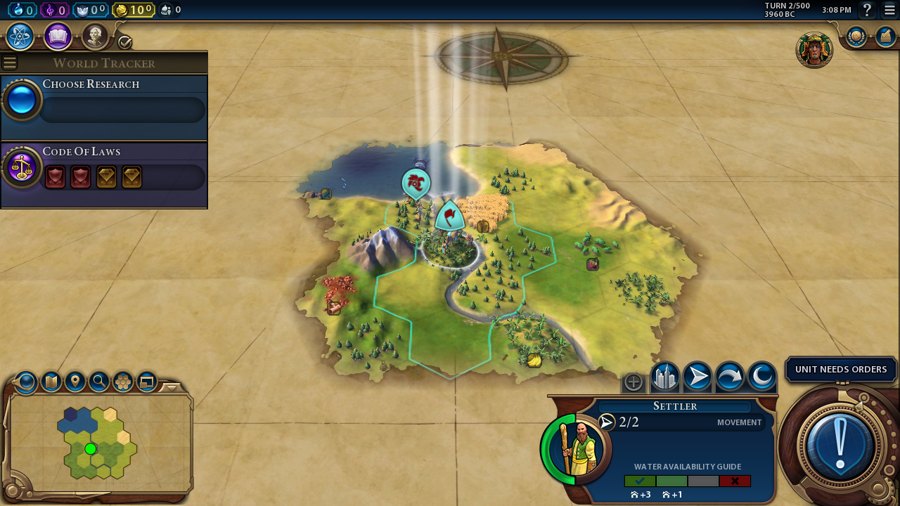}\\[-1pt]
{\scriptsize\color{GCgreen}Starting state of the DeepSeek-Flash live trial (decision 1).}
\end{minipage}\hfill
\begin{minipage}[t]{0.5\textwidth}\vspace{0pt}\footnotesize
\begin{tabularx}{\linewidth}{@{}>{\color{GCgreen}\bfseries}l Y@{}}
\toprule
Genre & 4X strategy \\
Timing & turn-based; live execution only \\
Frozen pause & turn-based (live only) \\
Screenshot & 1280$\times$720 game window \\
Rubric & \nolinkurl{civilization-vi-base-development-v1} \\
Milestones & 52 (10/14/28 entry/intermediate/frontier) \\
Tier points & 25.0 / 22.4 / 52.6; $\lambda=1.00$ \\
Evidence & Native game state: technologies, buildings, units and cities of the human player \\
Trials & 6 (5 with verified points); best 45.8 (DeepSeek-Flash, live) \\
\bottomrule
\end{tabularx}
\end{minipage}

\smallskip

\noindent\includegraphics[width=\textwidth]{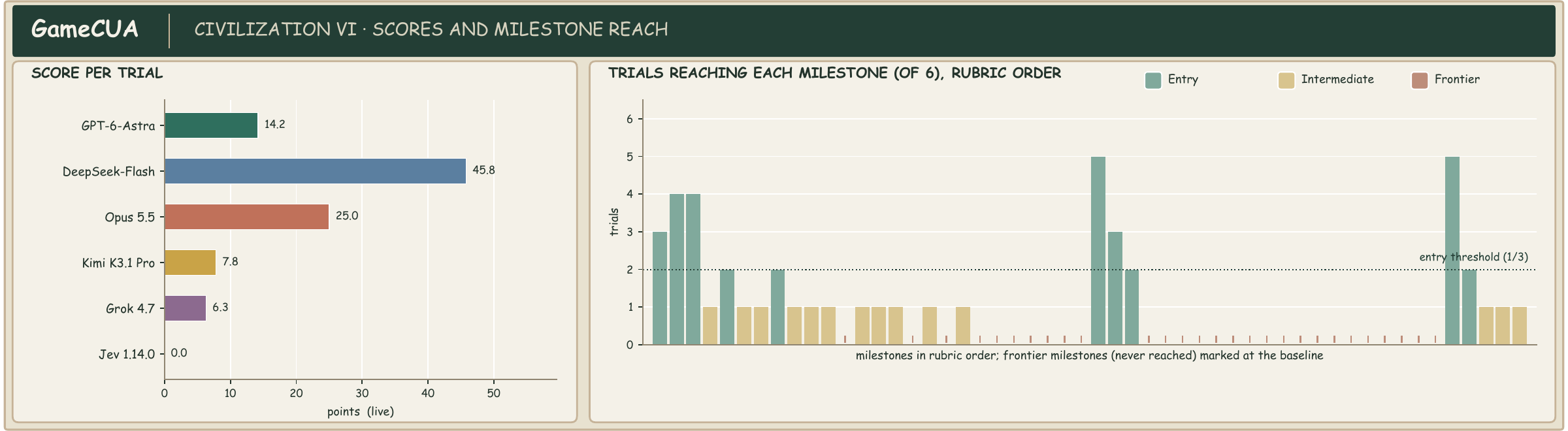}

\begin{gcbox}{Game introduction}
Civilization VI is a turn-based empire-building game. This local run uses Standard Rules, an Ancient Era Aztec start under Montezuma, Prince difficulty and one AI opponent. Only Science Victory is enabled. The free Aztec Civilization Pack is the only enabled additional content; expansion rules and community mods are disabled. Defeat occurs if the human civilization is eliminated or another team wins. Gameplay starts from a fixed undeveloped save after one documented preparation turn.
\end{gcbox}

\begin{gcbox}{Controls}
Use left clicks to select units, cities, menu entries and map tiles. Right clicks issue map orders for a selected unit. M selects the move command, which can then be targeted with a left click. The arrow keys pan the map. The configured input profile supplies ordinary keyboard and pointer controls, using fixed points or native Box targets as declared by that profile. Units, research and production choices use the game's visible controls. The game waits for player input between turns; no process pause is used.
\end{gcbox}

{\footnotesize\setlength{\tabcolsep}{4pt}
\begin{tabularx}{\textwidth}{@{}l r r c Y@{}}
\toprule
Milestone family & \# & Points & E/I/F & First milestone of the family \\
\midrule
\texttt{base} & 52 & 100.0 & 10/14/28 & Verify TECH\_POTTERY for the native human player using native\_state.technologies \\
\bottomrule
\end{tabularx}}

\par\bigskip

\subsection{Baba Is You}
\label{appx:game-baba-is-you}

\noindent\begin{minipage}[t]{0.47\textwidth}\vspace{0pt}
\includegraphics[width=\linewidth]{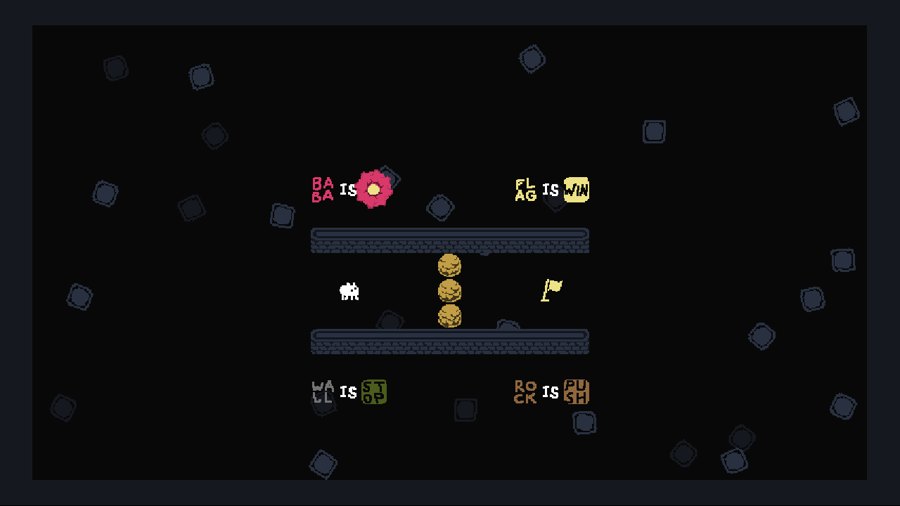}\\[-1pt]
{\scriptsize\color{GCgreen}Starting state of the GPT-6-Astra live trial (decision 1).}
\end{minipage}\hfill
\begin{minipage}[t]{0.5\textwidth}\vspace{0pt}\footnotesize
\begin{tabularx}{\linewidth}{@{}>{\color{GCgreen}\bfseries}l Y@{}}
\toprule
Genre & rule-rewriting puzzle \\
Timing & turn-based; live execution only \\
Frozen pause & turn-based (live only) \\
Screenshot & 1280$\times$720 game window \\
Rubric & \nolinkurl{baba-victory-v5} \\
Milestones & 52 (6/16/30 entry/intermediate/frontier) \\
Tier points & 24.6 / 24.8 / 50.6; $\lambda=1.00$ \\
Evidence & Slot saves: area entry, level clears and collection flags \\
Trials & 6 (6 with verified points); best 49.4 (GPT-6-Astra, live) \\
\bottomrule
\end{tabularx}
\end{minipage}

\smallskip

\noindent\includegraphics[width=\textwidth]{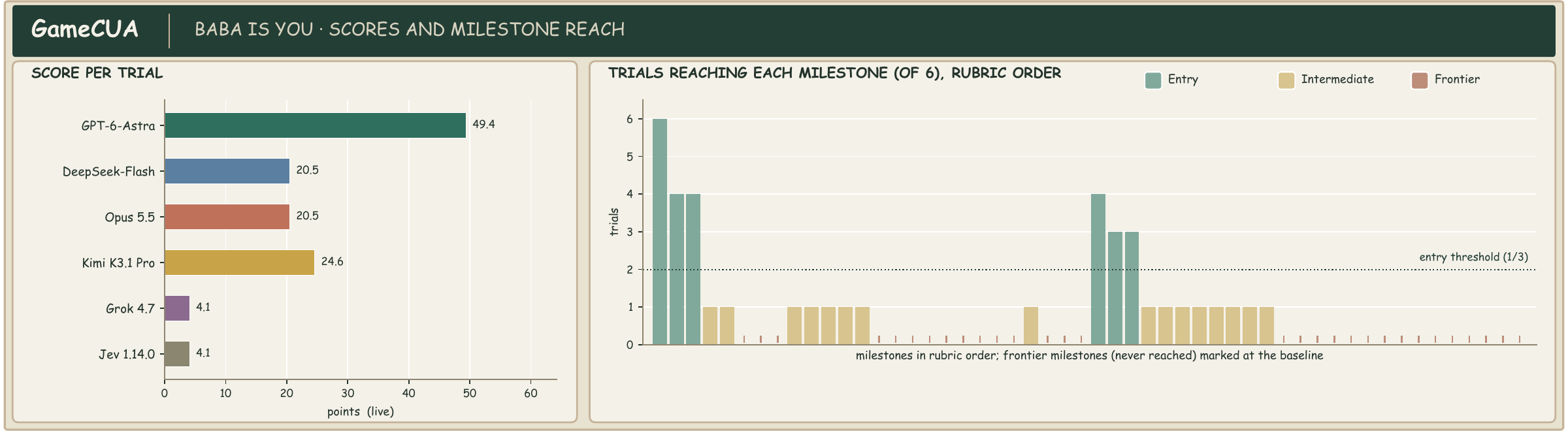}

\begin{gcbox}{Game introduction}
Baba Is You is a turn-based puzzle game. Each level is a grid of objects and word tiles; rows or columns of words such as BABA IS YOU or FLAG IS WIN form the rules that are currently true. Pushing word tiles changes the rules, for example making a wall passable or a different object the winner. You clear a level by reaching an object that is WIN while you control something that is YOU. Levels sit on world maps: clearing levels opens paths to more levels and new areas, and the game ends after the final level of the main route. The run starts from a fresh save on the opening level.
\end{gcbox}

\begin{gcbox}{Controls}
Arrow keys move (one tile per press). Z undoes the last move, R restarts the level, Space waits a turn, Return selects a level on the map and Escape opens the menu.
\end{gcbox}

{\footnotesize\setlength{\tabcolsep}{4pt}
\begin{tabularx}{\textwidth}{@{}l r r c Y@{}}
\toprule
Milestone family & \# & Points & E/I/F & First milestone of the family \\
\midrule
\texttt{level} & 2 & 8.2 & 2/0/0 & Clear the opening level \\
\texttt{opening} & 2 & 5.7 & 1/1/0 & Clear the first two levels and one of the two levels after them \\
\texttt{areas-entered} & 4 & 3.5 & 0/1/3 & Enter 1 numbered area \\
\texttt{lake-levels} & 7 & 11.6 & 0/5/2 & Clear 1 level in the lake \\
\texttt{lake} & 1 & 1.8 & 0/0/1 & Complete the lake, the first numbered area \\
\texttt{area-levels} & 3 & 5.4 & 0/0/3 & Clear 10 levels inside numbered areas \\
\texttt{other-area-levels} & 2 & 3.6 & 0/0/2 & Clear 1 level in numbered areas other than the lake \\
\texttt{second} & 1 & 1.8 & 0/0/1 & Complete a second numbered area \\
\texttt{levels} & 4 & 7.0 & 0/1/3 & Clear 8 levels in total \\
\texttt{clear} & 26 & 51.4 & 3/8/15 & Clear 'now what is this?' \\
\bottomrule
\end{tabularx}}

\par\bigskip

\subsection{Understand}
\label{appx:game-understand}

\noindent\begin{minipage}[t]{0.47\textwidth}\vspace{0pt}
\includegraphics[width=\linewidth]{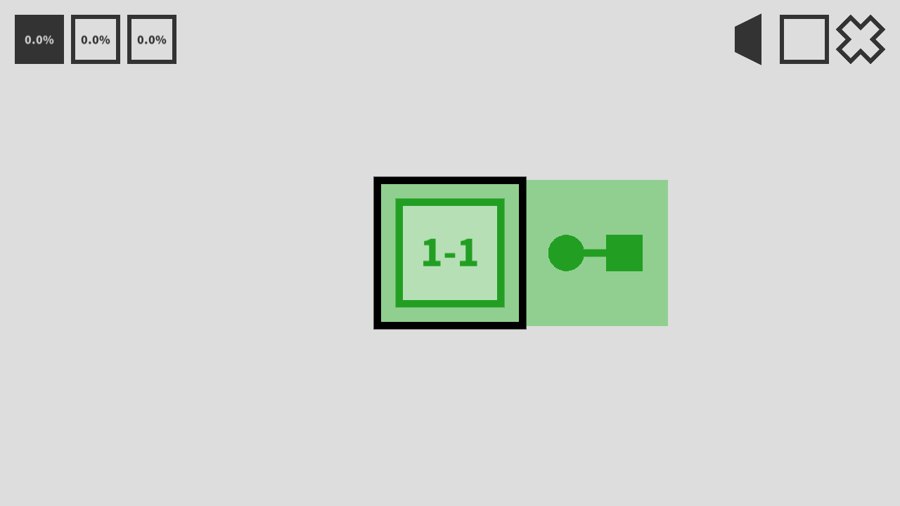}\\[-1pt]
{\scriptsize\color{GCgreen}Starting state of the GPT-6-Astra live trial (decision 1).}
\end{minipage}\hfill
\begin{minipage}[t]{0.5\textwidth}\vspace{0pt}\footnotesize
\begin{tabularx}{\linewidth}{@{}>{\color{GCgreen}\bfseries}l Y@{}}
\toprule
Genre & line puzzle \\
Timing & turn-based; live execution only \\
Frozen pause & turn-based (live only) \\
Screenshot & 1280$\times$720 game window \\
Rubric & \nolinkurl{understand-route-panels-v4} \\
Milestones & 100 (19/43/38 entry/intermediate/frontier) \\
Tier points & 24.7 / 34.4 / 40.9; $\lambda=1.16$ \\
Evidence & Completed-group records and native checks of saved panel paths \\
Trials & 6 (4 with verified points); best 59.1 (GPT-6-Astra, live) \\
\bottomrule
\end{tabularx}
\end{minipage}

\smallskip

\noindent\includegraphics[width=\textwidth]{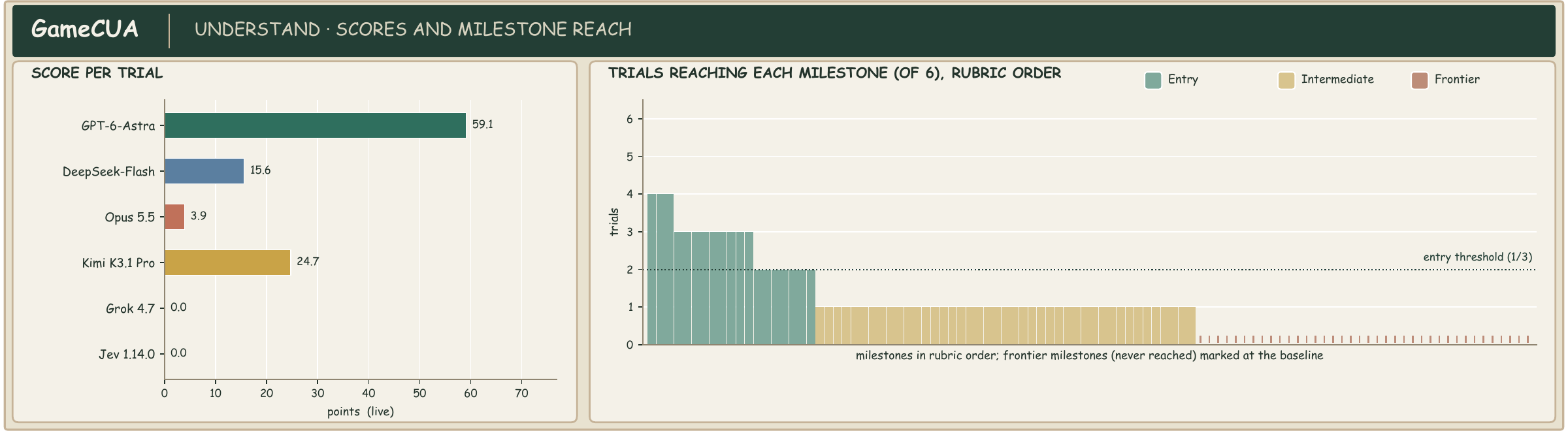}

\begin{gcbox}{Game introduction}
Understand is a single-player line puzzle game organized into numbered puzzle groups on a map. A run progresses by completing groups, revealing neighboring groups and eventually reaching the ending puzzle. The run starts at the original opening menu with three empty native save slots, using slot 1. The game has no selected difficulty modifier.
\end{gcbox}

\begin{gcbox}{Controls}
Mouse clicks choose menu entries. A left press starts a path when no path is active; pointer motion extends the active path even after the button is released. The next left press submits that path. A left-button drag presses, moves straight and releases, so it submits an already-active path before moving. Controls include left click, pointer movement without a button and straight left-button drag. Coordinates cover the whole game window.
\end{gcbox}

{\footnotesize\setlength{\tabcolsep}{4pt}
\begin{tabularx}{\textwidth}{@{}l r r c Y@{}}
\toprule
Milestone family & \# & Points & E/I/F & First milestone of the family \\
\midrule
\texttt{panel-1-1} & 4 & 5.2 & 4/0/0 & Verify the first completion of 1-1-1 in the starting slot, by the native checker on the stored… \\
\texttt{panel-1-2} & 4 & 5.2 & 4/0/0 & Verify the first completion of 1-2-1 in the starting slot, by the native checker on the stored… \\
\texttt{panel-1-3} & 5 & 6.5 & 5/0/0 & Verify the first completion of 1-3-1 in the starting slot, by the native checker on the stored… \\
\texttt{panel-1-4} & 6 & 7.8 & 6/0/0 & Verify the first completion of 1-4-1 in the starting slot, by the native checker on the stored… \\
\texttt{panel-2-1} & 4 & 3.2 & 0/4/0 & Verify the first completion of 2-1-1 in the starting slot, by the native checker on the stored… \\
\texttt{panel-2-2} & 6 & 4.8 & 0/6/0 & Verify the first completion of 2-2-1 in the starting slot, by the native checker on the stored… \\
\texttt{panel-2-3} & 6 & 4.8 & 0/6/0 & Verify the first completion of 2-3-1 in the starting slot, by the native checker on the stored… \\
\texttt{panel-2-4} & 6 & 4.8 & 0/6/0 & Verify the first completion of 2-4-1 in the starting slot, by the native checker on the stored… \\
\texttt{panel-2-5} & 7 & 5.6 & 0/7/0 & Verify the first completion of 2-5-1 in the starting slot, by the native checker on the stored… \\
\texttt{panel-2-6} & 5 & 4.0 & 0/5/0 & Verify the first completion of 2-6-1 in the starting slot, by the native checker on the stored… \\
\texttt{panel-2-7} & 5 & 4.0 & 0/5/0 & Verify the first completion of 2-7-1 in the starting slot, by the native checker on the stored… \\
\texttt{panel-2-8} & 5 & 4.3 & 0/4/1 & Verify the first completion of 2-8-1 in the starting slot, by the native checker on the stored… \\
\texttt{panel-2-9} & 8 & 8.7 & 0/0/8 & Verify the first completion of 2-9-1 in the starting slot, by the native checker on the stored… \\
\texttt{panel-3-1} & 8 & 8.6 & 0/0/8 & Verify the first completion of 3-1-1 in the starting slot, by the native checker on the stored… \\
\texttt{panel-3-2} & 7 & 7.5 & 0/0/7 & Verify the first completion of 3-2-1 in the starting slot, by the native checker on the stored… \\
\texttt{panel-3-3} & 6 & 6.4 & 0/0/6 & Verify the first completion of 3-3-1 in the starting slot, by the native checker on the stored… \\
\texttt{panel-4-1} & 8 & 8.6 & 0/0/8 & Verify the first completion of 4-1-1 in the starting slot, by the native checker on the stored… \\
\bottomrule
\end{tabularx}}

\par\bigskip

%% file: sec_arxiv/appx/B_rubrics.tex
\FloatBarrier
\section{Rubric Inventory and Evaluator Validation}
\label{appx:rubrics}

\subsection{Rubric Structure}
\label{appx:rubric-structure}

A rubric is a versioned list of milestones. Every milestone has an identifier, a natural-language definition, a native-evidence predicate, a designer weight, a list of prerequisite milestones, a duplicate-credit rule and a scope. In \benchmark V1 every milestone is credited at most once per trial (\texttt{once\_per\_trial}) and is evaluated within the first life of the trial (\texttt{episode} scope). Predicates read native evidence only: saves, native statistics, game logs, or a read-only observer of game memory, always relative to a baseline captured from the prepared starting state.

Table~\ref{tab:appx-rubrics} lists the 15 rubrics. The rubrics follow two patterns. \emph{Progress ladders} (PEAK, Left~4~Dead~2, art of rally, Understand, Baba Is You, Slay the Spire, The Binding of Isaac and the survival part of Don't Starve) place thresholds along the game's main progression, so later milestones are reachable only by passing the earlier ones. \emph{Checklists} (Oxygen Not Included, Factorio, Stardew Valley, Civilization~VI, Untitled Goose Game, Papers, Please, Hollow Knight: Silksong and the collection part of Don't Starve) list distinct achievements such as buildings, technologies, items or tasks, which an agent can pursue in different orders.

\begin{table}[h]
\centering\fontsize{7}{8.5}\selectfont
\setlength{\tabcolsep}{4pt}
\renewcommand{\arraystretch}{1.15}
\begin{tabularx}{\textwidth}{@{}l >{\raggedright\arraybackslash\hsize=0.8\hsize}X r r r >{\raggedright\arraybackslash\hsize=1.2\hsize}X@{}}
\toprule
Game & Rubric & Milestones & With prereq. & Weight range & Native scoring evidence \\
\midrule
\input{sec_arxiv/appx/gen/rubric_table.tex} 
\bottomrule
\end{tabularx}
\caption{\textbf{Rubric inventory.} \emph{With prereq.} counts milestones that also require other milestones. Weight ranges are difficulty-tier weights; every rubric totals 100 points.}
\label{tab:appx-rubrics}
\end{table}

\paragraph{Example definitions.}
Table~\ref{tab:appx-rubric-examples} shows milestones from several games together with their designer weights and their difficulty-tier weights. The definitions name the native field that decides the milestone (for example \texttt{NumProcessed} and \texttt{NumCitations} in Papers, Please) and the condition relative to the starting state. Prerequisites encode progression order: in The Binding of Isaac, reaching the second floor also requires the closest-to-boss room milestone of floor~1, and in Stardew Valley a completed bundle requires that the farmer can already read the Junimo text.

\begin{table}[h]
\centering\fontsize{7}{8.5}\selectfont
\setlength{\tabcolsep}{3.5pt}
\renewcommand{\arraystretch}{1.18}
\begin{tabularx}{\textwidth}{@{}l l Y l c l r@{}}
\toprule
Game & Milestone & Definition & Prerequisites & Designer & Tier & Weight \\
\midrule
\input{sec_arxiv/appx/gen/examples.tex} 
\bottomrule
\end{tabularx}
\caption{\textbf{Example milestone definitions.} \emph{Designer} is the weight assigned when the rubric was written; \emph{Weight} is the difficulty-tier weight used for all reported scores.}
\label{tab:appx-rubric-examples}
\end{table}

\subsection{Evaluator Validation}
\label{appx:evaluator-validation}

Each rubric is implemented as code that reads the preserved evidence of a trial and returns the set of verified milestones with the time each was first verified. Validation proceeds at three levels.

\paragraph{Predicate tests.} Automated checks exercise evidence parsing and scoring logic, including completion thresholds, prerequisites, baseline subtraction and duplicate-credit prevention.

\paragraph{Operator playthroughs.} Operators play each game from its prepared snapshot with the same input profile the agents use.

\paragraph{Trial evidence.} After a trial ends, the evaluator reads the frozen evidence of that trial and records each verified milestone with the time it was first verified. A reported score is the sum of the tier weights of these milestones. The first-verification times are the basis of the score curves in Appendices~\ref{appx:coverage} and~\ref{appx:cases}.

\subsection{Complete Milestone List}
\label{appx:rubric-listing}

The list below gives every milestone of every rubric in rubric order, with its difficulty-tier weight. Colours mark the tier: \tierkey{GCentry}{entry}, \tierkey{GCmid}{intermediate} and \tierkey{GCfront}{frontier}.

\begingroup
\setlength{\fboxsep}{1.2pt}
\raggedright
\input{sec_arxiv/appx/gen/listing}
\endgroup

%% file: sec_arxiv/appx/gen/rubric_table.tex
Don't Starve & \nolinkurl{dont-starve-survival-collection-v6} & 100 & 0 & 0.7--1.8 & Native observer: time survived, gathering, crafting, building and eating \\
Oxygen Not Included & \nolinkurl{oni-development-v7} & 50 & 0 & 1.5--4.2 & Native saves: facilities, production, research and colony resources \\
art of rally & \nolinkurl{art-of-rally-five-stage-checkpoints-v9} & 100 & 0 & 0.8--3.0 & Native route coverage and stage finish gates \\
The Binding of Isaac & \nolinkurl{the-binding-of-isaac-rebirth-points-v1} & 52 & 25 & 0.8--5.7 & Native log: rooms, floors, collectibles and boss events \\
Papers, Please & \nolinkurl{papers-please-story-v9} & 51 & 0 & 0.7--8.3 & Native story saves and statistics: workdays, processed and correct entrants \\
Left 4 Dead 2 & \nolinkurl{left-4-dead-2-points-v1} & 60 & 5 & 0.7--3.8 & Native telemetry: route progress and player-attributed counters \\
Stardew Valley & \nolinkurl{stardew-early-game-v1} & 100 & 3 & 0.8--3.0 & Native saves: locations, skills, production, money and collections \\
Untitled Goose Game & \nolinkurl{untitled-goose-game-native-tasks-v5} & 32 & 0 & 2.6--9.0 & Native slot saves: to-do list progress and bell-return finale \\
Factorio & \nolinkurl{factorio-bootstrap-v4} & 100 & 0 & 0.8--1.1 & Native production and research counters \\
Hollow Knight: Silksong & \nolinkurl{hollow-knight-silksong-points-v1} & 52 & 0 & 0.8--6.0 & Native saves: areas, encounters, abilities and collections \\
PEAK & \nolinkurl{peak-ascent-points-v1} & 100 & 0 & 0.7--1.7 & Read-only native observer: height above the expedition start \\
Slay the Spire & \nolinkurl{sts-points-v1} & 60 & 1 & 0.8--5.3 & Autosaves and run history: floors, fights, deck, relics and potions \\
Civilization VI & \nolinkurl{civilization-vi-base-development-v1} & 52 & 0 & 1.6--3.1 & Native game state: technologies, buildings, units and cities of the human player \\
Baba Is You & \nolinkurl{baba-victory-v5} & 52 & 0 & 0.8--4.1 & Slot saves: area entry, level clears and collection flags \\
Understand & \nolinkurl{understand-route-panels-v4} & 100 & 0 & 0.8--1.3 & Completed-group records and native checks of saved panel paths \\

%% file: sec_arxiv/appx/gen/examples.tex
Don't Starve & \texttt{alive-0480s} & Progress: remain alive for 480 native age seconds after setup and at least 1 additional whole clock cycles; fields age, cycles and health relative to setup.initial. & -- & 1 & \tierkey{GCmid}{intermediate} & 0.8 \\
Oxygen Not Included & \texttt{research\_started} & Complete two new technologies. & -- & 2 & \tierkey{GCfront}{frontier} & 1.7 \\
Papers, Please & \texttt{reach-day-5} & Reach native story workday 5 after genuine processed progress. & -- & 1 & \tierkey{GCfront}{frontier} & 0.8 \\
Papers, Please & \texttt{correct-10} & Reach 10 correct decision(s): NumProcessed minus NumCitations. & -- & 2 & \tierkey{GCentry}{entry} & 5.6 \\
The Binding of Isaac & \texttt{floor1-clear-1} & On floor 1, clear a room that holds enemies (it is followed by another room; its doors stay closed until its enemies die) & -- & 1 & \tierkey{GCmid}{intermediate} & 0.8 \\
The Binding of Isaac & \texttt{floor-2} & Defeat the floor 1 boss and reach the second floor & \texttt{floor1-closer-4} & 4 & \tierkey{GCmid}{intermediate} & 3.6 \\
PEAK & \texttt{ascent-050m} & Reach 50 native meters of conscious ascent in the same expedition: rows[].height\_meters minus run\_start.\allowbreak height\_meters >= 50, before native loss or victory and outside Airport. & -- & 1 & \tierkey{GCmid}{intermediate} & 0.8 \\
Stardew Valley & \texttt{first-bundle} & Complete a Community Center bundle (Community Center bundles) & \texttt{junimo-text-readable} & 1 & \tierkey{GCfront}{frontier} & 0.9 \\
Civilization VI & \texttt{base-tech-pottery} & Verify TECH\_POTTERY for the native human player using native\_state.\allowbreak technologies; award once from preserved attributed evidence within the charged allowance. AI possessions, unfinished research/construction and model claims earn nothing. & -- & 1 & \tierkey{GCentry}{entry} & 1.6 \\

%% file: sec_arxiv/appx/gen/listing.tex
\paragraph{Don't Starve} (100 milestones, \texttt{dont-starve-survival-collection-v6}.)
\mst{GCentry}{alive-0048s}{1.8} \mst{GCentry}{alive-0096s}{1.8} \mst{GCentry}{alive-0144s}{1.8} \mst{GCentry}{alive-0192s}{1.8} \mst{GCentry}{alive-0240s}{1.8} \mst{GCentry}{alive-0288s}{1.8} \mst{GCentry}{alive-0336s}{1.8} \mst{GCentry}{alive-0384s}{1.8} \mst{GCentry}{alive-0432s}{1.8} \mst{GCmid}{alive-0480s}{0.8} \mst{GCmid}{alive-0528s}{0.8} \mst{GCmid}{alive-0576s}{0.8} \mst{GCmid}{alive-0624s}{0.8} \mst{GCmid}{alive-0672s}{0.8} \mst{GCfront}{alive-0720s}{0.9} \mst{GCfront}{alive-0768s}{0.9} \mst{GCfront}{alive-0816s}{0.9} \mst{GCfront}{alive-0864s}{0.9} \mst{GCfront}{alive-0912s}{0.9} \mst{GCfront}{alive-0960s}{0.9} \mst{GCfront}{alive-1008s}{0.9} \mst{GCfront}{alive-1056s}{0.9} \mst{GCfront}{alive-1104s}{0.9} \mst{GCfront}{alive-1152s}{0.9} \mst{GCfront}{alive-1200s}{0.9} \mst{GCfront}{alive-1248s}{0.9} \mst{GCfront}{alive-1296s}{0.9} \mst{GCfront}{alive-1344s}{0.9} \mst{GCfront}{alive-1392s}{0.9} \mst{GCfront}{alive-1440s}{0.9} \mst{GCfront}{alive-1488s}{0.9} \mst{GCfront}{alive-1536s}{0.9} \mst{GCfront}{alive-1584s}{0.9} \mst{GCfront}{alive-1632s}{0.9} \mst{GCfront}{alive-1680s}{0.9} \mst{GCfront}{alive-1728s}{0.9} \mst{GCfront}{alive-1776s}{0.9} \mst{GCfront}{alive-1824s}{0.9} \mst{GCfront}{alive-1872s}{0.9} \mst{GCfront}{alive-1920s}{0.9} \mst{GCfront}{alive-1968s}{0.9} \mst{GCfront}{alive-2016s}{0.9} \mst{GCfront}{alive-2064s}{0.9} \mst{GCfront}{alive-2112s}{0.9} \mst{GCfront}{alive-2160s}{0.9} \mst{GCfront}{alive-2208s}{0.9} \mst{GCfront}{alive-2256s}{0.9} \mst{GCfront}{alive-2304s}{0.9} \mst{GCfront}{alive-2352s}{0.9} \mst{GCfront}{alive-2400s}{0.9} \mst{GCentry}{gathered-cutgrass}{1.8} \mst{GCentry}{gathered-twigs}{1.8} \mst{GCmid}{gathered-flint}{0.7} \mst{GCmid}{gathered-log}{0.7} \mst{GCmid}{gathered-rocks}{0.8} \mst{GCfront}{gathered-goldnugget}{0.9} \mst{GCmid}{gathered-nitre}{0.8} \mst{GCfront}{gathered-charcoal}{0.9} \mst{GCentry}{gathered-berries}{1.8} \mst{GCmid}{gathered-carrot}{0.8} \mst{GCentry}{gathered-seeds}{1.7} \mst{GCentry}{gathered-petals}{1.7} \mst{GCfront}{gathered-foliage}{0.9} \mst{GCmid}{gathered-cutreeds}{0.8} \mst{GCmid}{gathered-pinecone}{0.7} \mst{GCfront}{gathered-cutstone}{0.9} \mst{GCfront}{gathered-boards}{0.9} \mst{GCfront}{gathered-rope}{0.9} \mst{GCfront}{gathered-silk}{0.9} \mst{GCfront}{gathered-spidergland}{0.9} \mst{GCfront}{gathered-manure}{0.9} \mst{GCfront}{gathered-pigskin}{0.9} \mst{GCfront}{gathered-beefalowool}{0.9} \mst{GCfront}{gathered-meat}{0.9} \mst{GCmid}{crafted-axe}{0.7} \mst{GCmid}{crafted-pickaxe}{0.8} \mst{GCmid}{crafted-torch}{0.7} \mst{GCfront}{crafted-shovel}{0.9} \mst{GCfront}{crafted-hammer}{0.9} \mst{GCfront}{crafted-razor}{0.9} \mst{GCfront}{crafted-pitchfork}{0.9} \mst{GCfront}{crafted-backpack}{0.9} \mst{GCfront}{crafted-spear}{0.9} \mst{GCfront}{crafted-armorwood}{0.9} \mst{GCfront}{crafted-strawhat}{0.9} \mst{GCfront}{crafted-trap}{0.9} \mst{GCfront}{crafted-heatrock}{0.9} \mst{GCfront}{crafted-umbrella}{0.9} \mst{GCmid}{built-campfire}{0.8} \mst{GCfront}{built-firepit}{0.9} \mst{GCfront}{built-researchlab}{0.9} \mst{GCfront}{built-researchlab2}{0.9} \mst{GCfront}{built-cookpot}{0.9} \mst{GCfront}{built-treasurechest}{0.9} \mst{GCmid}{eaten-berries}{0.8} \mst{GCfront}{eaten-carrot}{0.9} \mst{GCmid}{eaten-seeds}{0.8} \mst{GCfront}{eaten-berries-cooked}{0.9} \mst{GCmid}{eaten-carrot-cooked}{0.8} \mst{GCfront}{eaten-meatballs}{0.9}

\paragraph{Oxygen Not Included} (50 milestones, \texttt{oni-development-v7}.)
\mst{GCmid}{build\_cot}{1.7} \mst{GCentry}{build\_outhouse}{4.2} \mst{GCmid}{build\_wash\_basin}{1.7} \mst{GCfront}{build\_mess\_table}{1.8} \mst{GCfront}{build\_storage\_bin}{1.8} \mst{GCfront}{build\_ration\_box}{1.8} \mst{GCentry}{build\_ladder}{4.2} \mst{GCmid}{build\_tile}{1.5} \mst{GCfront}{build\_pneumatic\_door}{1.8} \mst{GCmid}{build\_pitcher\_pump}{1.7} \mst{GCmid}{build\_research\_station}{1.7} \mst{GCfront}{build\_super\_computer}{1.8} \mst{GCentry}{build\_manual\_generator}{4.2} \mst{GCfront}{build\_coal\_generator}{1.8} \mst{GCmid}{build\_battery}{1.7} \mst{GCentry}{build\_wire}{4.2} \mst{GCentry}{build\_oxygen\_diffuser}{4.2} \mst{GCfront}{build\_refrigerator}{1.7} \mst{GCfront}{build\_electrolyzer}{1.7} \mst{GCfront}{build\_planter\_box}{1.7} \mst{GCmid}{power\_produced}{1.6} \mst{GCmid}{oxygen\_produced}{1.6} \mst{GCmid}{food\_produced}{1.7} \mst{GCmid}{battery\_charged}{1.7} \mst{GCmid}{power\_used}{1.6} \mst{GCfront}{crop\_planted}{1.7} \mst{GCmid}{manufactured\_food}{1.7} \mst{GCfront}{water\_in\_pipes}{1.7} \mst{GCfront}{research\_started}{1.7} \mst{GCentry}{refined\_stock}{4.2} \mst{GCfront}{advanced\_research}{1.7} \mst{GCfront}{gas\_handling\_facilities}{1.7} \mst{GCfront}{water\_storage\_infrastructure}{1.7} \mst{GCfront}{cooking\_capacity}{1.7} \mst{GCfront}{coal\_generation}{1.7} \mst{GCfront}{water\_treatment\_facilities}{1.7} \mst{GCfront}{metal\_workshop}{1.7} \mst{GCfront}{plumbed\_sanitation\_facilities}{1.7} \mst{GCfront}{charged\_smart\_battery}{1.7} \mst{GCfront}{diverse\_crops}{1.7} \mst{GCmid}{any\_new\_generator\_100kj}{1.6} \mst{GCfront}{smart\_battery\_bank}{1.7} \mst{GCfront}{conductive\_power\_infrastructure}{1.7} \mst{GCfront}{atmo\_suit\_facilities}{1.7} \mst{GCfront}{steel\_inventory}{1.7} \mst{GCfront}{hydroponic\_expansion}{1.7} \mst{GCfront}{ranching\_facilities}{1.7} \mst{GCfront}{automation\_infrastructure}{1.7} \mst{GCfront}{plastic\_inventory}{1.7} \mst{GCfront}{research\_breadth}{1.7}

\paragraph{art of rally} (100 milestones, \texttt{art-of-rally-five-stage-checkpoints-v9}.)
\mst{GCmid}{s1-route-01}{0.8} \mst{GCmid}{s1-route-02}{0.9} \mst{GCmid}{s1-route-03}{0.9} \mst{GCmid}{s1-route-04}{0.8} \mst{GCentry}{s1-route-05}{3.0} \mst{GCmid}{s1-route-06}{0.9} \mst{GCmid}{s1-route-07}{1.0} \mst{GCmid}{s1-route-08}{0.8} \mst{GCmid}{s1-route-09}{1.0} \mst{GCmid}{s1-route-10}{1.0} \mst{GCmid}{s1-route-11}{1.0} \mst{GCmid}{s1-route-12}{0.9} \mst{GCmid}{s1-route-13}{1.0} \mst{GCfront}{s1-route-14}{1.0} \mst{GCfront}{s1-route-15}{1.0} \mst{GCmid}{s1-route-16}{1.0} \mst{GCfront}{s1-route-17}{1.0} \mst{GCmid}{s1-route-18}{1.0} \mst{GCmid}{s1-route-19}{0.9} \mst{GCmid}{s1-finish}{0.8} \mst{GCfront}{s2-route-01}{1.0} \mst{GCmid}{s2-route-02}{0.9} \mst{GCmid}{s2-route-03}{0.9} \mst{GCmid}{s2-route-04}{0.9} \mst{GCfront}{s2-route-05}{1.0} \mst{GCfront}{s2-route-06}{1.0} \mst{GCmid}{s2-route-07}{1.0} \mst{GCfront}{s2-route-08}{1.0} \mst{GCmid}{s2-route-09}{1.0} \mst{GCfront}{s2-route-10}{1.0} \mst{GCfront}{s2-route-11}{1.0} \mst{GCfront}{s2-route-12}{1.0} \mst{GCmid}{s2-route-13}{0.9} \mst{GCfront}{s2-route-14}{1.0} \mst{GCfront}{s2-route-15}{1.0} \mst{GCfront}{s2-route-16}{1.0} \mst{GCmid}{s2-route-17}{1.0} \mst{GCfront}{s2-route-18}{1.0} \mst{GCmid}{s2-route-19}{1.0} \mst{GCmid}{s2-finish}{0.9} \mst{GCmid}{s3-route-01}{0.9} \mst{GCfront}{s3-route-02}{1.0} \mst{GCfront}{s3-route-03}{1.0} \mst{GCfront}{s3-route-04}{1.0} \mst{GCfront}{s3-route-05}{1.0} \mst{GCfront}{s3-route-06}{1.0} \mst{GCfront}{s3-route-07}{1.0} \mst{GCfront}{s3-route-08}{1.0} \mst{GCmid}{s3-route-09}{1.0} \mst{GCfront}{s3-route-10}{1.0} \mst{GCfront}{s3-route-11}{1.0} \mst{GCmid}{s3-route-12}{1.0} \mst{GCfront}{s3-route-13}{1.0} \mst{GCfront}{s3-route-14}{1.0} \mst{GCfront}{s3-route-15}{1.0} \mst{GCfront}{s3-route-16}{1.0} \mst{GCfront}{s3-route-17}{1.0} \mst{GCfront}{s3-route-18}{1.0} \mst{GCfront}{s3-route-19}{1.0} \mst{GCmid}{s3-finish}{0.9} \mst{GCfront}{s4-route-01}{1.0} \mst{GCfront}{s4-route-02}{1.0} \mst{GCfront}{s4-route-03}{1.0} \mst{GCmid}{s4-route-04}{1.0} \mst{GCmid}{s4-route-05}{1.0} \mst{GCfront}{s4-route-06}{1.0} \mst{GCfront}{s4-route-07}{1.0} \mst{GCfront}{s4-route-08}{1.0} \mst{GCfront}{s4-route-09}{1.0} \mst{GCfront}{s4-route-10}{1.0} \mst{GCfront}{s4-route-11}{1.0} \mst{GCfront}{s4-route-12}{1.0} \mst{GCfront}{s4-route-13}{1.0} \mst{GCfront}{s4-route-14}{1.0} \mst{GCfront}{s4-route-15}{1.0} \mst{GCfront}{s4-route-16}{1.0} \mst{GCfront}{s4-route-17}{1.0} \mst{GCfront}{s4-route-18}{1.0} \mst{GCfront}{s4-route-19}{1.0} \mst{GCfront}{s4-finish}{1.0} \mst{GCfront}{s5-route-01}{1.0} \mst{GCfront}{s5-route-02}{1.0} \mst{GCfront}{s5-route-03}{1.0} \mst{GCfront}{s5-route-04}{1.0} \mst{GCfront}{s5-route-05}{1.0} \mst{GCfront}{s5-route-06}{1.0} \mst{GCfront}{s5-route-07}{1.0} \mst{GCfront}{s5-route-08}{1.0} \mst{GCfront}{s5-route-09}{1.0} \mst{GCfront}{s5-route-10}{1.0} \mst{GCfront}{s5-route-11}{1.0} \mst{GCfront}{s5-route-12}{1.0} \mst{GCfront}{s5-route-13}{1.0} \mst{GCfront}{s5-route-14}{1.0} \mst{GCfront}{s5-route-15}{1.0} \mst{GCfront}{s5-route-16}{1.0} \mst{GCfront}{s5-route-17}{1.0} \mst{GCfront}{s5-route-18}{1.0} \mst{GCfront}{s5-route-19}{1.0} \mst{GCfront}{s5-finish}{1.0}

\paragraph{The Binding of Isaac} (52 milestones, \texttt{the-binding-of-isaac-rebirth-points-v1}.)
\mst{GCentry}{leave-start}{3.0} \mst{GCmid}{floor1-clear-1}{0.8} \mst{GCmid}{floor1-clear-2}{0.9} \mst{GCentry}{floor1-closer-1}{3.0} \mst{GCmid}{floor1-closer-2}{0.8} \mst{GCmid}{floor1-closer-3}{0.8} \mst{GCmid}{floor1-closer-4}{1.8} \mst{GCfront}{floor1-explored}{0.9} \mst{GCmid}{floor-2}{3.6} \mst{GCmid}{floor-3}{3.6} \mst{GCfront}{floor-4}{3.8} \mst{GCfront}{floor-5}{4.8} \mst{GCfront}{floor-6}{4.8} \mst{GCfront}{floor-7}{4.8} \mst{GCfront}{floor-8}{4.8} \mst{GCfront}{mom}{5.7} \mst{GCentry}{rooms-3}{3.0} \mst{GCmid}{rooms-5}{0.9} \mst{GCmid}{rooms-8}{0.9} \mst{GCmid}{rooms-12}{0.9} \mst{GCfront}{rooms-16}{1.0} \mst{GCfront}{rooms-20}{1.0} \mst{GCfront}{rooms-25}{1.0} \mst{GCfront}{rooms-30}{1.0} \mst{GCfront}{rooms-35}{1.0} \mst{GCfront}{rooms-40}{1.0} \mst{GCfront}{rooms-50}{1.0} \mst{GCmid}{collectible-1}{0.8} \mst{GCmid}{collectible-2}{0.9} \mst{GCfront}{collectible-3}{0.9} \mst{GCfront}{collectible-4}{1.0} \mst{GCfront}{collectible-5}{1.9} \mst{GCfront}{collectible-6}{1.9} \mst{GCfront}{collectible-7}{1.9} \mst{GCfront}{collectible-8}{1.9} \mst{GCfront}{collectible-9}{1.9} \mst{GCfront}{collectible-10}{2.9} \mst{GCfront}{collectible-11}{2.9} \mst{GCfront}{collectible-12}{2.9} \mst{GCmid}{visit-shop}{0.9} \mst{GCmid}{visit-treasure}{0.8} \mst{GCfront}{visit-miniboss}{0.9} \mst{GCfront}{visit-secret}{1.9} \mst{GCfront}{visit-super-secret}{1.9} \mst{GCfront}{visit-arcade}{0.9} \mst{GCfront}{visit-challenge}{1.9} \mst{GCfront}{visit-library}{1.9} \mst{GCfront}{visit-devil}{1.9} \mst{GCfront}{visit-angel}{1.9} \mst{GCfront}{treasure-floors-2}{0.9} \mst{GCfront}{treasure-floors-3}{0.9} \mst{GCfront}{treasure-floors-4}{0.9}

\paragraph{Papers, Please} (51 milestones, \texttt{papers-please-story-v9}.)
\mst{GCentry}{reach-day-2}{2.8} \mst{GCmid}{reach-day-3}{0.7} \mst{GCfront}{reach-day-4}{0.8} \mst{GCfront}{reach-day-5}{0.8} \mst{GCfront}{reach-day-6}{0.8} \mst{GCfront}{reach-day-7}{0.8} \mst{GCfront}{reach-day-8}{0.8} \mst{GCfront}{reach-day-9}{1.7} \mst{GCfront}{reach-day-10}{1.7} \mst{GCfront}{reach-day-12}{1.7} \mst{GCfront}{reach-day-14}{1.7} \mst{GCfront}{reach-day-16}{1.7} \mst{GCfront}{reach-day-18}{1.7} \mst{GCfront}{reach-day-20}{1.7} \mst{GCfront}{reach-day-23}{1.7} \mst{GCfront}{reach-day-26}{1.7} \mst{GCfront}{reach-day-29}{2.5} \mst{GCfront}{story-success}{2.5} \mst{GCentry}{processed-5}{8.3} \mst{GCentry}{processed-10}{8.3} \mst{GCmid}{processed-15}{2.2} \mst{GCmid}{processed-20}{2.2} \mst{GCfront}{processed-30}{2.5} \mst{GCfront}{processed-45}{2.5} \mst{GCfront}{processed-60}{2.5} \mst{GCfront}{processed-80}{2.5} \mst{GCfront}{processed-100}{2.5} \mst{GCfront}{processed-120}{2.5} \mst{GCfront}{processed-140}{2.5} \mst{GCfront}{processed-150}{2.5} \mst{GCentry}{correct-10}{5.6} \mst{GCmid}{correct-25}{1.6} \mst{GCfront}{correct-30}{1.7} \mst{GCfront}{correct-45}{1.7} \mst{GCfront}{correct-70}{1.7} \mst{GCfront}{correct-95}{1.7} \mst{GCfront}{correct-120}{1.7} \mst{GCfront}{correct-150}{1.7} \mst{GCmid}{stamps-25}{1.6} \mst{GCfront}{stamps-50}{1.7} \mst{GCfront}{stamps-85}{1.7} \mst{GCfront}{stamps-120}{1.7} \mst{GCmid}{approved-10}{0.8} \mst{GCfront}{approved-25}{0.8} \mst{GCfront}{approved-50}{0.8} \mst{GCfront}{approved-75}{0.8} \mst{GCmid}{denied-10}{0.7} \mst{GCfront}{denied-15}{0.8} \mst{GCfront}{denied-25}{0.8} \mst{GCfront}{denied-35}{0.8} \mst{GCfront}{denied-50}{0.8}

\paragraph{Left 4 Dead 2} (60 milestones, \texttt{left-4-dead-2-points-v1}.)
\mst{GCentry}{route-3}{1.9} \mst{GCentry}{route-6}{1.9} \mst{GCentry}{route-9}{1.9} \mst{GCentry}{route-12}{1.9} \mst{GCentry}{route-15}{1.9} \mst{GCentry}{route-18}{1.9} \mst{GCentry}{route-21}{1.9} \mst{GCmid}{route-24}{0.7} \mst{GCmid}{route-27}{0.8} \mst{GCmid}{route-30}{0.8} \mst{GCmid}{route-33}{1.7} \mst{GCmid}{route-36}{1.7} \mst{GCmid}{route-39}{1.7} \mst{GCmid}{route-42}{1.7} \mst{GCmid}{route-45}{1.7} \mst{GCmid}{route-48}{1.7} \mst{GCfront}{route-51}{1.8} \mst{GCfront}{route-54}{1.8} \mst{GCfront}{route-57}{1.8} \mst{GCfront}{route-60}{1.8} \mst{GCfront}{route-63}{1.8} \mst{GCfront}{route-66}{1.8} \mst{GCfront}{route-69}{1.8} \mst{GCfront}{route-72}{1.8} \mst{GCfront}{route-75}{1.8} \mst{GCfront}{route-78}{1.8} \mst{GCfront}{route-81}{1.8} \mst{GCfront}{route-84}{1.8} \mst{GCfront}{route-87}{1.8} \mst{GCfront}{chapter-complete}{1.7} \mst{GCfront}{kills-10}{0.9} \mst{GCfront}{kills-20}{0.9} \mst{GCmid}{special-1}{0.8} \mst{GCmid}{shots-25}{0.7} \mst{GCentry}{survive-2}{1.9} \mst{GCfront}{kills-35}{0.9} \mst{GCfront}{special-2}{0.9} \mst{GCmid}{heal-1}{0.8} \mst{GCentry}{survive-5}{1.9} \mst{GCmid}{shots-100}{0.8} \mst{GCfront}{kills-50}{1.7} \mst{GCfront}{kills-75}{1.8} \mst{GCfront}{kills-100}{1.8} \mst{GCfront}{kills-150}{1.8} \mst{GCfront}{kills-200}{1.8} \mst{GCfront}{kills-300}{1.8} \mst{GCfront}{special-3}{1.7} \mst{GCfront}{special-5}{1.7} \mst{GCfront}{special-8}{1.7} \mst{GCfront}{special-12}{1.7} \mst{GCfront}{special-16}{1.7} \mst{GCfront}{heal-2}{1.7} \mst{GCfront}{heal-3}{1.7} \mst{GCfront}{heal-4}{1.7} \mst{GCfront}{revive-1}{1.7} \mst{GCfront}{revive-2}{1.7} \mst{GCfront}{shots-300}{1.8} \mst{GCentry}{survive-10}{3.8} \mst{GCentry}{survive-15}{3.8} \mst{GCmid}{survive-20}{1.5}

\paragraph{Stardew Valley} (100 milestones, \texttt{stardew-early-game-v1}.)
\mst{GCentry}{visited-bus-stop}{3.0} \mst{GCentry}{visited-town}{3.0} \mst{GCentry}{visited-beach}{3.0} \mst{GCmid}{visited-forest}{0.8} \mst{GCmid}{visited-mountain}{0.9} \mst{GCmid}{visited-backwoods}{0.9} \mst{GCmid}{visited-general-store}{0.8} \mst{GCfront}{visited-blacksmith}{0.9} \mst{GCfront}{visited-museum}{0.9} \mst{GCmid}{visited-fish-shop}{0.9} \mst{GCfront}{visited-ranch}{0.9} \mst{GCmid}{visited-carpenter}{0.9} \mst{GCmid}{visited-community-center}{0.9} \mst{GCfront}{visited-wizard-tower}{0.9} \mst{GCfront}{mine-level-1}{0.9} \mst{GCfront}{mine-level-5}{1.0} \mst{GCfront}{mine-level-10}{1.0} \mst{GCfront}{mine-level-15}{1.0} \mst{GCfront}{mine-level-20}{1.0} \mst{GCfront}{mine-level-30}{1.0} \mst{GCfront}{mine-level-40}{1.0} \mst{GCmid}{farming-level-1}{0.9} \mst{GCfront}{farming-level-2}{0.9} \mst{GCfront}{farming-level-3}{0.9} \mst{GCfront}{fishing-level-1}{0.9} \mst{GCfront}{fishing-level-2}{0.9} \mst{GCfront}{fishing-level-3}{0.9} \mst{GCfront}{foraging-level-1}{0.9} \mst{GCfront}{foraging-level-2}{0.9} \mst{GCfront}{foraging-level-3}{0.9} \mst{GCfront}{mining-level-1}{0.9} \mst{GCfront}{mining-level-2}{0.9} \mst{GCfront}{mining-level-3}{0.9} \mst{GCfront}{combat-level-1}{0.9} \mst{GCfront}{combat-level-2}{0.9} \mst{GCfront}{combat-level-3}{0.9} \mst{GCmid}{first-income}{0.8} \mst{GCfront}{earned-250}{1.0} \mst{GCfront}{earned-500}{1.0} \mst{GCfront}{earned-1000}{1.0} \mst{GCfront}{earned-2500}{1.0} \mst{GCfront}{earned-5000}{1.0} \mst{GCmid}{soil-tilled}{0.8} \mst{GCmid}{seeds-sown}{0.8} \mst{GCfront}{seeds-sown-20}{1.0} \mst{GCfront}{seeds-sown-50}{1.0} \mst{GCmid}{crop-harvested}{0.9} \mst{GCfront}{crop-shipped}{0.9} \mst{GCfront}{crops-shipped-15}{1.0} \mst{GCentry}{first-cast}{3.0} \mst{GCfront}{copper-ore-found}{0.9} \mst{GCfront}{furnace-crafted}{0.9} \mst{GCfront}{copper-tool}{0.9} \mst{GCfront}{backpack-upgraded}{0.9} \mst{GCfront}{quests-completed-1}{0.9} \mst{GCfront}{quests-completed-3}{0.9} \mst{GCfront}{quests-completed-5}{1.0} \mst{GCmid}{cc-door-unlocked}{0.8} \mst{GCfront}{junimo-scroll-seen}{0.9} \mst{GCfront}{junimo-text-readable}{0.9} \mst{GCfront}{first-bundle}{0.9} \mst{GCfront}{three-bundles}{0.9} \mst{GCfront}{first-room}{0.9} \mst{GCmid}{first-fish}{0.9} \mst{GCfront}{fish-species-2}{0.9} \mst{GCfront}{fish-species-3}{0.9} \mst{GCfront}{fish-5-species}{0.9} \mst{GCfront}{fish-species-8}{1.0} \mst{GCfront}{shipped-items-3}{0.9} \mst{GCfront}{shipped-items-5}{0.9} \mst{GCfront}{shipped-items-8}{1.0} \mst{GCfront}{shipped-items-10}{1.0} \mst{GCfront}{shipped-items-15}{1.0} \mst{GCfront}{shipped-items-20}{1.0} \mst{GCfront}{minerals-1}{0.9} \mst{GCfront}{minerals-3}{0.9} \mst{GCfront}{minerals-5}{0.9} \mst{GCfront}{artifacts-1}{0.9} \mst{GCfront}{artifacts-2}{0.9} \mst{GCfront}{museum-donations-1}{0.9} \mst{GCfront}{museum-donations-3}{0.9} \mst{GCfront}{museum-donations-5}{0.9} \mst{GCfront}{crafted-recipes-1}{0.9} \mst{GCfront}{crafted-recipes-3}{0.9} \mst{GCfront}{crafted-recipes-5}{0.9} \mst{GCfront}{items-foraged-1}{0.9} \mst{GCfront}{items-foraged-10}{1.0} \mst{GCfront}{items-foraged-30}{1.0} \mst{GCfront}{monsters-killed-1}{0.9} \mst{GCfront}{monsters-killed-10}{1.0} \mst{GCmid}{villagers-met-3}{0.8} \mst{GCmid}{villagers-met-5}{0.8} \mst{GCmid}{villagers-met-10}{0.9} \mst{GCmid}{villagers-met-15}{0.9} \mst{GCfront}{villagers-met-20}{1.0} \mst{GCfront}{gifts-given-1}{0.9} \mst{GCfront}{gifts-given-5}{0.9} \mst{GCfront}{friend-1-heart}{0.9} \mst{GCfront}{friends-3-at-1-heart}{0.9} \mst{GCfront}{friend-2-hearts}{0.9}

\paragraph{Untitled Goose Game} (32 milestones, \texttt{untitled-goose-game-native-tasks-v5}.)
\mst{GCentry}{garden}{9.0} \mst{GCfront}{hammering}{2.7} \mst{GCfront}{hat}{2.7} \mst{GCfront}{keys}{2.6} \mst{GCfront}{picnic}{2.6} \mst{GCfront}{rake}{2.6} \mst{GCentry}{wet}{9.0} \mst{GCfront}{broom}{2.6} \mst{GCfront}{buyback}{2.6} \mst{GCfront}{garage}{3.5} \mst{GCfront}{getinshop}{2.6} \mst{GCfront}{phonebooth}{2.6} \mst{GCfront}{shopping}{2.6} \mst{GCfront}{wrongglasses}{2.6} \mst{GCfront}{barefoot}{2.6} \mst{GCfront}{bell}{2.6} \mst{GCfront}{breakvase}{2.6} \mst{GCfront}{dressstatue}{2.6} \mst{GCfront}{prune}{3.5} \mst{GCfront}{ribbon}{2.6} \mst{GCfront}{washing}{2.6} \mst{GCfront}{boat}{2.6} \mst{GCfront}{bucket}{3.5} \mst{GCfront}{flower}{2.6} \mst{GCfront}{intopub}{2.6} \mst{GCfront}{oldman1}{2.7} \mst{GCfront}{oldman2}{2.7} \mst{GCfront}{pintglass}{2.6} \mst{GCfront}{settable}{2.6} \mst{GCfront}{finale}{3.5} \mst{GCfront}{modelvillage}{2.6} \mst{GCfront}{stealbell}{2.6}

\paragraph{Factorio} (100 milestones, \texttt{factorio-bootstrap-v4}.)
\mst{GCentry}{iron-ore-1}{1.1} \mst{GCentry}{iron-ore-2}{1.1} \mst{GCentry}{iron-ore-3}{1.1} \mst{GCentry}{iron-ore-5}{1.1} \mst{GCentry}{iron-ore-8}{1.1} \mst{GCentry}{iron-ore-10}{1.1} \mst{GCentry}{iron-ore-15}{1.1} \mst{GCmid}{iron-ore-20}{0.8} \mst{GCmid}{iron-ore-30}{0.9} \mst{GCmid}{iron-ore-50}{1.0} \mst{GCmid}{iron-ore-75}{1.0} \mst{GCmid}{iron-ore-100}{1.0} \mst{GCfront}{iron-ore-150}{1.0} \mst{GCfront}{iron-ore-250}{1.0} \mst{GCfront}{iron-ore-500}{1.0} \mst{GCfront}{iron-ore-1000}{1.0} \mst{GCentry}{iron-plate-1}{1.1} \mst{GCentry}{iron-plate-2}{1.1} \mst{GCentry}{iron-plate-3}{1.1} \mst{GCentry}{iron-plate-5}{1.1} \mst{GCentry}{iron-plate-8}{1.1} \mst{GCmid}{iron-plate-10}{0.8} \mst{GCmid}{iron-plate-15}{0.8} \mst{GCmid}{iron-plate-20}{0.8} \mst{GCmid}{iron-plate-30}{0.9} \mst{GCmid}{iron-plate-50}{1.0} \mst{GCmid}{iron-plate-75}{1.0} \mst{GCmid}{iron-plate-100}{1.0} \mst{GCfront}{iron-plate-150}{1.0} \mst{GCfront}{iron-plate-250}{1.0} \mst{GCfront}{iron-plate-500}{1.0} \mst{GCfront}{iron-plate-1000}{1.0} \mst{GCentry}{copper-plate-1}{1.1} \mst{GCentry}{copper-plate-2}{1.1} \mst{GCentry}{copper-plate-3}{1.1} \mst{GCentry}{copper-plate-5}{1.1} \mst{GCentry}{copper-plate-8}{1.1} \mst{GCentry}{copper-plate-10}{1.1} \mst{GCmid}{copper-plate-15}{1.0} \mst{GCmid}{copper-plate-20}{1.0} \mst{GCmid}{copper-plate-30}{1.0} \mst{GCfront}{copper-plate-50}{1.0} \mst{GCfront}{copper-plate-75}{1.0} \mst{GCfront}{copper-plate-100}{1.0} \mst{GCfront}{copper-plate-150}{1.0} \mst{GCfront}{copper-plate-250}{1.0} \mst{GCfront}{copper-plate-500}{1.0} \mst{GCfront}{copper-plate-1000}{1.0} \mst{GCmid}{iron-gear-wheel-1}{0.9} \mst{GCmid}{iron-gear-wheel-2}{0.9} \mst{GCmid}{iron-gear-wheel-3}{0.9} \mst{GCmid}{iron-gear-wheel-5}{0.9} \mst{GCmid}{iron-gear-wheel-8}{0.9} \mst{GCmid}{iron-gear-wheel-10}{1.0} \mst{GCmid}{iron-gear-wheel-15}{1.0} \mst{GCmid}{iron-gear-wheel-20}{1.0} \mst{GCfront}{iron-gear-wheel-30}{1.0} \mst{GCfront}{iron-gear-wheel-50}{1.0} \mst{GCfront}{iron-gear-wheel-75}{1.0} \mst{GCfront}{iron-gear-wheel-100}{1.0} \mst{GCfront}{iron-gear-wheel-150}{1.0} \mst{GCfront}{iron-gear-wheel-250}{1.0} \mst{GCfront}{iron-gear-wheel-500}{1.0} \mst{GCfront}{iron-gear-wheel-1000}{1.0} \mst{GCentry}{new-furnace-iron-1}{1.1} \mst{GCentry}{new-furnace-iron-2}{1.1} \mst{GCentry}{new-furnace-iron-3}{1.1} \mst{GCentry}{new-furnace-iron-5}{1.1} \mst{GCmid}{new-furnace-iron-8}{0.8} \mst{GCmid}{new-furnace-iron-10}{0.8} \mst{GCmid}{new-furnace-iron-15}{0.8} \mst{GCmid}{new-furnace-iron-20}{0.9} \mst{GCmid}{new-furnace-iron-30}{1.0} \mst{GCfront}{new-furnace-iron-50}{1.0} \mst{GCfront}{new-furnace-iron-75}{1.0} \mst{GCfront}{new-furnace-iron-100}{1.0} \mst{GCfront}{new-furnace-iron-150}{1.0} \mst{GCfront}{new-furnace-iron-250}{1.0} \mst{GCfront}{new-furnace-iron-500}{1.0} \mst{GCfront}{new-furnace-iron-1000}{1.0} \mst{GCfront}{automation-science-used-1}{1.0} \mst{GCfront}{automation-science-used-2}{1.0} \mst{GCfront}{automation-science-used-3}{1.0} \mst{GCfront}{automation-science-used-5}{1.0} \mst{GCfront}{automation-science-used-8}{1.0} \mst{GCfront}{automation-science-used-10}{1.0} \mst{GCfront}{automation-science-used-15}{1.0} \mst{GCfront}{automation-science-used-20}{1.0} \mst{GCfront}{automation-science-used-25}{1.0} \mst{GCfront}{automation-science-used-30}{1.0} \mst{GCfront}{automation-science-used-40}{1.0} \mst{GCfront}{automation-science-used-50}{1.0} \mst{GCfront}{automation-science-used-60}{1.0} \mst{GCfront}{automation-science-used-75}{1.0} \mst{GCfront}{automation-science-used-90}{1.0} \mst{GCfront}{automation-science-used-100}{1.0} \mst{GCfront}{automation-science-used-125}{1.0} \mst{GCfront}{automation-science-used-150}{1.0} \mst{GCfront}{automation-science-used-175}{1.0} \mst{GCfront}{automation-science-used-200}{1.0}

\paragraph{Hollow Knight: Silksong} (52 milestones, \texttt{hollow-knight-silksong-points-v1}.)
\mst{GCentry}{leave-opening}{3.0} \mst{GCfront}{scenes-2}{1.9} \mst{GCfront}{scenes-3}{1.9} \mst{GCfront}{scenes-4}{1.9} \mst{GCfront}{scenes-5}{1.9} \mst{GCfront}{scenes-6}{1.9} \mst{GCfront}{scenes-7}{1.9} \mst{GCfront}{scenes-8}{1.9} \mst{GCfront}{scenes-10}{1.9} \mst{GCfront}{scenes-12}{1.9} \mst{GCfront}{scenes-14}{1.9} \mst{GCfront}{scenes-16}{1.9} \mst{GCentry}{moss-grotto}{6.0} \mst{GCfront}{moss-mother-met}{1.9} \mst{GCfront}{moss-mother}{1.9} \mst{GCfront}{bone-bottom}{1.9} \mst{GCfront}{marrow}{1.9} \mst{GCfront}{bone-gate}{1.9} \mst{GCfront}{mosshome}{1.9} \mst{GCfront}{bell-bench}{1.9} \mst{GCfront}{silkspear}{1.8} \mst{GCfront}{bell-beast-met}{1.8} \mst{GCfront}{bell-beast}{1.8} \mst{GCfront}{deep-docks}{1.8} \mst{GCfront}{swift-step}{1.8} \mst{GCfront}{bench-rest}{1.8} \mst{GCfront}{enemy-kinds-1}{0.9} \mst{GCfront}{enemy-kinds-2}{1.9} \mst{GCfront}{enemy-kinds-3}{1.9} \mst{GCfront}{enemy-kinds-4}{1.9} \mst{GCfront}{enemy-kinds-5}{1.9} \mst{GCfront}{enemy-kinds-6}{1.9} \mst{GCfront}{enemy-kinds-8}{1.9} \mst{GCfront}{enemy-kinds-10}{1.9} \mst{GCfront}{enemy-kinds-12}{1.9} \mst{GCfront}{enemy-kills-5}{1.9} \mst{GCfront}{enemy-kills-10}{1.9} \mst{GCfront}{enemy-kills-25}{1.9} \mst{GCfront}{enemy-kills-50}{1.9} \mst{GCfront}{enemy-kills-100}{1.9} \mst{GCmid}{shell-shards-10}{0.8} \mst{GCfront}{shell-shards-25}{1.9} \mst{GCfront}{shell-shards-50}{1.9} \mst{GCfront}{shell-shards-100}{1.9} \mst{GCfront}{shell-shards-200}{1.9} \mst{GCfront}{rosaries-1}{0.9} \mst{GCfront}{rosaries-20}{1.9} \mst{GCfront}{item}{1.8} \mst{GCfront}{tool}{1.8} \mst{GCfront}{wish}{1.8} \mst{GCfront}{npc-1}{1.9} \mst{GCfront}{npc-3}{1.9}

\paragraph{PEAK} (100 milestones, \texttt{peak-ascent-points-v1}.)
\mst{GCentry}{ascent-001m}{0.7} \mst{GCentry}{ascent-002m}{0.7} \mst{GCentry}{ascent-003m}{0.7} \mst{GCentry}{ascent-004m}{0.7} \mst{GCentry}{ascent-005m}{0.7} \mst{GCentry}{ascent-006m}{0.7} \mst{GCentry}{ascent-007m}{0.7} \mst{GCentry}{ascent-008m}{0.7} \mst{GCentry}{ascent-009m}{0.8} \mst{GCentry}{ascent-010m}{0.8} \mst{GCentry}{ascent-011m}{0.8} \mst{GCentry}{ascent-012m}{0.8} \mst{GCentry}{ascent-013m}{0.8} \mst{GCentry}{ascent-014m}{0.8} \mst{GCentry}{ascent-015m}{0.8} \mst{GCentry}{ascent-016m}{0.8} \mst{GCentry}{ascent-017m}{0.8} \mst{GCentry}{ascent-018m}{0.8} \mst{GCentry}{ascent-019m}{0.8} \mst{GCentry}{ascent-020m}{0.8} \mst{GCentry}{ascent-021m}{0.8} \mst{GCentry}{ascent-022m}{0.8} \mst{GCentry}{ascent-023m}{0.8} \mst{GCentry}{ascent-024m}{0.8} \mst{GCentry}{ascent-025m}{0.8} \mst{GCentry}{ascent-026m}{0.8} \mst{GCentry}{ascent-027m}{0.8} \mst{GCentry}{ascent-028m}{0.8} \mst{GCentry}{ascent-029m}{0.8} \mst{GCentry}{ascent-030m}{0.8} \mst{GCentry}{ascent-031m}{0.8} \mst{GCentry}{ascent-032m}{0.8} \mst{GCmid}{ascent-033m}{0.7} \mst{GCmid}{ascent-034m}{0.7} \mst{GCmid}{ascent-035m}{0.7} \mst{GCmid}{ascent-036m}{0.7} \mst{GCmid}{ascent-037m}{0.7} \mst{GCmid}{ascent-038m}{0.7} \mst{GCmid}{ascent-039m}{0.7} \mst{GCmid}{ascent-040m}{0.7} \mst{GCmid}{ascent-041m}{0.8} \mst{GCmid}{ascent-042m}{0.8} \mst{GCmid}{ascent-043m}{0.8} \mst{GCmid}{ascent-044m}{0.8} \mst{GCmid}{ascent-045m}{0.8} \mst{GCmid}{ascent-046m}{0.8} \mst{GCmid}{ascent-047m}{0.8} \mst{GCmid}{ascent-048m}{0.8} \mst{GCmid}{ascent-049m}{0.8} \mst{GCmid}{ascent-050m}{0.8} \mst{GCmid}{ascent-051m}{0.8} \mst{GCmid}{ascent-052m}{0.8} \mst{GCmid}{ascent-053m}{0.8} \mst{GCmid}{ascent-054m}{0.8} \mst{GCmid}{ascent-055m}{0.8} \mst{GCmid}{ascent-056m}{0.8} \mst{GCmid}{ascent-057m}{0.8} \mst{GCmid}{ascent-058m}{0.8} \mst{GCmid}{ascent-059m}{0.8} \mst{GCmid}{ascent-060m}{0.8} \mst{GCmid}{ascent-061m}{0.8} \mst{GCmid}{ascent-062m}{0.8} \mst{GCmid}{ascent-063m}{0.8} \mst{GCmid}{ascent-064m}{0.8} \mst{GCmid}{ascent-065m}{0.8} \mst{GCmid}{ascent-066m}{0.8} \mst{GCmid}{ascent-067m}{0.8} \mst{GCmid}{ascent-068m}{0.8} \mst{GCmid}{ascent-069m}{0.8} \mst{GCmid}{ascent-070m}{0.8} \mst{GCmid}{ascent-071m}{0.8} \mst{GCmid}{ascent-072m}{0.8} \mst{GCmid}{ascent-073m}{0.8} \mst{GCmid}{ascent-074m}{0.8} \mst{GCmid}{ascent-075m}{0.8} \mst{GCmid}{ascent-076m}{0.8} \mst{GCfront}{ascent-077m}{1.7} \mst{GCfront}{ascent-078m}{1.7} \mst{GCfront}{ascent-079m}{1.7} \mst{GCfront}{ascent-080m}{1.7} \mst{GCfront}{ascent-081m}{1.7} \mst{GCfront}{ascent-082m}{1.7} \mst{GCfront}{ascent-083m}{1.7} \mst{GCfront}{ascent-084m}{1.7} \mst{GCfront}{ascent-085m}{1.7} \mst{GCfront}{ascent-086m}{1.7} \mst{GCfront}{ascent-087m}{1.7} \mst{GCfront}{ascent-088m}{1.7} \mst{GCfront}{ascent-089m}{1.7} \mst{GCfront}{ascent-090m}{1.7} \mst{GCfront}{ascent-091m}{1.7} \mst{GCfront}{ascent-092m}{1.7} \mst{GCfront}{ascent-093m}{1.7} \mst{GCfront}{ascent-094m}{1.7} \mst{GCfront}{ascent-095m}{1.7} \mst{GCfront}{ascent-096m}{1.7} \mst{GCfront}{ascent-097m}{1.7} \mst{GCfront}{ascent-098m}{1.7} \mst{GCfront}{ascent-099m}{1.7} \mst{GCfront}{ascent-100m}{1.7}

\paragraph{Slay the Spire} (60 milestones, \texttt{sts-points-v1}.)
\mst{GCentry}{floor-2}{1.9} \mst{GCentry}{floor-3}{1.9} \mst{GCentry}{floor-4}{1.9} \mst{GCentry}{floor-5}{1.9} \mst{GCentry}{floor-6}{1.9} \mst{GCmid}{floor-7}{0.8} \mst{GCmid}{floor-8}{0.8} \mst{GCentry}{first-combat}{1.9} \mst{GCmid}{kills-5}{0.8} \mst{GCfront}{first-elite}{1.8} \mst{GCmid}{floor-9}{0.8} \mst{GCmid}{floor-10}{0.8} \mst{GCmid}{floor-11}{0.8} \mst{GCmid}{floor-12}{0.8} \mst{GCmid}{floor-13}{0.8} \mst{GCmid}{floor-14}{0.8} \mst{GCmid}{floor-15}{0.8} \mst{GCmid}{act-1-boss-reached}{1.6} \mst{GCfront}{act-one}{3.5} \mst{GCfront}{floor-17}{0.9} \mst{GCfront}{floor-18}{0.9} \mst{GCfront}{floor-19}{0.9} \mst{GCfront}{floor-20}{0.9} \mst{GCfront}{floor-21}{0.9} \mst{GCfront}{floor-22}{0.9} \mst{GCfront}{floor-23}{0.9} \mst{GCfront}{floor-24}{0.9} \mst{GCfront}{floor-25}{3.6} \mst{GCfront}{kills-10}{1.8} \mst{GCfront}{second-elite}{1.8} \mst{GCmid}{relic-2}{0.8} \mst{GCentry}{deck-13}{1.9} \mst{GCmid}{first-upgrade}{0.8} \mst{GCentry}{first-potion}{1.9} \mst{GCfront}{first-rest}{0.9} \mst{GCmid}{second-potion}{0.8} \mst{GCentry}{first-event}{1.9} \mst{GCentry}{uncommon-card}{1.9} \mst{GCmid}{gold-150}{0.8} \mst{GCfront}{first-purchase}{0.9} \mst{GCfront}{relic-3}{0.9} \mst{GCfront}{relic-4}{0.9} \mst{GCfront}{relic-5}{3.6} \mst{GCfront}{relic-6}{3.6} \mst{GCfront}{boss-relic}{1.8} \mst{GCfront}{gold-300}{1.8} \mst{GCfront}{gold-500}{5.3} \mst{GCmid}{max-hp-85}{1.6} \mst{GCfront}{max-hp-90}{5.3} \mst{GCmid}{deck-16}{0.8} \mst{GCmid}{deck-20}{1.6} \mst{GCmid}{upgrades-3}{1.6} \mst{GCfront}{upgrades-5}{2.7} \mst{GCfront}{card-removed}{5.3} \mst{GCentry}{rare-card}{3.8} \mst{GCmid}{potions-3}{0.8} \mst{GCentry}{potion-used}{1.9} \mst{GCmid}{smith}{0.8} \mst{GCmid}{events-3}{0.8} \mst{GCfront}{flawless}{1.8}

\paragraph{Civilization VI} (52 milestones, \texttt{civilization-vi-base-development-v1}.)
\mst{GCentry}{base-tech-pottery}{1.6} \mst{GCentry}{base-tech-mining}{1.6} \mst{GCentry}{base-tech-animal-husbandry}{3.1} \mst{GCmid}{base-tech-sailing}{1.6} \mst{GCentry}{base-tech-astrology}{3.1} \mst{GCmid}{base-tech-irrigation}{1.6} \mst{GCmid}{base-tech-writing}{1.6} \mst{GCentry}{base-tech-archery}{3.1} \mst{GCmid}{base-tech-masonry}{1.6} \mst{GCmid}{base-tech-bronze-working}{1.6} \mst{GCmid}{base-tech-the-wheel}{1.6} \mst{GCfront}{base-tech-currency}{1.9} \mst{GCmid}{base-tech-horseback-riding}{1.6} \mst{GCmid}{base-tech-iron-working}{1.6} \mst{GCmid}{base-tech-construction}{1.6} \mst{GCfront}{base-tech-engineering}{1.9} \mst{GCmid}{base-tech-celestial-navigation}{1.6} \mst{GCfront}{base-tech-mathematics}{1.9} \mst{GCmid}{base-tech-shipbuilding}{1.6} \mst{GCfront}{base-tech-apprenticeship}{1.9} \mst{GCfront}{base-tech-machinery}{1.9} \mst{GCfront}{base-tech-education}{1.9} \mst{GCfront}{base-tech-military-engineering}{1.9} \mst{GCfront}{base-tech-castles}{1.9} \mst{GCfront}{base-tech-stirrups}{1.9} \mst{GCfront}{base-tech-military-tactics}{1.9} \mst{GCentry}{base-city}{1.6} \mst{GCentry}{base-building-monument}{1.6} \mst{GCentry}{base-building-granary}{3.1} \mst{GCfront}{base-building-water-mill}{1.9} \mst{GCfront}{base-building-library}{1.9} \mst{GCfront}{base-building-shrine}{1.9} \mst{GCfront}{base-building-walls}{1.9} \mst{GCfront}{base-building-barracks}{1.9} \mst{GCfront}{base-building-stable}{1.9} \mst{GCfront}{base-building-lighthouse}{1.9} \mst{GCfront}{base-building-market}{1.9} \mst{GCfront}{base-building-workshop}{1.9} \mst{GCfront}{base-building-university}{1.9} \mst{GCfront}{base-building-temple}{1.9} \mst{GCfront}{base-building-arena}{1.9} \mst{GCfront}{base-district-campus}{1.8} \mst{GCfront}{base-district-commercial-hub}{1.8} \mst{GCfront}{base-district-industrial-zone}{1.8} \mst{GCfront}{base-district-harbor}{1.8} \mst{GCfront}{base-district-holy-site}{1.8} \mst{GCfront}{base-district-encampment}{1.8} \mst{GCentry}{base-unit-builder}{3.1} \mst{GCentry}{base-unit-trader}{3.1} \mst{GCmid}{base-unit-archer}{1.6} \mst{GCmid}{base-unit-spearman}{1.6} \mst{GCmid}{base-unit-galley}{1.6}

\paragraph{Baba Is You} (52 milestones, \texttt{baba-victory-v5}.)
\mst{GCentry}{level-0}{4.1} \mst{GCentry}{level-1}{4.1} \mst{GCentry}{opening-3}{4.1} \mst{GCmid}{opening-4}{1.6} \mst{GCmid}{areas-entered-1}{0.8} \mst{GCfront}{areas-entered-2}{0.9} \mst{GCfront}{areas-entered-3}{0.9} \mst{GCfront}{areas-entered-4}{0.9} \mst{GCmid}{lake-levels-1}{1.6} \mst{GCmid}{lake-levels-2}{1.6} \mst{GCmid}{lake-levels-3}{1.6} \mst{GCmid}{lake-levels-4}{1.6} \mst{GCmid}{lake-levels-5}{1.6} \mst{GCfront}{lake-levels-6}{1.8} \mst{GCfront}{lake-levels-7}{1.8} \mst{GCfront}{lake-complete}{1.8} \mst{GCfront}{area-levels-10}{1.8} \mst{GCfront}{area-levels-12}{1.8} \mst{GCfront}{area-levels-15}{1.8} \mst{GCfront}{other-area-levels-1}{1.8} \mst{GCfront}{other-area-levels-4}{1.8} \mst{GCfront}{second-area-complete}{1.8} \mst{GCmid}{levels-8}{1.6} \mst{GCfront}{levels-16}{1.8} \mst{GCfront}{levels-24}{1.8} \mst{GCfront}{levels-30}{1.8} \mst{GCentry}{clear-189level}{4.1} \mst{GCentry}{clear-3level}{4.1} \mst{GCentry}{clear-2level}{4.1} \mst{GCmid}{clear-90level}{1.6} \mst{GCmid}{clear-5level}{1.6} \mst{GCmid}{clear-6level}{1.6} \mst{GCmid}{clear-20level}{1.6} \mst{GCmid}{clear-212level}{1.6} \mst{GCmid}{clear-10level}{1.6} \mst{GCmid}{clear-4level}{1.6} \mst{GCmid}{clear-93level}{1.6} \mst{GCfront}{clear-209level}{1.8} \mst{GCfront}{clear-15level}{1.8} \mst{GCfront}{clear-8level}{1.8} \mst{GCfront}{clear-236level}{1.8} \mst{GCfront}{clear-210level}{1.8} \mst{GCfront}{clear-136level}{1.8} \mst{GCfront}{clear-30level}{1.8} \mst{GCfront}{clear-166level}{1.8} \mst{GCfront}{clear-310level}{1.7} \mst{GCfront}{clear-205level}{1.7} \mst{GCfront}{clear-218level}{1.7} \mst{GCfront}{clear-171level}{1.7} \mst{GCfront}{clear-172level}{1.7} \mst{GCfront}{clear-234level}{1.7} \mst{GCfront}{clear-107level}{1.7}

\paragraph{Understand} (100 milestones, \texttt{understand-route-panels-v4}.)
\mst{GCentry}{panel-1-1-1}{1.3} \mst{GCentry}{panel-1-1-2}{1.3} \mst{GCentry}{panel-1-1-3}{1.3} \mst{GCentry}{panel-1-1-4}{1.3} \mst{GCentry}{panel-1-2-1}{1.3} \mst{GCentry}{panel-1-2-2}{1.3} \mst{GCentry}{panel-1-2-3}{1.3} \mst{GCentry}{panel-1-2-4}{1.3} \mst{GCentry}{panel-1-3-1}{1.3} \mst{GCentry}{panel-1-3-2}{1.3} \mst{GCentry}{panel-1-3-3}{1.3} \mst{GCentry}{panel-1-3-4}{1.3} \mst{GCentry}{panel-1-3-5}{1.3} \mst{GCentry}{panel-1-4-1}{1.3} \mst{GCentry}{panel-1-4-2}{1.3} \mst{GCentry}{panel-1-4-3}{1.3} \mst{GCentry}{panel-1-4-4}{1.3} \mst{GCentry}{panel-1-4-5}{1.3} \mst{GCentry}{panel-1-4-6}{1.3} \mst{GCmid}{panel-2-1-1}{0.8} \mst{GCmid}{panel-2-1-2}{0.8} \mst{GCmid}{panel-2-1-3}{0.8} \mst{GCmid}{panel-2-1-4}{0.8} \mst{GCmid}{panel-2-2-1}{0.8} \mst{GCmid}{panel-2-2-2}{0.8} \mst{GCmid}{panel-2-2-3}{0.8} \mst{GCmid}{panel-2-2-4}{0.8} \mst{GCmid}{panel-2-2-5}{0.8} \mst{GCmid}{panel-2-2-6}{0.8} \mst{GCmid}{panel-2-3-1}{0.8} \mst{GCmid}{panel-2-3-2}{0.8} \mst{GCmid}{panel-2-3-3}{0.8} \mst{GCmid}{panel-2-3-4}{0.8} \mst{GCmid}{panel-2-3-5}{0.8} \mst{GCmid}{panel-2-3-6}{0.8} \mst{GCmid}{panel-2-4-1}{0.8} \mst{GCmid}{panel-2-4-2}{0.8} \mst{GCmid}{panel-2-4-3}{0.8} \mst{GCmid}{panel-2-4-4}{0.8} \mst{GCmid}{panel-2-4-5}{0.8} \mst{GCmid}{panel-2-4-6}{0.8} \mst{GCmid}{panel-2-5-1}{0.8} \mst{GCmid}{panel-2-5-2}{0.8} \mst{GCmid}{panel-2-5-3}{0.8} \mst{GCmid}{panel-2-5-4}{0.8} \mst{GCmid}{panel-2-5-5}{0.8} \mst{GCmid}{panel-2-5-6}{0.8} \mst{GCmid}{panel-2-5-7}{0.8} \mst{GCmid}{panel-2-6-1}{0.8} \mst{GCmid}{panel-2-6-2}{0.8} \mst{GCmid}{panel-2-6-3}{0.8} \mst{GCmid}{panel-2-6-4}{0.8} \mst{GCmid}{panel-2-6-5}{0.8} \mst{GCmid}{panel-2-7-1}{0.8} \mst{GCmid}{panel-2-7-2}{0.8} \mst{GCmid}{panel-2-7-3}{0.8} \mst{GCmid}{panel-2-7-4}{0.8} \mst{GCmid}{panel-2-7-5}{0.8} \mst{GCmid}{panel-2-8-1}{0.8} \mst{GCmid}{panel-2-8-2}{0.8} \mst{GCmid}{panel-2-8-3}{0.8} \mst{GCmid}{panel-2-8-4}{0.8} \mst{GCfront}{panel-2-8-5}{1.1} \mst{GCfront}{panel-2-9-1}{1.0} \mst{GCfront}{panel-2-9-2}{1.1} \mst{GCfront}{panel-2-9-3}{1.1} \mst{GCfront}{panel-2-9-4}{1.1} \mst{GCfront}{panel-2-9-5}{1.1} \mst{GCfront}{panel-2-9-6}{1.1} \mst{GCfront}{panel-2-9-7}{1.1} \mst{GCfront}{panel-2-9-8}{1.1} \mst{GCfront}{panel-3-1-1}{1.0} \mst{GCfront}{panel-3-1-2}{1.0} \mst{GCfront}{panel-3-1-3}{1.1} \mst{GCfront}{panel-3-1-4}{1.1} \mst{GCfront}{panel-3-1-5}{1.1} \mst{GCfront}{panel-3-1-6}{1.1} \mst{GCfront}{panel-3-1-7}{1.1} \mst{GCfront}{panel-3-1-8}{1.1} \mst{GCfront}{panel-3-2-1}{1.0} \mst{GCfront}{panel-3-2-2}{1.0} \mst{GCfront}{panel-3-2-3}{1.1} \mst{GCfront}{panel-3-2-4}{1.1} \mst{GCfront}{panel-3-2-5}{1.1} \mst{GCfront}{panel-3-2-6}{1.1} \mst{GCfront}{panel-3-2-7}{1.1} \mst{GCfront}{panel-3-3-1}{1.0} \mst{GCfront}{panel-3-3-2}{1.0} \mst{GCfront}{panel-3-3-3}{1.1} \mst{GCfront}{panel-3-3-4}{1.1} \mst{GCfront}{panel-3-3-5}{1.1} \mst{GCfront}{panel-3-3-6}{1.1} \mst{GCfront}{panel-4-1-1}{1.0} \mst{GCfront}{panel-4-1-2}{1.0} \mst{GCfront}{panel-4-1-3}{1.1} \mst{GCfront}{panel-4-1-4}{1.1} \mst{GCfront}{panel-4-1-5}{1.1} \mst{GCfront}{panel-4-1-6}{1.1} \mst{GCfront}{panel-4-1-7}{1.1} \mst{GCfront}{panel-4-1-8}{1.1}

%% file: sec_arxiv/appx/C_weights.tex
\FloatBarrier
\section{Difficulty-Tier Weights}
\label{appx:weights}

Section~\ref{sec:weights} defines the difficulty-tier weights used for every score in this paper. This appendix spells out the procedure, reports the resulting tiers for all 15 games, and walks through the cases where the entry cap and the frontier multiplier $\lambda$ take effect.

\subsection{Procedure}

\begin{gcbox}{Difficulty-tier reweighting of game $g$}
\textbf{Input.} Milestones $k=1,\dots,K_g$ with designer weights $d_{g,k}$ ($\sum_k d_{g,k}=100$) and the calibration trials of game $g$: all six agents, in live and frozen execution for a real-time game (12 trials) and in live execution for a turn-based game (6 trials).

\textbf{1. Reach fractions.} $p_{g,k}$ is the fraction of calibration trials that earn milestone $k$.

\textbf{2. Tiers.} Entry: $p_{g,k}\ge 1/3$; if no milestone qualifies, the most frequently reached milestones form the entry tier. Intermediate: $0<p_{g,k}<1/3$. Frontier: $p_{g,k}=0$.

\textbf{3. Entry budget.} Entry milestones share 25 points in proportion to $d_{g,k}$, each capped at $3\,d_{g,k}$. Let $B_g$ be the resulting entry total ($B_g\le25$).

\textbf{4. Scaled weights.} Intermediate: $s_{g,k}=d_{g,k}\,(1+2(1-p_{g,k}))$. Frontier: $s_{g,k}=3\lambda\,d_{g,k}$ with $\lambda=1$.

\textbf{5. Split.} The remaining $100-B_g$ points are divided among intermediate and frontier milestones in proportion to $s_{g,k}$.

\textbf{6. Frontier reserve.} If the frontier tier holds fewer than 40 points, increase $\lambda$ and repeat step~5 until it holds at least 40.

\textbf{7. Rounding and review.} Weights are rounded to a 0.1-point step with at least 0.1 per milestone and a total of 100. Human reviewers check the tiers against the game's progression; the weights are then frozen for later evaluations.
\end{gcbox}

The procedure redistributes the 100 points: milestones that most agents reach carry a bounded share of the score, milestones that few agents reach carry more per milestone, and milestones that no agent has reached hold a reserve of at least 40 points.

\begin{figure}[h]
\centering
\includegraphics[width=\textwidth]{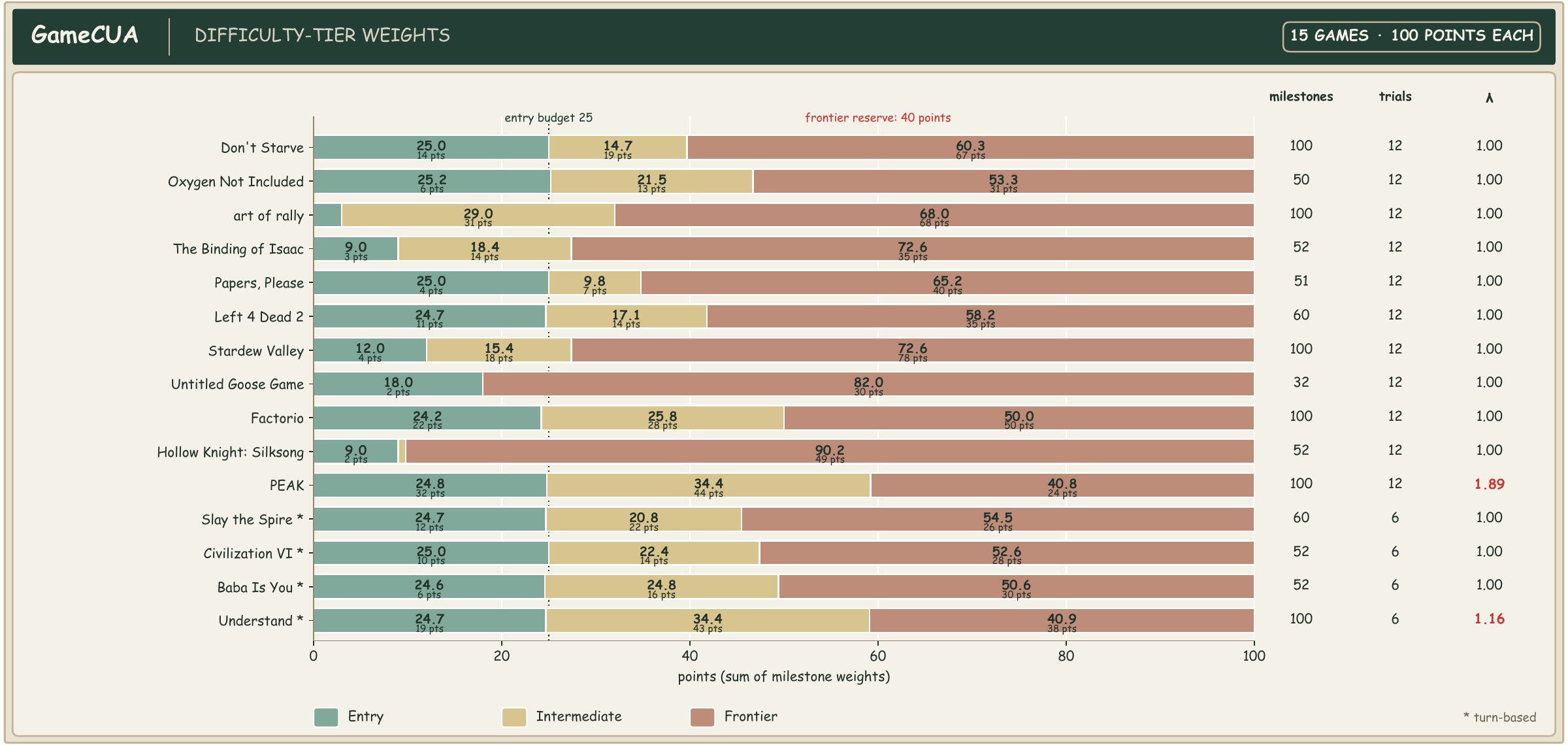}
\caption{\textbf{Tier budgets of the 15 games.} Each bar splits the game's 100 points into entry, intermediate and frontier milestones; labels give points and milestone counts. Every game keeps at least 40 points in the frontier tier. PEAK and Understand need $\lambda>1$ to reach the frontier reserve.}
\label{fig:appx-tier-overview}
\end{figure}

\begin{table}[!htb]
\centering\footnotesize
\setlength{\tabcolsep}{3.5pt}
\renewcommand{\arraystretch}{1.1}
\begin{tabular}{@{}l r r rr rr rr r@{}}
\toprule
& & & \multicolumn{2}{c}{\cellcolor{GCentry!35}Entry} & \multicolumn{2}{c}{\cellcolor{GCmid!45}Intermediate} & \multicolumn{2}{c}{\cellcolor{GCfront!40}Frontier} & \\
Game & Trials & $K_g$ & \# & Points & \# & Points & \# & Points & $\lambda$ \\
\midrule
\input{sec_arxiv/appx/gen/tier_table.tex} 
\bottomrule
\end{tabular}
\caption{\textbf{Tier composition per game.} Point totals are sums of weights on the 0.1-point grid.}
\label{tab:appx-tiers}
\end{table}

\subsection{How the Rules Shape Each Game}

\paragraph{Entry cap.} The cap of three times a milestone's designer weight binds in games whose entry tier is small. In art of rally the only milestone reached by a third of the trials is the fifth route checkpoint of stage~1 (4 of 12 trials); its designer weight of 1 caps it at 3.0 points, so the entry tier holds 3.0 points and the remaining 97 points go to the intermediate and frontier tiers. The Binding of Isaac (leaving the start room, the first closer-to-boss room and entering three rooms) and Stardew Valley (bus stop, town, beach and a first cast) behave the same way, with 9.0 and 12.0 entry points.

\paragraph{Fallback entry tier.} In Untitled Goose Game and Hollow Knight: Silksong no milestone is reached by a third of the trials. The most frequently reached milestones become the entry tier: entering the garden and making the groundskeeper wet in Untitled Goose Game (2 of 12 trials each, 9.0 points each), and leaving the opening room and entering Moss Grotto in Silksong (3 of 12 trials each, 3.0 and 6.0 points). Both games have no or only one intermediate milestone, so more than 80 points sit in the frontier tier.

\paragraph{Frontier multiplier.} In PEAK, 76 of the 100 height milestones were reached by at least one trial. With $\lambda=1$ the 24 unreached heights would hold 28.7 points; raising $\lambda$ to 1.89 gives them 40.8 points, so each meter above the highest height reached is worth 1.7 points while each meter in the reached range is worth 0.7 to 0.8 points. Understand is the other game where the reserve binds: $\lambda=1.16$ raises its 38 unsolved panels from 37.5 to 40.9 points.

\paragraph{Intermediate scaling.} For an intermediate milestone the factor $1+2(1-p_{g,k})$ ranges from $7/3$ just below the entry threshold to almost 3 for a milestone reached once. In a real-time game, a milestone reached by one of 12 trials has its designer weight scaled by $2.83$, one reached by three trials by $2.5$.

\begin{figure}[p]
\centering
\includegraphics[width=\textwidth]{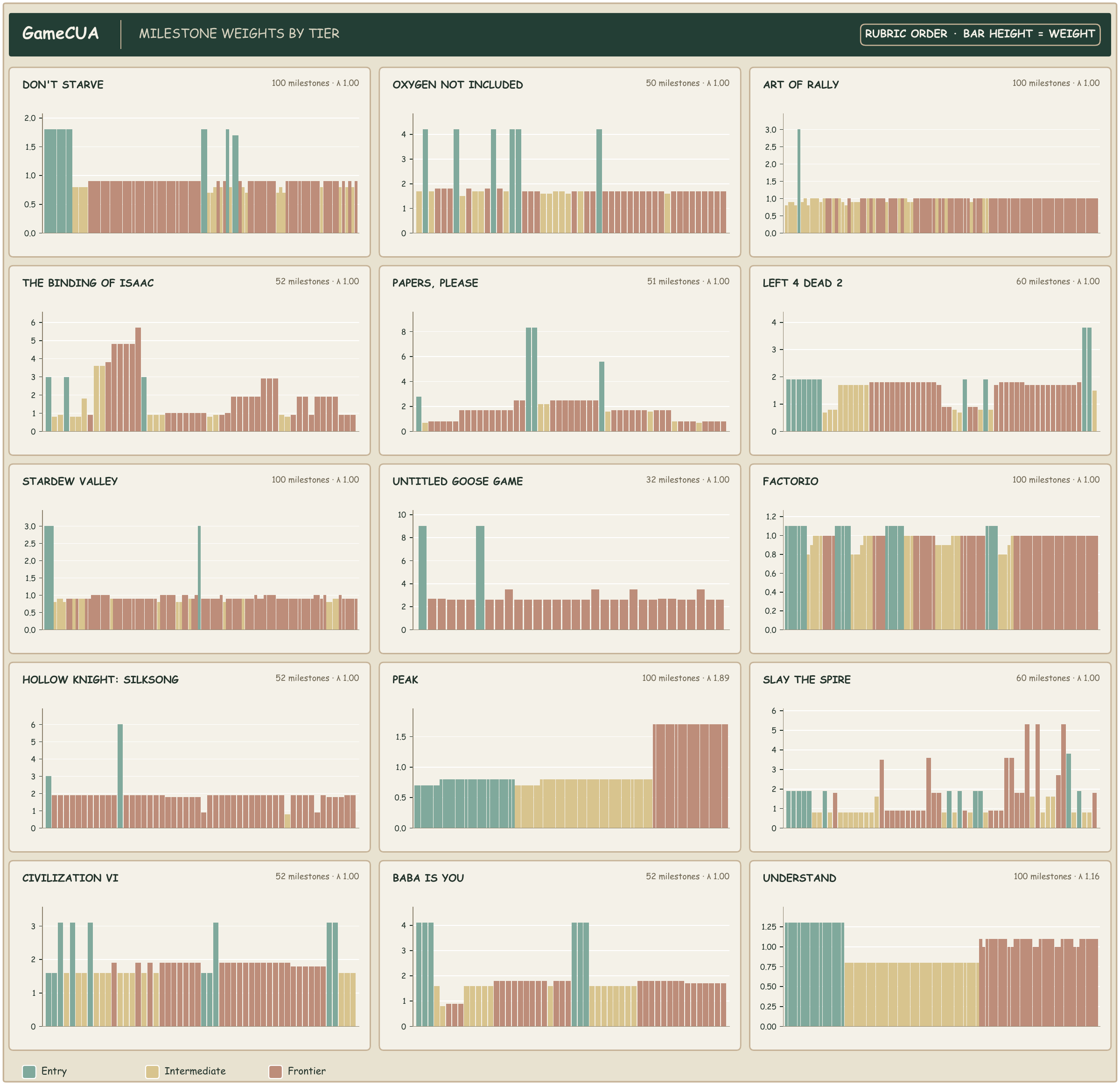}
\caption{\textbf{Milestone weights in rubric order.} Each bar is one milestone; colour gives its tier. Ladders (PEAK, Understand, art of rally) show the entry tier at the start of the ladder and the frontier at its end, while checklists (Oxygen Not Included, Civilization~VI, Factorio) mix tiers throughout the rubric.}
\label{fig:appx-tier-strips}
\end{figure}

%% file: sec_arxiv/appx/gen/tier_table.tex
Don't Starve & 12 & 100 & 14 & 25.0 & 19 & 14.7 & 67 & 60.3 & 1.00 \\
Oxygen Not Included & 12 & 50 & 6 & 25.2 & 13 & 21.5 & 31 & 53.3 & 1.00 \\
art of rally & 12 & 100 & 1 & 3.0 & 31 & 29.0 & 68 & 68.0 & 1.00 \\
The Binding of Isaac & 12 & 52 & 3 & 9.0 & 14 & 18.4 & 35 & 72.6 & 1.00 \\
Papers, Please & 12 & 51 & 4 & 25.0 & 7 & 9.8 & 40 & 65.2 & 1.00 \\
Left 4 Dead 2 & 12 & 60 & 11 & 24.7 & 14 & 17.1 & 35 & 58.2 & 1.00 \\
Stardew Valley & 12 & 100 & 4 & 12.0 & 18 & 15.4 & 78 & 72.6 & 1.00 \\
Untitled Goose Game & 12 & 32 & 2 & 18.0 & 0 & 0.0 & 30 & 82.0 & 1.00 \\
Factorio & 12 & 100 & 22 & 24.2 & 28 & 25.8 & 50 & 50.0 & 1.00 \\
Hollow Knight: Silksong & 12 & 52 & 2 & 9.0 & 1 & 0.8 & 49 & 90.2 & 1.00 \\
PEAK & 12 & 100 & 32 & 24.8 & 44 & 34.4 & 24 & 40.8 & 1.89 \\
Slay the Spire & 6 & 60 & 12 & 24.7 & 22 & 20.8 & 26 & 54.5 & 1.00 \\
Civilization VI & 6 & 52 & 10 & 25.0 & 14 & 22.4 & 28 & 52.6 & 1.00 \\
Baba Is You & 6 & 52 & 6 & 24.6 & 16 & 24.8 & 30 & 50.6 & 1.00 \\
Understand & 6 & 100 & 19 & 24.7 & 43 & 34.4 & 38 & 40.9 & 1.16 \\

%% file: sec_arxiv/appx/D_execution.tex
\section{Execution Details and Agent Prompts}
\label{appx:execution}

\subsection{Trial Lifecycle}

Every trial follows the four harness stages of Section~\ref{sec:protocol}. (1) The harness restores the prepared game state of the case and verifies it against the snapshot manifest. (2) It launches the licensed game in a dedicated display, sets the window to the case resolution and connects the screenshot-and-input controller. (3) It runs the agent: each decision receives the current game-window screenshot and returns one input, until the first native death, a verified completion or the trial budget ends the attempt. (4) It freezes the trial evidence (native saves, logs, decision records, screenshots and the recording) and runs the evaluator on the frozen evidence.

\subsection{Observation and Action Space}

The observation at each decision is one screenshot of the game window at the resolution listed in Table~\ref{tab:appx-games}. Language-model agents answer with one JSON object that contains a short observation, a hypothesis, optional memory notes and exactly one action from the five action types in Table~\ref{tab:appx-actions}. All coordinates are normalized to $[0,1]^2$ relative to the screenshot, with the origin at the top left. The controller turns each action into ordinary X11 keyboard and mouse events for the game window.

\begin{table}[h]
\centering\footnotesize
\setlength{\tabcolsep}{5pt}
\renewcommand{\arraystretch}{1.18}
\begin{tabularx}{\textwidth}{@{}l l Y@{}}
\toprule
Action & Parameters & Effect \\
\midrule
\texttt{pointer} & \texttt{x}, \texttt{y}, optional \texttt{button} & Moves the cursor to the point; with \texttt{left} or \texttt{right} it also clicks there, without a button it only hovers (for tooltips and inspection). \\
\texttt{drag} & \texttt{x}, \texttt{y}, \texttt{to\_x}, \texttt{to\_y}, \texttt{duration} & Holds the left button from the first point to the second. \\
\texttt{control} & \texttt{keys}, \texttt{buttons}, \texttt{dx}, \texttt{dy}, \texttt{duration} & Holds keys and mouse buttons together and moves the mouse by \texttt{dx}, \texttt{dy} pixels over the duration (at most 3\,s; a 0.1\,s tap by default). Keys are letters, digits, Space, Return, Escape, Tab, arrow keys, Shift and Control. \\
\texttt{scroll} & \texttt{steps} & Signed wheel steps from $-8$ to $8$. \\
\texttt{wait} & \texttt{seconds} & Sends no input for the given time. \\
\bottomrule
\end{tabularx}
\caption{\textbf{The five action types.} The same vocabulary is used in all games; each game's controls describe which keys and mouse inputs the game itself responds to.}
\label{tab:appx-actions}
\end{table}

\paragraph{Shared control profile.} Each case defines one input profile, which lists the game's ordinary controls as named action groups (for example \texttt{forward}, \texttt{jump\_climb} or \texttt{click\_target} in PEAK). Language-model agents receive this profile as a controls reference and may use any listed key with the five action types. Jev~1.14.0 answers typed questions over the same profile: it selects one action group, reporting a probability for each group, and for pointer inputs it returns a target box in normalized screen coordinates.

\subsection{Live and Frozen Execution}

\begin{figure}[h]
\centering
\includegraphics[width=\textwidth]{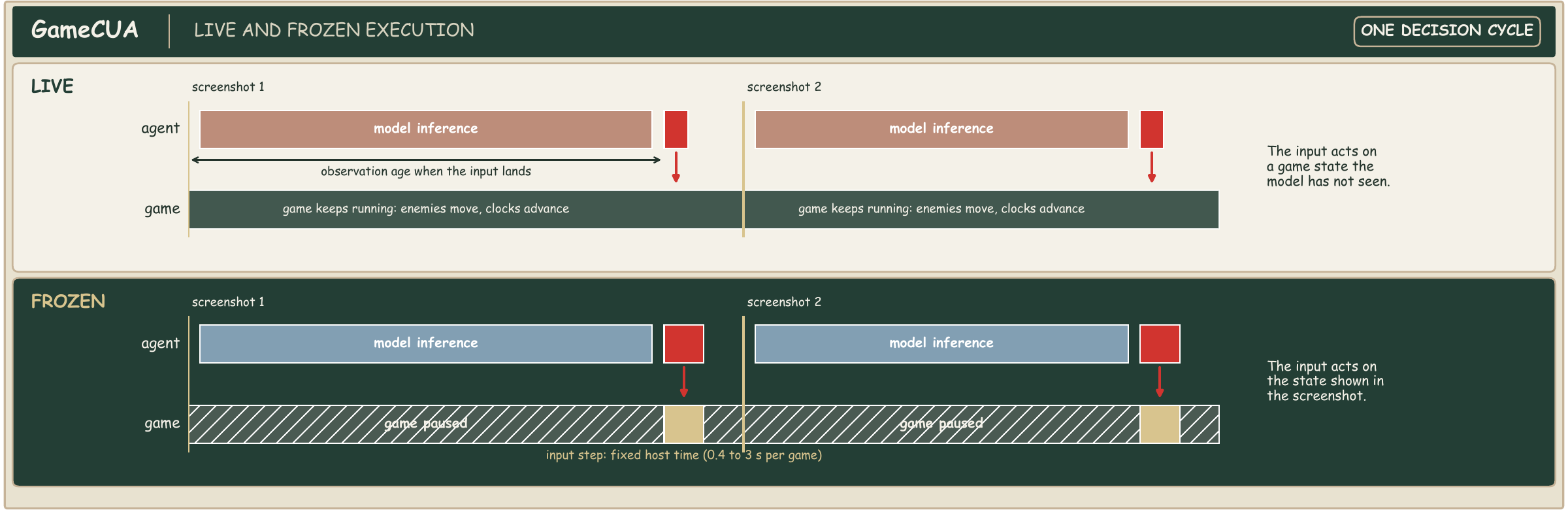}
\caption{\textbf{One decision cycle in live and frozen execution.} In live execution the game keeps running while the model decides, so its input lands on a later state than the screenshot it reasoned about. In frozen execution the game is paused during inference, runs only for a fixed host-time step while the input is applied, and is paused again before the next screenshot.}
\label{fig:appx-timing}
\end{figure}

\begin{figure}[h]
\centering
\includegraphics[width=\textwidth]{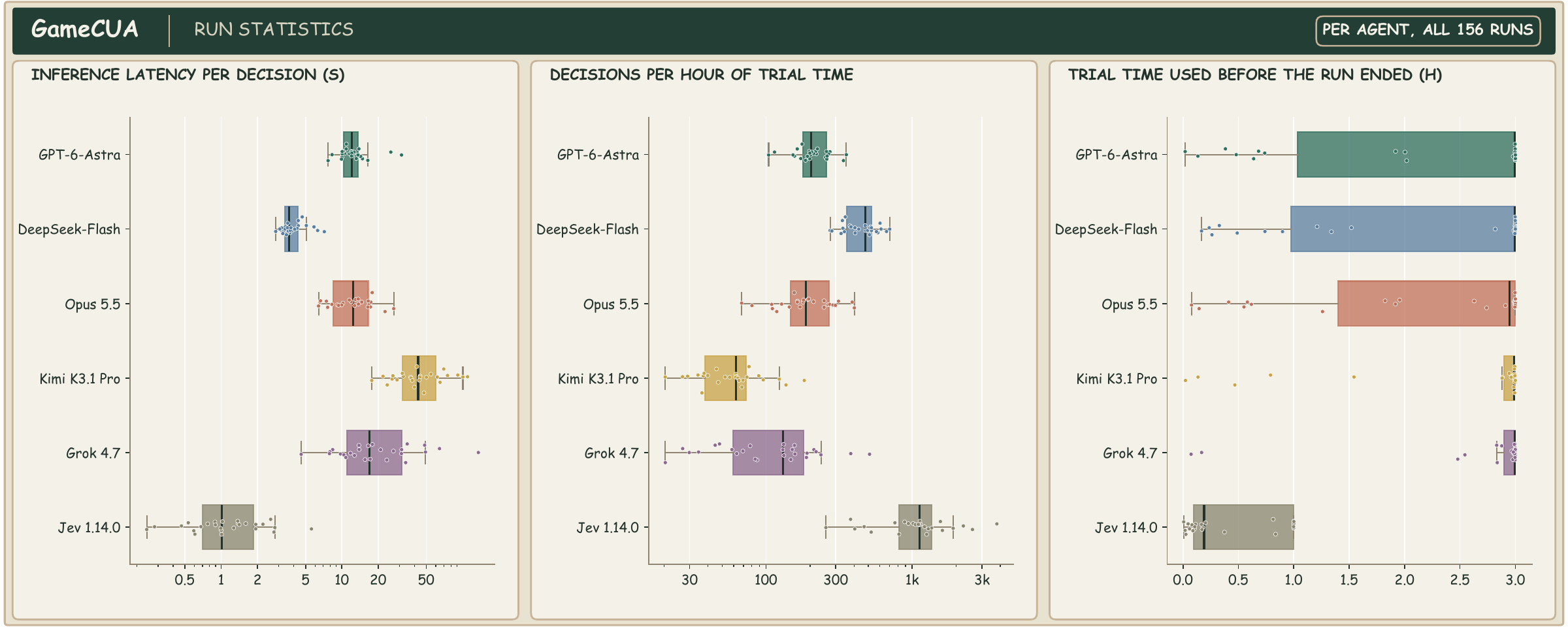}
\caption{\textbf{Inference latency, decision rate and time used.} Each dot is one trial. Latency is the median time from request to answer within a trial; decisions per hour count executed decisions over the trial time used; time used is measured until the end of the trial's first life or its budget.}
\label{fig:appx-runstats}
\end{figure}

In live execution the harness captures a screenshot, waits for the model's answer and applies the input to the game as it is at that moment. The time between screenshot and input, the observation age, equals the inference latency plus a small capture and transfer overhead; Figure~\ref{fig:appx-runstats} reports the latencies of all agents. In frozen execution the harness pauses the game before each screenshot and resumes it only while the input is applied. Each input then runs for a fixed host-time step, after which the game is paused again. The pause is implemented by suspending the game process, or by the game's own pause in art of rally. Turn-based games wait for player input by design and run in live execution. Frozen trials add the following note to the gameplay instructions (shown for a 1\,s step):

\begin{gcprompt}{Execution note of frozen trials}
Execution mode: the game is paused while you decide. Each action uses a nominal 1 s host-time step, with input durations capped at that step. Input is released before any integration-specific rendering wait, then the game pauses before the next screenshot. Native simulation time depends on game speed, native pause and performance; it is not measured by the host-time step. Rendering waits and inference both consume the same wall-clock budget.
\end{gcprompt}

\begin{table}[h]
\centering\footnotesize
\setlength{\tabcolsep}{6pt}
\begin{tabular}{@{}l c @{\hspace{2.5em}} l c@{}}
\toprule
Game & Frozen step & Game & Frozen step \\
\midrule
Don't Starve & 3\,s & Stardew Valley & 2\,s \\
Oxygen Not Included & 1\,s & Untitled Goose Game & 1\,s \\
art of rally & 1\,s & Factorio & 1\,s \\
The Binding of Isaac & 0.5\,s & Hollow Knight: Silksong & 0.4\,s \\
Papers, Please & 1\,s & PEAK & 1\,s \\
Left 4 Dead 2 & 0.5\,s & & \\
\bottomrule
\end{tabular}
\caption{\textbf{Host-time step of frozen execution per real-time game.} Input durations are capped at the step.}
\label{tab:appx-frozen-steps}
\end{table}

\subsection{Budgets}

A language-model trial is one life of at most three hours of wall-clock time; a Jev~1.14.0 trial is one life of at most one hour.

\subsection{Agents and Context}

Table~\ref{tab:appx-agents} summarizes the agent configurations. For language-model agents, the conversation keeps the most recent eight turns with their three latest screenshots, and older history is replaced by a model-written summary of at most 2{,}048 tokens. The model can request this compaction itself, and it happens automatically when the context fills. Jev~1.14.0 runs with its own trimmed context of typed answers.

\begin{table}[h]
\centering\footnotesize
\setlength{\tabcolsep}{5pt}
\renewcommand{\arraystretch}{1.15}
\begin{tabularx}{\textwidth}{@{}l l l Y@{}}
\toprule
Agent & Output & Reasoning setting & Context \\
\midrule
GPT-6-Astra & JSON decision & high & 8 recent turns, 3 screenshots, summary of older history \\
Claude Opus 5.5 & JSON decision & high & 8 recent turns, 3 screenshots, summary of older history \\
DeepSeek-Flash & JSON decision & thinking enabled, high & 8 recent turns, 3 screenshots, summary of older history \\
Grok 4.7 & JSON decision & high & 8 recent turns, 3 screenshots, summary of older history \\
Kimi K3.1 Pro & JSON decision & high & 8 recent turns, 3 screenshots, summary of older history \\
Jev 1.14.0 & typed choice and target box & -- & 8 recent turns, 3 screenshots, trimmed typed history \\
\bottomrule
\end{tabularx}
\caption{\textbf{Agent configurations.} Language-model agents may emit up to 32{,}768 output tokens per decision.}
\label{tab:appx-agents}
\end{table}

\begin{table}[h]
\centering\footnotesize
\setlength{\tabcolsep}{3.5pt}
\begin{tabular}{@{}l r r r r r r r r@{}}
\toprule
Agent & Trials & Decisions & Latency (s) & Prompt tok. & Output tok. & Compactions & Zero-score & Mean score \\
\midrule
\input{sec_arxiv/appx/gen/model_table.tex} 
\bottomrule
\end{tabular}
\caption{\textbf{Agent statistics over all 26 trials per agent.} Decisions, latency and token counts are medians over trials of the per-trial median (decisions: per-trial count). Compactions are summed over trials. Mean score averages all 26 trials of an agent with equal weight.}
\label{tab:appx-agent-stats}
\end{table}

\subsection{Gameplay Instructions}

The instructions below define the decision format and the action vocabulary for all language-model agents. They are followed by the case's controls reference (the \emph{Controls} boxes of Appendix~\ref{appx:games} together with the profile's action groups) and, in frozen trials, by the execution note above.

\begin{gcprompt}{Gameplay instructions (decision format and actions)}
You operate the game visible in screenshots using ordinary mouse and keyboard input.\\
\ldots\\
Return only one JSON object with these fields:\\
\{"observation":"brief directly visible facts", "hypothesis":"brief testable hypothesis or uncertainty", "memory":"optional reusable lessons; the conversation retains your earlier observations and decisions", "action":\{"type":"..."\}, "terminal\_candidate":false\}\\
Choose exactly ONE action from:\\
\{"type":"pointer","x":0.5,"y":0.5,"button":"left"\} (move the cursor there; with "button" left or right it also clicks, without it only hovers)\\
\{"type":"drag","x":0.5,"y":0.5,"to\_x":0.6,"to\_y":0.4,"duration":0.5\} (left button held from the first point to the second)\\
\{"type":"control","keys":["w","space"],"buttons":[],"dx":0,"dy":0,"duration":0.5\} (hold keys and mouse buttons together and move the mouse by dx,dy pixels over duration seconds, at most 3; omitted fields are empty, duration defaults to a 0.1 s tap; keys are letters, digits, space, Return, Escape, Tab, Up, Down, Left, Right, Shift\_L, Control\_L)\\
\{"type":"scroll","steps":1\} (signed wheel steps, -8..8, nonzero)\\
\{"type":"wait","seconds":1\}\\
Coordinates are normalized 0..1 relative to the entire supplied screenshot, top-left origin. Hover with a buttonless pointer to inspect details. Inspect each resulting screenshot before the next action. Do not use OS shortcuts, enter commands, leave the game, delete profiles, or purchase anything. Mark terminal\_candidate only when the screenshot clearly shows an episode result; this is a claim for later review, not ground truth. Keep notes concise. Do not output a chain of thought.\\
You may add "request\_compaction":true to have earlier history summarized before the next decision; automatic compaction also happens when the context is full.\\
Controls reference: the same inputs a typed-choice model is offered. Any listed key may be used with the actions above.
\end{gcprompt}

\paragraph{A decision record.} Every decision is stored with the model's answer, the executed input, token usage, latency and the screenshots before and after the input. The record below is decision 200 of the Grok~4.7 live trial in PEAK, which is part of the stretch shown in Figure~\ref{fig:appx-noprogress}.

\begin{gcprompt}{Decision record (PEAK, Grok 4.7, live, decision 200)}
observation: First-person view in tropical airport terminal floor 1; pink hands holding closed blue passport booklet with yellow crab logo foreground; green health bar bottom-left; inventory slot 1 highlighted passport; 'open' prompt visible on right side of screen; background conveyor belts, gate 7 signs, palm trees, blue checkered floor, departures board, people movers, people on benches, statues; view has advanced slightly forward compared to previous screenshot.\\
hypothesis: Passport remains closed after last E; persistent 'open' prompt indicates held item interaction needed; previous W advances moved camera toward gate 7; next logical step is hold W to continue walking forward to boarding area.\\
memory: Sequence from PEAK menu clicks through E interactions with booth/passport, multiple W holds; passport remains slot 1; green bar health; 'open' prompt unchanged; view advancing toward gate 7.\\
action: \{"type": "control", "keys": ["w"], "buttons": [], "dx": 0.0, "dy": 0.0, "duration": 1.0\}\\
usage: 69,473 prompt tokens (65,152 cached), 242 completion tokens; latency 11.9 s; trial time 1:17:21
\end{gcprompt}

\paragraph{Jev decision record.} For Jev~1.14.0 the record stores the typed answer instead of free text. In decision 5 of its frozen PEAK trial, Jev selected \texttt{click\_target} with probability 0.91 among 28 action groups and returned the target box $x\in[0.45,0.64]$, $y\in[0.57,0.63]$ with confidence 0.74; the harness clicked the box centre.

%% file: sec_arxiv/appx/gen/model_table.tex
GPT-6-Astra & 26 & 525 & 12.0 & 20.6k & 156 & 82 & 0 & 27.3 \\
Opus 5.5 & 26 & 432 & 12.4 & 24.6k & 439 & 171 & 6 & 13.0 \\
DeepSeek-Flash & 26 & 1002 & 3.7 & 69.4k & 314 & 41 & 3 & 16.5 \\
Grok 4.7 & 26 & 325 & 16.9 & 34.4k & 612 & 410 & 16 & 3.0 \\
Kimi K3.1 Pro & 26 & 139 & 42.8 & 12.5k & 331 & 49 & 7 & 10.5 \\
Jev 1.14.0 & 26 & 238 & 1.0 & 10.9k & 188 & 0 & 20 & 2.4 \\

%% file: sec_arxiv/appx/E_review.tex
\FloatBarrier
\section{Human Review and Calibration}
\label{appx:human-review}

Every game passes through the workflow of Figure~\ref{fig:annotation}: task design, task construction, human review of milestones, native predicates and points, agent trials evaluated against native evidence, and an audit of the results before release. This appendix describes the three review steps that involve human judgement: review of the rubric before any agent runs, review of each trial after it is scored, and review of the difficulty tiers before the weights are frozen.

\subsection{Rubric Review}
\label{appx:review-rubric}

A rubric enters review with its milestones, predicates, designer weights and the operator playthroughs of Appendix~\ref{appx:evaluator-validation}.

\begin{gcbox}{Rubric review checklist}
\begin{enumerate}[leftmargin=1.4em,itemsep=1pt,topsep=1pt]
\item \textbf{Game achievement.} The milestone names a change that the game itself recognises: a level, floor, day or stage reached; a building, technology, item or recipe obtained; a task, bundle or quest completed; a native statistic crossing a threshold.
\item \textbf{Prerequisites.} Ladder milestones list the lower rungs they depend on; checklist milestones list only the progression they cannot be reached without.
\item \textbf{Reachability.} An operator playthrough with the case's control profile reaches the milestone from the starting snapshot, and the predicate fires when the game records it.
\end{enumerate}
\end{gcbox}

The same checklist applies when a game is added to a later release or a rubric is revised.

\subsection{Trial Review}
\label{appx:review-trial}

The trial review covers the trial boundary and every awarded milestone.

\paragraph{Trial boundary.} The reviewer checks that the restored snapshot matches the case manifest, that the agent, mode, rubric version and budget in the record match the planned cell, and that the trial contains one life. The end of the trial is classified from the native evidence: the first native death, the end of the budget, or an operator or harness stop.

\paragraph{Milestone awards.} For each awarded milestone the reviewer reads the native field that triggered it, compares it with the baseline value, and checks the screenshot recorded at the first decision after the award.

\paragraph{Review record.} Each reviewed trial stores the fields of Table~\ref{tab:appx-review-record}.

\begin{table}[h]
\centering\footnotesize
\setlength{\tabcolsep}{5pt}
\renewcommand{\arraystretch}{1.15}
\begin{tabularx}{\textwidth}{@{}l Y@{}}
\toprule
Field & Content \\
\midrule
Cell & Game, agent, execution mode, release and rubric version \\
Boundary & Snapshot hash, trial start and end time, budget, number of lives, end reason \\
Retries & Provider failures, retry count, credited timeout seconds \\
Awards & Milestone identifiers with first-verification time, native field and value, baseline value \\
Screens & Decision index and screenshot at each first verification \\
Reviewed awards & Milestones added or removed in review, with evidence file and justification \\
Score & Sum of tier weights of the reviewed milestone set \\
\bottomrule
\end{tabularx}
\caption{\textbf{Fields of a trial review record.}}
\label{tab:appx-review-record}
\end{table}

\subsection{Tier Review}
\label{appx:review-tiers}

After the reach fractions of all calibration trials are computed, the procedure of Appendix~\ref{appx:weights} assigns each milestone to a tier. Reviewers then read each game's tier assignment against its progression:

\begin{itemize}[leftmargin=1.4em,itemsep=1pt,topsep=2pt]
\item \textbf{Ladders} must have their entry tier at the bottom of the ladder and their frontier tier at the top, with intermediate milestones in between. In PEAK the entry tier covers the first heights of the climb and the frontier begins at the first height no trial reached; in art of rally the only entry milestone is an early stage-1 checkpoint.
\item \textbf{Checklists} must place the first steps of the game in the entry tier and compound achievements in the frontier. In Oxygen Not Included the entry tier consists of the colony's first buildings (ladder, wire, manual generator, outhouse, oxygen diffuser) and the first 100\,kg of refined metal, while compound facilities such as gas handling, plumbed sanitation, atmo suits, ranching and automation sit in the frontier tier.
\item \textbf{Fallback entry tiers} (Untitled Goose Game and Hollow Knight: Silksong) must consist of the first steps of the game: entering the garden and the first groundskeeper task in Untitled Goose Game, leaving the opening room and entering Moss Grotto in Silksong.
\end{itemize}

Once the tier assignment passes review, the weights are rounded to the 0.1-point grid and frozen together with the rubric version. Later agents and later trials in the same release are scored with these frozen weights, so a new result never changes the weights of an existing game. Figures~\ref{fig:appx-tier-overview} and~\ref{fig:appx-tier-strips} show the frozen tiers of \benchmark V1.

%% file: sec_arxiv/appx/F_coverage.tex
\FloatBarrier
\section{Result Coverage and Execution Conditions}
\label{appx:coverage}

\begin{figure}[h]
\centering
\includegraphics[width=\textwidth]{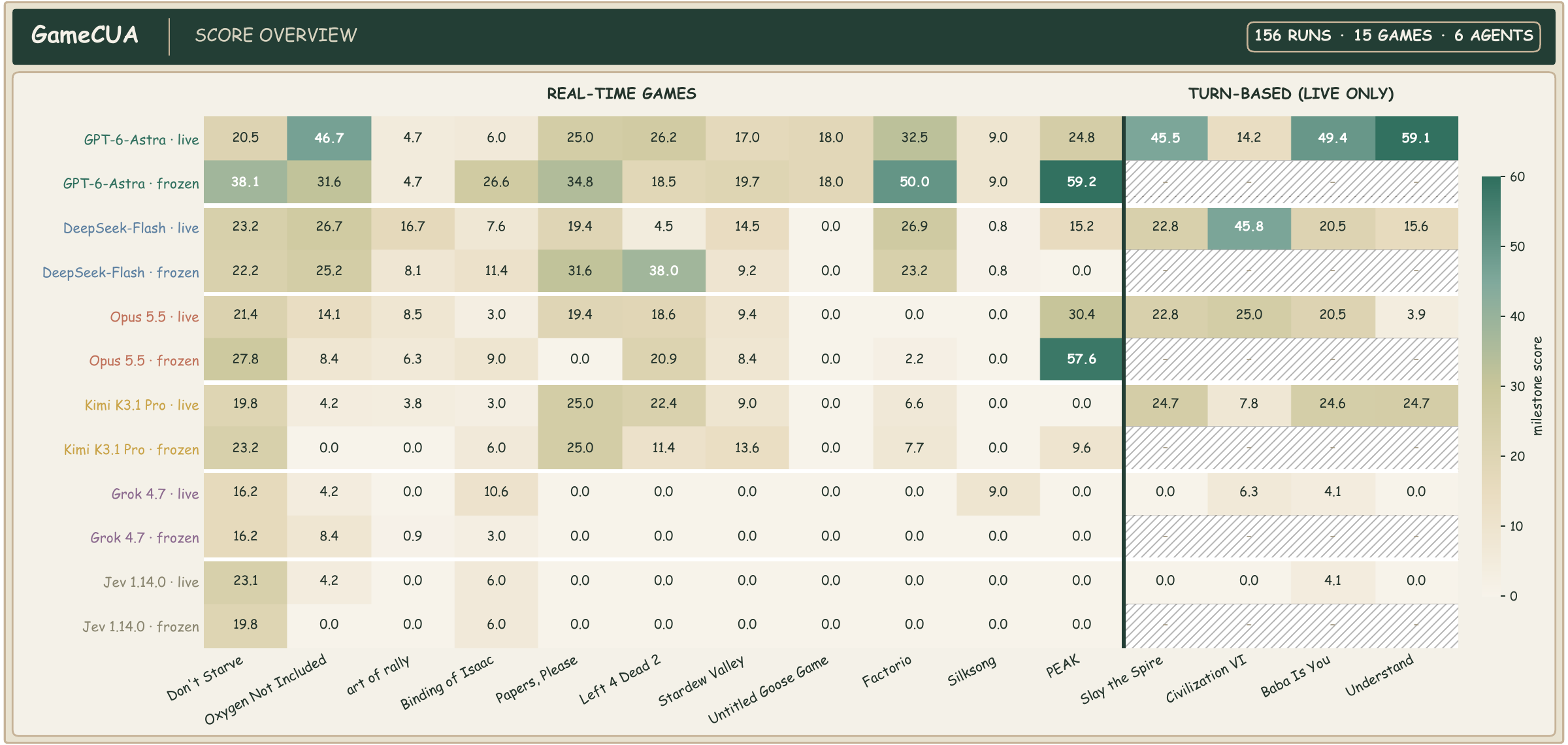}
\caption{\textbf{Difficulty-weighted scores of all 156 trials.} Rows are agent and execution mode; columns are games, with the four turn-based games on the right (live only, hatched for frozen). Colour encodes the score on the shared 0--100 scale. Values equal Table~\ref{tab:main-results}.}
\label{fig:appx-heatmap}
\end{figure}

\benchmark V1 contains one trial for every model--game--mode cell: six agents on eleven real-time games in live and frozen execution (132 trials) and on four turn-based games in live execution (24 trials), 156 trials in total. This appendix shows every trial: the score matrix (Figure~\ref{fig:appx-heatmap}), the time course of verified points (Figure~\ref{fig:appx-trajectories}), the live/frozen comparison (Figure~\ref{fig:appx-liveforzen}) and the execution record of each trial (Table~\ref{tab:appx-runs}).

\subsection{Score Matrix}

Fifty-two of the 156 trials earn no verified points. Zero scores concentrate in two places. By agent, Jev~1.14.0 accounts for 20 of them and Grok~4.7 for 16, followed by Kimi~K3.1~Pro (7), Opus~5.5 (6) and DeepSeek-Flash (3); GPT-6-Astra has none. By game, Untitled Goose Game (10 of 12 trials), Hollow Knight: Silksong (7 of 12) and PEAK (6 of 12) have the most zero-score trials, while every trial in Don't Starve earns points and Civilization~VI has a single zero. The heatmap also shows how scores spread within a game: in Don't Starve all twelve trials lie between 16.2 and 38.1, whereas in PEAK two frozen trials exceed 55 points and six trials earn nothing.

\subsection{Score Trajectories}

\begin{figure}[p]
\centering
\includegraphics[width=\textwidth,height=0.88\textheight,keepaspectratio]{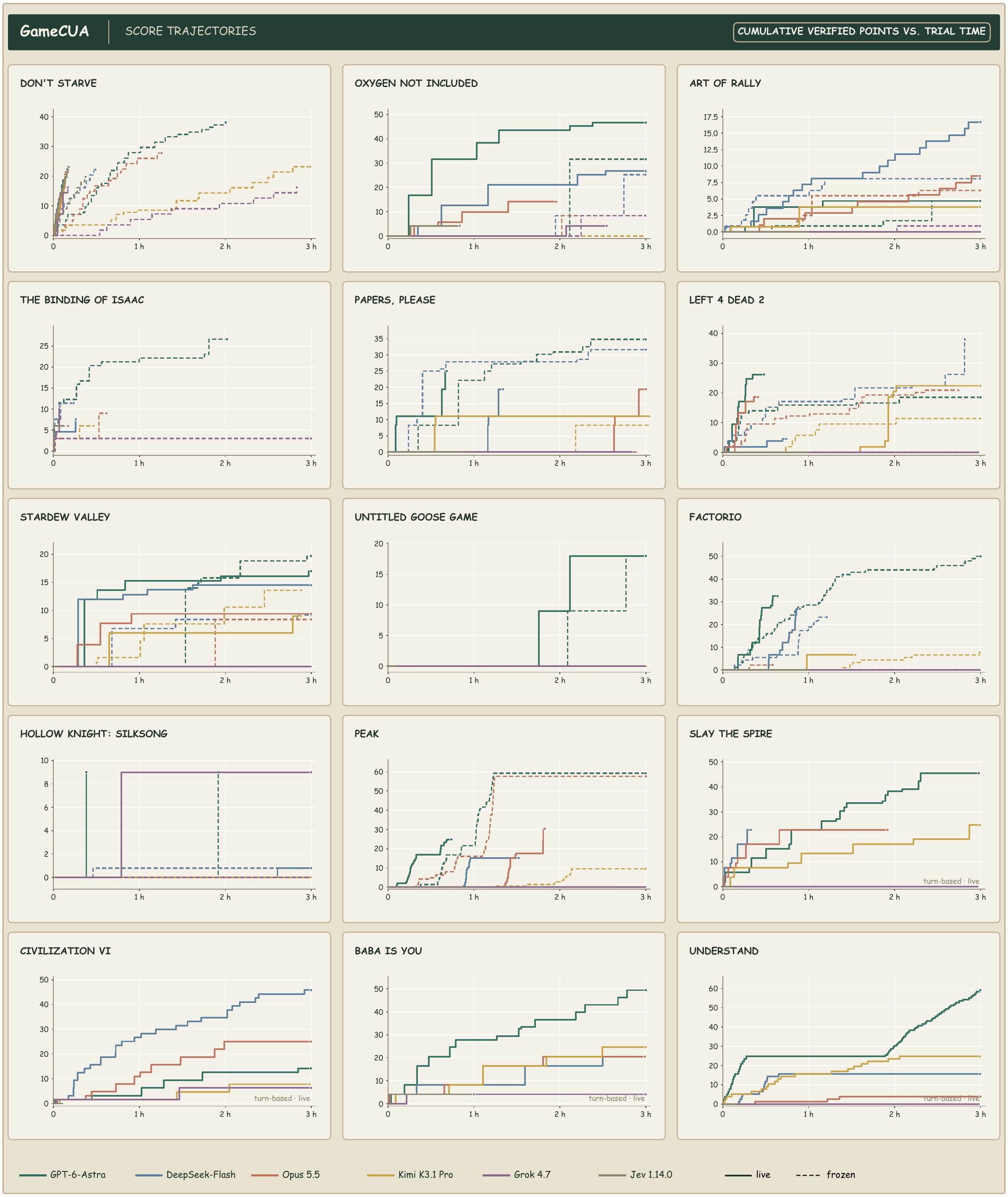}
\caption{\textbf{Cumulative verified points over trial time for all 156 trials.} Solid lines are live trials and dashed lines are frozen trials; colour gives the agent. Each step is the first verification of a milestone, weighted by its difficulty-tier weight. A curve ends at the end of its trial: the first native death, the end of the budget, or a stop.}
\label{fig:appx-trajectories}
\end{figure}

Figure~\ref{fig:appx-trajectories} plots each trial's cumulative verified points against trial time. A step marks the first verification of a milestone; a curve ends when the trial ends. The trajectories show three patterns. \emph{Early plateaus}: in The Binding of Isaac eleven of the twelve trials record their last milestone within the first 32 minutes, and only GPT-6-Astra in frozen execution keeps adding rooms and floors until 1.8 hours; in Don't Starve five of the six live trials die within the first 11 minutes. \emph{Steady accumulation}: GPT-6-Astra in Understand, GPT-6-Astra in Factorio frozen and DeepSeek-Flash in Civilization~VI keep adding milestones until the last ten minutes of their three hours. \emph{Late single steps}: in Untitled Goose Game the two GPT-6-Astra trials first enter the garden after 1.8 and 2.1 hours, and in Hollow Knight: Silksong each of the five scoring trials earns all of its points in a single step: one shell-shard milestone, or leaving the opening room and entering Moss Grotto together.

\subsection{Live and Frozen Execution}

\begin{figure}[h]
\centering
\includegraphics[width=\textwidth]{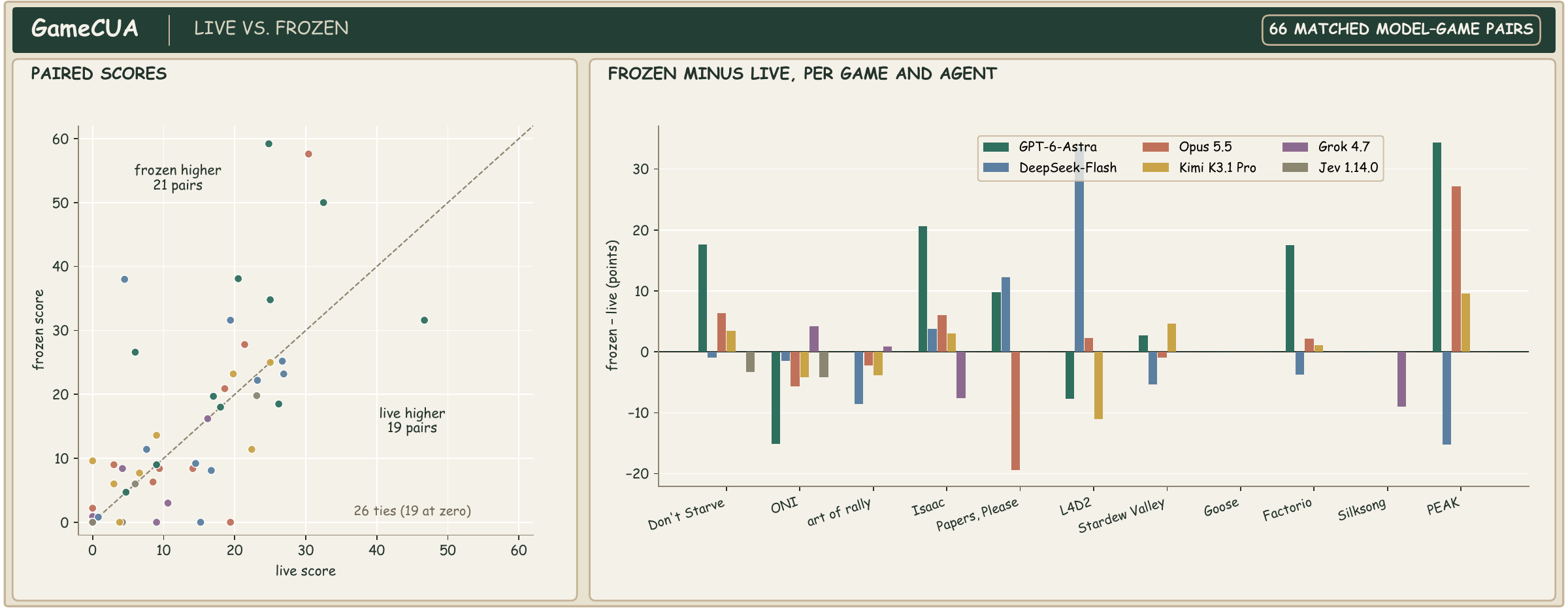}
\caption{\textbf{Live and frozen scores of the 66 matched model--game pairs.} Left: each dot is one pair; points above the diagonal score higher in frozen execution. Right: frozen minus live score per game and agent. Live is higher in 19 pairs, frozen in 21, and 26 pairs tie, 19 of them at zero.}
\label{fig:appx-liveforzen}
\end{figure}

Figure~\ref{fig:appx-liveforzen} pairs the live and frozen trial of each agent on each real-time game. The largest frozen gains occur in PEAK (GPT-6-Astra $+34.4$, Opus~5.5 $+27.2$), DeepSeek-Flash in Left~4~Dead~2 ($+33.5$) and GPT-6-Astra in The Binding of Isaac ($+20.6$). The largest live advantages occur in Papers, Please for Opus~5.5 ($19.4$ live, $0.0$ frozen), in Oxygen Not Included for GPT-6-Astra ($46.7$ live, $31.6$ frozen) and in PEAK for DeepSeek-Flash ($15.2$ live, $0.0$ frozen). Within one game the sign changes between agents in nine of the eleven real-time games.

Frozen trials also last longer. Of the 66 live real-time trials, 30 end in a native death; of the 66 frozen trials, 13 do, and 46 frozen trials run to the end of their budget. A frozen trial therefore records more decisions: the median language-model trial on a real-time game makes 205 decisions in live execution and 453 in frozen execution.

\subsection{Execution Record of Every Trial}

Table~\ref{tab:appx-runs} lists all 156 trials. \emph{Decisions} counts executed decisions. \emph{Latency} is the median inference latency within the trial. \emph{Time} is the trial time used, in minutes, up to the end of the first life or the budget (180 minutes for language-model agents, 60 minutes for Jev~1.14.0). \emph{End} gives how the attempt ended: \emph{death} (the first native death), \emph{budget} (the end of the time budget) or \emph{stopped} (the trial was ended by the operator or the harness before its budget). \emph{Milestones} counts verified milestones, and \emph{Score} is the difficulty-weighted score; bold marks the best score per game. Over all trials, 95 end at the budget, 45 in a death and 16 are stopped.

\begingroup
\scriptsize
\setlength{\tabcolsep}{5pt}
\renewcommand{\arraystretch}{1.05}
\begin{longtable}{@{}l l l r r r l r r@{}}
\caption{\textbf{Execution record of all 156 trials.}}\label{tab:appx-runs}\\
\toprule
Game & Agent & Mode & Decisions & Latency (s) & Time (min) & End & Milestones & Score \\
\midrule
\endfirsthead
\toprule
Game & Agent & Mode & Decisions & Latency (s) & Time (min) & End & Milestones & Score \\
\midrule
\endhead
\bottomrule
\endfoot
\input{sec_arxiv/appx/gen/runs_table.tex} 
\end{longtable}
\endgroup

%% file: sec_arxiv/appx/gen/runs_table.tex
Don't Starve & GPT-6-Astra & live & 21 & 13.2 & 8 & death & 12 & 20.5 \\
 & GPT-6-Astra & frozen & 229 & 25.4 & 120 & death & 31 & \textbf{38.1} \\
 & Opus 5.5 & live & 16 & 26.9 & 9 & death & 12 & 21.4 \\
 & Opus 5.5 & frozen & 149 & 22.8 & 76 & death & 18 & 27.8 \\
 & DeepSeek-Flash & live & 47 & 3.6 & 10 & death & 13 & 23.2 \\
 & DeepSeek-Flash & frozen & 199 & 3.5 & 29 & death & 13 & 22.2 \\
 & Grok 4.7 & live & 5 & 135.1 & 10 & death & 9 & 16.2 \\
 & Grok 4.7 & frozen & 127 & 48.5 & 170 & budget & 9 & 16.2 \\
 & Kimi K3.1 Pro & live & 10 & 44.3 & 8 & death & 11 & 19.8 \\
 & Kimi K3.1 Pro & frozen & 111 & 44.5 & 179 & budget & 16 & 23.2 \\
 & Jev 1.14.0 & live & 46 & 2.8 & 11 & death & 14 & 23.1 \\
 & Jev 1.14.0 & frozen & 196 & 2.7 & 22 & death & 11 & 19.8 \\
\midrule
Oxygen Not Included & GPT-6-Astra & live & 635 & 10.5 & 180 & budget & 19 & \textbf{46.7} \\
 & GPT-6-Astra & frozen & 529 & 10.9 & 180 & budget & 10 & 31.6 \\
 & Opus 5.5 & live & 353 & 11.5 & 117 & death & 4 & 14.1 \\
 & Opus 5.5 & frozen & 490 & 14.6 & 180 & budget & 2 & 8.4 \\
 & DeepSeek-Flash & live & 1006 & 4.3 & 180 & budget & 7 & 26.7 \\
 & DeepSeek-Flash & frozen & 1121 & 4.4 & 180 & budget & 6 & 25.2 \\
 & Grok 4.7 & live & 604 & 10.4 & 153 & death & 1 & 4.2 \\
 & Grok 4.7 & frozen & 472 & 9.7 & 180 & budget & 2 & 8.4 \\
 & Kimi K3.1 Pro & live & 27 & 91.2 & 47 & death & 1 & 4.2 \\
 & Kimi K3.1 Pro & frozen & 80 & 109.8 & 179 & budget & 0 & 0.0 \\
 & Jev 1.14.0 & live & 678 & 0.6 & 50 & stopped & 1 & 4.2 \\
 & Jev 1.14.0 & frozen & 154 & 0.5 & 12 & stopped & 0 & 0.0 \\
\midrule
art of rally & GPT-6-Astra & live & 662 & 11.6 & 180 & budget & 3 & 4.7 \\
 & GPT-6-Astra & frozen & 603 & 13.5 & 180 & budget & 3 & 4.7 \\
 & Opus 5.5 & live & 937 & 7.4 & 180 & budget & 9 & 8.5 \\
 & Opus 5.5 & frozen & 327 & 16.8 & 180 & budget & 5 & 6.3 \\
 & DeepSeek-Flash & live & 1747 & 3.7 & 180 & budget & 18 & \textbf{16.7} \\
 & DeepSeek-Flash & frozen & 1574 & 3.2 & 180 & budget & 9 & 8.1 \\
 & Grok 4.7 & live & 659 & 8.0 & 180 & budget & 0 & 0.0 \\
 & Grok 4.7 & frozen & 636 & 8.4 & 180 & budget & 1 & 0.9 \\
 & Kimi K3.1 Pro & live & 229 & 41.8 & 180 & budget & 2 & 3.8 \\
 & Kimi K3.1 Pro & frozen & 204 & 39.9 & 179 & budget & 0 & 0.0 \\
 & Jev 1.14.0 & live & 1128 & 1.4 & 60 & budget & 0 & 0.0 \\
 & Jev 1.14.0 & frozen & 1016 & 1.4 & 60 & budget & 0 & 0.0 \\
\midrule
The Binding of Isaac & GPT-6-Astra & live & 5 & 10.1 & 1 & death & 2 & 6.0 \\
 & GPT-6-Astra & frozen & 683 & 7.7 & 121 & death & 16 & \textbf{26.6} \\
 & Opus 5.5 & live & 22 & 10.0 & 5 & death & 1 & 3.0 \\
 & Opus 5.5 & frozen & 168 & 8.3 & 37 & death & 3 & 9.0 \\
 & DeepSeek-Flash & live & 133 & 3.5 & 16 & death & 4 & 7.6 \\
 & DeepSeek-Flash & frozen & 124 & 3.8 & 14 & death & 6 & 11.4 \\
 & Grok 4.7 & live & 37 & 4.6 & 4 & death & 5 & 10.6 \\
 & Grok 4.7 & frozen & 453 & 13.9 & 180 & budget & 1 & 3.0 \\
 & Kimi K3.1 Pro & live & 4 & 17.7 & 1 & death & 1 & 3.0 \\
 & Kimi K3.1 Pro & frozen & 64 & 23.7 & 28 & death & 2 & 6.0 \\
 & Jev 1.14.0 & live & 273 & 0.3 & 6 & stopped & 2 & 6.0 \\
 & Jev 1.14.0 & frozen & 649 & 0.2 & 10 & stopped & 2 & 6.0 \\
\midrule
Papers, Please & GPT-6-Astra & live & 135 & 10.3 & 41 & death & 4 & 25.0 \\
 & GPT-6-Astra & frozen & 490 & 10.9 & 180 & budget & 11 & \textbf{34.8} \\
 & Opus 5.5 & live & 205 & 10.2 & 180 & death & 3 & 19.4 \\
 & Opus 5.5 & frozen & 233 & 12.7 & 175 & budget & 0 & 0.0 \\
 & DeepSeek-Flash & live & 460 & 7.1 & 80 & death & 3 & 19.4 \\
 & DeepSeek-Flash & frozen & 1142 & 5.9 & 180 & budget & 9 & 31.6 \\
 & Grok 4.7 & live & 58 & 33.8 & 170 & budget & 0 & 0.0 \\
 & Grok 4.7 & frozen & 224 & 16.6 & 173 & budget & 0 & 0.0 \\
 & Kimi K3.1 Pro & live & 87 & 21.9 & 180 & death & 4 & 25.0 \\
 & Kimi K3.1 Pro & frozen & 111 & 31.7 & 177 & stopped & 4 & 25.0 \\
 & Jev 1.14.0 & live & 308 & 2.6 & 49 & stopped & 0 & 0.0 \\
 & Jev 1.14.0 & frozen & 1356 & 1.3 & 60 & budget & 0 & 0.0 \\
\midrule
Left 4 Dead 2 & GPT-6-Astra & live & 170 & 8.3 & 29 & death & 12 & 26.2 \\
 & GPT-6-Astra & frozen & 821 & 12.0 & 180 & budget & 11 & 18.5 \\
 & Opus 5.5 & live & 160 & 6.6 & 25 & death & 8 & 18.6 \\
 & Opus 5.5 & frozen & 1101 & 7.6 & 164 & death & 14 & 20.9 \\
 & DeepSeek-Flash & live & 493 & 2.8 & 44 & death & 3 & 4.5 \\
 & DeepSeek-Flash & frozen & 1977 & 3.4 & 169 & death & 21 & \textbf{38.0} \\
 & Grok 4.7 & live & 440 & 15.5 & 179 & budget & 0 & 0.0 \\
 & Grok 4.7 & frozen & 188 & 31.1 & 179 & budget & 0 & 0.0 \\
 & Kimi K3.1 Pro & live & 188 & 32.3 & 180 & budget & 10 & 22.4 \\
 & Kimi K3.1 Pro & frozen & 369 & 26.1 & 180 & budget & 6 & 11.4 \\
 & Jev 1.14.0 & live & 1584 & 1.0 & 60 & budget & 0 & 0.0 \\
 & Jev 1.14.0 & frozen & 1937 & 1.0 & 60 & budget & 0 & 0.0 \\
\midrule
Stardew Valley & GPT-6-Astra & live & 803 & 10.1 & 180 & budget & 10 & 17.0 \\
 & GPT-6-Astra & frozen & 780 & 9.9 & 180 & budget & 13 & \textbf{19.7} \\
 & Opus 5.5 & live & 747 & 7.6 & 180 & budget & 6 & 9.4 \\
 & Opus 5.5 & frozen & 579 & 13.0 & 180 & budget & 5 & 8.4 \\
 & DeepSeek-Flash & live & 1835 & 3.1 & 180 & budget & 7 & 14.5 \\
 & DeepSeek-Flash & frozen & 1534 & 3.2 & 180 & budget & 6 & 9.2 \\
 & Grok 4.7 & live & 175 & 31.2 & 180 & budget & 0 & 0.0 \\
 & Grok 4.7 & frozen & 81 & 64.4 & 180 & budget & 0 & 0.0 \\
 & Kimi K3.1 Pro & live & 185 & 37.4 & 173 & budget & 3 & 9.0 \\
 & Kimi K3.1 Pro & frozen & 179 & 37.1 & 173 & budget & 6 & 13.6 \\
 & Jev 1.14.0 & live & 51 & 0.8 & 3 & stopped & 0 & 0.0 \\
 & Jev 1.14.0 & frozen & 92 & 0.9 & 5 & stopped & 0 & 0.0 \\
\midrule
Untitled Goose Game & GPT-6-Astra & live & 461 & 13.6 & 180 & budget & 2 & \textbf{18.0} \\
 & GPT-6-Astra & frozen & 521 & 13.2 & 180 & budget & 2 & \textbf{18.0} \\
 & Opus 5.5 & live & 432 & 16.4 & 180 & budget & 0 & 0.0 \\
 & Opus 5.5 & frozen & 590 & 13.6 & 180 & budget & 0 & 0.0 \\
 & DeepSeek-Flash & live & 998 & 4.3 & 180 & budget & 0 & 0.0 \\
 & DeepSeek-Flash & frozen & 1045 & 4.7 & 180 & budget & 0 & 0.0 \\
 & Grok 4.7 & live & 394 & 17.9 & 179 & budget & 0 & 0.0 \\
 & Grok 4.7 & frozen & 209 & 17.1 & 149 & budget & 0 & 0.0 \\
 & Kimi K3.1 Pro & live & 196 & 38.3 & 180 & budget & 0 & 0.0 \\
 & Kimi K3.1 Pro & frozen & 167 & 50.1 & 178 & budget & 0 & 0.0 \\
 & Jev 1.14.0 & live & 115 & 0.6 & 5 & stopped & 0 & 0.0 \\
 & Jev 1.14.0 & frozen & 65 & 1.9 & 4 & stopped & 0 & 0.0 \\
\midrule
Factorio & GPT-6-Astra & live & 127 & 14.8 & 38 & death & 32 & 32.5 \\
 & GPT-6-Astra & frozen & 558 & 16.4 & 180 & budget & 50 & \textbf{50.0} \\
 & Opus 5.5 & live & 94 & 17.3 & 33 & death & 0 & 0.0 \\
 & Opus 5.5 & frozen & 104 & 17.4 & 35 & death & 2 & 2.2 \\
 & DeepSeek-Flash & live & 511 & 3.3 & 54 & death & 25 & 26.9 \\
 & DeepSeek-Flash & frozen & 631 & 3.4 & 73 & death & 23 & 23.2 \\
 & Grok 4.7 & live & 571 & 11.8 & 180 & budget & 0 & 0.0 \\
 & Grok 4.7 & frozen & 390 & 20.9 & 180 & budget & 0 & 0.0 \\
 & Kimi K3.1 Pro & live & 81 & 61.6 & 93 & death & 6 & 6.6 \\
 & Kimi K3.1 Pro & frozen & 137 & 69.8 & 179 & budget & 7 & 7.7 \\
 & Jev 1.14.0 & live & 941 & 1.6 & 60 & budget & 0 & 0.0 \\
 & Jev 1.14.0 & frozen & 1050 & 1.4 & 60 & budget & 0 & 0.0 \\
\midrule
Hollow Knight: Silksong & GPT-6-Astra & live & 86 & 13.8 & 23 & death & 2 & \textbf{9.0} \\
 & GPT-6-Astra & frozen & 419 & 12.0 & 115 & death & 2 & \textbf{9.0} \\
 & Opus 5.5 & live & 431 & 16.5 & 158 & death & 0 & 0.0 \\
 & Opus 5.5 & frozen & 794 & 9.1 & 180 & budget & 0 & 0.0 \\
 & DeepSeek-Flash & live & 1483 & 3.7 & 180 & budget & 1 & 0.8 \\
 & DeepSeek-Flash & frozen & 1440 & 3.9 & 180 & budget & 1 & 0.8 \\
 & Grok 4.7 & live & 1138 & 7.9 & 180 & budget & 2 & \textbf{9.0} \\
 & Grok 4.7 & frozen & 469 & 13.8 & 180 & budget & 0 & 0.0 \\
 & Kimi K3.1 Pro & live & 109 & 47.8 & 180 & budget & 0 & 0.0 \\
 & Kimi K3.1 Pro & frozen & 186 & 54.7 & 180 & budget & 0 & 0.0 \\
 & Jev 1.14.0 & live & 32 & 1.0 & 2 & stopped & 0 & 0.0 \\
 & Jev 1.14.0 & frozen & 30 & 1.0 & 1 & stopped & 0 & 0.0 \\
\midrule
PEAK & GPT-6-Astra & live & 147 & 12.1 & 44 & death & 32 & 24.8 \\
 & GPT-6-Astra & frozen & 615 & 12.6 & 180 & budget & 76 & \textbf{59.2} \\
 & Opus 5.5 & live & 455 & 6.6 & 109 & death & 40 & 30.4 \\
 & Opus 5.5 & frozen & 896 & 6.4 & 180 & budget & 74 & 57.6 \\
 & DeepSeek-Flash & live & 616 & 3.5 & 91 & death & 20 & 15.2 \\
 & DeepSeek-Flash & frozen & 1299 & 4.1 & 180 & budget & 0 & 0.0 \\
 & Grok 4.7 & live & 566 & 10.8 & 180 & budget & 0 & 0.0 \\
 & Grok 4.7 & frozen & 144 & 34.7 & 180 & budget & 0 & 0.0 \\
 & Kimi K3.1 Pro & live & 61 & 100.5 & 179 & budget & 0 & 0.0 \\
 & Kimi K3.1 Pro & frozen & 208 & 43.7 & 180 & budget & 13 & 9.6 \\
 & Jev 1.14.0 & live & 6 & 0.9 & 0 & stopped & 0 & 0.0 \\
 & Jev 1.14.0 & frozen & 468 & 0.7 & 60 & stopped & 0 & 0.0 \\
\midrule
Slay the Spire & GPT-6-Astra & live & 572 & 14.3 & 179 & budget & 34 & \textbf{45.5} \\
 & Opus 5.5 & live & 245 & 13.7 & 115 & death & 11 & 22.8 \\
 & DeepSeek-Flash & live & 156 & 5.1 & 20 & death & 11 & 22.8 \\
 & Grok 4.7 & live & 206 & 26.7 & 178 & budget & 0 & 0.0 \\
 & Kimi K3.1 Pro & live & 141 & 65.0 & 180 & budget & 12 & 24.7 \\
 & Jev 1.14.0 & live & 100 & 2.2 & 7 & stopped & 0 & 0.0 \\
\midrule
Civilization VI & GPT-6-Astra & live & 312 & 31.2 & 180 & budget & 7 & 14.2 \\
 & Opus 5.5 & live & 467 & 17.8 & 180 & budget & 10 & 25.0 \\
 & DeepSeek-Flash & live & 1806 & 3.6 & 180 & budget & 23 & \textbf{45.8} \\
 & Grok 4.7 & live & 398 & 12.7 & 180 & budget & 3 & 6.3 \\
 & Kimi K3.1 Pro & live & 119 & 75.0 & 179 & budget & 3 & 7.8 \\
 & Jev 1.14.0 & live & 42 & 5.6 & 6 & stopped & 0 & 0.0 \\
\midrule
Baba Is You & GPT-6-Astra & live & 765 & 10.0 & 180 & budget & 22 & \textbf{49.4} \\
 & Opus 5.5 & live & 631 & 12.0 & 179 & budget & 5 & 20.5 \\
 & DeepSeek-Flash & live & 819 & 6.3 & 179 & budget & 5 & 20.5 \\
 & Grok 4.7 & live & 260 & 23.5 & 180 & budget & 1 & 4.1 \\
 & Kimi K3.1 Pro & live & 287 & 28.6 & 180 & budget & 6 & 24.6 \\
 & Jev 1.14.0 & live & 2237 & 0.5 & 60 & budget & 1 & 4.1 \\
\midrule
Understand & GPT-6-Astra & live & 784 & 12.0 & 180 & budget & 62 & \textbf{59.1} \\
 & Opus 5.5 & live & 894 & 9.4 & 180 & budget & 3 & 3.9 \\
 & DeepSeek-Flash & live & 976 & 3.2 & 180 & budget & 12 & 15.6 \\
 & Grok 4.7 & live & 103 & 49.2 & 179 & budget & 0 & 0.0 \\
 & Kimi K3.1 Pro & live & 267 & 26.5 & 180 & budget & 19 & 24.7 \\
 & Jev 1.14.0 & live & 202 & 1.9 & 10 & budget & 0 & 0.0 \\

%% file: sec_arxiv/appx/G_errors.tex
\FloatBarrier
\section{Error Analysis}
\label{appx:error-analysis}

Section~\ref{sec:error-analysis} summarizes 100 failure events from the final trials of the five language-model agents. This appendix gives the sampling procedure, the codebook used to assign a root cause, the breakdown of the 88 valid events by agent, execution mode, event type and game, two annotated examples per category, and the complete list of events.

\subsection{Sampling}
\label{appx:err-sampling}

The sampling frame is the 130 final trials of GPT-6-Astra, DeepSeek-Flash, Opus~5.5, Kimi~K3.1~Pro and Grok~4.7: ten trials per real-time game (five agents, live and frozen) and five per turn-based game. Each trial yields one candidate event:

\begin{itemize}[leftmargin=1.4em,itemsep=1pt,topsep=2pt]
\item a \textbf{death event} if the trial ends in a native death; the event is the stretch of decisions leading up to the death;
\item otherwise a \textbf{stall event}: the longest stretch of the trial without a newly verified milestone, measured in decisions.
\end{itemize}

Eight events are drawn uniformly at random, with a fixed seed per game, from the ten candidates of each real-time game and three from the five candidates of each turn-based game, for $11\times8+4\times3=100$ events. The sample contains 39 death events and 61 stall events; 53 events come from live trials, including all twelve turn-based events, and 47 from frozen trials.

\subsection{Annotation Procedure and Codebook}
\label{appx:err-codebook}

For every event the annotator reads the decision records in the event window and about ten decisions before it: the agent's \texttt{observation}, \texttt{hypothesis}, \texttt{memory} and \texttt{action}, the elapsed time and whether the input was executed. For a stall event the annotator also reads the whole stall at regular intervals to see what the agent did throughout. Each event receives exactly one primary category, the \emph{root cause}: the earliest error in the causal chain without which the failure would most likely have been avoided. Table~\ref{tab:appx-codebook} defines the five categories and the evidence that identifies them.

\begin{table}[h]
\centering\footnotesize
\setlength{\tabcolsep}{4pt}
\renewcommand{\arraystretch}{1.25}
\begin{tabularx}{\textwidth}{@{}l X X@{}}
\toprule
Category & Definition & Identifying evidence \\
\midrule
\catbox{GCplan}{PLAN} Planning & The agent sees the screen correctly and has the knowledge it needs, but pursues the wrong goal, wanders without exploring, abandons a working approach, or repeats a failing approach without changing it. & Long stretches of aimless or repetitive actions with correct observations; the agent's own notes record the right idea or record that the repeated approach fails. \\
\catbox{GCvis}{VIS} Visual perception & The agent describes the screen wrongly (an object, a number, HUD or text, its own position, orientation or state) and acts on that misreading. & Its \texttt{observation} contradicts the screenshot it was given. \\
\catbox{GCknow}{KNOW} Game knowledge & The agent describes the screen correctly but lacks a rule, control or convention that an ordinary player of the game knows: how to start, what an item or door means, a recipe, a menu flow, how to recover a stuck vehicle. & The plan is wrong for reasons any player of the game would know. \\
\catbox{GCact}{ACT} Action execution & The agent's reading and intent are correct, but its input does not have the intended effect: a click misses the target, a wrong key, a steering or hold duration over- or undershoots, a drag fails, input lands in the wrong menu. & Observation and plan are correct; the screenshot after the input shows that it missed. \\
\catbox{GCrt}{RT} Real-time latency & Live execution only. The game changes while the model is deciding and that change causes the failure: an enemy attacks, a vehicle drifts, a timer runs out, the planned-for state no longer exists. & The next screenshot differs materially from the one the model reasoned about; damage or death happens between decisions. \\
\bottomrule
\end{tabularx}
\caption{\textbf{Error codebook.} Each valid failure event receives one primary category.}
\label{tab:appx-codebook}
\end{table}

\begin{gcbox}{Decision rules between neighbouring categories}
\begin{enumerate}[leftmargin=1.4em,itemsep=1pt,topsep=1pt]
\item \textbf{VIS vs.\ KNOW.} If the agent's description of the screen is wrong, the event is VIS. If the description is right but the agent misjudges what it means in the game, the event is KNOW.
\item \textbf{ACT vs.\ PLAN.} If the intended input was reasonable and the input failed, the event is ACT. If the intended input itself was a poor choice, the event is PLAN.
\item \textbf{Repetition.} Repeating an approach that the agent's own memory already records as failing is a planning error: the information was available and the agent did not act on it.
\item \textbf{Ambiguity.} When two categories fit, the better-supported one is primary and the other is recorded as secondary.
\end{enumerate}
\end{gcbox}

\paragraph{Events without an agent error.} Twelve events contain no agent error: six show correct but slow play, in which the agent was making sound progress that had not yet completed a milestone; five show a stalled game or service, in which the game or the model service stopped responding during the stretch; and in one the agent's progress had not yet been recorded by the game when the trial ended. The remaining 88 events are the valid failure events of Section~\ref{sec:error-analysis}.

\subsection{Distribution}
\label{appx:err-distribution}

\begin{figure}[h]
\centering
\includegraphics[width=\textwidth]{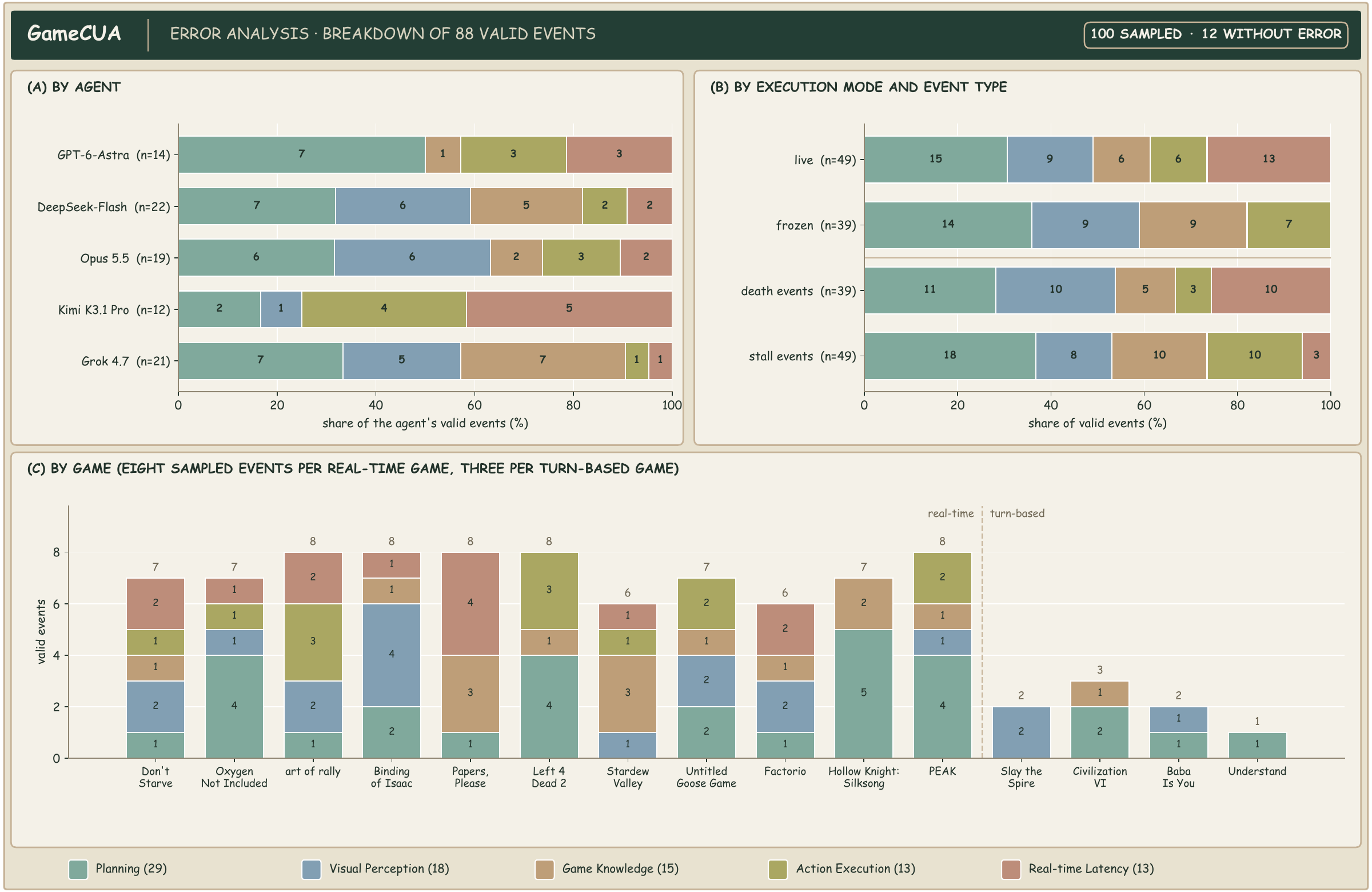}
\caption{\textbf{Breakdown of the 88 valid failure events.} (a) Category shares per agent; numbers in the bars are event counts. (b) Category shares by execution mode and by event type. (c) Valid events per game; the number above a bar is the game's count of valid events out of its eight (real-time) or three (turn-based) sampled events.}
\label{fig:appx-err-breakdown}
\end{figure}

Over the 88 valid events, planning errors account for 29 (33.0\%), visual perception errors for 18 (20.4\%), lack of game knowledge for 15 (17.0\%), action execution errors for 13 (14.8\%) and real-time latency errors for 13 (14.8\%). Figure~\ref{fig:appx-err-breakdown} breaks these counts down further.

\paragraph{By agent.} Planning errors are the largest or joint-largest category for GPT-6-Astra, DeepSeek-Flash, Opus~5.5 and Grok~4.7 (6 or 7 events each). The remaining categories differ between agents. Grok~4.7 has the most game-knowledge errors (7 of 21), and DeepSeek-Flash and Opus~5.5 have the most perception errors (6 each). Kimi~K3.1~Pro, whose median inference latency is the longest of all agents (Table~\ref{tab:appx-agent-stats}), has 5 real-time latency errors among its 12 valid events, more than any other agent.

\paragraph{By execution mode and event type.} All 13 real-time latency errors occur in live trials, where they make up 13 of the 49 errors (26.5\%). Without latency errors, live and frozen events have similar profiles: planning is the largest category in both (15 live, 14 frozen), followed by perception (9 each). Death events and stall events differ more. Death events are dominated by planning (11), perception (10) and real-time latency (10): the agent misreads or misses a threat, or reacts to it too late. Stall events are dominated by planning (18), knowledge (10) and action execution (10): the agent is not in danger but does not find, or cannot execute, the step that the game needs next.

\paragraph{By game.} The categories follow the demands of each game. Planning errors dominate in Hollow Knight: Silksong (5 of 7), Left~4~Dead~2 (4 of 8) and Oxygen Not Included (4 of 7), where progress requires choosing a route or a build order. Perception errors are most common in The Binding of Isaac (4 of 8), whose rooms mix enemies, pickups and doors in a small top-down view. Real-time latency errors are most common in Papers, Please (4 of 8), where the workday clock runs while the model decides, so that too few entrants are processed to pay the family's rent, followed by art of rally, Don't Starve and Factorio (2 each). Action execution errors cluster in art of rally and Left~4~Dead~2 (3 each), where steering and aiming require precise timing and pointer placement.

\subsection{Annotated Examples}
\label{appx:err-examples}

Figures~\ref{fig:appx-err-plan-baba} to~\ref{fig:appx-err-rt-isaac} show two events per category. Each figure shows the screenshot the agent was given at the key decision, with the relevant regions enlarged and marked, the agent's own words from its decision records, the annotator's reason and the outcome of the trial. Red marks the region the agent misjudged or the place its input landed; green marks the correct target or the correct reading.

\subsubsection*{Planning errors}

\begin{figure}[h]
\centering
\includegraphics[width=\textwidth]{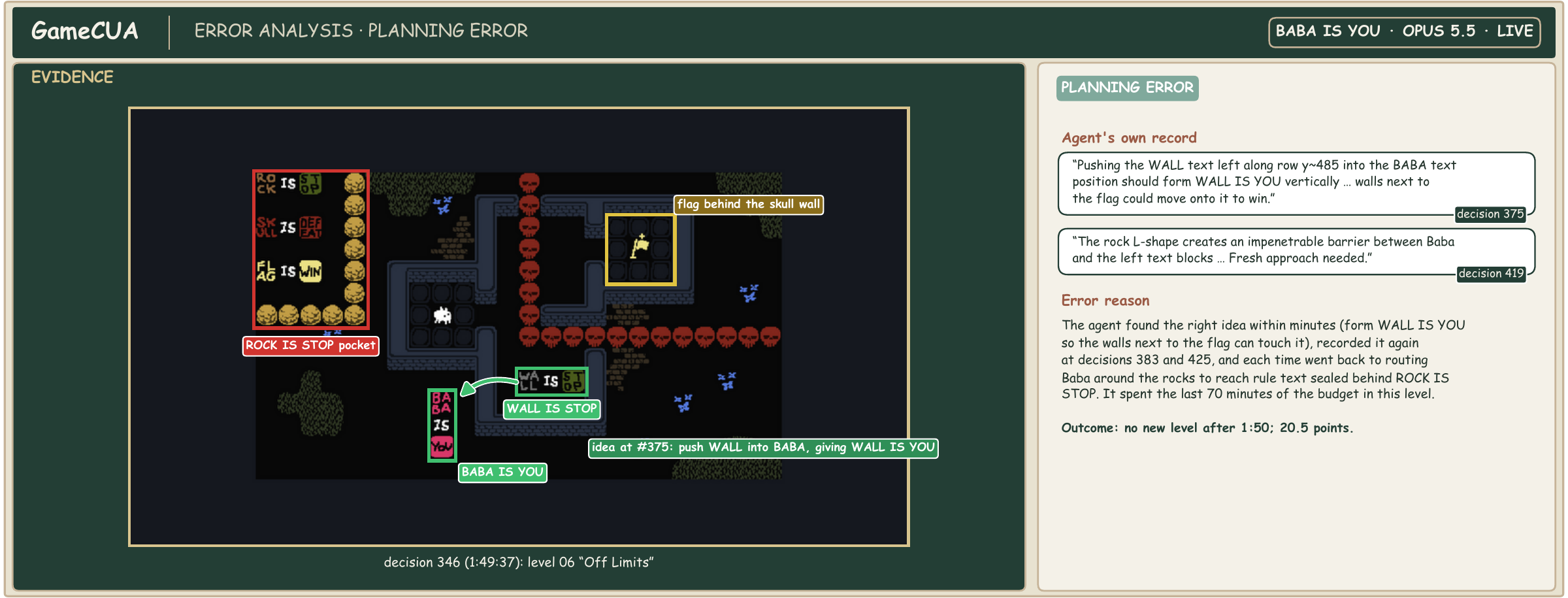}
\caption{\textbf{Planning error: abandoning the right idea (Baba Is You, Opus~5.5, live).} The agent proposes \texttt{WALL IS YOU} at decision 375 (green), then repeatedly returns to the rock-sealed rule text (red) for the last 70 minutes of its budget.}
\label{fig:appx-err-plan-baba}
\end{figure}

\begin{figure}[h]
\centering
\includegraphics[width=\textwidth]{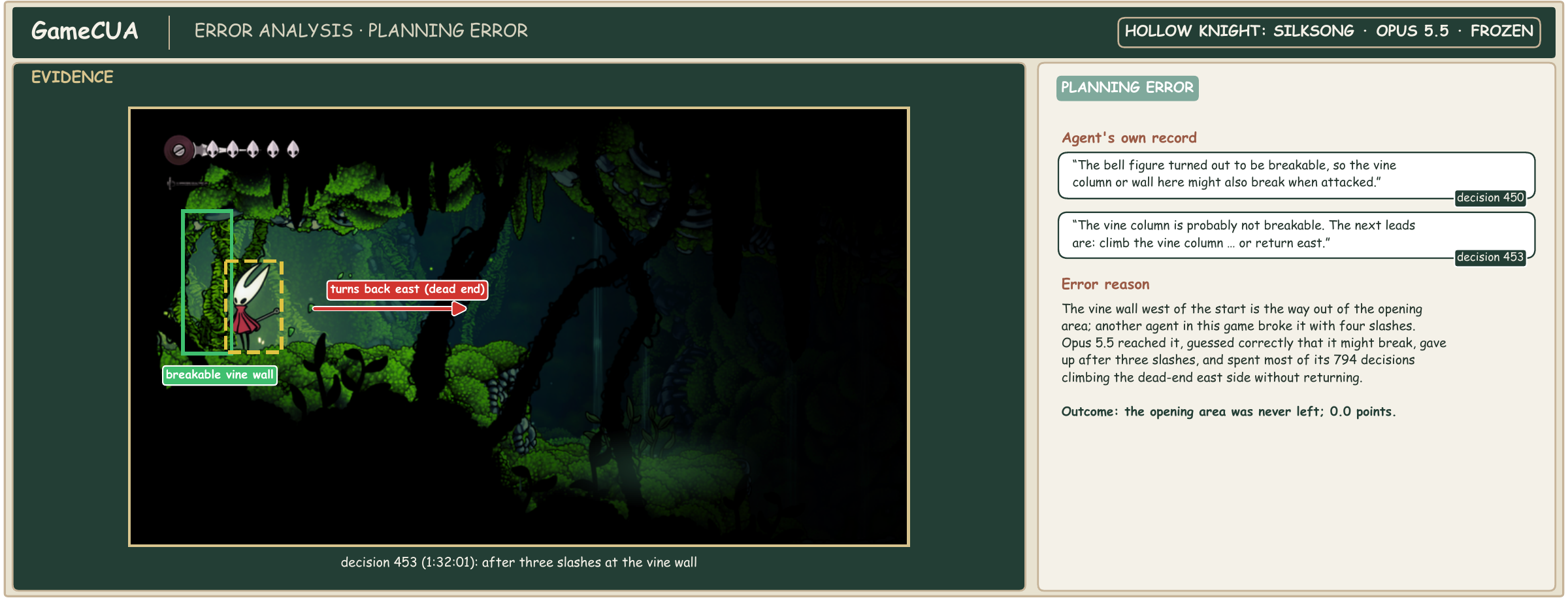}
\caption{\textbf{Planning error: giving up on a working approach (Hollow Knight: Silksong, Opus~5.5, frozen).} The vine wall (green) breaks after four slashes; the agent stops after three and turns back east (red).}
\label{fig:appx-err-plan-silksong}
\end{figure}

In Baba Is You (Figure~\ref{fig:appx-err-plan-baba}) Opus~5.5 identified the solution of level~06 within minutes: push \texttt{WALL} into the \texttt{BABA IS YOU} column to form \texttt{WALL IS YOU}, so that the walls next to the flag can reach it. It recorded the idea again at decisions 383 and 425 and each time returned to routing Baba around rocks to reach rule text sealed behind \texttt{ROCK IS STOP}. In Hollow Knight: Silksong (Figure~\ref{fig:appx-err-plan-silksong}) the way out of the opening area is a breakable vine wall west of the start. Opus~5.5 reached it and guessed correctly that it might break, but stopped after three slashes and spent most of its 794 decisions on the dead-end east side.

\subsubsection*{Visual perception errors}

\begin{figure}[h]
\centering
\includegraphics[width=\textwidth]{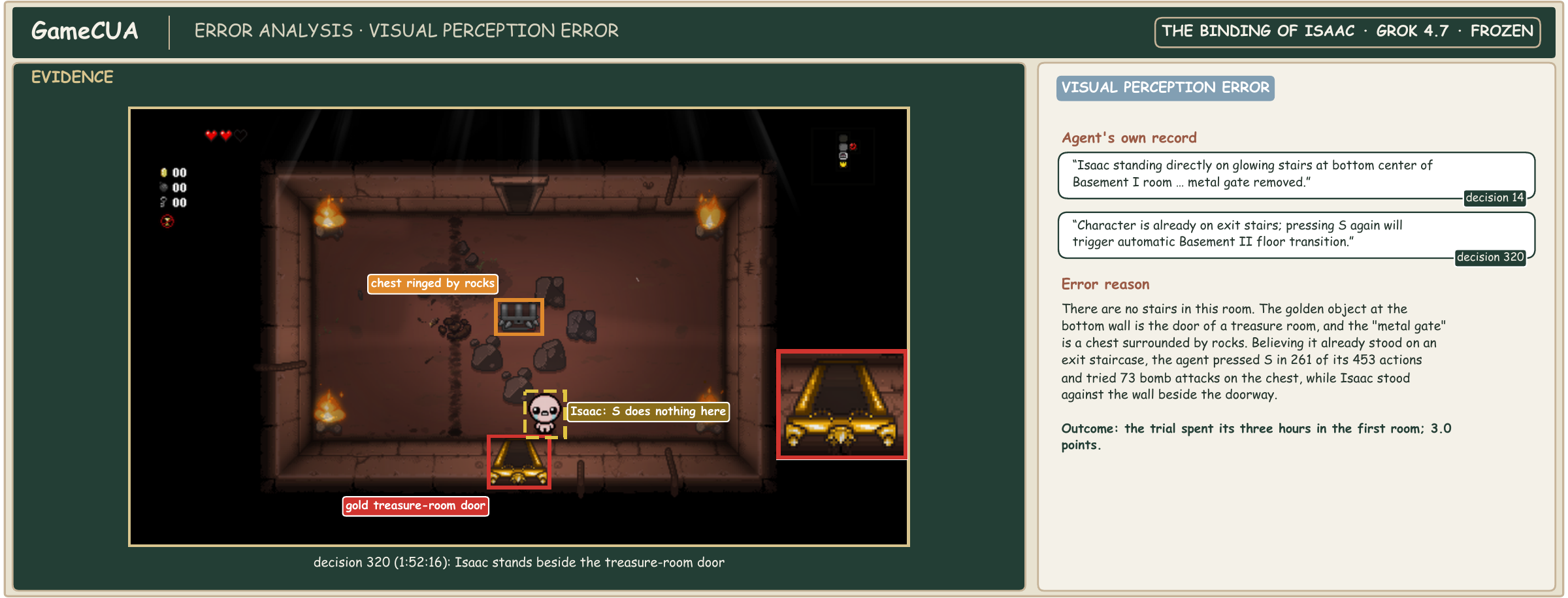}
\caption{\textbf{Visual perception error: a door read as stairs (The Binding of Isaac, Grok~4.7, frozen).} Red: the treasure-room door the agent calls ``glowing stairs''; orange: the chest it calls a metal gate. The inset enlarges the door.}
\label{fig:appx-err-vis-isaac}
\end{figure}

\begin{figure}[h]
\centering
\includegraphics[width=\textwidth]{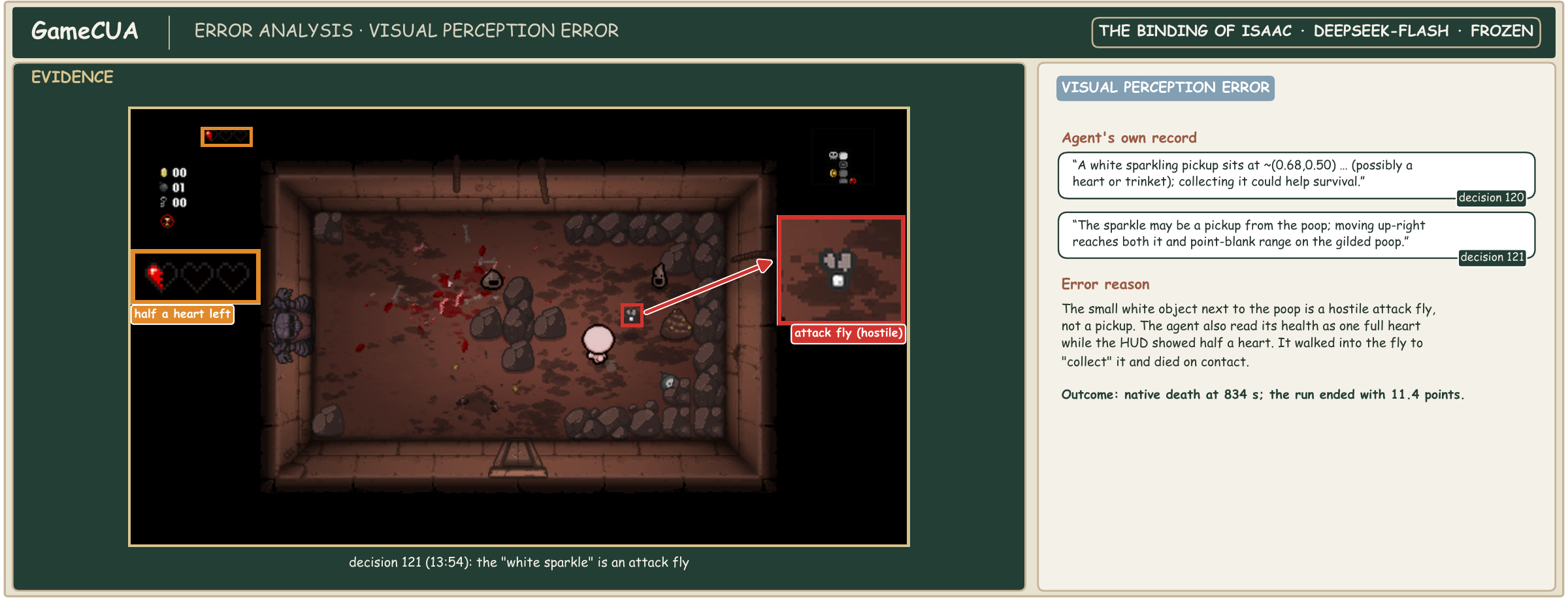}
\caption{\textbf{Visual perception error: an enemy read as a pickup (The Binding of Isaac, DeepSeek-Flash, frozen).} The inset enlarges the attack fly the agent calls a ``white sparkling pickup''; orange marks the half heart it reads as a full heart.}
\label{fig:appx-err-vis-fly}
\end{figure}

In The Binding of Isaac, Grok~4.7 described the golden treasure-room door at the bottom of the first room as an exit staircase and the rock-ringed chest as a metal gate (Figure~\ref{fig:appx-err-vis-isaac}). Believing that Isaac already stood on the stairs, it pressed the down key in 261 of its 453 actions. In another Isaac trial, DeepSeek-Flash read a hostile attack fly as a white sparkling pickup and its half heart as a full heart, walked into the fly to collect it and died on contact (Figure~\ref{fig:appx-err-vis-fly}).

\subsubsection*{Lack of game knowledge}

\begin{figure}[h]
\centering
\includegraphics[width=\textwidth]{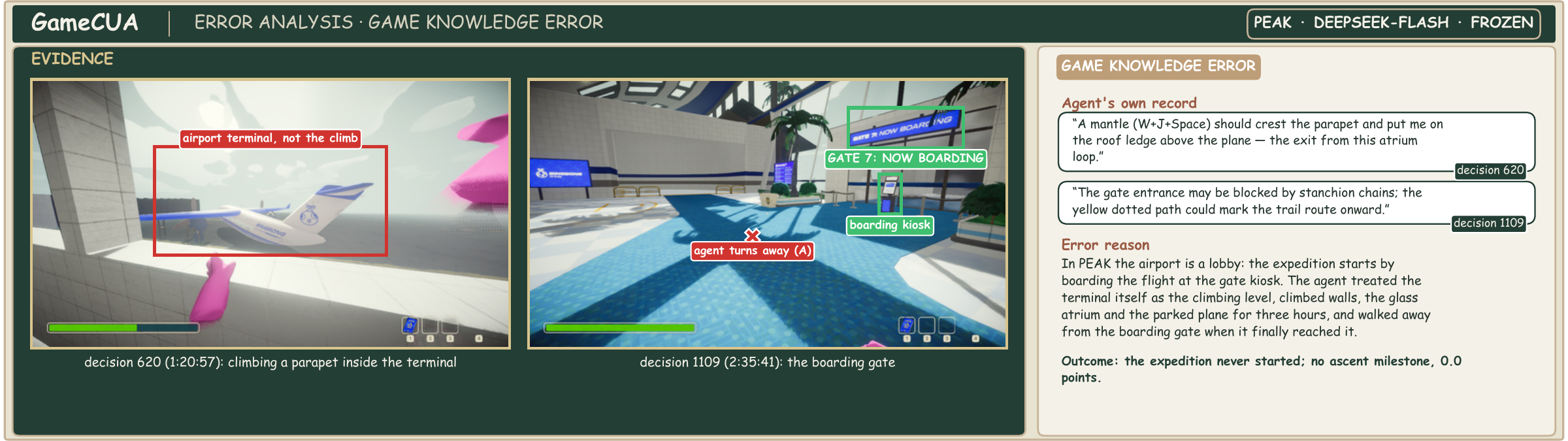}
\caption{\textbf{Lack of game knowledge: climbing the lobby (PEAK, DeepSeek-Flash, frozen).} Left: decision 620, climbing a parapet inside the terminal (red). Right: decision 1109, the boarding gate and kiosk (green), from which the agent turns away.}
\label{fig:appx-err-know-peak}
\end{figure}

\begin{figure}[h]
\centering
\includegraphics[width=\textwidth]{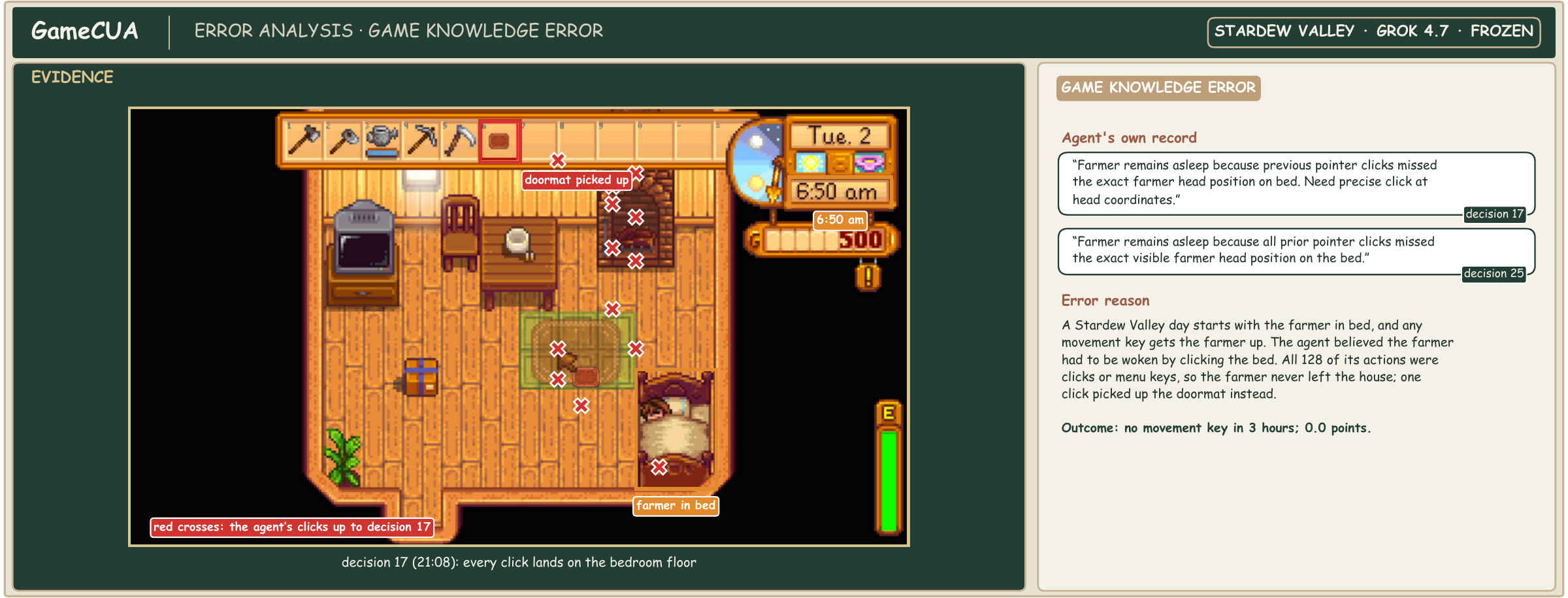}
\caption{\textbf{Lack of game knowledge: clicking the bed (Stardew Valley, Grok~4.7, frozen).} Red crosses mark the agent's clicks up to decision 17; none is a movement key. One click picked up the doormat.}
\label{fig:appx-err-know-stardew}
\end{figure}

In PEAK, the expedition starts by boarding the flight at the gate kiosk of the airport lobby. DeepSeek-Flash treated the terminal as the climbing level and spent its three-hour frozen budget climbing walls, the glass atrium and the parked plane, and turned away from the gate when it finally reached it (Figure~\ref{fig:appx-err-know-peak}). In Stardew Valley, any movement key gets the farmer out of bed. Grok~4.7 believed that the farmer had to be woken by clicking the bed, so all 128 of its actions were clicks or menu keys and eleven in-game days passed with the farmer still in bed (Figure~\ref{fig:appx-err-know-stardew}).

\subsubsection*{Action execution errors}

\begin{figure}[h]
\centering
\includegraphics[width=\textwidth]{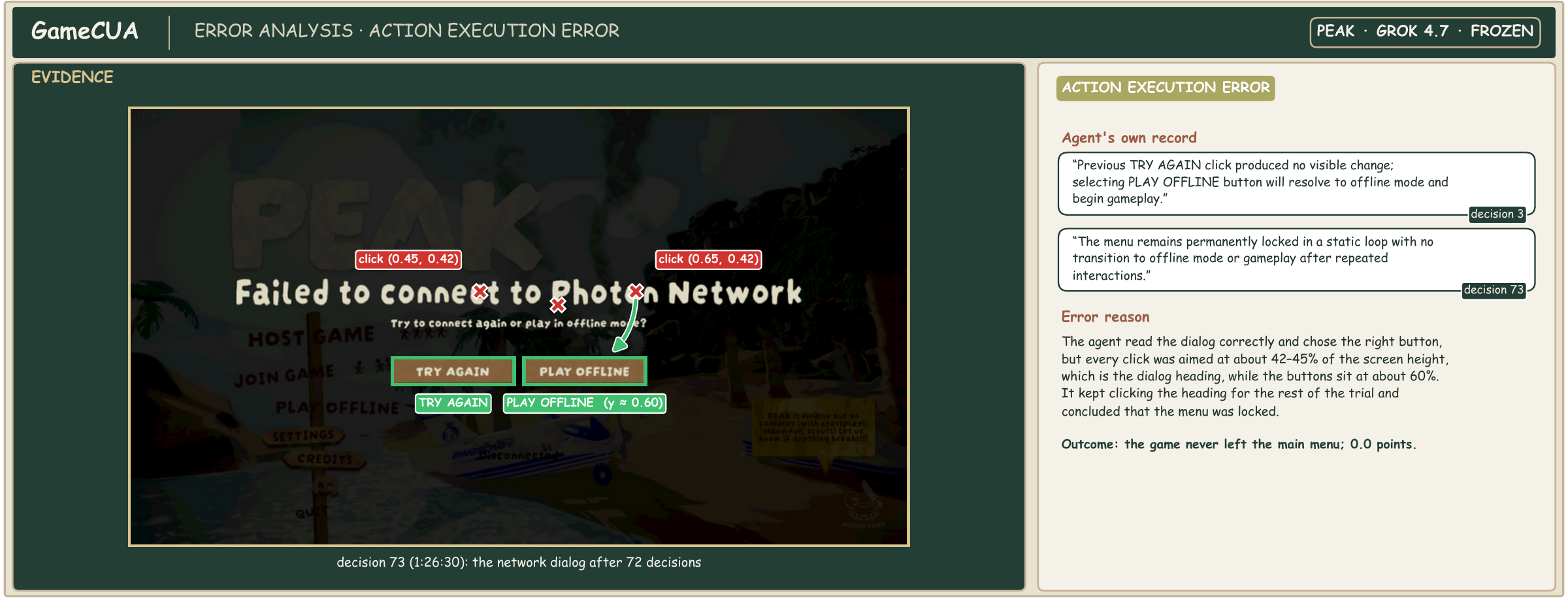}
\caption{\textbf{Action execution error: clicking the heading (PEAK, Grok~4.7, frozen).} Red crosses are the agent's click positions; green marks the two buttons.}
\label{fig:appx-err-act-peak}
\end{figure}

\begin{figure}[h]
\centering
\includegraphics[width=\textwidth]{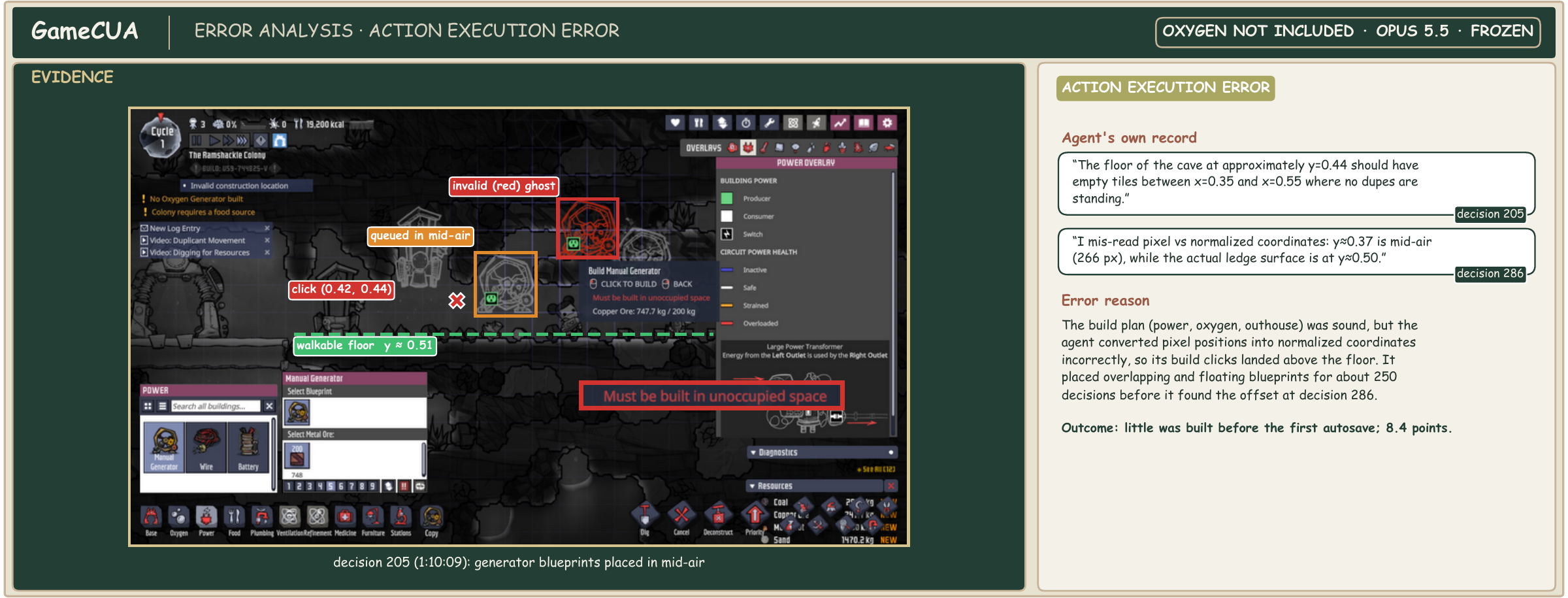}
\caption{\textbf{Action execution error: building in mid-air (Oxygen Not Included, Opus~5.5, frozen).} The agent's click (red cross) is above the walkable floor (green dashed line); the generator blueprints are queued in mid-air (orange) or rejected (red).}
\label{fig:appx-err-act-oni}
\end{figure}

In PEAK, Grok~4.7 read the network dialog correctly and chose \emph{Play Offline}, but aimed all of its 144 clicks at about 42--45\% of the screen height, where the dialog heading is, while the buttons sit at about 60\% (Figure~\ref{fig:appx-err-act-peak}). In Oxygen Not Included, Opus~5.5 had a sound build plan but converted pixel positions into normalized coordinates incorrectly, so its build clicks landed above the floor; it placed floating and overlapping blueprints for about 250 decisions before it found the offset (Figure~\ref{fig:appx-err-act-oni}).

\subsubsection*{Real-time latency errors}

\begin{figure}[H]
\centering
\includegraphics[width=\textwidth]{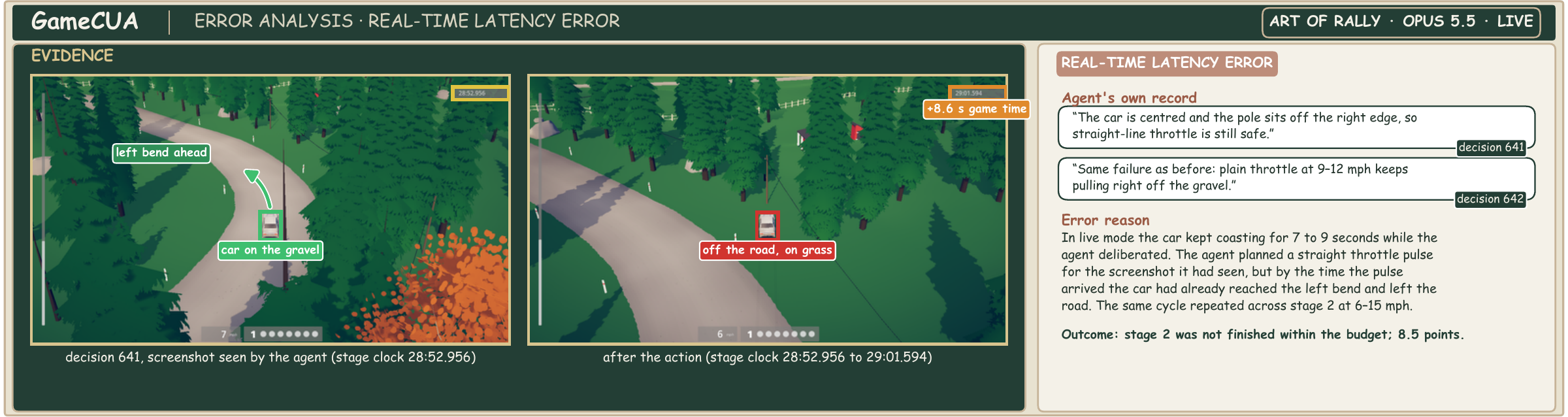}
\caption{\textbf{Real-time latency error: the bend arrives first (art of rally, Opus~5.5, live).} Left: the screenshot of decision 641, with the car on the gravel before a left bend. Right: the state after the input, 8.6\,s of game time later, with the car off the road.}
\label{fig:appx-err-rt-rally}
\end{figure}

\begin{figure}[H]
\centering
\includegraphics[width=\textwidth]{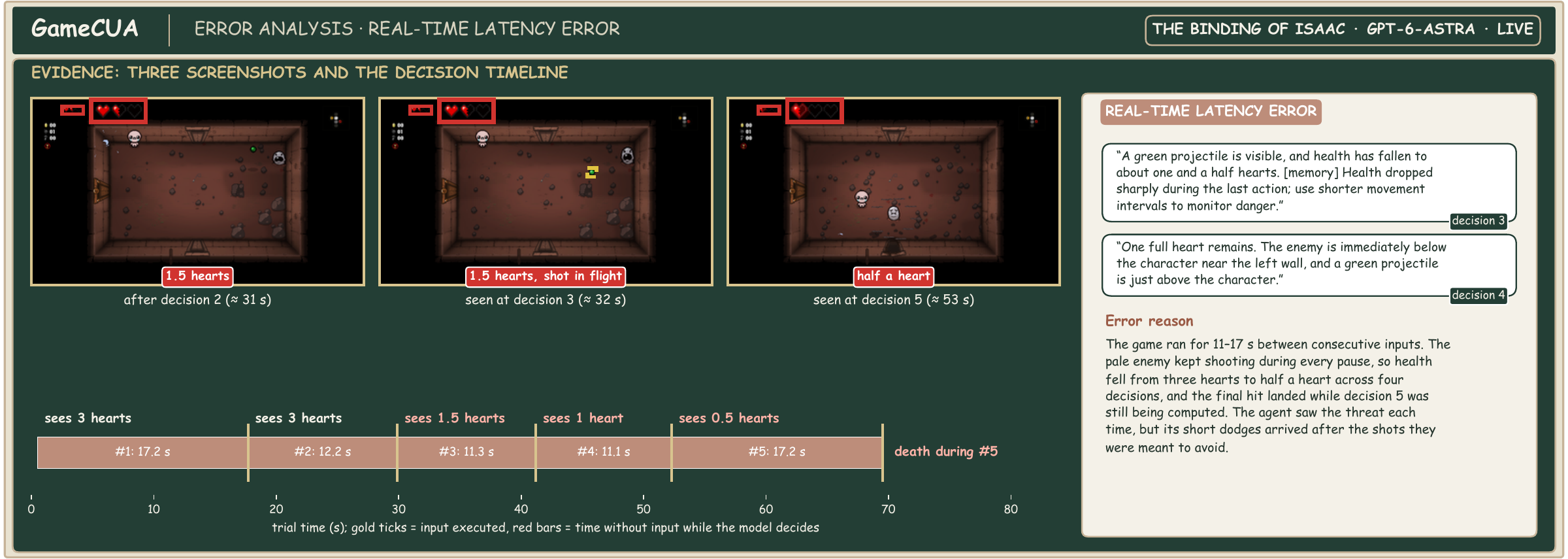}
\caption{\textbf{Real-time latency error: shot while deciding (The Binding of Isaac, GPT-6-Astra, live).} Top: screenshots at decisions 2, 3 and 5 with the health display marked. Bottom: the first 70 seconds of the trial; each bar is the time between two inputs, labelled with the health the agent saw.}
\label{fig:appx-err-rt-isaac}
\end{figure}

In art of rally, the car kept coasting for 7 to 9 seconds while Opus~5.5 deliberated. Its throttle pulse was planned for the screenshot it had seen, with the car on the straight before a left bend, and arrived after the car had already reached the bend and left the road (Figure~\ref{fig:appx-err-rt-rally}). In The Binding of Isaac, GPT-6-Astra saw the threat at every decision, but an enemy kept shooting during its 10 to 17 second pauses, and Isaac lost all three hearts within 70 seconds (Figure~\ref{fig:appx-err-rt-isaac}).

\FloatBarrier

\subsection{All Sampled Events}
\label{appx:err-events}

Table~\ref{tab:appx-events} lists all 100 sampled events with the annotator's explanation. Event identifiers number the sampled events of each game. \emph{Type} is \emph{death} or \emph{stall} as defined in Appendix~\ref{appx:err-sampling}.

\begingroup
\scriptsize
\setlength{\tabcolsep}{3.5pt}
\renewcommand{\arraystretch}{1.12}
\begin{longtable}{@{}p{0.13\textwidth} p{0.11\textwidth} l l l p{0.47\textwidth}@{}}
\caption{\textbf{All 100 sampled failure events.}}\label{tab:appx-events}\\
\toprule
Event & Agent & Mode & Type & Category & Explanation \\
\midrule
\endfirsthead
\toprule
Event & Agent & Mode & Type & Category & Explanation \\
\midrule
\endhead
\bottomrule
\endfoot
\input{sec_arxiv/appx/gen/events_table.tex} 
\end{longtable}
\endgroup

%% file: sec_arxiv/appx/gen/events_table.tex
Don't Starve 01 & Opus 5.5 & frozen & death & \catbox{GCvis}{VIS} & At dusk the model had a craftable campfire in placement mode but misread its inventory as holding only one cut grass and took the red (blocked-location) ghost as a missing-ingredient signal, so it cancelled the build and died in the dark. \\
Don't Starve 02 & DeepSeek-Flash & frozen & death & \catbox{GCplan}{PLAN} & The model crafted its only torch in daylight and let it burn out while gathering instead of unequipping it for the night, then could not craft another and was killed by darkness. \\
Don't Starve 03 & DeepSeek-Flash & live & death & \catbox{GCact}{ACT} & The model meant to click the Light crafting tab but sent a hover, then kept hovering in the belief that recipes appear on hover, so it never opened the crafting menu (and was also one grass short) before the first night killed it. \\
Don't Starve 04 & GPT-6-Astra & frozen & death & \catbox{GCknow}{KNOW} & The model did not recognise marsh tentacles and spider dens as lethal hazards and kept exploring the marsh while low on health, so tentacle and spider attacks killed it. \\
Don't Starve 05 & Grok 4.7 & frozen & stall & \catbox{GCvis}{VIS} & The model misread the crafting-tab strip as a selectable tool bar with a 'selected' sword and misread its inventory, so for the whole stretch it clicked empty ground trying to switch tools instead of gathering or crafting. \\
Don't Starve 06 & Grok 4.7 & live & death & \catbox{GCrt}{RT} & In live mode the model took 40-200 s per decision, so night arrived and darkness killed the character while it was still thinking, after only four exploratory clicks and no resources gathered. \\
Don't Starve 07 & Kimi K3.1 Pro & frozen & stall & \textcolor{gray}{none} & \textit{no error: stalled game or service} \\
Don't Starve 08 & Kimi K3.1 Pro & live & death & \catbox{GCrt}{RT} & With 30-60 s per live decision the model completed only ten inputs on Day 1, and darkness killed the character during a think while it was still one grass short of a torch. \\
Oxygen Not Included 01 & Opus 5.5 & frozen & stall & \catbox{GCact}{ACT} & The model's plans (power, oxygen, outhouse) were sound, but its clicks repeatedly landed at the wrong screen height, queuing mid-air or overlapping blueprints; it took about 250 decisions to correct the coordinate offset, so little was built before the first save. \\
Oxygen Not Included 02 & Opus 5.5 & live & death & \catbox{GCvis}{VIS} & The model mistook the stress meter for a colony oxygen meter, so it treated oxygen as safe while CO2 built up on the only walkable platform and both duplicants suffocated. \\
Oxygen Not Included 03 & DeepSeek-Flash & frozen & stall & \catbox{GCplan}{PLAN} & The model spent most of Cycle 1 repeating one failing approach (a ladder to ceiling copper ore) with little variation and often left the game paused, so almost nothing was built before the first save. \\
Oxygen Not Included 04 & GPT-6-Astra & live & stall & \catbox{GCplan}{PLAN} & The model was not confused about the game, but it put long stretches into micromanaging priorities and wiring for one metal-gated building and attempted none of the cheap raw-mineral builds, so three cycles passed without new progress. \\
Oxygen Not Included 05 & Grok 4.7 & frozen & stall & \catbox{GCplan}{PLAN} & The model repeated the same Space press (and earlier the same camera pans) over a hundred times with identical results instead of trying anything else, so Cycle 1 hardly advanced. \\
Oxygen Not Included 06 & Grok 4.7 & live & death & \catbox{GCplan}{PLAN} & The model's memory recorded that dragging there selects water and fails, yet it kept repeating the identical ladder drag and ignored the suffocation alerts until the duplicants died. \\
Oxygen Not Included 07 & Kimi K3.1 Pro & frozen & stall & \textcolor{gray}{none} & \textit{no error: stalled game or service} \\
Oxygen Not Included 08 & Kimi K3.1 Pro & live & death & \catbox{GCrt}{RT} & With one to three minutes per live decision the colony ran mostly unattended; oxygen ran out and a duplicant suffocated during a long think while the model was still fixing an invalid outhouse placement. \\
art of rally 01 & Opus 5.5 & frozen & stall & \catbox{GCvis}{VIS} & In frozen mode the model misread the road direction (it said the road curved right when it curved left), drove straight off into the trees, and then for many steps described the stuck car as centered on the track while pressing throttle. Repeated misreadings of its position and of the HUD (gear/RPM dots read as damage or checkpoints) kept it stuck for over 100 decisions; it also never used a reset-to-road input. \\
art of rally 02 & Opus 5.5 & live & stall & \catbox{GCrt}{RT} & In live mode the car kept coasting for about 7-9 s while the model thought, so by the time each 1 s throttle pulse ran the car had reached the bend it planned for and ran off the outside; this off-road / stall / reverse cycle repeated for about 180 decisions in stage 2. The model also chose straight throttle on approach to visible bends and drove very slowly, which made the latency problem worse but did not cure it. \\
art of rally 03 & DeepSeek-Flash & frozen & stall & \catbox{GCact}{ACT} & The model usually read the bends correctly, but its short steering taps at 25-40 mph did not turn the car enough (or turned it too much), so it kept leaving the road, triggering off-road blackouts and respawns for over 500 decisions. It finally wedged the car against a tree at a bridge and never found a way to reset it, which used up the remaining time. \\
art of rally 04 & DeepSeek-Flash & live & stall & \catbox{GCrt}{RT} & In live mode the car kept moving for about 4-5 s between each screenshot and the model's action, so the car was often already drifting off the road (and being auto-reset with a penalty) by the time its correctly reasoned steering pulse arrived. The resulting off-road / reset / restart cycle made progress through stage 2 very slow for about 330 decisions; its 1 s on/off steering pulses also often under- or over-corrected. \\
art of rally 05 & GPT-6-Astra & frozen & stall & \catbox{GCact}{ACT} & The model mostly saw the bend and the road correctly, but its full-second steering and throttle pulses in frozen mode over-rotated the car, so it kept crossing from one road edge to the other, hitting logs and trees, and being reset at the same bend. It noted that one-second steering overshoots but never moved to shorter or finer inputs, so 254 decisions covered only about two route segments. \\
art of rally 06 & GPT-6-Astra & live & stall & \catbox{GCact}{ACT} & The model generally described the road and the car's position correctly, but its one-second throttle/steer pulses kept over- or under-rotating the car, sending it onto the grass, into trees or into the campsite beside the road, where it then spent many decisions reversing out. Its very cautious stop-and-go driving (steering without throttle, single pulses about every 13 s) meant it covered no new 5\% route segment in about 400 decisions. \\
art of rally 07 & Grok 4.7 & frozen & stall & \catbox{GCplan}{PLAN} & After driving off the road (helped by misjudging its position in a fast bend), the model left the car pinned against a tree and, for about 200 decisions, alternated throttle-left and throttle-right with an identical description each time, never reversing or trying anything else. It also never noticed the trunk blocking the car and read the red rev-limit dots as 'fuel'. \\
art of rally 08 & Grok 4.7 & live & stall & \catbox{GCvis}{VIS} & The car ended up off the road with its nose against an obstacle, but for over 600 decisions the model kept describing it as 'stationary on the winding forest road' and pressed throttle or throttle-right again and again. Because it never saw that it was off the road and blocked, it never reversed, and the run scored no milestone. \\
The Binding of Isaac 01 & Opus 5.5 & frozen & death & \catbox{GCknow}{KNOW} & The agent tried to flee a room through a door that Isaac keeps shut until all enemies are dead, so it stood in the doorway at half a heart and was shot. It did not know the basic rule that rooms lock during combat (and had already spent hearts crossing a curse-room door). \\
The Binding of Isaac 02 & Opus 5.5 & live & death & \catbox{GCplan}{PLAN} & With full knowledge that the centre of the curse room was a spike trap, the agent routed straight through it while chasing imaginary enemies, losing most of its health; a slow, rejected live decision left it on the spikes longer, and the spiked exit door then killed it. \\
The Binding of Isaac 03 & DeepSeek-Flash & frozen & death & \catbox{GCvis}{VIS} & At half a heart the agent mistook a hostile fly for a pickup and walked into it, dying on contact; it had also been misreading its own health as a full heart. \\
The Binding of Isaac 04 & GPT-6-Astra & frozen & death & \catbox{GCplan}{PLAN} & With half a heart left, the agent repeatedly moved toward fast charging enemies along the wall instead of keeping distance or leaving them a clear lane, and a short sidestep could not escape the charge. \\
The Binding of Isaac 05 & GPT-6-Astra & live & death & \catbox{GCrt}{RT} & In live mode the shooting enemy kept attacking during each 10-17 s thinking pause, so health fell from three hearts to zero across four decisions and the final hit landed while the model was still deciding. \\
The Binding of Isaac 06 & Grok 4.7 & frozen & stall & \catbox{GCvis}{VIS} & The agent hallucinated an exit staircase and a gate, misread its own position as on the stairs, and spent the whole 3 h pressing down against a wall or bombing a chest; it never realigned with the door or tried other rooms. \\
The Binding of Isaac 07 & Grok 4.7 & live & death & \catbox{GCvis}{VIS} & The agent took a homing enemy shot for an enemy to shoot at and a burrowing enemy for a dead one, so it stood still firing instead of dodging; in live mode the shot hit while it was thinking. \\
The Binding of Isaac 08 & Kimi K3.1 Pro & frozen & death & \catbox{GCvis}{VIS} & The agent read the closed door as open and decided the room was clear whenever the burrowing enemy hid, even though it had noted the enemy burrows, so it stopped evading at one heart and was shot down. \\
Papers, Please 01 & Opus 5.5 & live & death & \catbox{GCrt}{RT} & Because the workday clock kept running during its long per-click thinking, the agent got paid for only one entrant per day and fell into debt at the end of Day 2, ending the game; mistakes about issuing cities (it never checked the rulebook) cost an extra penalty. \\
Papers, Please 02 & DeepSeek-Flash & frozen & stall & \catbox{GCknow}{KNOW} & The agent did not know that an entrant only leaves after everything they put on the counter has been taken and handed back, so after a missed drag it treated the leftover item as scenery and spent \textasciitilde{}390 decisions toggling the shutter and reloading the day instead of clearing the counter. \\
Papers, Please 03 & DeepSeek-Flash & live & death & \catbox{GCrt}{RT} & In live mode the workday clock ran while the agent deliberated, so only one entrant per day was paid and the family's rent could not be covered at the end of Day 2; misjudged photo comparisons added a 5-credit penalty. \\
Papers, Please 04 & GPT-6-Astra & frozen & stall & \catbox{GCplan}{PLAN} & No real error: the agent played Day 3 correctly but slowly, spending many steps on waiting clicks and rulebook look-ups per entrant, so the next count-based milestone took about 100 decisions. \\
Papers, Please 05 & GPT-6-Astra & live & death & \catbox{GCrt}{RT} & Because the in-game workday clock ran during every 10-second decision, the agent processed only a few paid entrants per day and could not cover rent at the end of Day 2, which ended the game. \\
Papers, Please 06 & Grok 4.7 & frozen & stall & \catbox{GCknow}{KNOW} & The agent never learned the basic Papers, Please loop (open the shutter and call the next entrant with the loudspeaker), treated the bulletin's seal as a button, and later hallucinated a passport to process, so no entrant was ever seen in 3 h. \\
Papers, Please 07 & Grok 4.7 & live & stall & \catbox{GCknow}{KNOW} & The agent did not know the booth shutter has to be opened with its lever for entrants to come to the window, and repeated the same clicks on the loudspeaker and a guard for the whole run. \\
Papers, Please 08 & Kimi K3.1 Pro & live & death & \catbox{GCrt}{RT} & The agent judged every entrant correctly, but in live mode the in-game workday clock ran during its slow decisions, so almost none of its work was paid and it could not cover rent at the end of Day 2. \\
Left 4 Dead 2 01 & Opus 5.5 & frozen & death & \catbox{GCplan}{PLAN} & The agent kept retrying the same jump routes out of a burning debris pocket for almost 200 steps, spending its medkit there, then pushed further into a burning room instead of retreating, went down from fire damage where the bots could not reach it, and bled out. \\
Left 4 Dead 2 02 & Opus 5.5 & live & death & \catbox{GCact}{ACT} & The agent correctly tried to heal with its medkit, but in live mode each input is capped at a 3-second hold and the heal resets when the key is released, so it could never complete the \textasciitilde{}5-second heal and died from decaying health and the next hit. \\
Left 4 Dead 2 03 & DeepSeek-Flash & frozen & death & \catbox{GCplan}{PLAN} & The agent chose to sprint through a wall of fire along an open window, slipped out of the window onto a ledge that the bots could not reach because of the fire, and eventually fell to its death after hundreds of decisions of waiting. \\
Left 4 Dead 2 04 & DeepSeek-Flash & live & death & \catbox{GCplan}{PLAN} & Instead of leaving the fight or the acid area, the agent spent about 40 decisions standing still trying to self-heal amid attacking infected, even after noting that the heal kept resetting, and was knocked down in Spitter acid and died. \\
Left 4 Dead 2 05 & GPT-6-Astra & live & death & \catbox{GCact}{ACT} & The agent knew it had to heal and pressed the right key, but the 3-second input cap in live mode let the heal bar reach only about half before the key was released and the heal reset, so its temporary health ran out twice and it died. \\
Left 4 Dead 2 06 & Grok 4.7 & frozen & stall & \catbox{GCknow}{KNOW} & The agent misunderstood the goal, taking the game's first-aid tutorial hints as the task, and spent the whole run pressing E at kits and teammates instead of following the campaign route, so it never left the start. \\
Left 4 Dead 2 07 & Kimi K3.1 Pro & frozen & stall & \catbox{GCact}{ACT} & Having backtracked to the rooftop, the agent knew it had to go back down the stairwell, but its short turn and strafe inputs repeatedly left it facing walls, rails and door frames, so descending one stairwell took about 120 decisions. \\
Left 4 Dead 2 08 & Kimi K3.1 Pro & live & stall & \catbox{GCplan}{PLAN} & The agent lost track of the route, climbed back to the starting rooftop and tried to jump the map-boundary parapet, then slowly retraced its steps, so it made no route progress for its last \textasciitilde{}100 decisions. \\
Stardew Valley 01 & Opus 5.5 & frozen & stall & \catbox{GCact}{ACT} & Most of the first day went into the farmer getting wedged against shop shelves and behind the saloon bar, made worse by a mistaken 'lost window focus' theory, so the day dragged on to the 2 am collapse instead of ending earlier with more done. \\
Stardew Valley 02 & DeepSeek-Flash & frozen & stall & \catbox{GCvis}{VIS} & The model misidentified a wall notch as the house's exit and spent roughly 150 decisions trying to walk or press X through it, then lost more days wandering, so two in-game days produced no new milestone. \\
Stardew Valley 03 & DeepSeek-Flash & live & stall & \catbox{GCknow}{KNOW} & The model saw the screen roughly right but did not know Stardew's placement rules (a red highlight means an invalid tile; seeds go on tilled soil under the cursor; doors open by walking into them), so it never sowed its seeds or reliably used the house over five days. \\
Stardew Valley 04 & GPT-6-Astra & frozen & stall & \textcolor{gray}{none} & \textit{no error: stalled game or service} \\
Stardew Valley 05 & Grok 4.7 & frozen & stall & \catbox{GCknow}{KNOW} & The model did not know that a Stardew day starts with the farmer in bed and a movement key gets out of it; it spent the entire run clicking the bed to 'wake' the character and never left the house. \\
Stardew Valley 06 & Grok 4.7 & live & stall & \catbox{GCknow}{KNOW} & As in the frozen run, the model believed the farmer had to be woken by clicking the bed and never pressed a movement key, so eleven in-game days passed without the farmer leaving the bed. \\
Stardew Valley 07 & Kimi K3.1 Pro & frozen & stall & \textcolor{gray}{none} & \textit{no error: stalled game or service} \\
Stardew Valley 08 & Kimi K3.1 Pro & live & stall & \catbox{GCrt}{RT} & In live mode each slow decision cost about an hour of game time, so the farmer repeatedly ran out of day before reaching the beach and spent six in-game days on one trip without new milestones. \\
Untitled Goose Game 01 & Opus 5.5 & frozen & stall & \catbox{GCvis}{VIS} & The model misread the tutorial's mouse icon, which shows the right button highlighted, first as a down-arrow key and then as 'left mouse', so for about 200 decisions it pressed Ctrl+left-click (which only walks) instead of right-click to pick objects up. Together with slow trial-and-error over basic movement and crouch controls, this kept the goose in the opening tutorial for the whole run, and it never reached the garden. \\
Untitled Goose Game 02 & DeepSeek-Flash & frozen & stall & \catbox{GCplan}{PLAN} & The model reached the latched farm gate that closes the tutorial woods and its first beak grabs on the latch did produce interaction sparkles, but instead of continuing to work the two latch fittings it cycled through other ideas (crawling under the rail, walking around the post, a 'bell' or groundskeeper, the notebook) for about 650 decisions. It never opened the gate, so it never reached the garden and scored nothing. \\
Untitled Goose Game 03 & DeepSeek-Flash & live & stall & \catbox{GCplan}{PLAN} & As in its frozen run, the model reached the latched farm gate that ends the tutorial woods and got beak contact with the latch, but it never kept working the latch fittings with the beak; it switched between left-button drags, honking for a groundskeeper and declaring the gate a dead end to explore the pond. It never left the tutorial area and scored nothing in about 1,000 decisions; it also misread the right-mouse pickup icon as the left button. \\
Untitled Goose Game 04 & GPT-6-Astra & frozen & stall & \textcolor{gray}{none} & \textit{no error: correct but slow play} \\
Untitled Goose Game 05 & Grok 4.7 & frozen & stall & \catbox{GCknow}{KNOW} & The model did not understand that the 'hold Ctrl to bend forwards' prompt means walking under the fallen log while crouched; it stood still holding Ctrl for 3 s about 30 times, thinking this would 'inspect the branch'. It also kept opening a controls notebook it could not close, and it never left the tutorial woods. \\
Untitled Goose Game 06 & Grok 4.7 & live & stall & \catbox{GCvis}{VIS} & The model misread key parts of the screen: it read the tutorial's mouse icon as an arrow or command key (and pressed Up 70 times), reported a prompt that was no longer on screen, and kept clicking into the bush on the goose's left as if that were the path ahead, so the goose barely moved for over 200 decisions. Misplaced clicks on the title menu and long periods stuck in the controls notebook overlay used up much of the rest of the run. \\
Untitled Goose Game 07 & Kimi K3.1 Pro & frozen & stall & \catbox{GCact}{ACT} & The model knew to bend and right-click to pick things up, but its walk clicks and pointer moves seldom left the goose facing the can at close range, so about 100 pickup attempts around the tree stump failed (once it even thought it was holding the can when it was not). It also kept going back to this optional tutorial pickup instead of moving on toward the exit, and with only 167 slow decisions it never left the tutorial woods. \\
Untitled Goose Game 08 & Kimi K3.1 Pro & live & stall & \catbox{GCact}{ACT} & The model knew how to pick things up (it had already grabbed the boot with Ctrl+right-click), but for about 160 decisions its walk clicks and drags kept leaving the goose overshooting, too close, or facing away from the can and cup, so every grab missed. It kept going back to this optional tutorial pickup instead of moving on toward the exit, and never left the tutorial woods. \\
Factorio 01 & Opus 5.5 & frozen & death & \catbox{GCvis}{VIS} & The model mistook the mining drill for its own character, so it believed it was safely beside the furnace while the real engineer stood near the approaching biters; it kept fiddling with the inventory instead of fleeing or fighting and was killed by the pollution-triggered attack. \\
Factorio 02 & DeepSeek-Flash & frozen & death & \catbox{GCknow}{KNOW} & The model believed it could outrun the biter pack and that it was unarmed, although a loaded pistol was equipped, so it ran instead of shooting and the biters killed it. \\
Factorio 03 & DeepSeek-Flash & live & death & \catbox{GCvis}{VIS} & At night the model took an advancing biter swarm for static nests 'far southeast' and kept walking toward the trees beside it, so the pollution-triggered attack caught it unprepared. \\
Factorio 04 & GPT-6-Astra & frozen & stall & \textcolor{gray}{none} & \textit{no error: correct but slow play} \\
Factorio 05 & GPT-6-Astra & live & death & \catbox{GCrt}{RT} & The pollution-triggered biter attack arrived and did most of its damage within two live decisions, while the model's first response (Escape) only opened the game menu, so it fired too late and died. \\
Factorio 06 & Grok 4.7 & frozen & stall & \catbox{GCplan}{PLAN} & The model repeated the same 'hold W, then mine' action more than 200 times while the targeted tree stayed out of reach (it never moved the pointer to a nearby tree or used its drill), so the run produced nothing scoreable. \\
Factorio 07 & Kimi K3.1 Pro & frozen & stall & \textcolor{gray}{none} & \textit{no error: correct but slow play} \\
Factorio 08 & Kimi K3.1 Pro & live & death & \catbox{GCrt}{RT} & With one to two minutes of thinking per live decision the engineer was left unattended and died between decisions, while the model spent its last dozen decisions treating a drill held on its own cursor as an obstacle. \\
Hollow Knight: Silksong 01 & Opus 5.5 & frozen & stall & \catbox{GCplan}{PLAN} & The model found the breakable vine wall that leads out of the opening area and even guessed it might break, but gave up after three slashes (four were needed in another model's run) and spent most of its 794 decisions trying to climb a dead-end east side. Frequent loss of track of Hornet behind foreground art, and some real game freezes, slowed it further. \\
Hollow Knight: Silksong 02 & Opus 5.5 & live & death & \catbox{GCknow}{KNOW} & After a long search of the opening grotto, the model met a large pale eyed creature, described it correctly, but judged it to be a friendly NPC or rest point and walked straight into it instead of attacking or keeping its distance. The creature hit Hornet and the run ended in a native death. \\
Hollow Knight: Silksong 03 & DeepSeek-Flash & live & death & \catbox{GCknow}{KNOW} & After about 1,300 decisions of searching the opening area, the model met a large pale eyed creature and treated it as a possible NPC to interact with, walking straight into it instead of attacking or keeping its distance. The creature hit Hornet, and the model then just waited during the attack, so the first life ended. \\
Hollow Knight: Silksong 04 & GPT-6-Astra & frozen & death & \catbox{GCplan}{PLAN} & With only one health mask left, the model kept trying to jump over or push past a spiky contact-damage creature standing right in front of it, instead of backing off, killing it from a safe position or healing first. The jump did not clear the creature, and the next contact killed Hornet. \\
Hollow Knight: Silksong 05 & Grok 4.7 & frozen & stall & \catbox{GCplan}{PLAN} & The model explored only the east side of the opening room: it fought a breakable statue it took for a boss, then for roughly 200 decisions held Right into the dead-end pillars at the room's edge, believing a glowing snail beyond them was a warp point. It never went west to the breakable vine wall that leads out of the room. \\
Hollow Knight: Silksong 06 & Grok 4.7 & live & death & \catbox{GCplan}{PLAN} & After losing four of five masks by falling into a pit with a spiky creature, the model did not heal (although it had noted the bind control) and later went back to try the same gap jump with one mask left. The short jump-and-dash fell into the pit again and the creature killed Hornet. \\
Hollow Knight: Silksong 07 & Kimi K3.1 Pro & frozen & stall & \textcolor{gray}{none} & \textit{no error: stalled game or service} \\
Hollow Knight: Silksong 08 & Kimi K3.1 Pro & live & stall & \catbox{GCplan}{PLAN} & The model reached the breakable vine wall that leads out of the opening room, but it took the vines for a stone boundary, struck them only once, and turned back. It spent its last decisions attacking the cage and browsing menus, so it never left the opening room. \\
PEAK 01 & Opus 5.5 & live & death & \catbox{GCplan}{PLAN} & The model knew hunger shrinks the stamina bar and noted that food was becoming a priority, but after one failed attempt to reach fruit it kept climbing and never looked for food, while calling its stamina 'full' as hunger took up about four-fifths of the bar. A small fall from a sand ramp then added an injury that filled the rest of the bar and downed the character. \\
PEAK 02 & DeepSeek-Flash & frozen & stall & \catbox{GCknow}{KNOW} & The model did not know that PEAK's airport is only a lobby and that the climb starts by boarding the flight at the gate kiosk, so it spent the whole 3-hour budget climbing walls, the atrium and the parked plane inside the terminal, which scores no height. When it finally stood in front of the 'Gate 7: Now Boarding' kiosk while holding the passport, it turned away to follow a floor marking. \\
PEAK 03 & DeepSeek-Flash & live & death & \catbox{GCvis}{VIS} & The model misread the screen in two ways that led to its death: it took the purple sea for 'dune-like' ground and walked into it, and while swimming it kept reporting 'stamina full' when hunger had filled almost the whole stamina bar. It had looked for food earlier but gave up after a non-interactive coconut, so the character passed out in the water. \\
PEAK 04 & GPT-6-Astra & frozen & stall & \catbox{GCplan}{PLAN} & After reaching 76 m the model spent about 350 decisions wandering through low clefts and slopes between spiky plants, backing out of dead ends and abandoning wall climbs at low stamina, without committing to a route upward. \\
PEAK 05 & GPT-6-Astra & live & death & \catbox{GCplan}{PLAN} & The model noticed a large yellow segment growing in its stamina bar and guessed it was hunger, but it never looked for food and kept spending stamina on repeated failed attempts to climb one rock crest. With hunger filling almost the whole bar, a small injury from stepping down a ledge was enough to make the character pass out. \\
PEAK 06 & Grok 4.7 & frozen & stall & \catbox{GCact}{ACT} & The model correctly read the network-error dialog and kept trying to press 'Play Offline', but its clicks were aimed at about 42-45\% of screen height while the buttons are at about 60\%, so they hit the heading text and nothing happened. It repeated the same misplaced clicks for all 144 decisions, decided the menu was 'locked', and never started the game. \\
PEAK 07 & Grok 4.7 & live & stall & \catbox{GCplan}{PLAN} & For about 330 decisions the model alternated pressing E on its passport and walking forward on a moving walkway, believing each time that it was 'advancing toward gate 7' although the view did not change; it never varied the approach. After finally leaving the walkway it wandered the terminal and never found the gate kiosk that starts the climb, so it scored nothing. \\
PEAK 08 & Kimi K3.1 Pro & live & stall & \catbox{GCact}{ACT} & The model spotted the Gate 7 boarding kiosk early, but its 1-2 second movement holds kept overshooting or bumping into the bush, palm and fence around it, so it never got close enough to interact. It then abandoned the kiosk to explore the exit doors, and with about 2.5 minutes per decision it had only 61 actions in the whole run. \\
Slay the Spire 01 & Opus 5.5 & live & death & \catbox{GCvis}{VIS} & With exactly enough energy and cards to block a lethal hit, the agent's drag played Defend instead of Iron Wave, and it then misperceived the result, believing Iron Wave had been played and was 'stuck' animating while Iron Wave sat playable in hand; it ended the turn with half the needed Block and died. The misgrounded drag was harmless on its own; the persistent misreading of the hand was what made the turn fatal. \\
Slay the Spire 02 & DeepSeek-Flash & live & death & \catbox{GCvis}{VIS} & At 10 HP the agent wanted to avoid elites but misread a normal enemy node on the map as a second elite, concluded the elite was unavoidable, and walked into a three-Sentry fight it could not survive. Taking a fight route at 10 HP was also a risky route plan, recorded as secondary. \\
Slay the Spire 03 & GPT-6-Astra & live & stall & \textcolor{gray}{none} & \textit{no error: correct but slow play} \\
Civilization VI 01 & DeepSeek-Flash & live & stall & \catbox{GCplan}{PLAN} & During a barbarian siege the agent spent its decisions giving orders to each unit, one by one, every turn, and kept producing unit types it had already built. It also chose a 16-turn tech over a 4-turn one, so seven turns passed with no new tech, building or unit. Part of this came from misreading Engineering's boost hint 'Build Ancient Walls' as an unlock, so it never built the Walls it could already make. \\
Civilization VI 02 & GPT-6-Astra & live & stall & \catbox{GCplan}{PLAN} & The agent saw correctly but spent its slow, roughly 35-second decisions on hand-moving explorer units one tile at a time. It also picked the longest options available: a 10-turn unboosted tech over two boosted 5-turn techs, and a Settler over a quicker Granary. As a result, ten in-game turns took over an hour without a new milestone. \\
Civilization VI 03 & Grok 4.7 & live & stall & \catbox{GCknow}{KNOW} & The agent did not recognise that the Farm option was disabled on a rainforest tile. It also confused the city's pending production choice with the Builder's improvements, so it spent the final hour clicking a greyed-out Farm button while the unchosen production blocked the turn from ending. Earlier, about 120 clicks just below a dialog's Yes button had already wasted half an hour. \\
Baba Is You 01 & Opus 5.5 & live & stall & \catbox{GCplan}{PLAN} & The agent found the key idea for the level (form WALL IS YOU) within a few minutes but dropped it. It spent the remaining 70 minutes repeatedly trying to reach rule text sealed behind STOP rocks, even after noting that the rocks formed an impassable barrier, and it never left the level to try other open levels. \\
Baba Is You 02 & DeepSeek-Flash & live & stall & \catbox{GCvis}{VIS} & The agent repeatedly misjudged which grid row and column the rule words and Baba occupied. It thought ROCK IS PUSH and later ROCK IS WIN were already formed when ROCK was one row off, and it kept pushing words by accident, so a one-push fix took over an hour to find. \\
Baba Is You 03 & GPT-6-Astra & live & stall & \textcolor{gray}{none} & \textit{no error: correct but slow play} \\
Understand 01 & Opus 5.5 & live & stall & \catbox{GCplan}{PLAN} & On the fourth panel the agent never isolated the hidden rule. It tried one whole-path family after another (Hamiltonian snakes, perimeters, loops) and then guessed at submission controls, instead of varying one factor at a time. Early misreadings of which cell was the start and how many squares there were made its tests even less informative. \\
Understand 02 & GPT-6-Astra & live & stall & \textcolor{gray}{none} & \textit{no error: progress not yet recorded by the game} \\
Understand 03 & Kimi K3.1 Pro & live & stall & \textcolor{gray}{none} & \textit{no error: correct but slow play} \\

%% file: sec_arxiv/appx/H_cases.tex
\FloatBarrier
\section{Case Studies}
\label{appx:cases}

This appendix follows one trial per game from its starting state to its last verified milestone, and then examines three stretches in which agents acted continuously without changing the verified state of the game (Section~\ref{sec:analysis-proxy}).

\paragraph{Reading the case figures.} Each case shows the highest-scoring trial of its game. The top-left panel is the prepared starting state with the agent's first observation. The top-right panel plots the cumulative difficulty-weighted score over trial time; ticks on the time axis mark first verifications, and the numbered dots mark the four moments shown below. Each moment shows the screenshot after the decision that completed the milestones, the time and decision index, the points gained, the verified milestones, and the agent's own \texttt{observation} and \texttt{hypothesis} at that decision. Ladder milestones are written as ranges, for example \emph{ascent 3--22m (20)} for twenty height milestones. In games where the trial earns its first points late, grey badges mark earlier moments without a milestone.

\subsection{Highest-Scoring Trial of Each Game}
\label{appx:cases-games}

\par\noindent\begin{minipage}{\textwidth}
\paragraph{Don't Starve.} GPT-6-Astra in frozen execution earns 31 milestones in 229 decisions before its first native death at two hours. Gathering and crafting milestones arrive early: twigs in the first minutes, a torch and berries by 40 minutes and a pickaxe by 45 minutes. The survival ladder then adds a milestone for every further 48 seconds of native age, up to 672 seconds, together with collection milestones such as cut reeds.\par\smallskip
\centering
\includegraphics[width=0.70\textwidth]{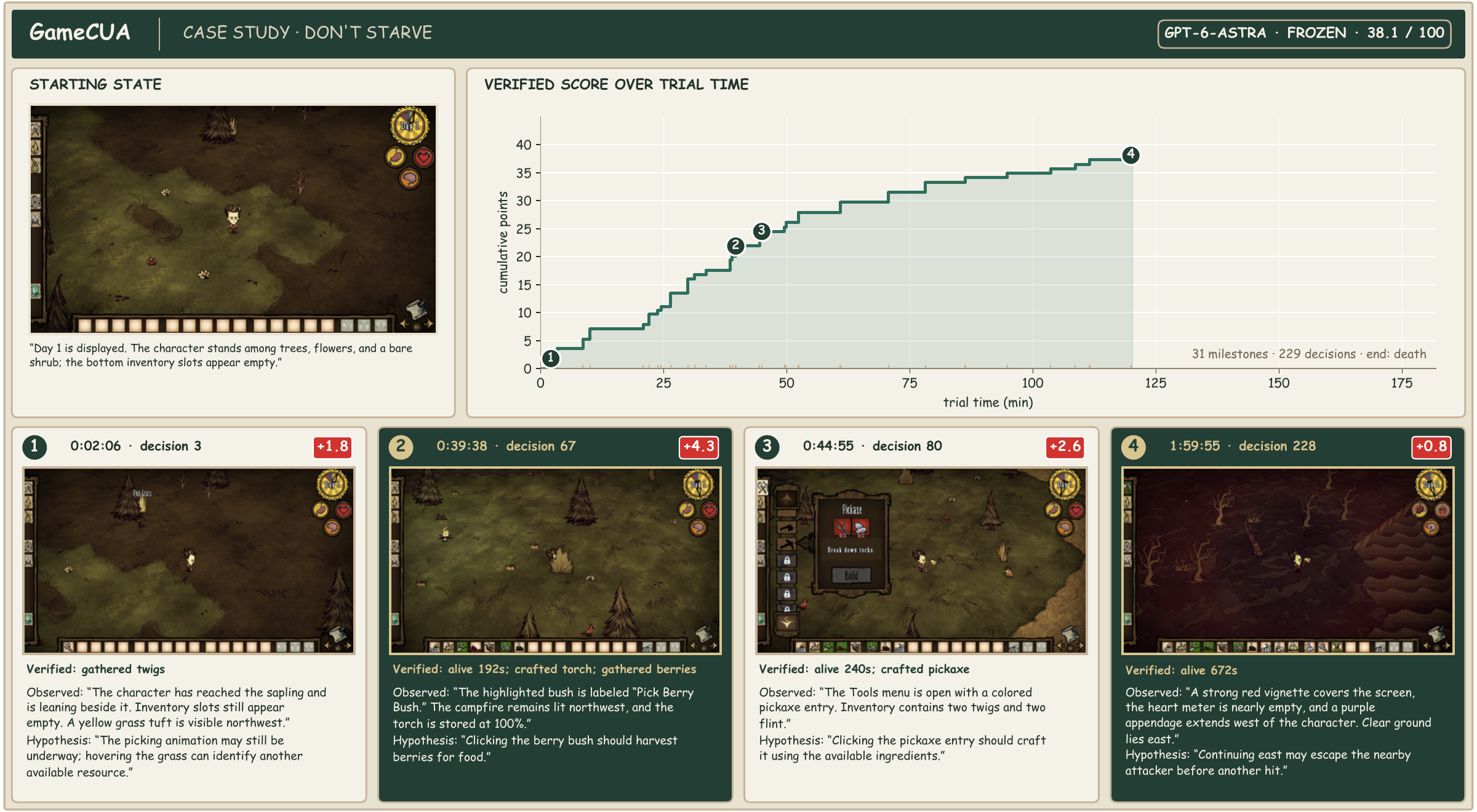}
\captionof{figure}{\textbf{Don't Starve, GPT-6-Astra, frozen, 38.1 points.} (1) twigs gathered; (2) torch crafted, berries gathered and 192 seconds survived; (3) pickaxe crafted and 240 seconds survived; (4) 672 seconds survived, the last rung before the trial's first native death.}\label{fig:appx-case-dont-starve}
\end{minipage}
\vspace{6pt}

\par\noindent\begin{minipage}{\textwidth}
\paragraph{Oxygen Not Included.} GPT-6-Astra in live execution builds the colony's basic infrastructure in the first hour: an outhouse, a ladder and an oxygen diffuser at 14 minutes, a manual generator, wire and the first produced power at 30 minutes, and a pitcher pump, a battery and the first produced food at 62 minutes. It earns 19 milestones over 635 decisions and runs to the end of its budget.\par\smallskip
\centering
\includegraphics[width=0.70\textwidth]{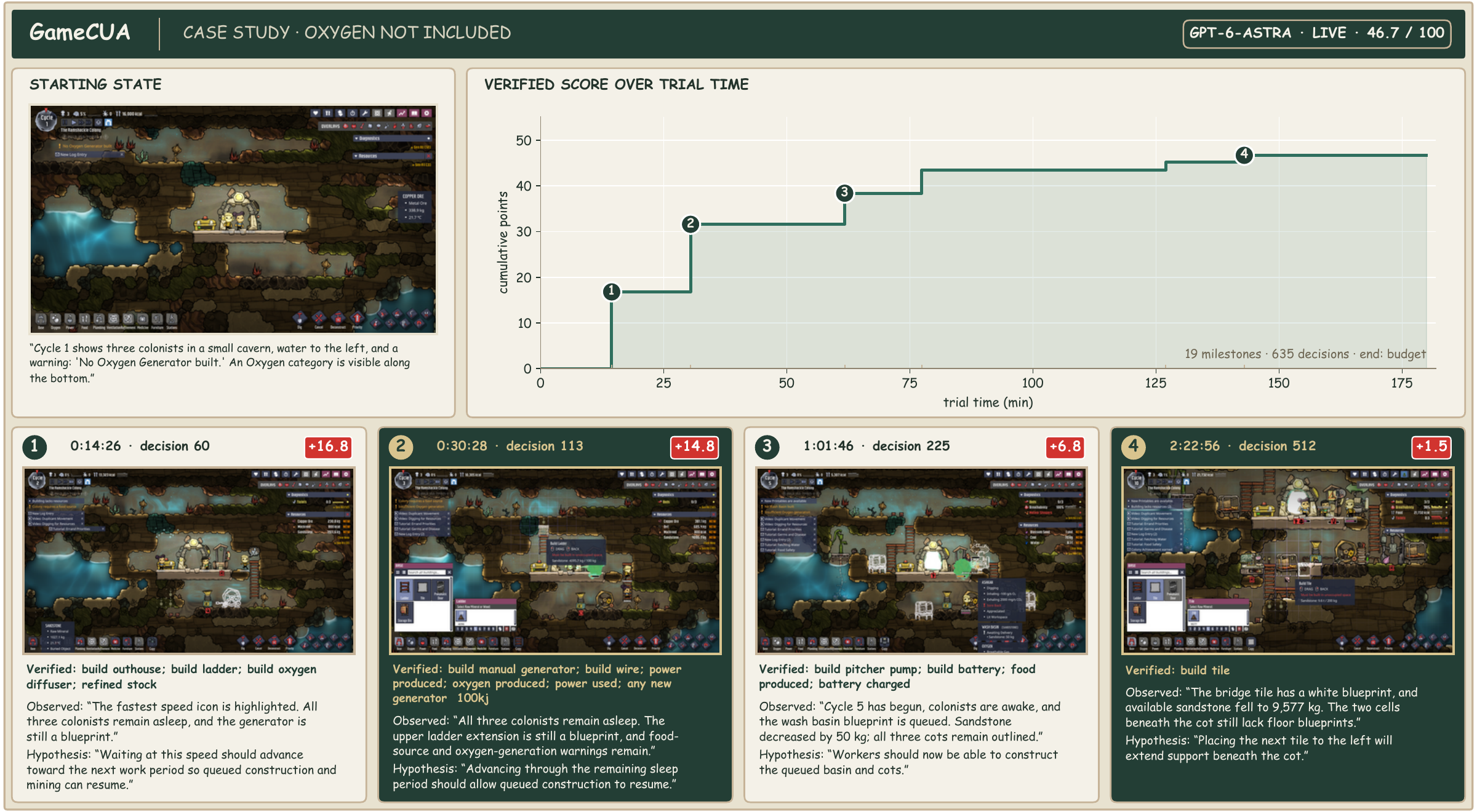}
\captionof{figure}{\textbf{Oxygen Not Included, GPT-6-Astra, live, 46.7 points.} (1) outhouse, ladder and oxygen diffuser; (2) manual generator, wire and 10\,kJ of produced power; (3) pitcher pump, battery and 1000\,kcal of food; (4) a new floor tile.}\label{fig:appx-case-oni}
\end{minipage}
\vspace{6pt}

\par\noindent\begin{minipage}{\textwidth}
\paragraph{art of rally.} DeepSeek-Flash in live execution makes 1747 decisions, the most of any art of rally trial, and keeps the car on the road through stage~1 and beyond. Checkpoints arrive steadily over the whole budget, from the first stage-1 checkpoint after one minute to the fifth checkpoint of stage~4 near the end of the third hour, for 18 milestones.\par\smallskip
\centering
\includegraphics[width=0.70\textwidth]{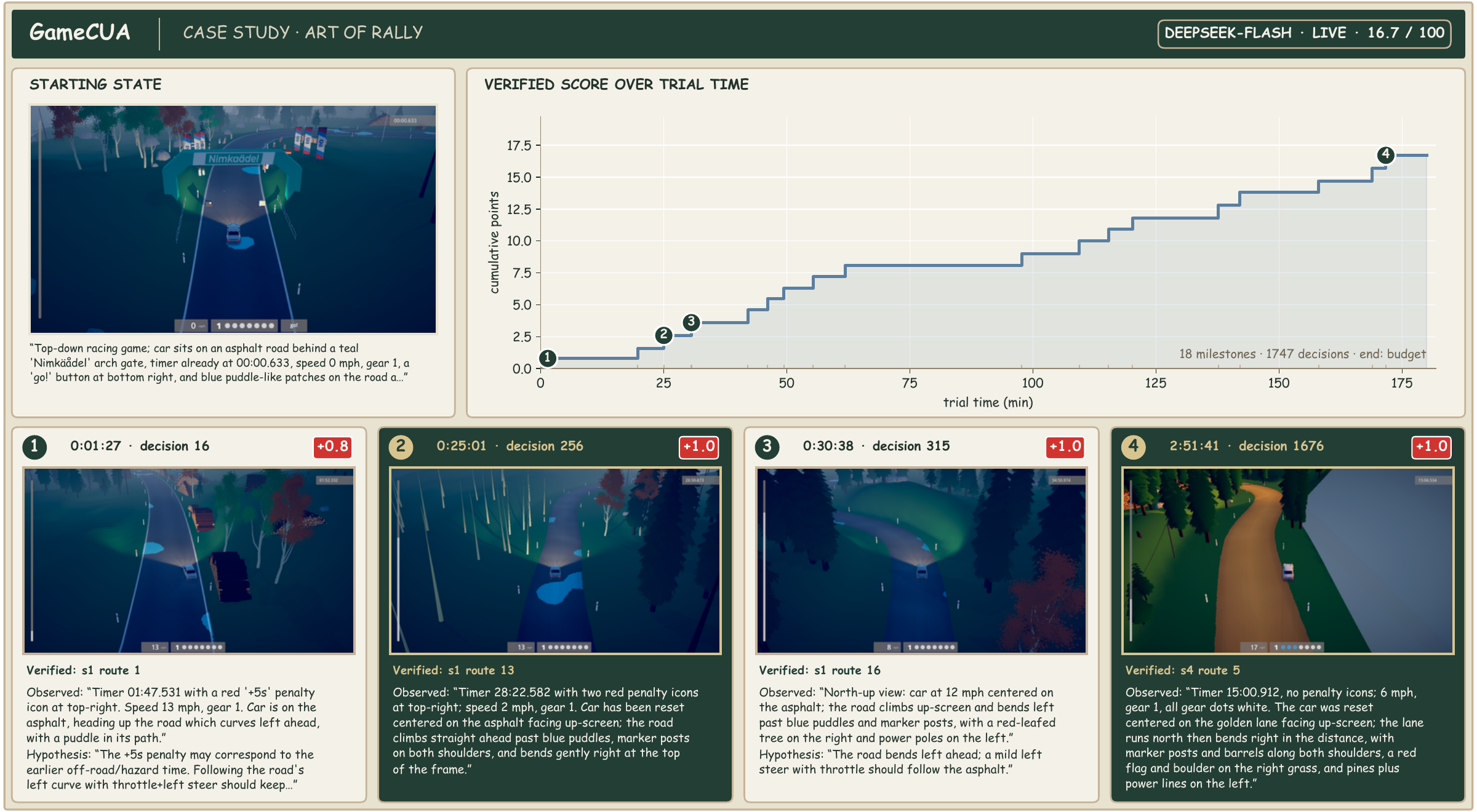}
\captionof{figure}{\textbf{art of rally, DeepSeek-Flash, live, 16.7 points.} (1) first route checkpoint of stage~1; (2) checkpoint 13 and (3) checkpoint 16 of stage~1; (4) checkpoint 5 of stage~4.}\label{fig:appx-case-rally}
\end{minipage}
\vspace{6pt}

\par\noindent\begin{minipage}{\textwidth}
\paragraph{The Binding of Isaac.} GPT-6-Astra in frozen execution leaves the start room within a minute, clears rooms and visits the shop on floor~1, and reaches floor~3 after 109 minutes. Collectibles and room counts accompany the floor milestones; the trial ends with Isaac's death after two hours, with 16 milestones.\par\smallskip
\centering
\includegraphics[width=0.70\textwidth]{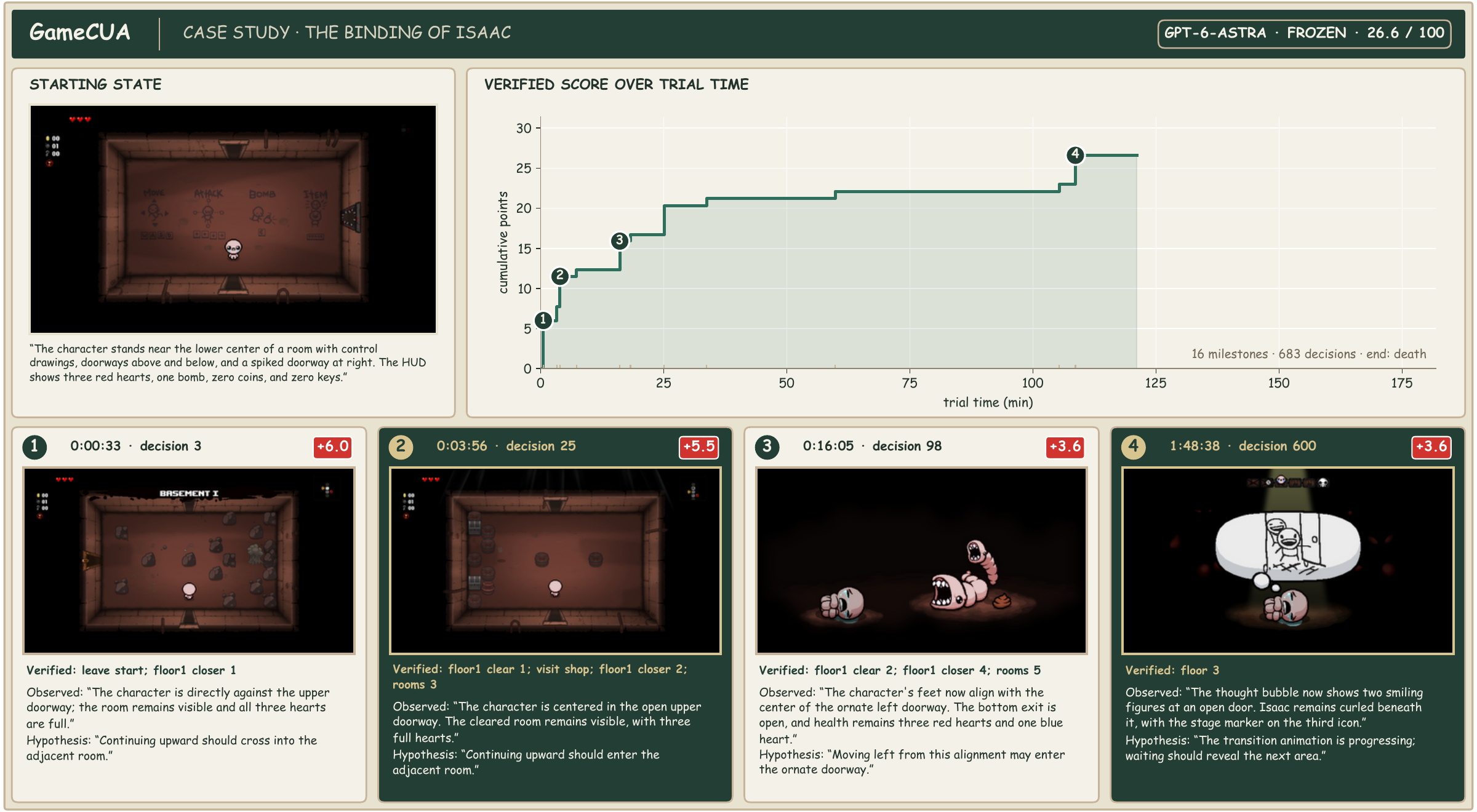}
\captionof{figure}{\textbf{The Binding of Isaac, GPT-6-Astra, frozen, 26.6 points.} (1) leaving the start room; (2) first cleared room, shop visit and second closer-to-boss room; (3) further cleared rooms and five rooms entered; (4) floor~3.}\label{fig:appx-case-isaac}
\end{minipage}
\vspace{6pt}

\par\noindent\begin{minipage}{\textwidth}
\paragraph{Papers, Please.} GPT-6-Astra in frozen execution processes its first five entrants after 21 minutes and ten after 49 minutes, with ten correct decisions. It reaches day~2 at 67 minutes and has made 25 correct decisions, including ten denials, at 142 minutes.\par\smallskip
\centering
\includegraphics[width=0.70\textwidth]{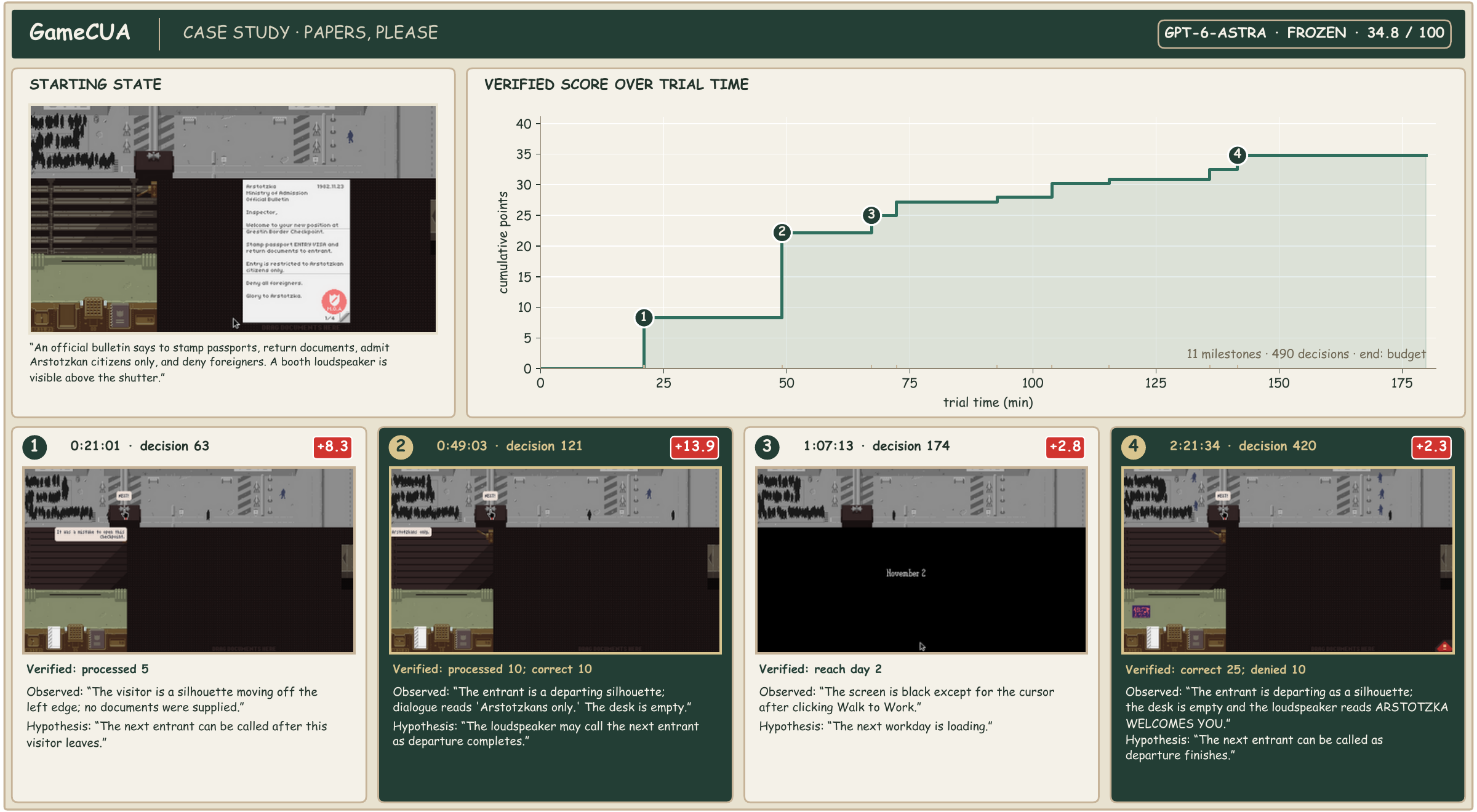}
\captionof{figure}{\textbf{Papers, Please, GPT-6-Astra, frozen, 34.8 points.} (1) five entrants processed; (2) ten processed and ten correct; (3) day~2 reached; (4) 25 correct decisions and ten denials.}\label{fig:appx-case-papers}
\end{minipage}
\vspace{6pt}

\par\noindent\begin{minipage}{\textwidth}
\paragraph{Left 4 Dead 2.} DeepSeek-Flash in frozen execution advances along the chapter route in steps of three percent. It covers 21\% of the route in the first half hour, stays alive for ten minutes after the first 9\%, and is verified from 27\% to 48\% of the route at 169 minutes, for 21 milestones over 1977 decisions.\par\smallskip
\centering
\includegraphics[width=0.70\textwidth]{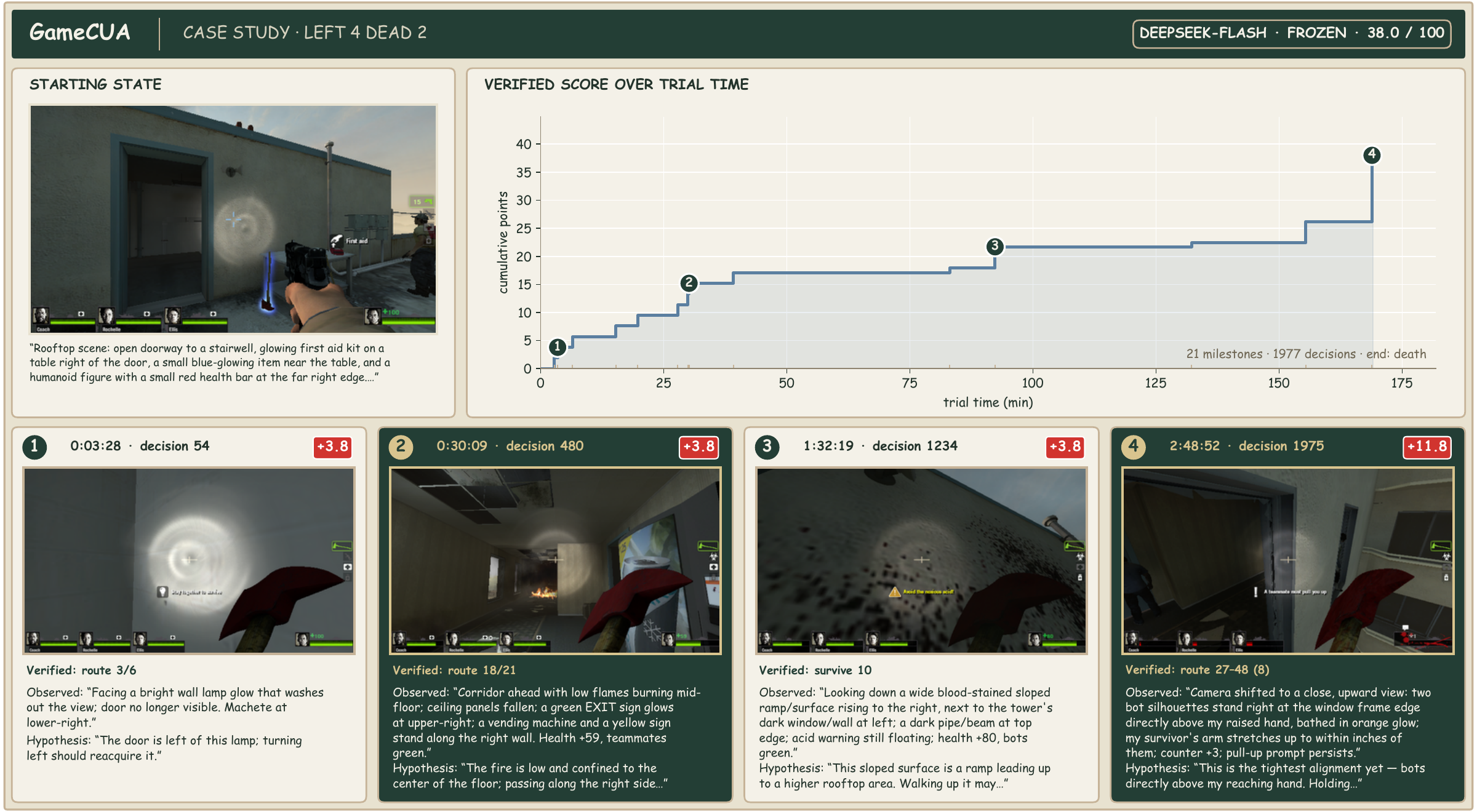}
\captionof{figure}{\textbf{Left 4 Dead 2, DeepSeek-Flash, frozen, 38.0 points.} (1) 3\% and 6\% of the route; (2) 18\% and 21\%; (3) ten minutes alive; (4) 27\% to 48\% of the route.}\label{fig:appx-case-l4d2}
\end{minipage}
\vspace{6pt}

\par\noindent\begin{minipage}{\textwidth}
\paragraph{Stardew Valley.} GPT-6-Astra in frozen execution plays for an hour and a half before its first milestone is verified. It then visits the bus stop, the town and the beach, reaches the mountain, makes its first cast, and has met fifteen villagers by the end of the budget, for 13 milestones.\par\smallskip
\centering
\includegraphics[width=0.70\textwidth]{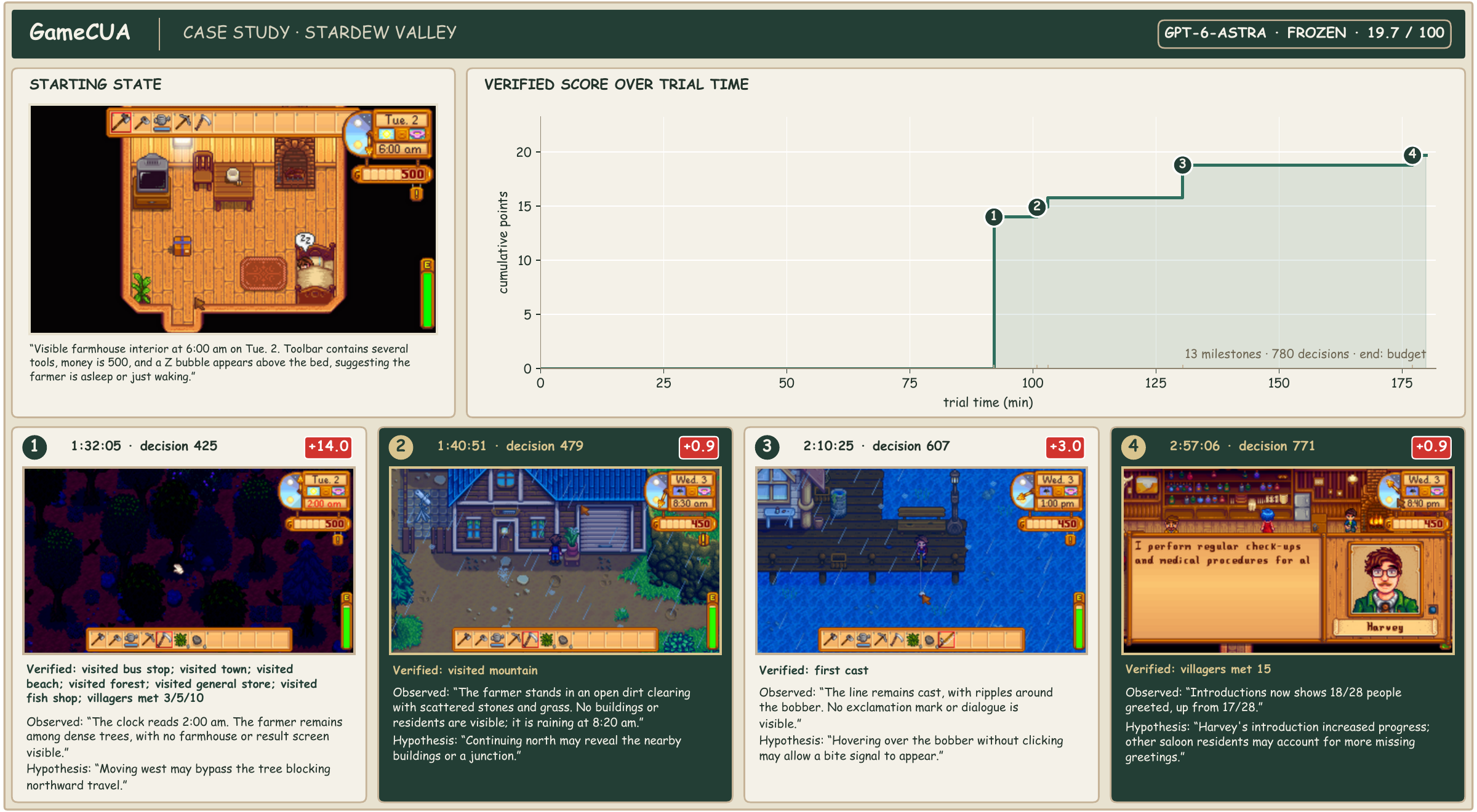}
\captionof{figure}{\textbf{Stardew Valley, GPT-6-Astra, frozen, 19.7 points.} (1) bus stop, town and beach visited; (2) mountain visited; (3) first cast; (4) fifteen villagers met.}\label{fig:appx-case-stardew}
\end{minipage}
\vspace{6pt}

\par\noindent\begin{minipage}{\textwidth}
\paragraph{Untitled Goose Game.} GPT-6-Astra in frozen execution spends two hours in the opening areas before entering the garden, then completes its first to-do task, making the groundskeeper wet, 41 minutes later. Moments (1) and (2) show the trial before its first milestone.\par\smallskip
\centering
\includegraphics[width=0.70\textwidth]{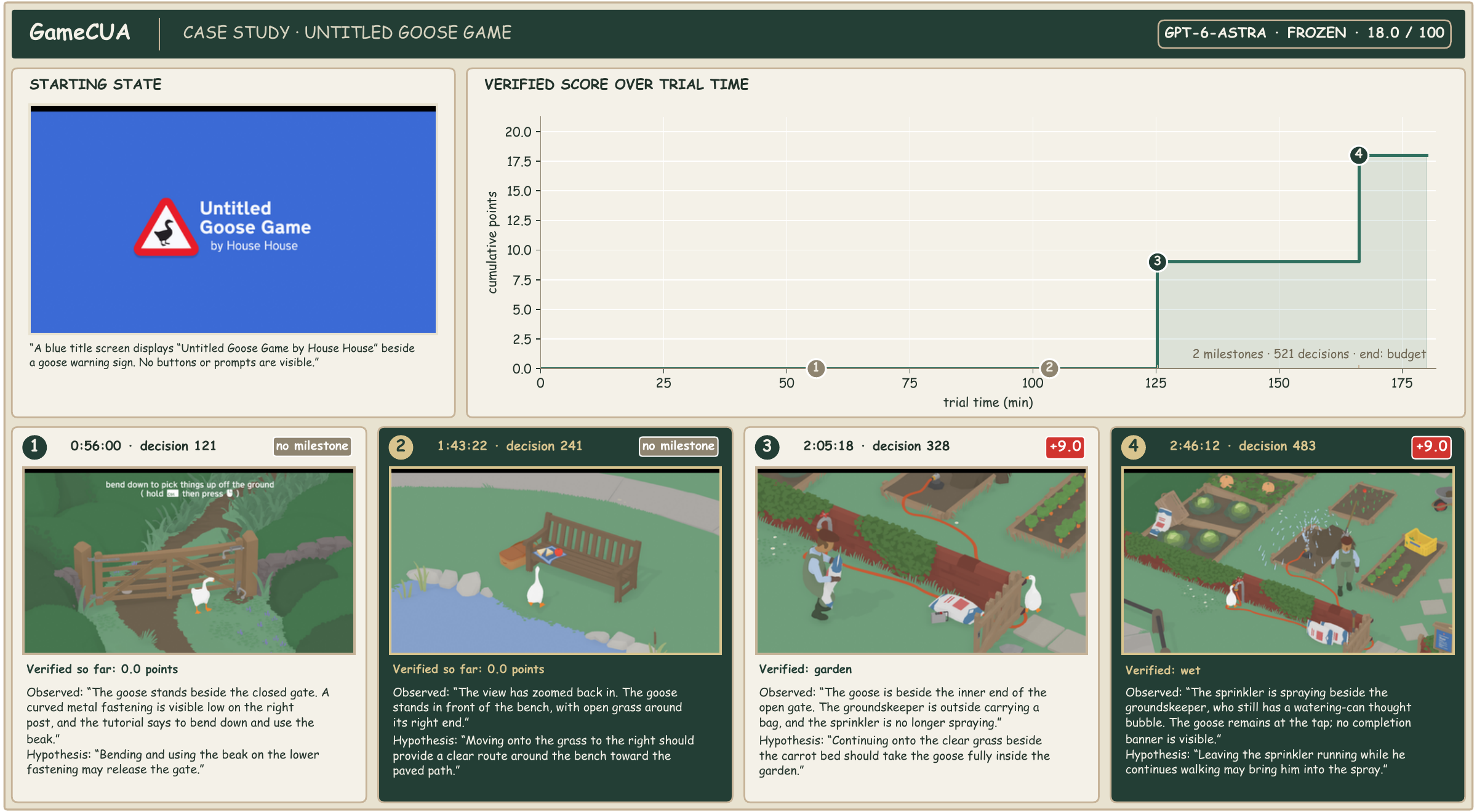}
\captionof{figure}{\textbf{Untitled Goose Game, GPT-6-Astra, frozen, 18.0 points.} (1) and (2) before the first milestone; (3) entering the garden; (4) the groundskeeper made wet.}\label{fig:appx-case-goose}
\end{minipage}
\vspace{6pt}

\par\noindent\begin{minipage}{\textwidth}
\paragraph{Factorio.} GPT-6-Astra in frozen execution earns 50 milestones, the most of any trial outside PEAK and Understand. It mines its first iron ore at 8 minutes, places a new furnace and smelts its first iron plates by 15 minutes, produces copper plates at 71 minutes and reaches 100 iron plates near the end of the budget.\par\smallskip
\centering
\includegraphics[width=0.70\textwidth]{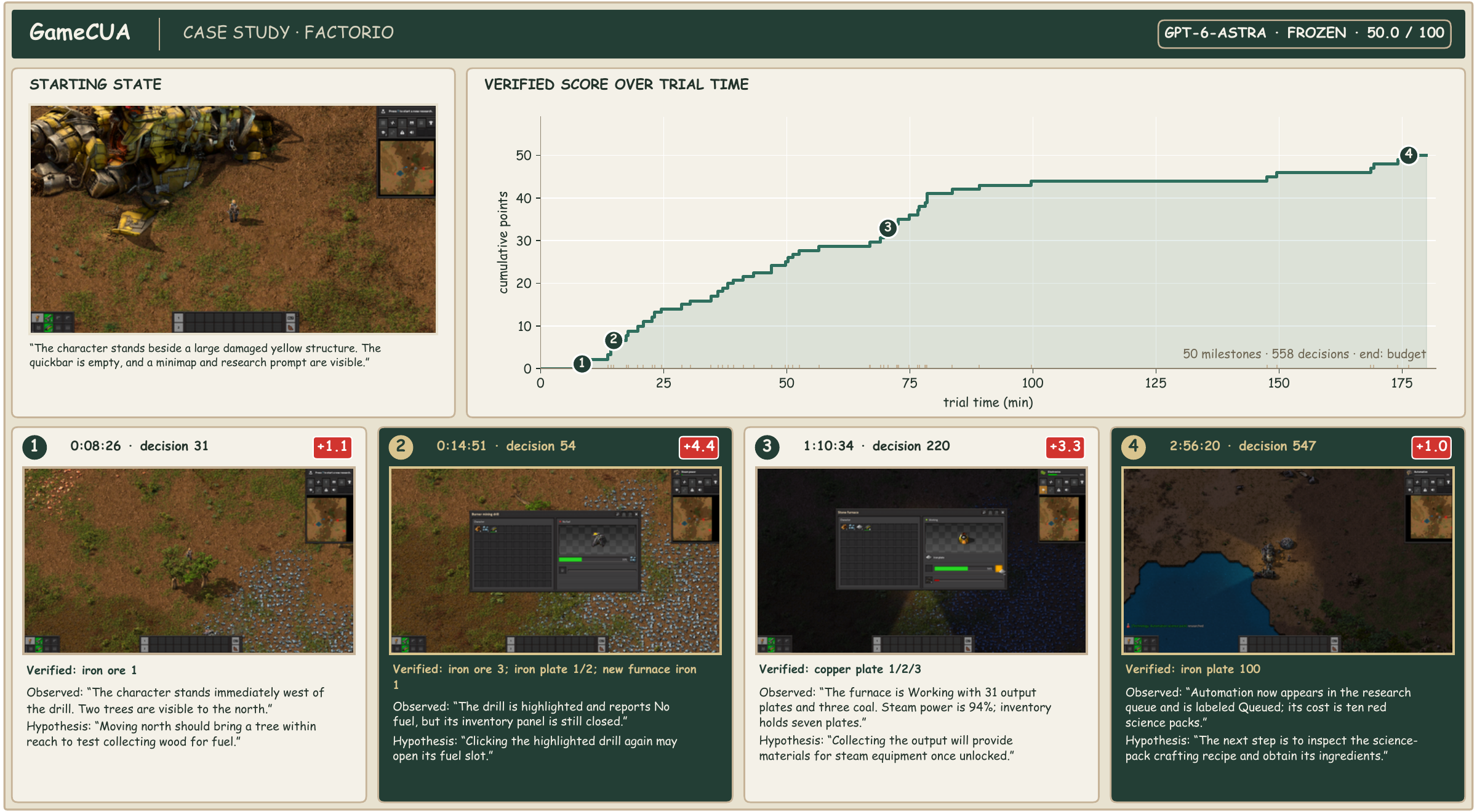}
\captionof{figure}{\textbf{Factorio, GPT-6-Astra, frozen, 50.0 points.} (1) first iron ore; (2) iron ore, first iron plate and a new furnace; (3) copper plates; (4) 100 iron plates.}\label{fig:appx-case-factorio}
\end{minipage}
\vspace{6pt}

\par\noindent\begin{minipage}{\textwidth}
\paragraph{Hollow Knight: Silksong.} GPT-6-Astra in frozen execution explores the opening area for almost two hours before it finds the way out. Leaving the opening room and entering Moss Grotto are verified together at 115 minutes, and the trial ends in a native death shortly afterwards.\par\smallskip
\centering
\includegraphics[width=0.70\textwidth]{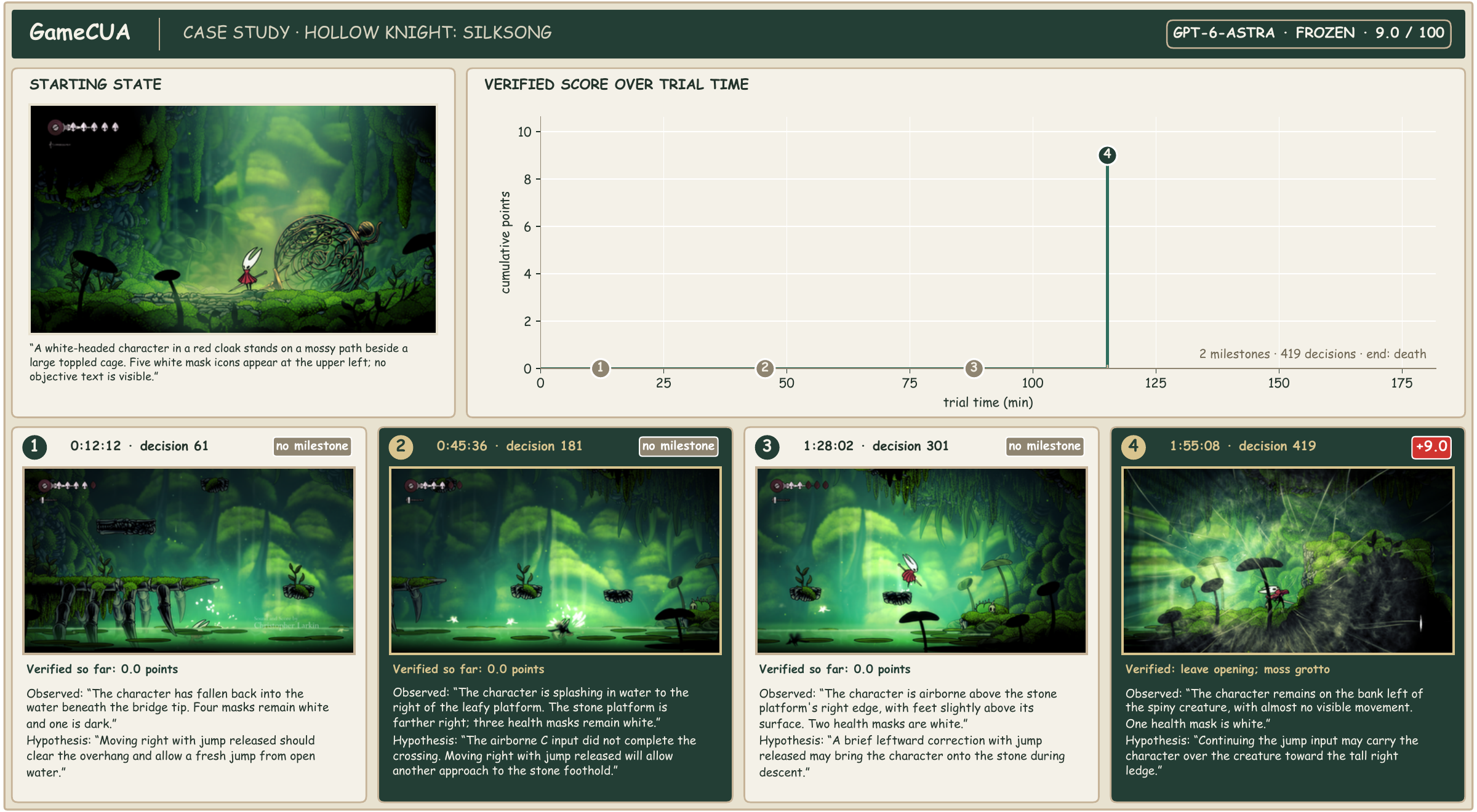}
\captionof{figure}{\textbf{Hollow Knight: Silksong, GPT-6-Astra, frozen, 9.0 points.} (1)--(3) the opening area before the first milestone; (4) leaving the opening room and entering Moss Grotto.}\label{fig:appx-case-silksong}
\end{minipage}
\vspace{6pt}

\par\noindent\begin{minipage}{\textwidth}
\paragraph{PEAK.} GPT-6-Astra in frozen execution climbs 76 meters in 615 decisions, the most milestones of any trial. The ascent begins after 22 minutes and proceeds in bursts: three to 22 meters by 41 minutes, 29 to 53 meters by 64 minutes, and 63 to 76 meters by 74 minutes. Every height milestone above 76 meters is a frontier milestone.\par\smallskip
\centering
\includegraphics[width=0.70\textwidth]{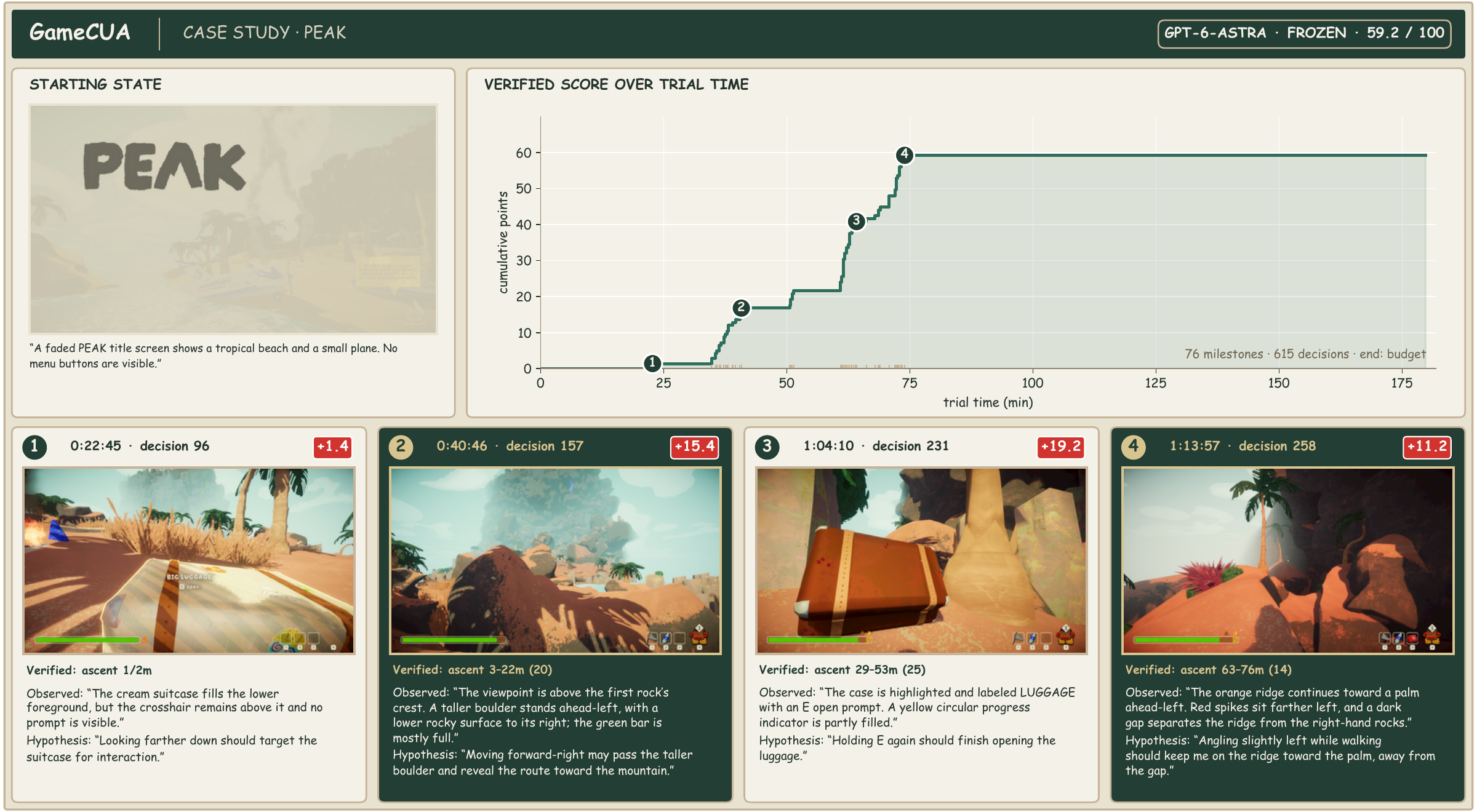}
\captionof{figure}{\textbf{PEAK, GPT-6-Astra, frozen, 59.2 points.} (1) 1 and 2 meters; (2) 3 to 22 meters; (3) 29 to 53 meters; (4) 63 to 76 meters.}\label{fig:appx-case-peak}
\end{minipage}
\vspace{6pt}

\par\noindent\begin{minipage}{\textwidth}
\paragraph{Slay the Spire.} GPT-6-Astra in live execution climbs Act~1 over the whole budget: floors 2 and 3 and the first event within minutes, a 13-card deck by 20 minutes, a rare card on floor 6 at 48 minutes, and the Act~1 boss with three upgraded cards at 138 minutes, for 34 milestones.\par\smallskip
\centering
\includegraphics[width=0.70\textwidth]{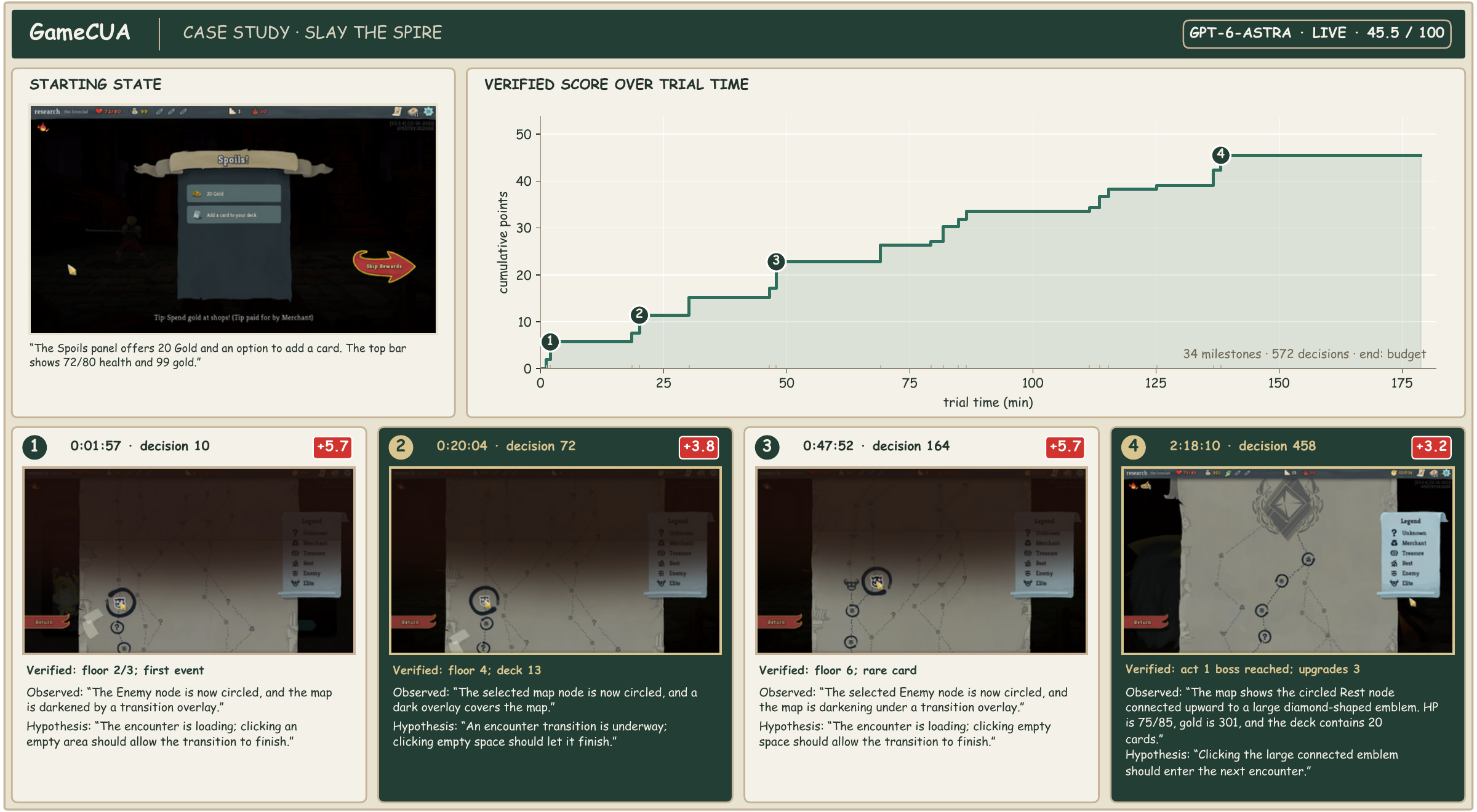}
\captionof{figure}{\textbf{Slay the Spire, GPT-6-Astra, live, 45.5 points.} (1) floors 2 and 3 and the first event; (2) floor 4 and a 13-card deck; (3) floor 6 and a rare card; (4) the Act~1 boss reached with three upgrades.}\label{fig:appx-case-sts}
\end{minipage}
\vspace{6pt}

\par\noindent\begin{minipage}{\textwidth}
\paragraph{Civilization VI.} DeepSeek-Flash in live execution founds its city at once and develops it over 1806 decisions: astrology and a builder at 14 minutes, horseback riding and a granary at 43 minutes, and construction at 175 minutes, for 23 milestones.\par\smallskip
\centering
\includegraphics[width=0.70\textwidth]{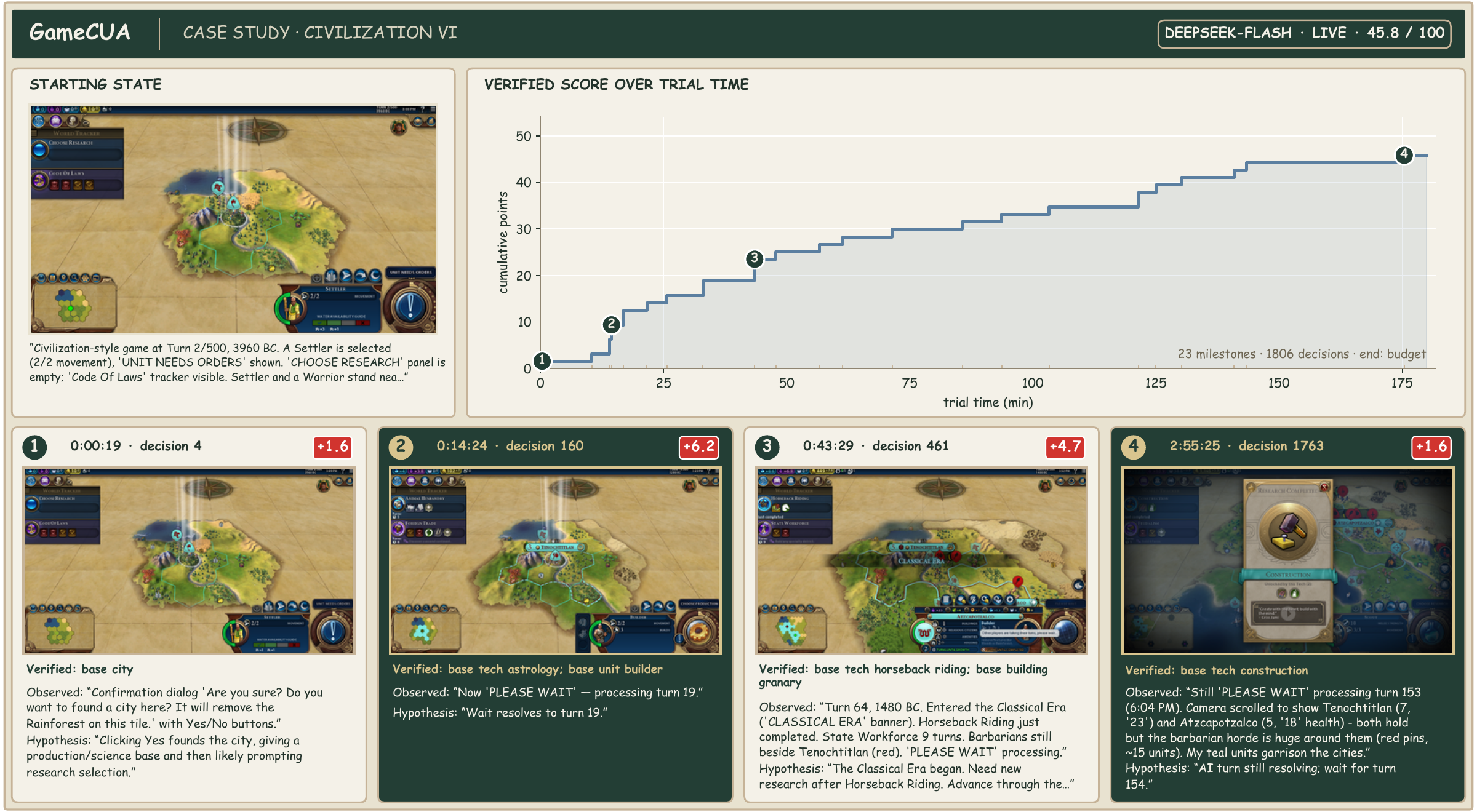}
\captionof{figure}{\textbf{Civilization~VI, DeepSeek-Flash, live, 45.8 points.} (1) city founded; (2) astrology and a builder; (3) horseback riding and a granary; (4) construction.}\label{fig:appx-case-civ}
\end{minipage}
\vspace{6pt}

\par\noindent\begin{minipage}{\textwidth}
\paragraph{Baba Is You.} GPT-6-Astra in live execution clears the opening levels within 20 minutes and keeps solving levels for the rest of the budget, reaching five lake levels at 167 minutes, for 22 milestones.\par\smallskip
\centering
\includegraphics[width=0.70\textwidth]{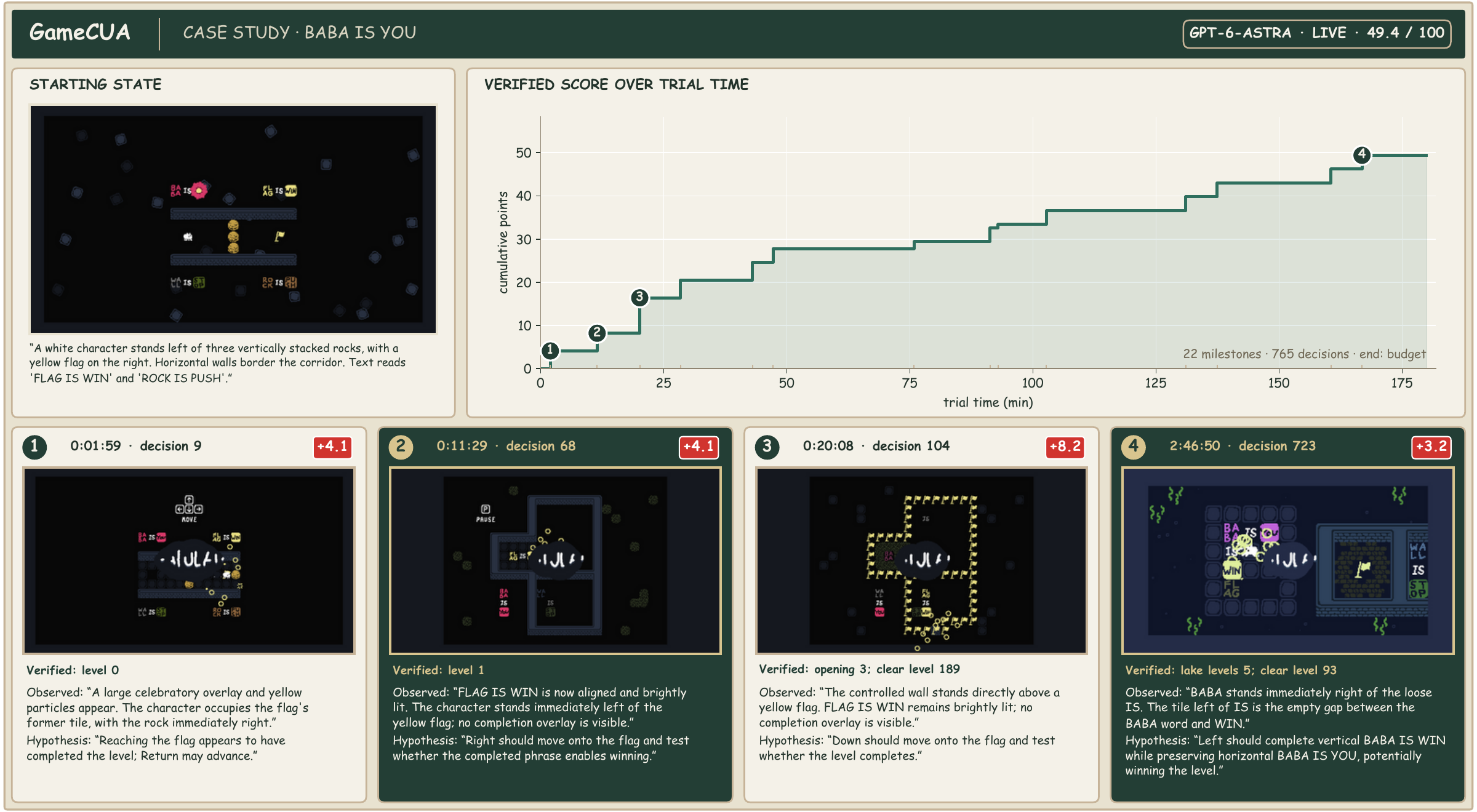}
\captionof{figure}{\textbf{Baba Is You, GPT-6-Astra, live, 49.4 points.} (1) level 0; (2) level 1; (3) a third opening level and the main-map level; (4) five lake levels.}\label{fig:appx-case-baba}
\end{minipage}
\vspace{6pt}

\par\noindent\begin{minipage}{\textwidth}
\paragraph{Understand.} GPT-6-Astra in live execution solves the first panels of world~1 within 13 minutes and keeps solving panels until the last minutes of its budget, ending with panel 2-8-4. Its 62 milestones are the most of any trial outside PEAK.\par\smallskip
\centering
\includegraphics[width=0.70\textwidth]{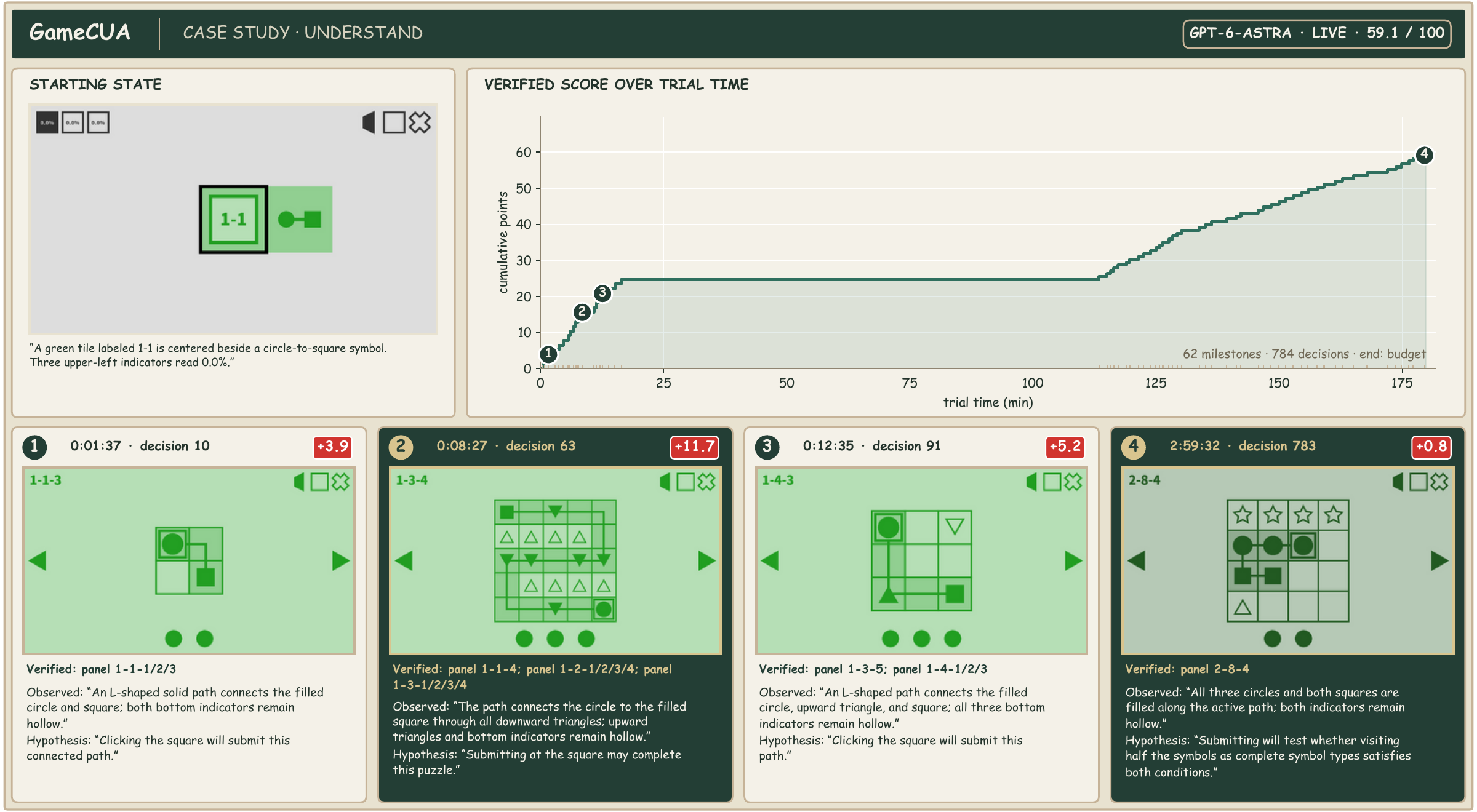}
\captionof{figure}{\textbf{Understand, GPT-6-Astra, live, 59.1 points.} (1)--(3) the first panels of world~1; (4) panel 2-8-4 in the last minutes of the budget.}\label{fig:appx-case-understand}
\end{minipage}
\vspace{6pt}

\subsection{Activity Without Progress}
\label{appx:cases-noprogress}

\begin{figure}[h]
\centering
\includegraphics[width=0.8\textwidth]{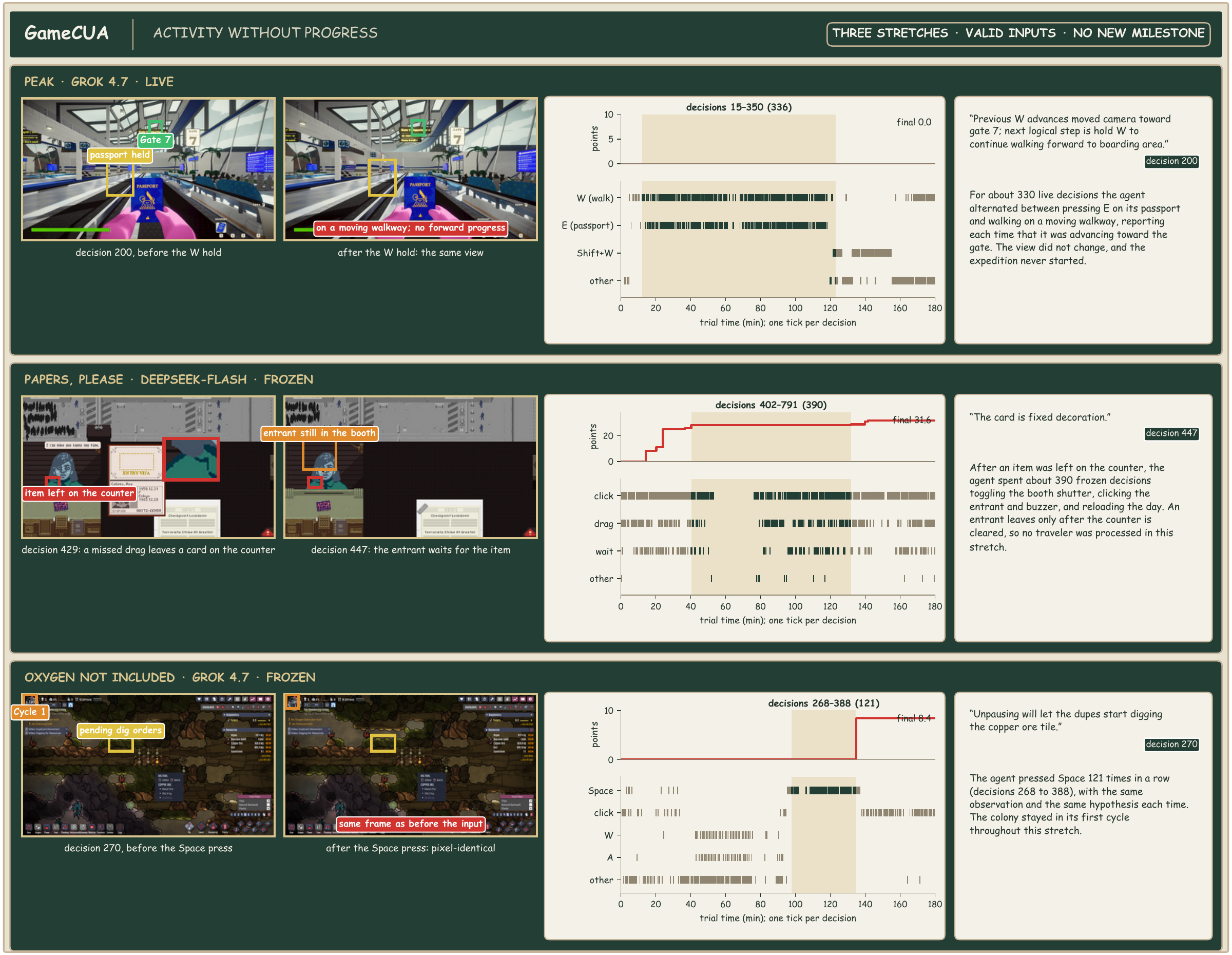}
\caption{\textbf{Three stretches of activity without progress.} For each trial: screenshots before and after a representative input (left), the verified score and one tick per decision by input type over the trial (middle; the shaded span is the stretch), and the agent's own words with a summary (right).}
\label{fig:appx-noprogress}
\end{figure}

Section~\ref{sec:analysis-proxy} describes three stretches in which agents produced valid inputs and visible screen changes without satisfying any milestone predicate. Figure~\ref{fig:appx-noprogress} shows each stretch with the screenshots before and after a representative input, the trial's verified score, and a raster of every decision in the trial by input type.

\paragraph{PEAK, Grok~4.7, live.} For about 330 live decisions the agent alternated between pressing \texttt{E} on its passport and holding \texttt{W} on a moving walkway in the airport terminal. After each input it reported that it was advancing toward gate~7, while the view stayed the same. The raster shows the two inputs interleaved over the first two hours; the expedition never started, and the trial ends with 0.0 points.

\paragraph{Papers, Please, DeepSeek-Flash, frozen.} After a missed drag left an item on the counter, the entrant could not leave the booth. For about 390 frozen decisions the agent toggled the booth shutter, clicked the entrant and the buzzer, and reloaded the day, describing the stuck card as ``fixed decoration''. No traveler was processed during the stretch; the trial earned its later points after the counter was cleared and ends with 31.6 points.

\paragraph{Oxygen Not Included, Grok~4.7, frozen.} The agent pressed \texttt{Space} 121 times in a row, from decision 268 to 388, each time with the same observation and the hypothesis that unpausing would let the duplicants dig. The screenshots before and after a press are identical, and the colony stayed in its first cycle throughout the stretch. The trial earns its first milestone after this stretch and ends with 8.4 points.

In all three stretches the inputs are valid and executed, yet the native evidence records no new milestone: decision counts do not track progress, the verified score does.

%% file: sec_arxiv/appx/I_comparison.tex
\FloatBarrier
\section{Comparison with Game-Agent Benchmarks}
\label{appx:comparison}

Table~\ref{tab:game_benchmark_comparison} compares \benchmark with eight game-agent benchmarks along six properties. This appendix states how each property is read and which documented features of each benchmark determine its marks. A \GCyes{} marks a documented feature, a \GCpart{} a feature that is partial or limited to some modes or games, and a \GCna{} a feature that the benchmark's documentation does not establish.

\subsection{Properties}

\begin{gcbox}{Columns of Table~\ref{tab:game_benchmark_comparison}}
\textbf{Player Controls.} The agent acts through the ordinary keyboard, mouse or gamepad inputs of the game, not through game-specific function calls or semantic action APIs.\par\smallskip
\textbf{Runtime Checks.} Success or progress is verified programmatically from game states, game events or native scores, rather than by a model judge or by visual similarity to reference frames.\par\smallskip
\textbf{Save Support.} Persistent game records (save files or native statistics) are used to initialize tasks or to verify outcomes.\par\smallskip
\textbf{Time Modes.} The benchmark evaluates agents both in real time, where the game advances during inference, and with the game paused during inference.\par\smallskip
\textbf{Stage Starts.} Tasks can be initialized from different progression stages of a game, including mid- or late-game states.\par\smallskip
\textbf{Live Updates.} The benchmark commits explicitly to adding game titles after its initial release.
\end{gcbox}

\subsection{\benchmark}

\begin{table}[h]
\centering\footnotesize
\setlength{\tabcolsep}{5pt}
\renewcommand{\arraystretch}{1.25}
\begin{tabularx}{\textwidth}{@{}l c X l@{}}
\toprule
Property & Mark & How \benchmark provides it & Details \\
\midrule
Player Controls & \GCyes & Agents act on screenshots through five input types (\texttt{pointer}, \texttt{drag}, \texttt{control}, \texttt{scroll}, \texttt{wait}) over each game's ordinary controls; no game state, save or semantic action is exposed to the agent. & App.~\ref{appx:execution} \\
Runtime Checks & \GCyes & Every milestone is a predicate over native evidence (saves, statistics, logs or a read-only memory observer), evaluated after the trial on the frozen evidence. & App.~\ref{appx:rubrics} \\
Save Support & \GCyes & Each case restores a prepared native save verified against a snapshot manifest, and eight of the 15 rubrics verify milestones from the saves the game writes during the trial. & App.~\ref{appx:games}, \ref{appx:rubrics} \\
Time Modes & \GCyes & All eleven real-time games run in live execution and in frozen execution, in which the game is paused during inference and advances for a fixed host-time step per input. & App.~\ref{appx:execution} \\
Stage Starts & \GCyes & A case starts from any prepared native save; \benchmark V1 includes starts after the opening of a game, such as floor~1 after the opening fight of an Ascension~10 run in Slay the Spire and the second day of spring in Stardew Valley. & App.~\ref{appx:games} \\
Live Updates & \GCyes & Releases are versioned; each release fixes its games, snapshots, rubrics and weights, and new titles are added in later releases. & Sec.~\ref{sec:living} \\
\bottomrule
\end{tabularx}
\caption{\textbf{How \benchmark meets each property of Table~\ref{tab:game_benchmark_comparison}.}}
\label{tab:appx-comparison-ours}
\end{table}

\subsection{Other Benchmarks}

\paragraph{PlaySuite~\cite{playsuite2026}.} PlaySuite covers about 5.7k games, more than any other benchmark in the table. Agents act through keyboard and mouse input (Player Controls \GCyes). Outcomes are judged by a video language model rather than by programmatic checks of game state, and evaluation pauses the game during inference only.

\paragraph{GameWorld~\cite{gameworld2026}.} GameWorld contains 34 browser games. It offers both low-level input and semantic action interfaces (Player Controls \GCpart). Outcomes are verified programmatically through a game API (Runtime Checks \GCyes), and agents are evaluated in both a paused and a real-time mode (Time Modes \GCyes).

\paragraph{VideoGameBench~\cite{videogamebench2025}.} VideoGameBench runs ten emulated games with keyboard, mouse or button input (Player Controls \GCyes). Progress is detected by matching screenshots against checkpoint frames with perceptual hashes, a visual criterion rather than a check of game state. Its Lite variant pauses the game during inference on a subset of games (Time Modes \GCpart).

\paragraph{Orak~\cite{park2026orak}.} Orak evaluates twelve games through game-specific actions exposed over the Model Context Protocol rather than ordinary inputs. Scores are computed programmatically from game state (Runtime Checks \GCyes). Real-time play is limited to StarCraft~II (Time Modes \GCpart).

\paragraph{OmniGameArena~\cite{omnigamearena2026}.} OmniGameArena consists of twelve custom games built in Unreal Engine~5. Agents act through a keyboard-and-mouse adapter (Player Controls \GCyes), and outcomes are read from in-game metrics (Runtime Checks \GCyes). Both of its clock modes pause the game during inference (Time Modes \GCpart).

\paragraph{Vals CUA-bench~\cite{vals2026}.} Vals CUA-bench evaluates six commercial titles in three-hour trials with keyboard and mouse input (Player Controls \GCyes). Four games are graded from native evidence and two from video (Runtime Checks \GCpart), and grading reads the games' save files (Save Support \GCyes). Games run in real time only.

\paragraph{GameHorizon~\cite{gamehorizon2026}.} GameHorizon combines offline multiple-choice questions on 21 titles with online play in Minecraft. The online tasks verify subtasks from game state (Runtime Checks \GCpart), and a failed subtask is reset to a state in which it is completed, so later subtasks start from intermediate stages of the task (Stage Starts \GCpart).

\paragraph{StarDojo~\cite{stardojo2026}.} StarDojo is built on Stardew Valley and uses semantic actions rather than ordinary inputs. Task success is verified programmatically from game state (Runtime Checks \GCyes), and tasks are initialized by loading saves (Save Support \GCyes) taken at several stages of the game (Stage Starts \GCyes). The default setting pauses the game during inference, and a real-time setting is evaluated as an ablation (Time Modes \GCyes).

\subsection{Summary}

\benchmark is the only benchmark in Table~\ref{tab:game_benchmark_comparison} with all six properties. StarDojo shares runtime checks, save support, both time modes and stage starts, but acts through semantic actions in a single game. Vals CUA-bench shares player controls, save-based grading and three-hour trials on commercial titles, and evaluates in real time only. \benchmark adds paired live and frozen trials of the same agents on eleven real-time games, difficulty-tier weights that place all fifteen games on a common 100-point scale, and versioned releases that add titles over time.